\documentclass[10pt,twocolumn,letterpaper]{article}

\usepackage[pagenumbers]{s001}

\usepackage{cuted}
\usepackage{tikz}     %
\usepackage{listings} %
\lstdefinestyle{pytorch}{language=Python, basicstyle=\ttfamily\footnotesize\color{ink}, columns=fullflexible,
  keepspaces=true, showstringspaces=false, keywordstyle=\color{cin}\bfseries, commentstyle=\color{zqdk},
  emph={where}, emphstyle=\color{zqcz}\bfseries, aboveskip=0pt, belowskip=0pt,
  backgroundcolor=\color{panel}, frame=single, framerule=0pt, framesep=4pt, xleftmargin=4pt, xrightmargin=4pt}
\usepackage{placeins} %
\usepackage{amsthm}
\theoremstyle{plain}
\newtheorem{ricetheorem}{Theorem}
\newtheorem{ricelemma}[ricetheorem]{Lemma}
\newtheorem{riceproposition}[ricetheorem]{Proposition}

\definecolor{rice-axx}{HTML}{E03C31}
\definecolor{rice-axy}{HTML}{2E9E4F}
\definecolor{rice-axz}{HTML}{2F6FDE}
\usetikzlibrary{arrows.meta}

\definecolor{zqdu}{rgb}{1, 0.6, 0.6}
\definecolor{zqdt}{rgb}{1, 0.8, 0.6}
\definecolor{zqdv}{rgb}{1, 1, 0.6}
\newcommand{\zqcm}{\cellcolor{zqdu}\bfseries}
\newcommand{\zqcn}{\cellcolor{zqdt}}
\newcommand{\zqco}{\cellcolor{zqdv}}

\newcommand{\method}{\leavevmode Atlas\xspace} %
\newcommand{\zql}{RICE\xspace}                                 %
\newcommand{\zqy}{{\underline R}igid {\underline I}nvariant {\underline C}amera {\underline E}ncoding\xspace} %

\newcommand{\vx}{\mathbf{x}}       %
\newcommand{\vz}{\mathbf{z}}       %
\newcommand{\veps}{\bm{\epsilon}}  %
\newcommand{\vv}{\mathbf{v}}       %
\newcommand{\vq}{\mathbf{q}}       %
\newcommand{\vk}{\mathbf{k}}       %
\newcommand{\vd}{\mathbf{d}}       %
\newcommand{\vb}{\mathbf{b}}       %
\newcommand{\vy}{\mathbf{y}}       %
\newcommand{\vu}{\mathbf{u}}       %

\newtoggle{zqed}

\newcommand{\zqcc}{Autoregressive View Synthesis from Reconstruction to Generation}

\makeatletter
\NewDocumentEnvironment{prebuilt}{s O{} m +b}{\includegraphics{#3}}{}
\newcommand{\zqcd}[1]{}
\makeatother

\usepackage{s002}
\hypersetup{allcolors=zqda} %
\toggletrue{zqed} %
\usepackage{stfloats} %
\makeatletter
\patchcmd{\NAT@citexnum}{\NAT@parse{\@citeb}}{\Hy@backout{\@citeb}\NAT@parse{\@citeb}}{}{}
\makeatother

\title{\method: \zqcc}
\makeatletter
\patchcmd{\@maketitle}{\vskip .375in}{\vspace*{-14pt}}{}{}
\patchcmd{\@maketitle}{\vspace*{24pt}}{\vspace*{10pt}}{}{}
\patchcmd{\@maketitle}{\vspace*{12pt}}{\vspace*{2pt}}{}{}
\makeatother
\author{%
\hspace*{-\tabcolsep}\parbox{\textwidth}{\centering\normalsize
\method{} Team: \mbox{Keunhong Park$^{\dagger}$}, \mbox{Justin Johnson$^{\dagger}$},
\mbox{Ben Mildenhall$^{\dagger}$}, \mbox{Panini Bhamidipati$^{*}$}, \mbox{Jason Bunk$^{*}$},
\mbox{Minhao Chen$^{*}$}, \mbox{Zeyi Chen$^{*}$}, \mbox{Jen-Hao Cheng$^{*}$}, \mbox{Karan Desai$^{*}$},
\mbox{Mohamed El Banani$^{*}$}, \mbox{Raghav Garg$^{*}$}, \mbox{Nikunj Gupta$^{*}$}, \mbox{Winnie Lin$^{*}$},
\mbox{Baqiao Liu$^{*}$}, \mbox{Bailey Miller$^{*}$}, \mbox{Eryn Qian$^{*}$}, \mbox{Katja Schwarz$^{*}$},
\mbox{Gowthami Somepalli$^{*}$}, \mbox{Chris Wendler$^{*}$}, \mbox{Chao-Yuan Wu$^{*}$},
\mbox{Chongjie Ye$^{*}$}, \mbox{Hao Zhang$^{*}$}, \mbox{Bingbing Zhuang$^{*}$}, \mbox{Daniel Chao$^{\S}$},
\mbox{Mukesh Hira$^{\S}$}, \mbox{Yi Hua$^{\S}$}, \mbox{Eunjae Kim$^{\S}$}, \mbox{Neilson Koerner-Safrata$^{\S}$}, \mbox{Oscar Lorentzon$^{\S}$},
\mbox{Anushka Sagar$^{\S}$}, \mbox{Joned Sarwar$^{\S}$}, \mbox{Madhumitha Sivaraj$^{\S}$}, \mbox{Vibhaa Sivaraman$^{\S}$},
\mbox{Andreas Sundquist$^{\S}$}, \mbox{Zach Teed$^{\S}$}, \mbox{David Tian$^{\S}$}, \mbox{Jos van der Westhuizen$^{\S}$},
\mbox{Yunhua Zhang$^{\S}$}, \mbox{Yufeng Zhou$^{\S}$}, \mbox{Martin Casado$^{\circ}$}, \mbox{Bardienus Duisterhof$^{\circ}$},
\mbox{Sheldon Lewis$^{\circ}$}, \mbox{Alexander Mcneilly$^{\circ}$}, \mbox{David Pantera$^{\circ}$},
\mbox{Li Fei-Fei$^{\ddagger}$}\\[5pt]
World Labs\\[3pt]
{\small $^{\dagger}$Project Lead, $^{*}$Core Contributor, $^{\S}$Contributor, $^{\circ}$Intern,
$^{\ddagger}$Scientific Leadership}}\hspace*{-\tabcolsep}}

\begin{document}

\addtocontents{toc}{\protect\setcounter{tocdepth}{-1}}

\maketitle
\makeatletter
{\def\@thefnmark{}\H@@footnotetext{$^{*\S\circ}$Listed alphabetically within each group, with equal contribution.}}
\makeatother

\begin{strip}
\centering
\vspace*{-\stripsep}\vspace*{-20pt}%
\definecolor{cin}{HTML}{3A5A8C}
\definecolor{zqcz}{HTML}{E07A5F}
\definecolor{ink}{HTML}{1F2937}
\definecolor{zqdk}{HTML}{6B7280}
\definecolor{zqdi}{HTML}{D1D5DB}
\definecolor{panel}{HTML}{F3F4F6}
\colorlet{zqcy}{zqcz!32}
\tikzset{role/.style={line width=0.9pt, rounded corners=1pt}}
\tikzset{tag/.style={font=\scriptsize, fill=white, fill opacity=0.85, text opacity=1, rounded corners=0.6pt, inner sep=0.6pt}}
\definecolor{zqdq}{HTML}{D6E2EB}
\definecolor{zqdr}{HTML}{F4F7F9}
\definecolor{sun}{HTML}{EBCB8B}
\definecolor{zqdn}{HTML}{AEBCC9}
\definecolor{zqdj}{HTML}{86A09B}
\definecolor{field}{HTML}{5B7A6C}
\definecolor{pine}{HTML}{38544A}
\def\vw{0.98}\def\vh{0.58}
\newcommand{\view}[6]{%
  \begin{scope}[shift={(#1,#2)}, xscale=\vw, yscale=\vh]
    \begin{scope}
      \clip[rounded corners=0.8pt] (0,0) rectangle (1,1);
      
        \fill[top color=zqdq, bottom color=zqdr] (0,0) rectangle (1,1);
        \fill[sun] ({0.74-0.05*#3},0.76) ellipse (0.055 and {0.055*\vw/\vh});
        \def\cr{zqdn}\def\ch{zqdj}\def\cf{field}\def\ct{pine}
      
      \fill[\cr, xshift={-0.3*#3*\vw cm}] (-1,0.5) -- (-0.7,0.66) -- (-0.5,0.56) -- (-0.28,0.73) -- (-0.08,0.58)
        -- (0.12,0.7) -- (0.3,0.6) -- (0.5,0.8) -- (0.7,0.6) -- (0.86,0.69) -- (1.05,0.55) -- (1.3,0.71)
        -- (1.5,0.58) -- (1.75,0.68) -- (2,0.55) -- (2,0) -- (-1,0) -- cycle;
      \fill[\ch, xshift={-0.75*#3*\vw cm}] plot[smooth] coordinates {(-1.5,0.42) (-1,0.5) (-0.5,0.4) (0,0.49)
        (0.45,0.37) (0.9,0.5) (1.4,0.39) (1.9,0.48) (2.5,0.42)} -- (2.5,0) -- (-1.5,0) -- cycle;
      
        \fill[\cf, xshift={-1.4*#3*\vw cm}] plot[smooth] coordinates {(-2,0.24) (-1.3,0.3) (-0.6,0.2) (0,0.27)
          (0.6,0.17) (1.2,0.28) (1.8,0.2) (2.5,0.26) (3,0.22)} -- (3,0) -- (-2,0) -- cycle;
      
      \begin{scope}[xshift={-1.4*#3*\vw cm}]
        \foreach \tx in {-0.9,0.2,1.3,2.4}{
          \fill[\ct] ({\tx-0.036},0.14) -- (\tx,0.47) -- ({\tx+0.036},0.14) -- cycle;
          \fill[\ct] ({\tx+0.042},0.12) -- ({\tx+0.07},0.36) -- ({\tx+0.098},0.12) -- cycle;}
      \end{scope}
      
    \end{scope}
    \draw[black!22, line width=0.3pt, rounded corners=0.8pt] (0,0) rectangle (1,1);
  \end{scope}}

\begin{prebuilt}{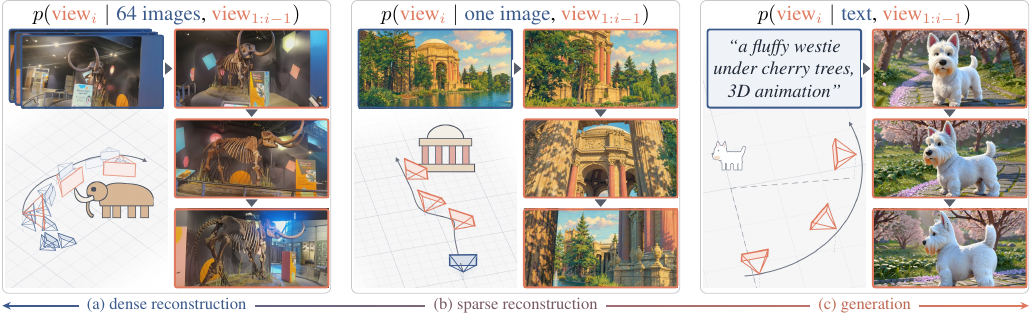}\end{prebuilt}
\vspace{-6mm}
\captionsetup{hypcap=false}
\captionof{figure}{
\textbf{\method treats reconstruction and generation as endpoints of one spectrum}. Inputs in \textcolor{cin}{blue} and outputs in \textcolor{zqcz}{orange}.
}
\captionsetup{hypcap=true}
\label{zqreh}%
\end{strip}

\begin{abstract}
Reconstructing and generating 3D worlds are critical problems in computer vision and AI that share the requirement of producing consistent views of a world.
Yet the community has studied reconstruction and generation as separate tasks.
We argue that they lie at opposite ends of a single spectrum with inputs that constrain it to varying degrees.
We present \method, a framewise autoregressive model, which spans this spectrum and unifies the two tasks.
\method is a diffusion model that operates on text, images, depth maps, and timestamps, producing one frame at a time conditioned on prior frames, whether observed or generated.
We introduce a novel camera encoding scheme and represent worlds as posed spacetime images.
This design allows \method to train on large-scale image and video data.
On novel view synthesis benchmarks, \method beats previous methods in nearly every setting, from dense to sparse inputs.
When post-trained on depth data, \method outperforms specialist models designed for 3D reconstruction.
Project page: \href{https://worldlabs.ai/blog/atlas-paper}{\textup{\texttt{worldlabs.ai/blog/atlas-paper}}}
\end{abstract}
\vspace{-2mm}

\section{Introduction}
\label{zqrkc}

Recreating the real world (\emph{reconstruction}) and imagining potential worlds (\emph{generation})
are important problems in computer vision and AI,
with broad applications spanning media (e.g., gaming, film), design (e.g., architecture, engineering), and physical AI (e.g., robotics, industrial automation).
Just as language models are general engines for processing and generating text,
\emph{world models} promise to be general engines for reconstructing and generating worlds.

Reconstruction and generation have historically been treated as separate tasks, each with its own subcommunity and specialized approaches.
We instead view them as endpoints of a spectrum and unify them through the lens of \emph{view synthesis}.
Both must produce mutually consistent output views from inputs that describe a world; they differ in how tightly these inputs constrain the outputs (\cref{zqreh}).
Dense reconstruction from many input views tightly constrains the outputs; text-to-world can have many plausible outputs.

We believe that \emph{views are all you need} for world modeling.
A set of images of a world captured from different positions in space and time provides a flexible, universal representation with minimal inductive bias.
Building on views also enables training on abundant image and video data.
When required, explicit 3D representations can be recovered from generated views to facilitate integration with other systems, such as game engines, simulators, and on-device renderers.

We use these principles to design \method,
a framewise autoregressive model
unifying generation and reconstruction.
Trained from scratch on large-scale image and video data,
\method combines three key technical innovations:

{\bf \method is an autoregressive diffusion model} (\cref{zqrjx}).
It operates on sequences of text, images, and depth maps, denoising each frame conditioned on prior frames.
It processes any number of inputs, covering a full spectrum of generation and reconstruction tasks.
We compare several ways to train autoregressive diffusion models
and identify \emph{teacher forcing} as simple and scalable.
Our final model trains with a native context of 128 frames
but generates thousands of view-consistent frames with non-sequential \emph{rollout orders}.

{\bf \method represents worlds as sets of posed images} (\cref{zqrjy}).
{}
Each image may carry a camera (intrinsics and extrinsics), a wall-clock timestamp, or both.
We introduce \emph{\zql} (\zqy), a camera conditioning mechanism that handles varying resolutions, aspect ratios, and intrinsics.
We introduce \emph{scale anchors} to resolve single-view scale ambiguity,
and use \emph{time control} to disentangle space and time in dynamic scenes.

{\bf \method predicts 3D by pretraining on 2D} (\cref{zqrkd}). 
Pretraining on large-scale image and video data gives \method an implicit understanding of 3D. We post-train it on smaller depth datasets to obtain \method-3D, which also predicts depth maps and Gaussian splats from posed images. Both image and video pretraining improve explicit 3D prediction.

We are not the first to attempt unifying reconstruction and generation.
Prior work used generative models to produce novel views
in 3D~\cite{zqrjf,zqrpy,zqrrv}
and 4D~\cite{zqrqf,zqrpz}. Such models can aid explicit 3D reconstruction~\cite{zqrqg,zqrep}.
We generalize and scale these approaches with one autoregressive model.

{\bf \method achieves state-of-the-art performance across generation and reconstruction}.
On consistent world generation, it surpasses prior commercial video generation systems.
On novel view synthesis from sparse to dense reconstruction, \method outperforms optimization-based, feedforward, and generative methods in nearly every setting (\cref{zqrke}).
On explicit 3D reconstruction, \method-3D exceeds prior specialist models, including
VGGT-$\Omega$~\cite{zqrpx}, $\pi^3$~\cite{zqrpt},
and InfiniSplat v2~\cite{zqrfh}.
On 4D reconstruction and generation, \method outperforms prior work.
We believe \method will underpin future world models.

\section{Related work}
\label{zqrkf}

\method is a single model that reconstructs the observed parts of a scene and generates the unobserved ones, in both appearance and geometry.
Prior work falls along the same two axes:
observed or unobserved scene, and geometry or appearance.
We give an overview below and details in \cref{zqrld}.

\zqbx{3D reconstruction.}
Early approaches fit statistical or learned shape models~\cite{zqrs,zqrqd,zqrie,zqrin,zqrhv}; recent models predict a full 3D object from an image or text~\cite{zqrfe,zqrhi,zqrgs,zqriu,zqrrq} or from noise~\cite{zqrjm,zqrbb}.
These approaches commit to an explicit 3D representation and often require 3D supervision.
\method generates views directly, which lets it learn from more scalable data and frees it from any one 3D representation,
minimizing inductive bias.

\zqbw{Surface reconstruction.}
Other approaches model only the visible surfaces and recover cameras and geometry through per-scene optimization~\cite{zqrpd,zqrho,zqrmm,zqra,zqrjj,zqrbw,zqrmo,zqrid,zqrmf,zqren,zqrjk,zqrbu,zqrfw}.
Recent approaches predict depth, point maps, or 3D Gaussians in a single forward pass~\cite{zqrpn,zqrgq,zqrpr,zqrpu,zqrpx,zqrpt,zqrhd,zqrfy,zqrps}, which is faster and handles sparser inputs.
\method models both the visible and the unobserved parts of a scene, and we can post-train it to predict depth and 3D Gaussians when an explicit 3D representation is needed. 

\zqbw{Novel view synthesis.}
Novel view synthesis (NVS) renders an observed scene from new viewpoints.
Early work interpolates between input views without explicit geometry~\cite{zqrbe,zqrhs,zqrgr,zqrev}; later methods optimize a per-scene feature volume, radiance field, or set of 3D Gaussians~\cite{zqrmj,zqrhx,zqro,zqrfz}.
These methods are accurate with dense captures but degrade with sparse inputs,
and do not utilize learned priors over large-scale training data.
Methods trained across scenes predict a scene representation~\cite{zqrmk,zqrqz,zqrpm,zqrbd,zqrbk} or regress target views~\cite{zqrel,zqrey,zqrjh,zqrft,zqrmu}. They model only the observed scene and produce blurry outputs elsewhere~(\cref{zqrdc}).
NVS often relies on differentiable rendering,
which can be difficult to incorporate with diffusion training.
\method learns a generative prior from large-scale pretraining and produces sharp outputs where earlier methods degrade.

\zqbw{Generation.}
A complementary line of work generates novel views with limited conditioning.
Early methods generate each view independently~\cite{zqrjf,zqrhj} or from one or a few earlier views~\cite{zqrpy,zqrbc}, so their views are only approximately consistent.
Joint denoising across views improved consistency~\cite{zqrqf,zqrpz,zqrgg,zqrbq}, especially when built on text- and camera-conditioned video models~\cite{zqrfd,zqrt,zqrw,zqreu,zqrpj,zqrif,zqrex,zqrpo,zqrrb,zqrn}. 
Autoregressive approaches enable efficient interactive generation~\cite{zqry,zqriq,zqrfk,zqrmr,zqrja,zqrb}, but they drift over long generations~\cite{zqrhr}.
\method is also autoregressive but generates posed views in any order, which enables long interactive generation with minimal drift (\cref{zqrdd}).

\zqbw{Unifying reconstruction and generation.}
One line of work combines a generative model with per-scene optimization~\cite{zqrru,zqrji,zqrqg,zqrep,zqrjn}, which can be slow.
Two-pathway models use different branches for reconstruction and generation~\cite{zqrgm,zqrba,zqrgl,zqrfm}.
This keeps the tasks separate and often degrades with dense inputs. 
Closer to our approach are conditional generation methods that treat observed and unobserved regions alike~\cite{zqrjd,zqrce,zqrgj,zqrbz,zqrf,zqrbi,zqrmt,zqrg,zqrrb,zqrjc,zqrgh} with recent work on conditional video modeling~\cite{zqrjf,zqrpy,zqrgg,zqrqf,zqrpz,zqrrv,zqrhl,zqrqh}.
These approaches generate well but struggle with input adherence (\cref{zqrnl}). 
\method predicts views directly, with no per-scene optimization or intermediate representation, and generates them autoregressively in any order, so one model covers one input view to hundreds.
\section{\method: Framewise Autoregressive Model} %
\label{zqrjw}

\begin{figure}[t]
\centering
\input{t034.tex}
\begin{prebuilt}{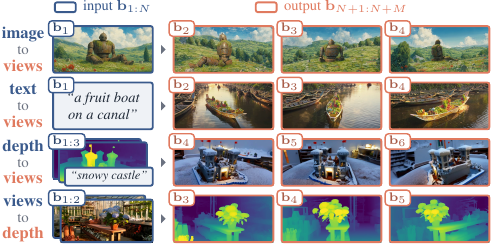}\end{prebuilt}
\caption{
\textbf{\method defines tasks through sequence composition.}
It generates outputs one at a time, each conditioned on blocks before it (\cref{eq:factorization}). The two depth rows use \method-3D (\cref{zqrka}).
}
\label{zqrcw}
\end{figure}

We aim to design a model that handles the full spectrum of tasks from reconstruction to generation (\cref{zqreh}).
We build on the notion that \emph{views are all you need} for representing scenes;
the model should
accept a varying number of views of different types and produce a varying number of output views that are consistent with the inputs and with each other.

\subsection{Autoregressive diffusion}
\label{zqrjx}

\method is an \emph{autoregressive diffusion model} that generates each view of a sequence by diffusion, conditioned on prior views, as in autoregressive video models~\cite{zqrqv,zqrfi,zqrb,zqrff} and block diffusion language models~\cite{zqrj}.

\zqbx{Autoregressive sequences.}
\method operates on \emph{sequences} of text, images, and depth maps in various orders.
Images and depth maps may carry a camera pose, a timestamp, or both.
Sequence modeling unifies inputs and outputs: the input is a prefix, and the output continues it.
Different sequences define different tasks, such as sparse view synthesis, text to views, and depth estimation (\cref{zqrcw}).

Formally, a sequence is a series of \emph{blocks} $\vb_1,\ldots,\vb_{N+M}$, of which the first $N$ are inputs and the last $M$ are outputs.
Each block may contain a variable number of tokens.
Each output depends only on the blocks before it, so we factorize
\begin{equation}
  \vspace{-1mm}
  p(\vb_{N+1:N+M} \mid \vb_{1:N}) = \prod_{i=N+1}^{N+M} p(\vb_i \mid \vb_{1:i-1}).
  \vspace{-1mm}
\label{eq:factorization}
\end{equation}

\begin{figure}[t]
\centering
\input{t010.tex}
\newcommand{\zqi}[1]{\raisebox{-\height}{\includegraphics[page=#1, scale=0.98]{f005.pdf}}}
\zqcd{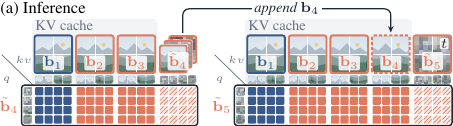}%
\begin{subfigure}{\linewidth}
\centering\zqi{1}\phantomsubcaption\label{zqrcu}
\end{subfigure}\\[5pt]
\newsavebox{\zqk}\sbox{\zqk}{\zqi{3}}%
\newlength{\zqj}\settototalheight{\zqj}{\usebox{\zqk}}%
\begin{subfigure}[t]{\zqg}
\centering
\begin{minipage}[t][\zqj][t]{\linewidth}
\centering\zqi{4}\par\vfill\zqi{2}
\end{minipage}\phantomsubcaption\label{zqrct}
\end{subfigure}\hfill
\begin{subfigure}[t]{\zqh}
\centering\usebox{\zqk}\phantomsubcaption\label{zqrcv}
\end{subfigure}
\caption{
\textbf{Attention masks.}
At inference (a), a noisy block attends to clean blocks in the KV cache and joins it once generated. During training, \emph{diffusion forcing} (b) uses a causal mask with noise added to all target views. Our teacher forcing (c) keeps a clean copy $\vb$ and a noisy copy $\tilde{\vb}$ of each block to match inference better.
}
\label{zqrcs}
\end{figure}

\zqbx{Diffusion.}
We model each conditional distribution with rectified flow~\cite{zqrhh},
using a straight path between a clean image block $\vx$ and Gaussian noise $\veps$:
$\vz_t = (1 - t)\,\vx + t\,\veps$, $t \in [0, 1]$.
As in JiT~\cite{zqrgu}, a diffusion transformer~\cite{zqrir}
$f_\theta$ (\cref{zqrkn}) predicts the clean image block
$\hat{\vx} = f_\theta(\vz_t, t, \vb_{1:i-1})$,
from which the velocity follows as $\hat{\vv} = (\vz_t - \hat{\vx})/t$.
We give each block its own noise level; input views and finished outputs are clean, with $t = 0$.
To sample an output, \method starts from noise $\vz_1$
and integrates $\hat{\vv}$ from $t = 1$ to $t = 0$
while prior blocks stay clean (\cref{zqrcu}).
It then appends the finished block, so each generated view constrains later views.

\zqbx{Block-causal attention.}
\method uses a block-causal attention mask~\cite{zqrrw,zqrqv}, in which each token attends to its own block and all prior blocks.
The mask permits key-value (KV) caching~\cite{zqriv} at inference (\cref{zqrcu}): we compute the keys and values of each denoised block once and reuse them for later blocks.
Bidirectional models~\cite{zqrrv,zqrep} cannot use a KV cache, since later views change earlier keys and values.
\method trains with a native context length of 460K tokens (128 views at $1280{\times}720$).
To reduce cost, every other layer uses local attention, in which each token attends only to its own block (\cref{zqrkn}); we found this has little effect on quality.

\zqbx{Teacher forcing training.}
\label{zqrme}
During training, we need an attention pattern compatible with block-causal inference (\cref{zqrcu}).
One solution is diffusion forcing~\cite{zqrbj} (\cref{zqrct}), in which each output is noised independently and attends to all prior noisy blocks.
This does not match inference, however, in which noisy outputs attend to clean prior blocks.

We fix this mismatch with \emph{teacher forcing}~\cite{zqrqb}, in which a noisy copy of each block attends to a clean copy of all prior blocks (\cref{zqrcv}).
This requires a \emph{double sequence} during training, with a clean and a noisy copy of every output block, as in ACDiT~\cite{zqrff} and BD3-LMs~\cite{zqrj}.
One training iteration of teacher forcing costs about as many FLOPs as \emph{two} iterations of diffusion forcing, but in our ablations teacher forcing performs better at matched FLOPs (\cref{zqrjo}).

\begin{figure}[t]
\centering
\input{t034.tex}
\begin{prebuilt}{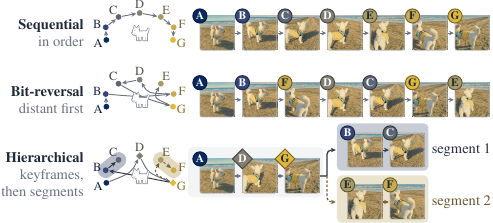}\end{prebuilt}
\vspace{-6mm}
\caption{
\textbf{Rollout orders.}
Different render orders for the same views (A--G).
Bit-reversal traverses distant views first;
a hierarchical rollout traverses the keyframes ($\blacklozenge$) first and then each segment separately, so that no step exceeds the context size (\cref{zqrlg}).
}
\label{zqrde}
\end{figure}

\zqbx{Rollout order.}
As shown in \cref{zqrde}, \method can generate the same outputs in different orders,
which need not match the natural temporal order of views.
We can generate many frames using \emph{hierarchical rollouts} that first generate and KV-cache
keyframes, then generate segments between them in parallel.
Each view attends to the inputs, all keyframes, and prior views in its segment.
This enables efficient generation of thousands of mutually consistent frames beyond the 128-frame context window (\cref{zqrdd}).

\subsection{Worlds as posed images}
\label{zqrjy}
\method represents a world as a set of images captured at different positions and times.
It identifies each token by its position in space and time, as a language model identifies each token by its position in a 1D sequence.

\zqbx{Camera conditioning: \zql.}
\method conditions each view on its camera.
Raymaps~\cite{zqrep,zqrrv} encode each ray in a global frame,
so outputs depend on an arbitrary choice of frame.
Relative methods~\cite{zqrib,zqrgv} avoid a global frame
but use a transform per view, so they support only pinhole cameras.

\begin{figure}[t]
\centering
\input{t034.tex}%
\begin{prebuilt}{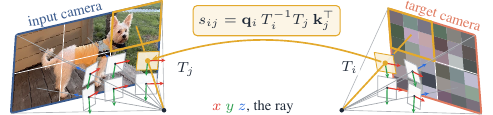}\end{prebuilt}
\caption{\textbf{\zql conditions attention on per-patch poses.}
Each patch has a frame $T$ aligned with the ray through its center. The score $s_{ij}$ between patches $i$ and $j$ (gold) depends only on $T_i^{-1}T_j$.}
\label{zqrcx}
\end{figure}

We address both limitations with \zql
(\zqy).
Each token $i$ corresponds to an image patch with a pose $T_i\in \mathrm{SE}(3)$
whose $z$-axis points along the patch's ray $\vd_i$ and whose $x$-axis points along $\vy \times \vd_i$, where $\vy$ points down the image (\cref{zqrcx}).
\zql transforms queries by $T_i^{-1}$ and keys by $T_j^\top$, so the attention score $s_{ij}=\vq_i T_i^{-1} T_j \vk_j^\top$ between tokens $i$ and $j$ depends only on their \emph{relative} pose and is $\mathrm{SE}(3)$-invariant.
Here, $T_i^{-1}$ multiplies each group of four \zql channels of $\vq_i$.
Since each token has its own ray, \zql can encode non-pinhole cameras.

UCPE~\cite{zqrro} uses a similar mechanism,
but it loses $\mathrm{SE}(3)$ invariance by encoding each ray's absolute pitch and roll.

\zqbx{Missing cameras.}
Unposed training data and classifier-free guidance on cameras both require encoding a missing camera.
An untransformed view has the identity pose,
so relative encodings~\cite{zqrib,zqrgg,zqrgv,zqrqi,zqrro} cannot distinguish it from a static camera.
\zql instead multiplies the keys of unposed views by the reflection $S{=}\mathrm{diag}(1, 1, 1, -1)$.
Since $\det S{=}-1$, no two real cameras are related by $S$ (\cref{zqrlk}).

\zqbx{Timestamps and patch coordinates.}
We use RoPE~\cite{zqrmp} to encode each view's wall-clock timestamp
and each patch's position relative to the view's center, so the encoding generalizes to unseen resolutions and aspect ratios (\cref{zqrln}).
RoPE uses 108 of the 128 channels of each attention head, and \zql uses the other 20.

\zqbx{Scale anchors.}
One image determines a scene only up to scale~\cite{zqrew,zqrcd},
and camera poses estimated from images share this ambiguity.
Instead of calibrating training poses to an ill-defined metric scale,
we use \emph{scale anchors}: optional tokens that annotate the depth of selected pixels and ground the scale of the outputs (\cref{zqrkm,zqrnb}).
Each anchor token has the position and pose of its pixel and an embedding of its log z-depth.
During training, we multiply the camera centers and anchor depths of each scene by the same random factor.
The images do not change, so with one input view the anchors are the only signal of how far the cameras move relative to the scene.

\zqbx{Time control.}
\zql and timestamp RoPE let us control space and time independently.
Setting all timestamps to zero and varying camera pose models a static scene;
varying timestamps across views models a dynamic scene.

\subsection{View synthesis as pretraining for 3D}
\label{zqrkd}
\emph{Views are all you need}, so we treat 3D as another kind of view
and post-train \method to input and output posed depth maps as a new modality
to be composed with RGB in sequences,
and predict Gaussian splats alongside depth.
We call this model \method-3D.
High-quality 3D data are scarce,
but we find that view synthesis pretraining has strong transfer to 3D tasks.
\method-3D retains its view synthesis capabilities,
enabling \emph{view densification} to improve results (\cref{zqrka}).
We represent depth as log-depth in pixel space.
A light dense head regresses depth in one step from the posed images and the preceding depth blocks.
We unproject the predicted depth into 3D, and a Gaussian branch predicts per-pixel color, opacity, scale, rotation, and a position offset (\cref{zqrks}).

\subsection{Implementation details}

\zqbx{Architecture.}
\method uses latent diffusion: the FLUX.2 VAE~\cite{zqrek} encodes images,
and Qwen3-4B-FP8~\cite{zqrqs} encodes text.
We use dense single-stream blocks with parallel attention~\cite{zqrpl,zqrbr},
SwiGLU~\cite{zqrmg}, and GQA~\cite{zqrc}.
Our final model has 14B parameters;
ablations use 5B models with shorter training.
We use muP~\cite{zqrqr} to set hyperparameters.

\begin{figure*}[t]
\centering
\input{t034.tex}
\newlength{\zqz}\setlength{\zqz}{0.09\linewidth}
\newcommand{\labelfont}{\fontsize{6}{7}\selectfont}
\newcommand{\zqbv}{\fontsize{5.5}{6}\selectfont}
\newcommand{\photo}[2][\zqz]{\includegraphics[width=#1]{#2}}
\newcommand{\zqch}[1]{\tikz[baseline=(l.center)]\node[rotate=90, inner sep=0pt, font=\labelfont] (l) {#1};}
\newcommand{\zqbq}[1]{\draw[#1, line width=0.8pt] ([shift={(0.4pt,0.4pt)}]p.south west) rectangle ([shift={(-0.4pt,-0.4pt)}]p.north east);}
\newlength{\zqbu}
\newcommand{\inputs}[2]{\settoheight{\zqbu}{\photo{#1}}\setlength{\zqbu}{0.5\zqbu-0.25pt}%
  \tikz[baseline=(current bounding box.center)]{
  \node[inner sep=0pt] (p) {\includegraphics[height=\zqbu]{#1}}; \zqbq{cin}
  \node[inner sep=0pt, anchor=north] (p) at ([yshift=-0.5pt]p.south) {\includegraphics[height=\zqbu]{#2}}; \zqbq{cin}}}
\newcommand{\zqbr}[1]{\tikz[baseline=(p.center)]\node[inner sep=0pt] (p) {\photo{#1}};}
\newcommand{\result}[3]{\tikz[baseline=(p.center)]{
  \node[inner sep=0pt] (p) {\photo{#1}};
  \node[anchor=south east, inner sep=0.7pt, fill=white, fill opacity=0.8, text opacity=1, font=\zqbv] at ([shift={(-0.8pt,0.8pt)}]p.south east) {#2/#3};
  \zqbq{zqcz}}}
\setlength{\tabcolsep}{0.5pt}
\setlength{\aboverulesep}{0pt}\setlength{\belowrulesep}{0.5pt}  %
\labelfont
\begin{tabular}{c cc@{\hspace{3pt}}ccccc@{\hspace{3pt}}cccc}
 &  &  & \multicolumn{5}{c}{\labelfont Generative} & \multicolumn{4}{c}{\labelfont Regression} \\[-0.5pt]\cmidrule(lr){4-8}\cmidrule(lr){9-12}
 & {\labelfont Inputs} & {\labelfont Ground truth} & {\labelfont \method (ours)} & {\labelfont GenRec~\cite{zqrba}} & {\labelfont SEVA~\cite{zqrrv}} & {\labelfont FrameCrafter~\cite{zqrqh}} & {\labelfont RoGe~\cite{zqrgl}} & {\labelfont ReSplat~\cite{zqrqq}} & {\labelfont LagerNVS~\cite{zqrmu}} & {\labelfont tttLRM~\cite{zqrpw}} & {\labelfont LaCT~\cite{zqrrl}} \\
\zqch{Pine} &
\inputs{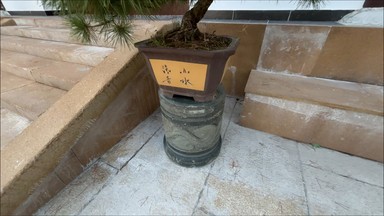}{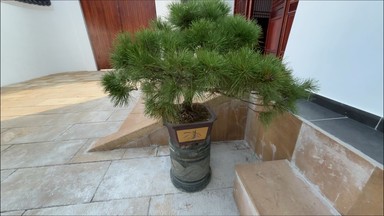} &
\zqbr{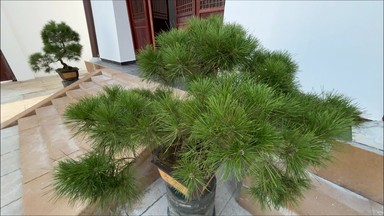} &
\result{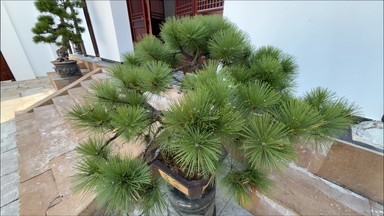}{14.6}{\textbf{.452}} &
\result{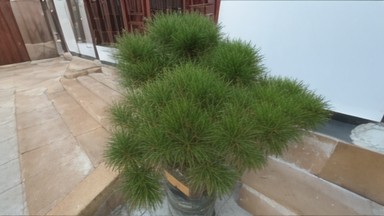}{12.9}{.561} &
\result{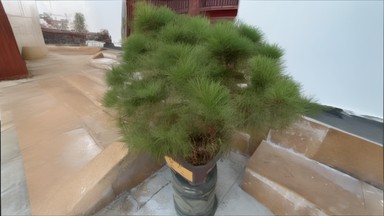}{13.6}{.578} &
\result{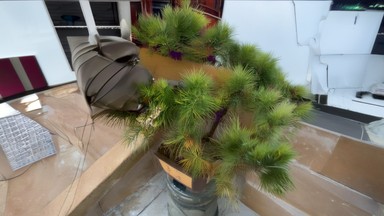}{11.7}{.630} &
\result{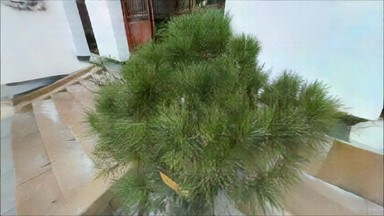}{13.9}{.572} &
\result{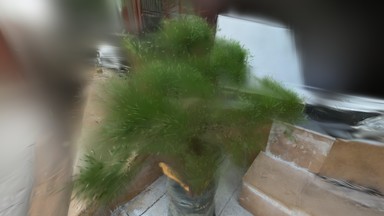}{9.9}{.660} &
\result{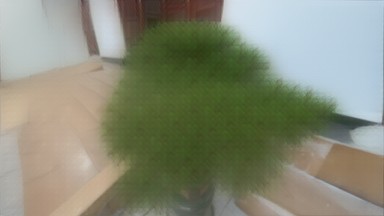}{\textbf{14.9}}{.612} &
\result{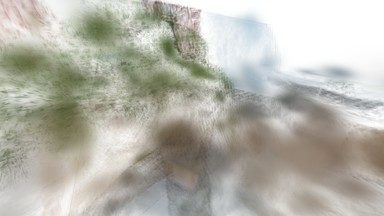}{9.8}{.701} &
\result{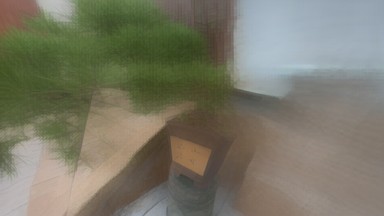}{11.6}{.750} \\ \noalign{\vspace{1.5pt}}
\zqch{Truck} &
\inputs{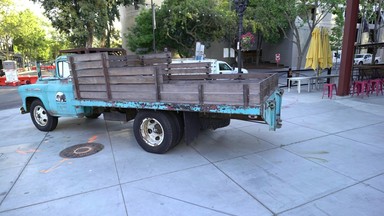}{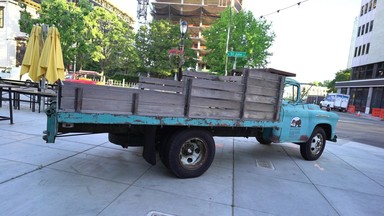} &
\zqbr{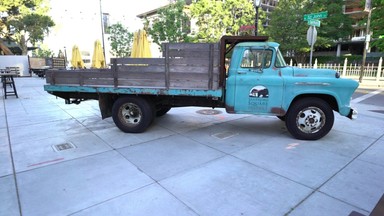} &
\result{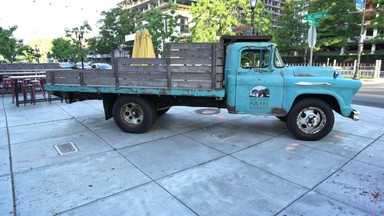}{\textbf{13.8}}{\textbf{.339}} &
\result{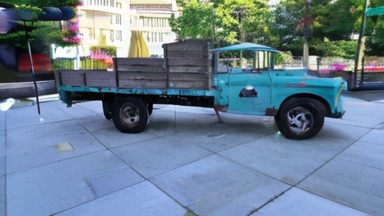}{12.0}{.505} &
\result{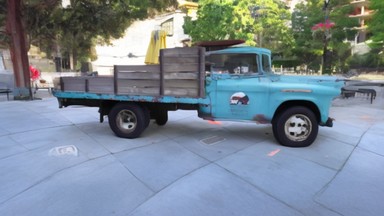}{11.0}{.514} &
\result{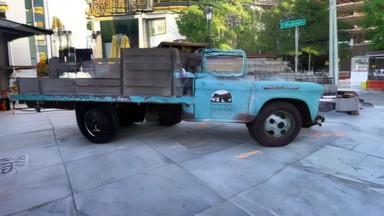}{10.6}{.581} &
\result{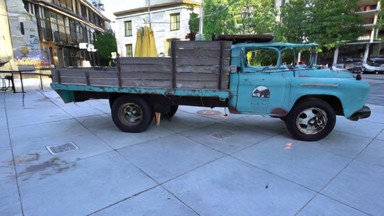}{12.3}{.401} &
\result{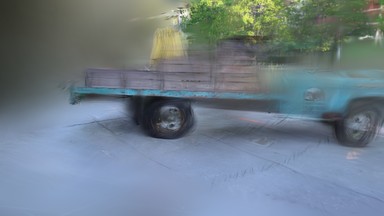}{11.8}{.620} &
\result{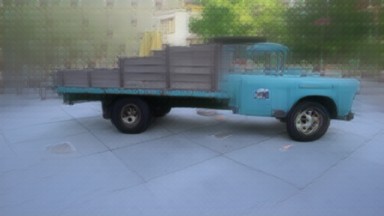}{13.3}{.532} &
\result{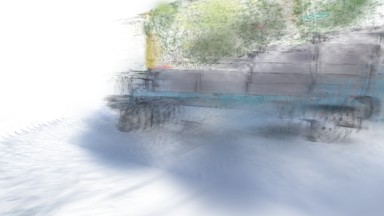}{10.8}{.683} &
\result{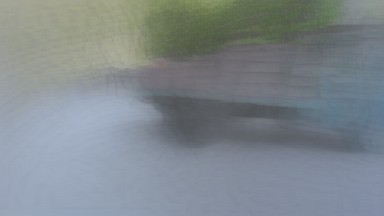}{12.3}{.777} \\
\end{tabular}
\vspace{-2mm}
\caption{
  \textbf{Sparse view synthesis from two views.}
  Labeled with PSNR/LPIPS (best in bold).
  Blurry predictions can achieve high PSNR despite looking unrealistic,
  motivating LPIPS as our primary reconstruction metric.
  \method gives sharp, realistic outputs with better LPIPS.
}
\label{zqrdc}
\end{figure*}

\zqbx{Training recipe.}
We train \method on internal images and videos; unlike prior work, we use their native camera parameters instead of undistorting views to pinhole images:
an internal structure-from-motion pipeline poses all videos, dynamic and static,
with Kannala--Brandt~\cite{zqrfv} and Brown--Conrady~\cite{zqrx} cameras.
Static scenes use timestamp zero.
We first train text-to-image (T2I) at $256{\times}256$,
then jointly on T2I and view generation from video.
Rather than take only consecutive video frames, we use \emph{covisibility sampling} to show scenes from diverse viewpoints (\cref{zqrjp}).
We arrange the views of each view-generation sequence in one of five orders (\cref{zqrcq}).
All videos are captioned, and text always precedes the images.
We increase sequence length and resolution over several phases
to 128 frames at $1280{\times}720$, then distill for few-step inference (\cref{zqrlb}).

\zqbx{System optimization.}
We use HSDP~\cite{zqrrr} with Ulysses~\cite{zqrfo} along the sharding dimension for distributed training.
We train with BF16 attention and MXFP8 matmuls~\cite{zqrjg}.
We implement custom kernels for block-sparse attention and MXFP8 GEMMs.
We use sequence packing to train on sequences of heterogeneous length and resolution.
Sidecar processes compute text embeddings during training.

\section{Experiments}
\label{zqrjz}

\input{t044.tex}

We evaluate \method on tasks spanning reconstruction and generation,
and show that it outperforms specialist models
in sparse and dense reconstruction,
generation,
explicit 3D prediction,
and 4D reconstruction and generation.

\zqbx{Models.}
Unless stated otherwise,
results use the 14B model distilled to 8 steps~\cite{zqrsc} with baked guidance (\cref{zqrlb}).

\subsection{Reconstruction}
\label{zqrke}
The number of input views places a task between generation and reconstruction.
We vary it from 2 to 128 on Mip-NeRF~360~\cite{zqro} and DL3DV-140~\cite{zqrhg}.
We compare with three groups:
\emph{SSO (single scene optimization)}~\cite{zqrp,zqrra,zqrgb}
fits a 3D representation per scene;
\emph{regression}~\cite{zqrqq,zqrrl}
predicts splats or images in one forward pass;
and \emph{diffusion}~\cite{zqrrv,zqrgl,zqrba,zqrqh}
creates images with diffusion.
LPIPS~\cite{zqrri} is our main metric
since PSNR is misleading for few views (\cref{zqrdc}).

\zqbx{Setup.}
Following standard evaluation splits~\cite{zqro,zqrfz,zqrqg,zqrbk}, we select every eighth frame of a capture as a test view and use the remaining frames as candidates for input views.
For each scene, we fix one ordering of up to 128 candidates and use its first $N$ frames as input views, so the input sets are nested.
Every method receives the same input views, test cameras, and, if applicable, captions.
\method, LaCT, ReSplat, RoGe, and GenRec always use all input views. \Cref{zqrei} shows the main results (details in \cref{zqrlr}).

\zqbx{\method reconstructs well in both sparse and dense settings.}
Most methods excel at only one:
in dense settings, SSO is preferable for its geometric priors;
in sparse settings, the learned priors of regression and diffusion methods are critical.
\method outperforms all earlier methods in nearly every setting:
it exceeds the best diffusion methods with few views and matches the best SSO methods
with 128 views.

\zqbx{\method reconstructs plausibly from few input views.}
\method draws on a strong prior over real-world appearance.
\Cref{zqrdc} shows novel views synthesized from two input views.
Regression methods blur where the inputs give too little evidence.
Earlier diffusion methods produce sharp views that often contradict the inputs.
\method combines its prior with the inputs and generates sharp, consistent views.

\begin{table}[t]
\caption{\textbf{\method generates consistent camera-conditioned videos.} 
Our approach outperforms text-, action-, and camera-conditioned models on the Orbia benchmark~\cite{zqrhr}, with the largest gains in camera control, content persistence, and input preservation.
$^*$Leaderboard score; no videos released. 
}
\label{zqrnl}
\centering
\footnotesize
\adjustbox{max width=\linewidth}{%
\setlength{\tabcolsep}{4pt}%
\begin{tabular}{@{}c@{\hspace{3pt}}l@{\hspace{6pt}}||cccccc|c}
\toprule
 & Method & \makecell{Cam\\Ctrl.} & \makecell{Vis.\\Qual.} & \makecell{Input\\Pres.} & \makecell{Content\\Pers.} & \makecell{3D\\Cons.} & \makecell{Temp.\\Stab.} & \makecell{Overall\\} \\ \hline
\multirow{5}{*}{\rotatebox[origin=c]{90}{\scriptsize\textit{Text}}} & MiniMax-H3~\cite{zqrhy} & 32.4 & \zqcn78.1 & 63.6 & 55.8 & 74.5 & 77.1 & 62.4 \\
 & HunyuanVideo1.5~\cite{zqroy} & 36.1 & 77.1 & 63.2 & 57.4 & \zqcn75.7 & 78.5 & 63.6 \\
 & Cosmos3-Super~\cite{zqrig} & 27.9 & \zqcm79.0 & 66.2 & 69.6 & \zqcm79.2 & 79.3 & 64.1 \\
 & Kling3.0$^*$~\cite{zqrge} & 38.6 & \zqco77.4 & 69.1 & 63.3 & 71.3 & 79.3 & 65.2 \\
 & Seedance2.5$^*$~\cite{zqrz} & 43.2 & 77.0 & 72.8 & 67.7 & 72.5 & 80.4 & 67.4 \\
\hline
\multirow{2}{*}{\rotatebox[origin=c]{90}{\scriptsize\textit{Action}}} & HappyOyster$^*$~\cite{zqrd} & 60.5 & 68.8 & 58.2 & 46.3 & 59.2 & 78.3 & 64.3 \\
 & Genie3$^*$~\cite{zqriq} & 55.3 & 74.4 & 61.0 & 54.4 & 61.3 & 83.2 & 66.7 \\
\hline
\multirow{7}{*}{\rotatebox[origin=c]{90}{\scriptsize\textit{Camera}}} & Cosmos3-Nano~\cite{zqrig} & 35.8 & 74.2 & 67.0 & 66.4 & 73.9 & 74.7 & 63.2 \\
 & LingBot-World v2~\cite{zqrer} & 58.2 & 75.3 & 61.7 & 52.1 & 60.3 & 77.3 & 66.2 \\
 & GEN3C~\cite{zqrjc} & 75.5 & 67.5 & \zqco75.5 & 68.6 & 64.2 & 78.9 & 72.4 \\
 & Lyra2~\cite{zqrmh} & \zqco81.6 & 71.3 & 68.9 & 70.2 & 65.4 & 82.3 & 75.1 \\
 & SolarWM-H3~\cite{zqrfl} & 80.1 & 74.7 & 69.5 & \zqco70.3 & 72.7 & \zqco84.1 & \zqco76.8 \\
 & WorldCrafter-Fast~\cite{zqrrg} & \zqcn85.8 & 73.3 & \zqcn78.2 & \zqcn84.8 & 74.7 & \zqcn86.8 & \zqcn80.9 \\
\cline{2-9}
 & \method (ours) & \zqcm93.3 & 77.0 & \zqcm83.6 & \zqcm90.9 & \zqco75.3 & \zqcm91.1 & \zqcm85.8 \\
\bottomrule
\end{tabular}%
}
{}
\end{table}

\zqbx{\method improves with more input views.} 
Several recent methods use generative priors to unify reconstruction and generation.
This makes them strong at sparse reconstruction, but they struggle with dense inputs.
In \cref{zqrei}, RoGe and GenRec stop improving after 4 to 32 input views and then get worse.
\method improves at every view count.

\subsection{Generation}
\label{zqrkb}

We test \method's ability to generate consistent worlds following user input.
We evaluate on the Orbia benchmark~\cite{zqrhr}:
each test case gives an image, a text description, and a camera trajectory as input,
and the benchmark scores the generated frames along six axes.
\Cref{zqrnl} shows selected models, and \cref{zqrlf} gives full results.

\zqbx{Setup.}
Each camera trajectory starts at the input view, moves to unseen parts of the scene, and returns to the input view.
There are 480 short cases of 357 frames and 240 long cases of 961 frames, at $1280{\times}720$ and 16 frames per second.
\method generates each case with one hierarchical rollout (\cref{zqrde}), with the input image as the only input view.
Metric depth of the input view, estimated by MoGe-2~\cite{zqrps}, sets the scene units and provides 16 scale anchors.

\zqbx{\method generates consistent and controllable video.}
\method has the highest overall score by a large margin and leads on camera control, input preservation, content persistence, and temporal stability.
The best text-conditioned models lead on visual quality and 3D consistency, but they have the weakest camera control (at most 43.2, against 93.3 for \method); their videos contain little camera motion, which makes both easier.
We analyze the results further in \cref{zqrlf}.

\subsection{View synthesis as pretraining for 3D}
\label{zqrka}

Novel view synthesis is a useful form of reconstruction,
but downstream applications can benefit from explicit 3D representations.
We therefore post-train our 14B model to predict depth maps and Gaussian splats
and call the result \method-3D (\cref{zqrkd});
\cref{zqrlc} details the training recipe.

\zqbx{Setup.}
In \cref{zqrnj}, we evaluate depth on DTU~\cite{zqrfq}, ETH3D~\cite{zqrjl}, KITTI~\cite{zqres}, NRGBD~\cite{zqrk}, 7-Scenes~\cite{zqrmi}, Tanks and Temples~\cite{zqrgf}, and ScanNet~\cite{zqrbv}.
Methods take the same $512{\times}512$ frames: all 14 to 76 images of each ETH3D scene and at most 48 frames per scene elsewhere.
We align each predicted scene with one median scale and score it on valid ground-truth pixels.
In \cref{zqrmv}, we evaluate every method on the same 744 examples, each with four held-out views and 4, 8, or 16 input views with ground-truth poses and intrinsics.
We render and score held-out views at $512{\times}512$ without sky pixels.
On DL3DV, ETH3D, NRGBD, and DTU, we use ground-truth depth to score only pixels visible in at least one input view.

\begin{table}[t]
\caption{
  \textbf{Depth estimation with \method-3D.}
  We evaluate on multiview depth estimation benchmarks 
  and report AbsRel~$\times10^{-3}$.
  \method-3D$^\dagger$ uses VGGT-$\Omega$ poses for comparison with methods taking unposed inputs.
   T\&T refers to Tanks and Temples.
}
\label{zqrnj}
\centering
\footnotesize
\adjustbox{width=\linewidth}{%
\setlength{\tabcolsep}{2pt}%
\begin{tabular}{@{}c@{\hspace{3pt}}l@{\hspace{5pt}}||ccccccc|c}
\toprule
 & Method & DTU & ETH3D & KITTI & NRGBD & 7-Scenes & T\&T & ScanNet & Avg. \\ \hline
\multirow{3}{*}{\rotatebox[origin=c]{90}{\scriptsize\itshape\shortstack{Without\\GT pose}}} & VGGT-$\Omega$ 1B~\cite{zqrpx} & 11.7 & \zqco17.0 & 83.3 & 13.3 & 59.5 & 52.5 & 30.3 & 38.2 \\
 & $\pi^3$~\cite{zqrpt} & 16.2 & 25.4 & \zqco74.8 & 17.5 & \zqco44.4 & 54.1 & \zqco17.4 & 35.7 \\
 & \method-3D$^\dagger$ & \zqco11.4 & \zqcn14.0 & 77.3 & \zqcn10.7 & 49.0 & \zqco48.4 & 26.1 & \zqco33.8 \\
\hline
\multirow{4}{*}{\rotatebox[origin=c]{90}{\scriptsize\itshape\shortstack{With\\GT pose}}} & MapAnything~\cite{zqrfy} & 18.2 & 34.8 & 115 & 20.2 & 47.4 & 58.8 & 37.0 & 47.3 \\
 & DA3~\cite{zqrhd} & 11.9 & 23.8 & 93.3 & \zqco11.3 & 50.8 & 58.7 & 29.0 & 39.8 \\
 & $\pi^3$X~\cite{zqrpt} & \zqcn11.1 & 18.7 & \zqcn60.2 & 13.3 & \zqcn39.3 & \zqcn45.7 & \zqcn15.7 & \zqcn29.1 \\
\cline{2-10}
 & \method-3D  & \zqcm8.90 & \zqcm8.60 & \zqcm56.6 & \zqcm7.73 & \zqcm38.5 & \zqcm42.9 & \zqcm14.9 & \zqcm25.5 \\
\bottomrule
\end{tabular}%
}
\end{table}

\begin{figure}[t]
\centering
\input{t034.tex}
\definecolor{zqdl}{HTML}{AA4499}
\definecolor{zqdm}{HTML}{228877}
\expandafter\def\csname pretrainmark@none\endcsname{\makebox[4.4pt][c]{\tikz[remember picture, baseline=-0.55ex, x=1cm, y=1cm]{\path[fill=white, draw=zqdl, line width=0.4pt] (0.000,0.045) -- (0.041,-0.027) -- (-0.041,-0.027) -- cycle;\coordinate (pretrainrow-none) at (-0.065,0);}}\hspace{1pt}}
\expandafter\def\csname pretrainmark@t2i\endcsname{\makebox[4.4pt][c]{\tikz[remember picture, baseline=-0.55ex, x=1cm, y=1cm]{\path[fill=white, draw=zqdm, line width=0.4pt] (-0.030,-0.030) rectangle (0.030,0.030);\coordinate (pretrainrow-t2i) at (-0.065,0);}}\hspace{1pt}}
\expandafter\def\csname pretrainmark@nvs\endcsname{\makebox[4.4pt][c]{\tikz[remember picture, baseline=-0.55ex, x=1cm, y=1cm]{\path[fill=ink] (0.000,0.000) circle (1.05pt);\coordinate (pretrainrow-nvs) at (-0.065,0);}}\hspace{1pt}}
\newcommand{\zqcf}[1]{\csname pretrainmark@#1\endcsname}
\newcommand{\zqcg}{%
\begin{tikzpicture}[remember picture, baseline={([yshift=-1.5pt]current bounding box.center)}, x=1cm, y=1cm, font=\fontsize{6.5}{7.5}\selectfont ]%
\draw[zqdk, line width=0.3pt] (-0.080,0) -- (-0.080,0.945);%
\draw[zqdk, line width=0.3pt] (-0.080,0.234) -- (-0.140,0.234);%
\node[anchor=east, inner sep=1pt, text=zqdk] at (-0.140,0.234) {.1};%
\draw[zqdk, line width=0.3pt] (-0.080,0.515) -- (-0.140,0.515);%
\node[anchor=east, inner sep=1pt, text=zqdk] at (-0.140,0.515) {.2};%
\draw[zqdk, line width=0.3pt] (-0.080,0.795) -- (-0.140,0.795);%
\node[anchor=east, inner sep=1pt, text=zqdk] at (-0.140,0.795) {.4};%
\node[anchor=north east, inner sep=1pt] (quantity) at (2.492,0.975) {AbsRel$\downarrow$};%
\draw[zqdk, line width=0.3pt] (0,-0.08) -- (2.452,-0.08);%
\draw[zqdk, line width=0.3pt] (0.000,-0.08) -- (0.000,-0.12);%
\node[anchor=north, inner sep=0.7pt, text=zqdk, font=\fontsize{6}{7}\selectfont ] at (0.000,-0.12) {0};%
\draw[zqdk, line width=0.3pt] (0.613,-0.08) -- (0.613,-0.12);%
\node[anchor=north, inner sep=0.7pt, text=zqdk, font=\fontsize{6}{7}\selectfont ] at (0.613,-0.12) {20k};%
\draw[zqdk, line width=0.3pt] (1.226,-0.08) -- (1.226,-0.12);%
\node[anchor=north, inner sep=0.7pt, text=zqdk, font=\fontsize{6}{7}\selectfont ] at (1.226,-0.12) {40k};%
\draw[zqdk, line width=0.3pt] (1.839,-0.08) -- (1.839,-0.12);%
\node[anchor=north, inner sep=0.7pt, text=zqdk, font=\fontsize{6}{7}\selectfont ] at (1.839,-0.12) {60k};%
\draw[zqdk, line width=0.3pt] (2.452,-0.08) -- (2.452,-0.12);%
\node[anchor=north, inner sep=0.7pt, text=zqdk, font=\fontsize{6}{7}\selectfont ] at (2.452,-0.12) {80k};%
\node[anchor=north, inner sep=0.7pt] at (1.226,-0.325) {depth steps};%
\draw[zqdl, line width=0.7pt, line join=round, dash pattern=on 2.2pt off 0.9pt on 0.5pt off 0.9pt] (0.306,0.599) -- (0.613,0.670) -- (0.919,0.630) -- (1.226,0.551) -- (1.532,0.447) -- (1.839,0.382) -- (2.145,0.363) -- (2.452,0.360);%
\path[fill=white, draw=zqdl, line width=0.4pt] (0.306,0.644) -- (0.348,0.572) -- (0.265,0.572) -- cycle;%
\path[fill=white, draw=zqdl, line width=0.4pt] (0.613,0.715) -- (0.654,0.643) -- (0.572,0.643) -- cycle;%
\path[fill=white, draw=zqdl, line width=0.4pt] (0.919,0.675) -- (0.961,0.603) -- (0.878,0.603) -- cycle;%
\path[fill=white, draw=zqdl, line width=0.4pt] (1.226,0.596) -- (1.267,0.524) -- (1.185,0.524) -- cycle;%
\path[fill=white, draw=zqdl, line width=0.4pt] (1.532,0.492) -- (1.574,0.420) -- (1.491,0.420) -- cycle;%
\path[fill=white, draw=zqdl, line width=0.4pt] (1.839,0.427) -- (1.880,0.355) -- (1.798,0.355) -- cycle;%
\path[fill=white, draw=zqdl, line width=0.4pt] (2.145,0.408) -- (2.187,0.336) -- (2.104,0.336) -- cycle;%
\path[fill=white, draw=zqdl, line width=0.4pt] (2.452,0.405) -- (2.493,0.333) -- (2.411,0.333) -- cycle;%
\coordinate (pretrainend-none) at (2.552,0.360);%
\draw[zqdm, line width=0.7pt, line join=round, dash pattern=on 1.4pt off 1pt] (0.245,0.896) -- (0.490,0.729) -- (0.736,0.616) -- (0.981,0.443) -- (1.226,0.330) -- (1.471,0.273) -- (1.716,0.240) -- (1.962,0.219) -- (2.207,0.198) -- (2.452,0.181);%
\path[fill=white, draw=zqdm, line width=0.4pt] (0.215,0.866) rectangle (0.275,0.926);%
\path[fill=white, draw=zqdm, line width=0.4pt] (0.460,0.699) rectangle (0.520,0.759);%
\path[fill=white, draw=zqdm, line width=0.4pt] (0.706,0.586) rectangle (0.766,0.646);%
\path[fill=white, draw=zqdm, line width=0.4pt] (0.951,0.413) rectangle (1.011,0.473);%
\path[fill=white, draw=zqdm, line width=0.4pt] (1.196,0.300) rectangle (1.256,0.360);%
\path[fill=white, draw=zqdm, line width=0.4pt] (1.441,0.243) rectangle (1.501,0.303);%
\path[fill=white, draw=zqdm, line width=0.4pt] (1.686,0.210) rectangle (1.746,0.270);%
\path[fill=white, draw=zqdm, line width=0.4pt] (1.932,0.189) rectangle (1.992,0.249);%
\path[fill=white, draw=zqdm, line width=0.4pt] (2.177,0.168) rectangle (2.237,0.228);%
\path[fill=white, draw=zqdm, line width=0.4pt] (2.422,0.151) rectangle (2.482,0.211);%
\coordinate (pretrainend-t2i) at (2.552,0.181);%
\draw[ink, line width=1.1pt, line join=round] (0.245,0.564) -- (0.490,0.354) -- (0.736,0.232) -- (0.981,0.150) -- (1.226,0.122) -- (1.471,0.100) -- (1.716,0.080) -- (1.962,0.063) -- (2.207,0.051) -- (2.452,0.047);%
\path[fill=ink] (0.245,0.564) circle (1.05pt);%
\path[fill=ink] (0.490,0.354) circle (1.05pt);%
\path[fill=ink] (0.736,0.232) circle (1.05pt);%
\path[fill=ink] (0.981,0.150) circle (1.05pt);%
\path[fill=ink] (1.226,0.122) circle (1.05pt);%
\path[fill=ink] (1.471,0.100) circle (1.05pt);%
\path[fill=ink] (1.716,0.080) circle (1.05pt);%
\path[fill=ink] (1.962,0.063) circle (1.05pt);%
\path[fill=ink] (2.207,0.051) circle (1.05pt);%
\path[fill=ink] (2.452,0.047) circle (1.05pt);%
\coordinate (pretrainend-nvs) at (2.552,0.047);%
\end{tikzpicture}%
}
\newcommand{\zqce}{\tikz[remember picture, overlay]{%
\draw[zqdl!38, line width=0.3pt] (pretrainend-none) -- (pretrainrow-none);%
\draw[zqdm!38, line width=0.3pt] (pretrainend-t2i) -- (pretrainrow-t2i);%
\draw[ink!38, line width=0.3pt] (pretrainend-nvs) -- (pretrainrow-nvs);%
}}
\makebox[\linewidth]{%
\fontsize{6.5}{7.5}\selectfont
\zqcg
\hfill%
\setlength{\tabcolsep}{2.6pt}\renewcommand{\arraystretch}{1.26}%
\begin{tabular}{@{}l||ccc}
\toprule
Pretraining & AbsRel$\downarrow$ & $\delta_{1.15}\uparrow$ & AUC@30\%$\uparrow$ \\ \hline
\zqcf{none}None & .136 & .661 & .606 \\
\zqcf{t2i}T2I & .0877 & .834 & .738 \\
\zqcf{nvs}T2I + NVS & \zqcm .0630 & \zqcm .877 & \zqcm .820 \\
\bottomrule
\end{tabular}%
\zqce
}
\vspace{-2mm}
\caption{
  \textbf{Pretraining for depth estimation.}
  We evaluate 5B \method-3D with differing pretraining settings and report metrics over five datasets.
  \emph{None} trains from scratch;
  \emph{T2I} pretrains for text-to-image;
  \emph{T2I+NVS} pretrains for T2I followed by view synthesis.
}
\label{zqrck}
\end{figure}

\zqbx{\method-3D accurately reconstructs depth.}
\Cref{zqrnj} compares depth accuracy on seven common benchmarks.
Given ground-truth camera poses,
\method-3D outperforms all prior methods on all seven.
Without them, \method-3D$^\dagger$ takes its poses from VGGT-$\Omega$
and still has lower average AbsRel than every prior method that is not given poses.

\zqbx{\method-3D accurately reconstructs Gaussian splats.}
\method-3D also predicts per-pixel Gaussian splats.
In \cref{zqrmv} we compare it with other methods
that predict splats from posed images
and score novel views with LPIPS and DISTS~\cite{zqrca}.
Across 4 to 16 input views, \method-3D outperforms all other methods on both metrics,
averaged over six datasets.

\zqbx{View densification improves Gaussian reconstruction.}
Methods that predict Gaussian splats usually align them to the input images,
which limits their ability to reconstruct unseen regions.
\method-3D overcomes this limitation via \emph{view densification}:
given input RGB views,
it first predicts additional RGB views (a capability it inherits from \method)
and then predicts splats from both input and predicted views.
\Cref{zqrmv} shows that $2\times$ view densification
(one new view per input view)
improves reconstruction at every input count.

\zqbx{View synthesis outperforms Gaussian reconstruction.}
In \cref{zqrmv}, predicted splats are rendered and compared with held-out ground-truth views.
\method can also generate views at target poses without predicting splats;
these far outperform views rendered from splats.
Explicit 3D predictions are useful for fast rendering and integration with other systems,
but limit novel view quality.

\begin{table}[t]
\caption{
  \textbf{Splat reconstruction with \method-3D.}
  We evaluate view synthesis from predicted splats,
  averaged over six datasets (DL3DV, ETH3D, NRGBD, Mip-NeRF 360, RealEstate10K (RE10K), DTU).
  We report \method's view synthesis performance for comparison.
}
\label{zqrmv}
\centering
\footnotesize
\adjustbox{width=\linewidth}{%
\setlength{\tabcolsep}{2pt}%
\begin{tabular}{l@{\hspace{5pt}}||cc|cc|cc|cc}
\toprule
 & \multicolumn{2}{c|}{$N{=}4$} & \multicolumn{2}{c|}{$N{=}8$} & \multicolumn{2}{c|}{$N{=}16$} & \multicolumn{2}{c}{Avg.} \\
Method & LPIPS & DISTS & LPIPS & DISTS & LPIPS & DISTS & LPIPS & DISTS \\ \hline
tttLRM~\cite{zqrpw} & .551 & .255 & .413 & .187 & .310 & .130 & .435 & .196 \\
DA3-GS~\cite{zqrhd} & .530 & .188 & .476 & .169 & .421 & .150 & .482 & .171 \\
WorldMirror 2.0~\cite{zqrfm} & .381 & .130 & .351 & .123 & .314 & .113 & .354 & .123 \\
SplatAnything~\cite{zqrrf} & .367 & .128 & .334 & .117 & .305 & .110 & .338 & .119 \\
InfiniSplat v2~\cite{zqrfh} & \zqco.344 & \zqco.117 & \zqco.321 & \zqco.111 & \zqco.292 & \zqco.104 & \zqco.321 & \zqco.110 \\
\hline
\method-3D & \zqcn.324 & \zqcn.115 & \zqcn.291 & \zqcn.104 & \zqcn.255 & \zqcn.0922 & \zqcn.293 & \zqcn.105 \\
\quad + $2\times$ densification & \zqcm.313 & \zqcm.108 & \zqcm.285 & \zqcm.0986 & \zqcm.247 & \zqcm.0862 & \zqcm.284 & \zqcm.0987 \\
\hline
\textcolor{gray}{\textit{\method, no Gaussians}} & \textcolor{gray}{.216} & \textcolor{gray}{.0686} & \textcolor{gray}{.186} & \textcolor{gray}{.0593} & \textcolor{gray}{.159} & \textcolor{gray}{.0506} & \textcolor{gray}{.188} & \textcolor{gray}{.0599} \\
\bottomrule
\end{tabular}%
}
{}
\end{table}

\zqbx{Generative pretraining improves depth reconstruction.}
\method-3D differs from prior methods
in its extensive generative pretraining for text-to-image (T2I) and novel view synthesis (NVS),
which gives it broad 3D world knowledge that improves reconstruction.
We verify this intuition in \cref{zqrck} by ablating the pretraining task.
Each variant is a short 5B run from scratch or from a T2I or T2I+NVS checkpoint.
The runs have matched expected depth-training FLOPs, and the two checkpoints have matched pretraining FLOPs (\cref{zqrkh}).
T2I pretraining strongly outperforms training from scratch, as others have found~\cite{zqrfx,zqrqp,zqrcc},
and T2I+NVS pretraining outperforms T2I alone.

\subsection{Dynamic reconstruction and generation}
\label{zqrkg}

Many real world scenarios contain dynamics, so, in addition to static scenes, \method needs to accurately model dynamics; given input frames at different poses and times, the model must generate frames at new poses, new times, or both.
We compare with \emph{4D recon.} methods that predict or optimize explicit 4D scenes;
\emph{Warp} methods that use a video model after warping geometry to target views;
and \emph{Direct} methods that predict views without explicit geometry (\cref{zqrlv}).

\zqbx{Setup.}
We group the benchmarks by \emph{covisibility}, the fraction of target pixels visible in at least one input frame, measured over pixels with confident depth.
Mean covisibility is 92.8\% on Cam${\times}$Time~\cite{zqrfj} and 90.7\% on NVIDIA Dynamic Scene (NVDynScene)~\cite{zqrqy}, but 69.9\% on DyCheck~\cite{zqreo} and 28.2\% on the AnyViewBench~\cite{zqrpg} zero-shot split.
We give each method the same inputs (frames, cameras, and times) and target cameras and times, subject to its released input format.
No method receives target pixels or ground-truth depth.
For methods without a time input, we use the input frame nearest each target's time: warp methods warp that frame, and video models that take a source video receive the source retimed to the targets.
MIND~\cite{zqrr} compares the distributions of generated and ground-truth target frames.

\zqbx{\method accurately reconstructs 4D scenes.}
We evaluate 4D reconstruction on the two high-covisibility benchmarks, Cam${\times}$Time and NVDynScene. 
The best 4D recon. method excels in this setting, outperforming all generative methods except \method (\cref{zqrnp}). 
Although \method is generative, 
its high consistency makes it a strong reconstruction model. 

\zqbx{\method can generate dynamic events.}
The target views in DyCheck and AnyViewBench have lower covisibility, which requires the model to generate much more unseen content. 
4D recon. methods trail generative methods by a wide margin, see~\cref{zqrnp}. 
\method generates more plausible outputs as shown by the large improvement on MIND.

\begin{table}[t]
\caption{
  \textbf{4D generation and reconstruction in dynamic scenes.}
  Methods with $^\ast$ optimize scenes per input video.
  Other papers often use AlexNet LPIPS,
  but we use VGG for consistency with \cref{zqrke}.
}
\label{zqrnp}
\centering\scriptsize\setlength{\tabcolsep}{3pt}
\adjustbox{max width=\linewidth}{%
\begin{tabular}{@{}cl@{\hspace{5pt}}||cc|cc}
\toprule
 & & \multicolumn{2}{c|}{Reconstruction (LPIPS$\downarrow$)} & \multicolumn{2}{c}{Generation (MIND$\downarrow$)} \\
 & Method & Cam$\times$Time & NVDynScene & DyCheck & AnyViewBench \\
\midrule
\multirow{4}{*}{\rotatebox[origin=c]{90}{\shortstack{\textit{4D}\\\textit{recon.}}}}
& 4DGT~\cite{zqrqo} & .538 & .656 & 137 & 364 \\
& MoSca~\cite{zqrgo}$^{\ast}$ & .308 & .455 & 135 & 354 \\
& Shape of Motion~\cite{zqrpp}$^{\ast}$ & \zqco.269 & \zqcn.406 & 149 & 359 \\
& MoVieS~\cite{zqrhe} & \zqcn.256 & \zqco.415 & 92.5 & 295 \\
\midrule
\multirow{4}{*}{\rotatebox[origin=c]{90}{\shortstack{\textit{Warp}}}}
& SierpinskiCam~\cite{zqrqc} & .298 & .552 & 41.0 & 98.5 \\
& GEN3C~\cite{zqrjc} & .292 & .580 & 34.7 & 60.5 \\
& Holo4D~\cite{zqrgk} & .292 & .507 & \zqco26.3 & \zqco45.1 \\
& Vista4D~\cite{zqrhf} & .290 & .551 & \zqcn25.4 & \zqcn36.8 \\
\midrule
\multirow{5}{*}{\rotatebox[origin=c]{90}{\shortstack{\textit{Direct}}}}
& AnyView~\cite{zqrpg} & .544 & .649 & 30.5 & 81.5 \\
& ReDirector~\cite{zqrip} & .351 & .541 & 42.0 & 125 \\
& SpaceTimePilot~\cite{zqrfj} & .272 & .622 & 47.0 & 123 \\
& InfCam~\cite{zqrgc} & .387 & .554 & 37.5 & 59.6 \\
& \method (ours) & \zqcm.189 & \zqcm.236 & \zqcm16.2 & \zqcm36.4 \\
\bottomrule
\end{tabular}%
}
\end{table}

\section{Analysis and discussion}
\label{zqrjo}
We discuss design choices for \method (\cref{zqrjw}).
Ablations use undistilled 5B models trained for fixed budgets.

\begin{table}[t]
\caption{\textbf{Autoregressive training methods.}
We compare methods to train an autoregressive model.
\method directly trains with teacher forcing. 
It performs close to training a bidirectional model first, and outperforms diffusion forcing~\cite{zqrbj}.
Results averaged over Mip-NeRF 360 and DL3DV with 2, 4, 8, and 16 input views.
}
\label{zqrmx}
\centering
\footnotesize
\setlength{\tabcolsep}{4pt}%
\begin{tabular*}{\linewidth}{@{\hspace{\tabcolsep}\extracolsep{\fill}}ll@{\hspace{\tabcolsep}}>{\vline\hskip\doublerulesep\vline\hskip\tabcolsep\hfill}l<{\hfill}@{\extracolsep{0pt}\hspace{2\tabcolsep}}c}
\toprule
Method & Inference order
& {\scriptsize LPIPS$\downarrow$}
& {\scriptsize MIND$\downarrow$} \\
\midrule
Bidirectional
& Joint denoising & .280 & 5.51 \\
\midrule
Diffusion forcing~\cite{zqrbj}
& Bit-reversal & .319 & 6.83 \\
Bidir.\ $\to$ TF
& Bit-reversal & .298 & 5.47 \\
Double-seq.\ teacher forcing
& Bit-reversal & .311 & 5.84 \\
\bottomrule
\end{tabular*}%
\end{table}

\zqbx{Teacher forcing outperforms diffusion forcing.}
\Cref{zqrmx} compares three FLOP-matched ways to train autoregressive models:
diffusion forcing~\cite{zqrbj},
double-sequence teacher forcing (TF),
and bidirectional (BD) pretraining followed by TF post-training.
We train each recipe for the equivalent of 130K steps on our phase~1 data mix (\cref{zqrju}).
Over this mix, a TF sample costs on average $1.89\times$ the FLOPs of a diffusion-forcing sample and $1.71\times$ those of a BD one (\cref{zqri}).
We approximately match training FLOPs by giving cheaper recipes larger effective batches (\cref{zqrmd}).

Both TF variants outperform diffusion forcing.
BD pretraining is slightly better than TF but adds a training stage,
so we use TF pretraining throughout.
A fully BD upper bound has the lowest LPIPS but incurs extra inference FLOPs and does not support KV-caching.
Autoregressive models trade some absolute quality for extra flexibility.

\begin{figure}[t]
\centering
\input{t034.tex}
\definecolor{zqdo}{HTML}{C2410C}
\definecolor{zqdp}{HTML}{2B6CB0}
\makebox[\linewidth]{%
\begin{tikzpicture}[remember picture, baseline=(title.base), x=1cm, y=1cm, font=\fontsize{6}{7}\selectfont ]
\node[anchor=south west, inner sep=1pt] (title) at (-0.42,1.290) {\textbf{(a) DL3DV}, LPIPS$\downarrow$ by \# output views};
\fill[panel] (0,0) rectangle (0.823,1.220);
\node[anchor=north west, inner sep=1.5pt, text=zqdk] at (0,1.220) {fits};
\node[anchor=north west, inner sep=1.5pt, text=zqdk] at (0,1.010) {context};
\draw[zqdk, line width=0.3pt] (-0.080,0) -- (-0.080,1.220);
\draw[zqdk, line width=0.3pt] (-0.080,0.058) -- (-0.140,0.058);
\node[anchor=east, inner sep=1pt, text=zqdk] at (-0.140,0.058) {.2};
\draw[zqdk, line width=0.3pt] (-0.080,0.575) -- (-0.140,0.575);
\node[anchor=east, inner sep=1pt, text=zqdk] at (-0.140,0.575) {.4};
\draw[zqdk, line width=0.3pt] (-0.080,1.092) -- (-0.140,1.092);
\node[anchor=east, inner sep=1pt, text=zqdk] at (-0.140,1.092) {.8};
\draw[zqdk, line width=0.3pt] (0,-0.08) -- (2.750,-0.08);
\draw[zqdk, line width=0.3pt] (0.168,-0.08) -- (0.168,-0.14);
\node[anchor=north, inner sep=1pt, text=zqdk] at (0.168,-0.14) {$\le$64};
\draw[zqdk, line width=0.3pt] (0.865,-0.08) -- (0.865,-0.14);
\node[anchor=north, inner sep=1pt, text=zqdk] at (0.865,-0.14) {128};
\draw[zqdk, line width=0.3pt] (1.317,-0.08) -- (1.317,-0.14);
\draw[zqdk, line width=0.3pt] (1.770,-0.08) -- (1.770,-0.14);
\node[anchor=north, inner sep=1pt, text=zqdk] at (1.770,-0.14) {512};
\draw[zqdk, line width=0.3pt] (2.222,-0.08) -- (2.222,-0.14);
\draw[zqdk, line width=0.3pt] (2.674,-0.08) -- (2.674,-0.14);
\node[anchor=north, inner sep=1pt, text=zqdk] at (2.674,-0.14) {2048};
\draw[zqdp, line width=0.8pt, line join=round, dash pattern=on 2.2pt off 0.9pt on 0.5pt off 0.9pt] (0.168,0.536) -- (0.865,0.528) -- (1.317,0.549) -- (1.770,0.559) -- (2.222,0.564) -- (2.674,0.579);
\path[fill=white, draw=zqdp, line width=0.45pt] (0.138,0.506) rectangle (0.198,0.566);
\path[fill=white, draw=zqdp, line width=0.45pt] (0.835,0.498) rectangle (0.895,0.558);
\path[fill=white, draw=zqdp, line width=0.45pt] (1.287,0.519) rectangle (1.347,0.579);
\path[fill=white, draw=zqdp, line width=0.45pt] (1.740,0.529) rectangle (1.800,0.589);
\path[fill=white, draw=zqdp, line width=0.45pt] (2.192,0.534) rectangle (2.252,0.594);
\path[fill=white, draw=zqdp, line width=0.45pt] (2.644,0.549) rectangle (2.704,0.609);
\node[anchor=west, inner sep=0.5pt, text=zqdp] (value-seva) at (2.754,0.579) {.402};
\coordinate (rollend-seva) at ([xshift=1.5pt]value-seva.east);
\draw[zqdo, line width=0.8pt, line join=round, dash pattern=on 1.4pt off 1pt] (0.168,0.100) -- (0.865,0.183) -- (1.317,0.351) -- (1.770,0.800) -- (2.222,1.038) -- (2.674,1.128);
\path[fill=white, draw=zqdo, line width=0.45pt] (0.168,0.144) -- (0.212,0.100) -- (0.168,0.056) -- (0.124,0.100) -- cycle;
\path[fill=white, draw=zqdo, line width=0.45pt] (0.865,0.227) -- (0.909,0.183) -- (0.865,0.138) -- (0.821,0.183) -- cycle;
\path[fill=white, draw=zqdo, line width=0.45pt] (1.317,0.396) -- (1.362,0.351) -- (1.317,0.307) -- (1.273,0.351) -- cycle;
\path[fill=white, draw=zqdo, line width=0.45pt] (1.770,0.844) -- (1.814,0.800) -- (1.770,0.756) -- (1.725,0.800) -- cycle;
\path[fill=white, draw=zqdo, line width=0.45pt] (2.222,1.082) -- (2.266,1.038) -- (2.222,0.993) -- (2.178,1.038) -- cycle;
\path[fill=white, draw=zqdo, line width=0.45pt] (2.674,1.172) -- (2.718,1.128) -- (2.674,1.084) -- (2.630,1.128) -- cycle;
\node[anchor=west, inner sep=0.5pt, text=zqdo] (value-sliding) at (2.754,1.128) {.839};
\coordinate (rollend-sliding) at ([xshift=1.5pt]value-sliding.east);
\draw[ink, line width=1.2pt, line join=round] (0.168,0.088) -- (0.865,0.099) -- (1.317,0.103) -- (1.770,0.112) -- (2.222,0.119) -- (2.674,0.127);
\path[fill=ink] (0.168,0.088) circle (1.1pt);
\path[fill=ink] (0.865,0.099) circle (1.1pt);
\path[fill=ink] (1.317,0.103) circle (1.1pt);
\path[fill=ink] (1.770,0.112) circle (1.1pt);
\path[fill=ink] (2.222,0.119) circle (1.1pt);
\path[fill=ink] (2.674,0.127) circle (1.1pt);
\node[anchor=west, inner sep=0.5pt, text=ink] (value-hierarchical_fewest) at (2.754,0.127) {.219};
\coordinate (rollend-hierarchical_fewest) at ([xshift=1.5pt]value-hierarchical_fewest.east);
\end{tikzpicture}%
\hfill%
\fontsize{6}{7}\selectfont \setlength{\tabcolsep}{1.6pt}\renewcommand{\arraystretch}{1.22}\setlength{\aboverulesep}{0.6pt}\setlength{\belowrulesep}{1pt}%
\begin{tabular}[t]{@{}l@{\hspace{3pt}}cccc@{}}
\multicolumn{5}{@{}l@{}}{\textbf{(b) Zip-NeRF scenes}, MIND$\downarrow$ per scene} \\[1pt]
\toprule
 & NYC & Berlin & Alameda & London \\
{\color{zqdk}\# output views} & {\color{zqdk}958} & {\color{zqdk}1479} & {\color{zqdk}1702} & {\color{zqdk}1842} \\
\midrule
\makebox[3.6pt][c]{\tikz[remember picture, baseline=-0.55ex, x=1cm, y=1cm]{\path[fill=white, draw=zqdp, line width=0.45pt] (-0.030,-0.030) rectangle (0.030,0.030);\path[overlay] (-0.065,0) coordinate (rollrow-seva);}}\hspace{1pt}SEVA~\cite{zqrrv} & 23.4 & 20.6 & 24.2 & 31.1 \\
\specialrule{0.2pt}{0.3pt}{0.9pt}
\makebox[3.6pt][c]{\tikz[remember picture, baseline=-0.55ex, x=1cm, y=1cm]{\path[fill=white, draw=zqdo, line width=0.45pt] (0.000,0.044) -- (0.044,0.000) -- (0.000,-0.044) -- (-0.044,0.000) -- cycle;\path[overlay] (-0.065,0) coordinate (rollrow-sliding);}}\hspace{1pt}Ours, seq. & \phantom{0}6.6 & \phantom{0}7.1 & 12.8 & 15.9 \\
\makebox[3.6pt][c]{\tikz[remember picture, baseline=-0.55ex, x=1cm, y=1cm]{\path[fill=ink] (0.000,0.000) circle (1.1pt);\path[overlay] (-0.065,0) coordinate (rollrow-hierarchical_fewest);}}\hspace{1pt}\textbf{Ours, hier.} & \phantom{0}5.2 & \phantom{0}3.6 & \phantom{0}4.7 & \phantom{0}7.7 \\
\bottomrule
\end{tabular}%
\tikz[remember picture, overlay]{\draw[zqdp!38, line width=0.3pt] (rollend-seva) -- (rollrow-seva);\draw[zqdo!38, line width=0.3pt] (rollend-sliding) -- (rollrow-sliding);\draw[ink!38, line width=0.3pt] (rollend-hierarchical_fewest) -- (rollrow-hierarchical_fewest);}
}
\caption{
\textbf{Fidelity on long rollouts.}
In (a) we show LPIPS on increasingly dense trajectories on DL3DV given 8 inputs. In (b) we show MIND on large Zip-NeRF scenes given 32 inputs. In both cases \method with hierarchical rollouts (\cref{zqrde}) performs best.
}
\label{zqrdd}
\end{figure}

\begin{table}[t]
\caption{
  \textbf{Camera conditioning.}
  We train 5B variants of \method with different camera conditioning and matched training FLOPs.
  We evaluate view synthesis with 4 input and 28 output views on RE10K, DL3DV, and Mip-NeRF 360,
  averaging over datasets.
  We report LPIPS and pose error (rotation degree and rel. translation error)
  against oracle poses from VGGT-$\Omega$.
  FA4 shows whether a method is efficiently computable with black-box attention kernels.
}
\label{zqrmy}
\centering
\footnotesize
\setlength{\tabcolsep}{4pt}%
\begin{tabularx}{\linewidth}{Xc||ccc}
\toprule
Encoding & FA4 & {\scriptsize Rotation\,(\textdegree)$\downarrow$} & {\scriptsize Translation$\downarrow$} & {\scriptsize LPIPS$\downarrow$} \\ \hline
CamRay~\cite{zqrgv} & $\checkmark$
 & 58.7 & .163 & .682 \\
Raymap~\cite{zqrep} & $\checkmark$
 & 9.52 & .0259 & .470 \\
Pl\"ucker raymap~\cite{zqrml} & $\checkmark$
 & 11.6 & .0274 & .463 \\
\hline
CaPE~\cite{zqrgg} & $\checkmark$
 & 25.5 & .0641 & .648 \\
GTA~\cite{zqrib} & $\checkmark$
 & 15.5 & .0557 & .637 \\
ViewRoPE~\cite{zqrqj} & $\checkmark$
 & 9.70 & .0839 & .573 \\
PRoPE~\cite{zqrgv} & $\checkmark$
 & \zqco9.09 & .0219 & .416 \\
UCPE~\cite{zqrro} & $\checkmark$
 & 11.5 & .0220 & .425 \\
URoPE~\cite{zqrqm} & $\times$
 & 14.9 & .0239 & .426 \\
RayRoPE~\cite{zqrqi} & $\times$
 & 13.2 & .0197 & .419 \\
MeRoPE~\cite{zqrjb} & $\times$
 & 10.6 & \zqcn.0159 & \zqcn.406 \\
\hline
\zql (ours) & $\checkmark$
 & \zqcm6.29 & \zqcm.0125 & \zqcm.391 \\
\quad No camera guidance & $\checkmark$
 & 9.71 & .0171 & \zqco.407 \\
\quad No v-transform & $\checkmark$
 & \zqcn6.43 & \zqco.0169 & .418 \\
\quad Neither & $\checkmark$
 & 10.4 & .0190 & .432 \\
\bottomrule
\end{tabularx}%
\end{table}

\zqbx{Hierarchical rollouts let \method exceed training context.}
\method generates views in any order, which permits many rollout strategies (\cref{zqrde}).
A sequential sliding-window rollout keeps the input views and the most recently generated views that fit in the cache.
Views that leave the window are forgotten, so errors accumulate.
To gauge robustness to rollout length, we densify the trajectories of 20 DL3DV-140 scenes to 128--2048 views and measure LPIPS of the outputs given 8 input views.
Hierarchical rollouts remain robust, but sequential sliding-window rollouts degrade (\cref{zqrdd}a).
Hierarchical rollouts also achieve lower MIND on the four large Zip-NeRF scenes~\cite{zqrp} from 32 input views (\cref{zqrdd}b).

\begin{figure}[t]
\centering
\input{t034.tex}
\begin{prebuilt}{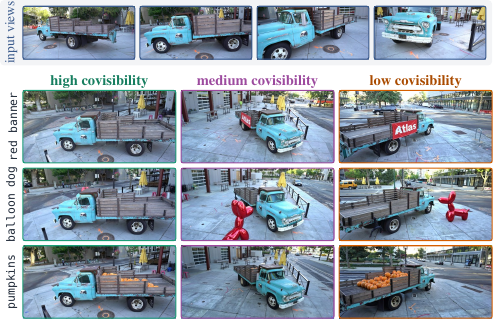}\end{prebuilt}
\vspace{-4mm}
\caption{
  \textbf{Inputs ground the generation.}
  Outputs with high covisibility to the inputs (left) are similar,
  since they are determined by input views.
  Outputs with lower covisibility (right) are more diverse,
  with variations driven by the input text prompt.
}
\label{zqrcy}
\end{figure}
\zqbx{\zql gives accurate camera control.}
We compare many camera encodings in \cref{zqrmy},
restricting to pinhole cameras since some methods cannot handle more general cameras.

\zql gives the best image quality and pose adherence among variants.
Since \zql can encode missing cameras,
we randomly drop cameras during training and use camera guidance at inference;
guidance improves results significantly, so we use it throughout.
Transforming values along with queries and keys (\emph{v-transform}), as GTA~\cite{zqrib} does,
improves performance further but adds complexity,
so our 14B model omits it; its rotation error is still the lowest.

Some other camera encodings are incompatible with black-box attention kernels:
MeRoPE~\cite{zqrjb} transforms keys differently per query,
so it cannot efficiently use FA4~\cite{zqrrh}.
A naive implementation trains $11\times$ slower than \zql;
a custom fused attention kernel reduces this to $2.5\times$.

\zqbx{\zql handles non-pinhole cameras.}
\zql works on rays, not a projection matrix, so it handles arbitrary cameras.
The models of \cref{zqrmy} are trained on $256{\times}256$ pinhole cameras; \cref{zqrnt} tests them on a ladder of increasingly complex cameras.
Easy levels vary the aspect ratio of pinhole inputs, medium levels vary their resolution or focal length, and hard levels add barrel distortion and fisheye lenses.
\zql outperforms all prior methods in these settings and enables training directly on data with complex camera models.

\begin{table}[t]
\caption{\textbf{Scale anchors fix the scale of single-view generation.}
Scale is fundamentally ambiguous for a single view. 
Conditioning the generation on scale anchors improves reconstruction quality and scale consistency. 
}
\label{zqrnb}
\centering
\footnotesize
\setlength{\tabcolsep}{3pt}%
\begin{tabularx}{\linewidth}{cc||*{3}{>{\centering\arraybackslash}X}|*{3}{>{\centering\arraybackslash}X}}
\toprule
 & & \multicolumn{3}{c|}{DL3DV} & \multicolumn{3}{c}{Mip-NeRF 360} \\
Views & Anchors & {\scriptsize Trans.$\downarrow$} & {\scriptsize Scale$\downarrow$} & {\scriptsize LPIPS$\downarrow$} & {\scriptsize Trans.$\downarrow$} & {\scriptsize Scale$\downarrow$} & {\scriptsize LPIPS$\downarrow$} \\
\midrule
\multirow{2}{*}{1} & $\times$ & 1.00 & .788 & .472 & .303 & .193 & .502 \\
 & $\checkmark$ & \zqcm .247 & \zqcm .0682 & \zqcm .339 & \zqcm .115 & \zqcm .0663 & \zqcm .429 \\
\midrule
\multirow{2}{*}{4} & $\times$ & .147 & .0221 & .147 & .0330 & .00618 & .180 \\
 & $\checkmark$ & \zqcm .140 & \zqcm .0195 & \zqcm .146 & \zqcm .0327 & \zqcm .00602 & \zqcm .178 \\
\bottomrule
\end{tabularx}%
\end{table}

\begin{figure}[t]
\centering
\begin{subcaptiongroup}\phantomcaption\label{zqrci}\phantomcaption\label{zqrcj}\end{subcaptiongroup}%
\input{t034.tex}
\input{t001.tex}
\makebox[\linewidth]{%
\fontsize{6.5}{7.5}\selectfont
\zqbn
\hfill%
\setlength{\tabcolsep}{2.6pt}\renewcommand{\arraystretch}{1.55}%
\begin{tabular}{@{}l@{\hspace{8pt}}l||c}
\toprule
(a) Init. & Training data & LPIPS$\downarrow$ \\
\midrule
\zqbm{scratch}None & DL3DV + RE10K & .329\,{\scriptsize$\pm$}\,.004 \\
\zqbm{t2i}T2I & DL3DV + RE10K & .335\,{\scriptsize$\pm$}\,.005 \\
\zqbm{web}T2I & + web-scale video & \zqcm .314\,{\scriptsize$\pm$}\,.004 \\
\midrule
\multicolumn{2}{@{}l||}{(b) Sampling strategies} & \\
\midrule
\multicolumn{2}{@{}l||}{\zqbm{unposed}Sequential frames, unposed} & .551\,{\scriptsize$\pm$}\,.018 \\
\multicolumn{2}{@{}l||}{\zqbm{poses}+ poses} & .373\,{\scriptsize$\pm$}\,.005 \\
\multicolumn{2}{@{}l||}{\zqbm{crops}+ random crops} & .369\,{\scriptsize$\pm$}\,.003 \\
\multicolumn{2}{@{}l||}{\zqbm{covis}+ covisibility sampling} & .352\,{\scriptsize$\pm$}\,.006 \\
\multicolumn{2}{@{}l||}{\zqbm{shuffle}+ frame shuffling} & \zqcm .330\,{\scriptsize$\pm$}\,.005 \\
\bottomrule
\end{tabular}%
\zqbl
}
\caption{\textbf{Training data and sequences.}
We train variants of 5B \method. Results are averaged over 2--16 views on Mip-NeRF 360 and DL3DV.
(a) varies initialization and data; (b) varies frame sampling.
Bands are 95\% Cousineau--Morey intervals~\cite{zqrbs,zqric}.
}
\label{zqrch}
\end{figure}

\zqbx{Scale anchors resolve scale ambiguity.}
To test whether \emph{scale anchors} ground scene scale, we train \method with and without them and rescale each test scene by $.25\times$ to $4\times$ (\cref{zqrnb}).
Scale error is the mean $|\log_2 \hat{s}|$, where $\hat{s}$ is the ratio of estimated to requested average camera distance from the first input view; an error of $1$ means the scene is twice or half the requested size.
With one input view, anchors cut translation and scale errors by at least $4\times$ on DL3DV and $2.6\times$ on Mip-NeRF 360.
With four input views they change little, since multiple non-colocated views fix the scale.

\zqbx{\method can sample diverse and plausible scenes.}
Given a set of input views, \method can generate infinitely many scenes consistent with them.
In \cref{zqrcy}, we generate samples from the same input views and camera trajectory with different text prompts.
At covisible viewpoints, the samples agree and reconstruct the scene.
Farther from the inputs they diverge,
yet each still follows its text prompt and stays plausible with the inputs.
The model adds new scene elements (\emph{red banner}, \emph{balloon dog}, \emph{pumpkins}) based on the text prompt,
seamlessly blending new content with input views.

\zqbx{Performance scales with data.}
View-based training scales with abundant image and video data.
\cref{zqrci} verifies this
by varying our initialization and video data.
T2I initialization improves early convergence speed,
and web-scale video continues improving while DL3DV and RE10K alone saturate.

\begin{figure}[t]
\centering
\input{t034.tex}
\begin{prebuilt}{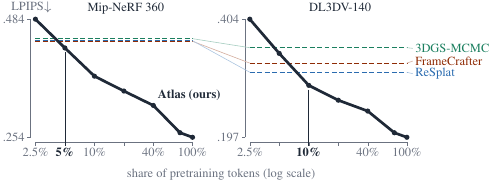}\end{prebuilt}
\vspace{-7mm}
\caption{
  \textbf{Reconstruction improves with pretraining.}
  We evaluate NVS with 2--128 inputs at undistilled 14B checkpoints,
  each intermediate one after a 2K-step resolution matching finetune.
}
\label{zqrda}
\end{figure}

\zqbx{Our data sampling improves performance.}
Naive scaling to larger data is not enough for strong performance;
the precise way that training sequences are prepared from video data is also critical.
Posed video models typically pretrain on unposed frames in sequential order then fine-tune with poses.
With the T2I + DL3DV + RE10K setting of \cref{zqrci},
\cref{zqrcj} adds in turn poses during pretraining, random crops within frames,
covisibility-based frame sampling (\cref{zqrjp}), and frame shuffling (vs sequential order).
Each addition improves sparse reconstruction,
showing meaningful gains (LPIPS .551 to .330) on fixed data due to data sampling.

\zqbx{Performance scales with compute.}
Our final 14B model improves log-linearly over pretraining (\cref{zqrda}),
beating prior methods after 10\% of its pretraining schedule.
We fine-tune each intermediate checkpoint for 2{,}000 steps with the recipe of phase~3 (\cref{zqrju,zqrlo}).
Every fine-tuning run reads the same training sequences in the same order, from a mixture that none of the starting checkpoints was trained on.
The log-linear trend would likely continue with more compute and data.

\zqbx{Limitations.}
Autoregressive drift on long rollouts frustrates streaming inference;
hierarchical sampling and distillation with self-gradient forcing~\cite{zqrsc}
reduce but do not eliminate it.
Videos generated at high FPS flicker between frames, perhaps because we use an image VAE instead of a video VAE.
Unlike VGGT-$\Omega$ and other methods,
\method takes camera poses as input but does not predict them.

\zqbx{Conclusion.}
We introduced \method, a world model that unifies generation and reconstruction
through view synthesis.
We show that \emph{views are all you need} for learning the structure of worlds when paired with a flexible model architecture;
through large-scale training on images and posed video data,
\method learns to predict views of scenes at new points in space and time,
outperforming prior work on a broad range of reconstruction and generation tasks.

\clearpage
\hypersetup{urlcolor=black}
{
    \small
    \bibliography{abbrev,main}

\begin{thebibliography}{283}
\providecommand{\natexlab}[1]{#1}
\providecommand{\url}[1]{\texttt{#1}}
\expandafter\ifx\csname urlstyle\endcsname\relax
  \providecommand{\doi}[1]{doi: #1}\else
  \providecommand{\doi}{doi: \begingroup \urlstyle{rm}\Url}\fi

\bibitem[Rombach et~al.(2021)Rombach, Esser, and Ommer]{zqrjf}
Robin Rombach, Patrick Esser, and Bj{\"o}rn Ommer.
\newblock Geometry-free view synthesis: Transformers and no {3D} priors.
\newblock In \emph{ICCV}, 2021.

\bibitem[Watson et~al.(2023)Watson, Chan, Martin-Brualla, Ho, Tagliasacchi, and
  Norouzi]{zqrpy}
Daniel Watson, William Chan, Ricardo Martin-Brualla, Jonathan Ho, Andrea
  Tagliasacchi, and Mohammad Norouzi.
\newblock Novel view synthesis with diffusion models.
\newblock In \emph{ICLR}, 2023.

\bibitem[Zhou et~al.(2025)Zhou, Gao, Voleti, Vasishta, Yao, Boss, Torr,
  Rupprecht, and Jampani]{zqrrv}
Jensen Zhou, Hang Gao, Vikram Voleti, Aaryaman Vasishta, Chun-Han Yao, Mark
  Boss, Philip Torr, Christian Rupprecht, and Varun Jampani.
\newblock Stable virtual camera: Generative view synthesis with diffusion
  models.
\newblock In \emph{ICCV}, 2025.

\bibitem[Wu et~al.(2025)Wu, Gao, Poole, Trevithick, Zheng, Barron, and
  Holynski]{zqrqf}
Rundi Wu, Ruiqi Gao, Ben Poole, Alex Trevithick, Changxi Zheng, Jonathan~T.
  Barron, and Aleksander Holynski.
\newblock {CAT4D}: Create anything in {4D} with multi-view video diffusion
  models.
\newblock In \emph{CVPR}, 2025.

\bibitem[Watson et~al.(2025)Watson, Saxena, Li, Tagliasacchi, and
  Fleet]{zqrpz}
Daniel Watson, Saurabh Saxena, Lala Li, Andrea Tagliasacchi, and David~J.
  Fleet.
\newblock Controlling space and time with diffusion models.
\newblock In \emph{ICLR}, 2025.

\bibitem[Wu et~al.(2024)Wu, Mildenhall, Henzler, Park, Gao, Watson, Srinivasan,
  Verbin, Barron, Poole, and Holynski]{zqrqg}
Rundi Wu, Ben Mildenhall, Philipp Henzler, Keunhong Park, Ruiqi Gao, Daniel
  Watson, Pratul~P. Srinivasan, Dor Verbin, Jonathan~T. Barron, Ben Poole, and
  Aleksander Holynski.
\newblock {ReconFusion}: {3D} reconstruction with diffusion priors.
\newblock In \emph{CVPR}, 2024.

\bibitem[Gao et~al.(2024)Gao, Holynski, Henzler, Brussee, Martin-Brualla,
  Srinivasan, Barron, and Poole]{zqrep}
Ruiqi Gao, Aleksander Holynski, Philipp Henzler, Arthur Brussee, Ricardo
  Martin-Brualla, Pratul~P. Srinivasan, Jonathan~T. Barron, and Ben Poole.
\newblock {CAT3D}: Create anything in {3D} with multi-view diffusion models.
\newblock In \emph{NeurIPS}, 2024.

\bibitem[Wang et~al.(2026{\natexlab{a}})Wang, Chen, Zhang, Karaev,
  Sch{\"{o}}nberger, Labatut, Bojanowski, Novotny, Vedaldi, and
  Rupprecht]{zqrpx}
Jianyuan Wang, Minghao Chen, Shangzhan Zhang, Nikita Karaev, Johannes
  Sch{\"{o}}nberger, Patrick Labatut, Piotr Bojanowski, David Novotny, Andrea
  Vedaldi, and Christian Rupprecht.
\newblock {VGGT-$\Omega$}.
\newblock In \emph{CVPR}, 2026{\natexlab{a}}.

\bibitem[Wang et~al.(2026{\natexlab{b}})Wang, Zhou, Zhu, Chang, Zhou, Li, Chen,
  Pang, Shen, and He]{zqrpt}
Yifan Wang, Jianjun Zhou, Haoyi Zhu, Wenzheng Chang, Yang Zhou, Zizun Li, Junyi
  Chen, Jiangmiao Pang, Chunhua Shen, and Tong He.
\newblock $\pi^3$: Permutation-equivariant visual geometry learning.
\newblock In \emph{ICLR}, 2026{\natexlab{b}}.

\bibitem[Hu et~al.(2026)Hu, Yu, Wang, Zeng, Xu, Liu, Hu, Zhou, Bao, and
  Peng]{zqrfh}
Yongzhen Hu, Hao Yu, Jiawei Wang, Xianming Zeng, Jianyun Xu, Xingliang Liu,
  Ruizhen Hu, Xiaowei Zhou, Hujun Bao, and Sida Peng.
\newblock {InfiniSplat} v2: Analyzing and improving feed-forward {3DGS} from
  any views.
\newblock \emph{arXiv preprint arXiv:2610.20341}, 2026.

\bibitem[Blanz and Vetter(1999)]{zqrs}
Volker Blanz and Thomas Vetter.
\newblock A morphable model for the synthesis of {3D} faces.
\newblock In \emph{SIGGRAPH}, 1999.

\bibitem[Wu et~al.(2015)Wu, Song, Khosla, Yu, Zhang, Tang, and
  Xiao]{zqrqd}
Zhirong Wu, Shuran Song, Aditya Khosla, Fisher Yu, Linguang Zhang, Xiaoou Tang,
  and Jianxiong Xiao.
\newblock {3D} {ShapeNets}: A deep representation for volumetric shapes.
\newblock In \emph{CVPR}, 2015.

\bibitem[Nguyen-Phuoc et~al.(2018)Nguyen-Phuoc, Li, Balaban, and
  Yang]{zqrie}
Thu Nguyen-Phuoc, Chuan Li, Stephen Balaban, and Yong-Liang Yang.
\newblock {RenderNet}: A deep convolutional network for differentiable
  rendering from {3D} shapes.
\newblock In \emph{NeurIPS}, 2018.

\bibitem[Park et~al.(2019)Park, Florence, Straub, Newcombe, and
  Lovegrove]{zqrin}
Jeong~Joon Park, Peter Florence, Julian Straub, Richard Newcombe, and Steven
  Lovegrove.
\newblock {DeepSDF}: Learning continuous signed distance functions for shape
  representation.
\newblock In \emph{CVPR}, 2019.

\bibitem[Mescheder et~al.(2019)Mescheder, Oechsle, Niemeyer, Nowozin, and
  Geiger]{zqrhv}
Lars Mescheder, Michael Oechsle, Michael Niemeyer, Sebastian Nowozin, and
  Andreas Geiger.
\newblock Occupancy networks: Learning {3D} reconstruction in function space.
\newblock In \emph{CVPR}, 2019.

\bibitem[Hong et~al.(2024)Hong, Zhang, Gu, Bi, Zhou, Liu, Liu, Sunkavalli, Bui,
  and Tan]{zqrfe}
Yicong Hong, Kai Zhang, Jiuxiang Gu, Sai Bi, Yang Zhou, Difan Liu, Feng Liu,
  Kalyan Sunkavalli, Trung Bui, and Hao Tan.
\newblock {LRM}: Large reconstruction model for single image to {3D}.
\newblock In \emph{ICLR}, 2024.

\bibitem[Liu et~al.(2023)Liu, Xu, Jin, Chen, T, Xu, and Su]{zqrhi}
Minghua Liu, Chao Xu, Haian Jin, Linghao Chen, Mukund~Varma T, Zexiang Xu, and
  Hao Su.
\newblock One-2-3-45: Any single image to {3D} mesh in 45 seconds without
  per-shape optimization.
\newblock In \emph{NeurIPS}, 2023.

\bibitem[Li et~al.(2024)Li, Tan, Zhang, Xu, Luan, Xu, Hong, Sunkavalli,
  Shakhnarovich, and Bi]{zqrgs}
Jiahao Li, Hao Tan, Kai Zhang, Zexiang Xu, Fujun Luan, Yinghao Xu, Yicong Hong,
  Kalyan Sunkavalli, Greg Shakhnarovich, and Sai Bi.
\newblock {Instant3D}: Fast text-to-{3D} with sparse-view generation and large
  reconstruction model.
\newblock In \emph{ICLR}, 2024.

\bibitem[Poole et~al.(2023)Poole, Jain, Barron, and
  Mildenhall]{zqriu}
Ben Poole, Ajay Jain, Jonathan~T. Barron, and Ben Mildenhall.
\newblock {DreamFusion}: Text-to-{3D} using {2D} diffusion.
\newblock In \emph{ICLR}, 2023.

\bibitem[Zhang et~al.(2026)Zhang, El~Banani, Cheng, Zhang, Hua, Mildenhall,
  Lassner, Ahuja, and Yang]{zqrrq}
Hao Zhang, Mohamed El~Banani, Jen-Hao Cheng, Paul Zhang, Yi Hua, Ben
  Mildenhall, Christoph Lassner, Narendra Ahuja, and Gengshan Yang.
\newblock World tracing: Generative pixel-aligned geometry beyond the visible.
\newblock In \emph{NeurIPS}, 2026.

\bibitem[Schwarz et~al.(2020)Schwarz, Liao, Niemeyer, and
  Geiger]{zqrjm}
Katja Schwarz, Yiyi Liao, Michael Niemeyer, and Andreas Geiger.
\newblock {GRAF}: Generative radiance fields for {3D}-aware image synthesis.
\newblock In \emph{NeurIPS}, 2020.

\bibitem[Chan et~al.(2022)Chan, Lin, Chan, Nagano, Pan, De~Mello, Gallo,
  Guibas, Tremblay, Khamis, Karras, and Wetzstein]{zqrbb}
Eric~R. Chan, Connor~Z. Lin, Matthew~A. Chan, Koki Nagano, Boxiao Pan, Shalini
  De~Mello, Orazio Gallo, Leonidas Guibas, Jonathan Tremblay, Sameh Khamis,
  Tero Karras, and Gordon Wetzstein.
\newblock Efficient geometry-aware {3D} generative adversarial networks.
\newblock In \emph{CVPR}, 2022.

\bibitem[Ullman(1979)]{zqrpd}
Shimon Ullman.
\newblock The interpretation of structure from motion.
\newblock \emph{Proc. R. Soc. Lond. B}, 1979.

\bibitem[Longuet-Higgins(1981)]{zqrho}
H.~Christopher Longuet-Higgins.
\newblock A computer algorithm for reconstructing a scene from two projections.
\newblock \emph{Nature}, 1981.

\bibitem[Snavely et~al.(2006)Snavely, Seitz, and Szeliski]{zqrmm}
Noah Snavely, Steven~M. Seitz, and Richard Szeliski.
\newblock {Photo Tourism}: Exploring photo collections in {3D}.
\newblock In \emph{SIGGRAPH}, 2006.

\bibitem[Agarwal et~al.(2009)Agarwal, Snavely, Simon, Seitz, and
  Szeliski]{zqra}
Sameer Agarwal, Noah Snavely, Ian Simon, Steven~M. Seitz, and Richard Szeliski.
\newblock Building {Rome} in a day.
\newblock In \emph{ICCV}, 2009.

\bibitem[Sch{\"{o}}nberger and Frahm(2016)]{zqrjj}
Johannes~L. Sch{\"{o}}nberger and Jan-Michael Frahm.
\newblock Structure-from-motion revisited.
\newblock In \emph{CVPR}, 2016.

\bibitem[Davison et~al.(2007)Davison, Reid, Molton, and
  Stasse]{zqrbw}
Andrew~J. Davison, Ian~D. Reid, Nicholas~D. Molton, and Olivier Stasse.
\newblock {MonoSLAM}: Real-time single camera {SLAM}.
\newblock \emph{PAMI}, 2007.

\bibitem[Strasdat et~al.(2011)Strasdat, Davison, Montiel, and
  Konolige]{zqrmo}
Hauke Strasdat, Andrew~J. Davison, J.~M.~M. Montiel, and Kurt Konolige.
\newblock Double window optimisation for constant time visual {SLAM}.
\newblock In \emph{ICCV}, 2011.

\bibitem[Mur-Artal et~al.(2015)Mur-Artal, Montiel, and
  Tard{\'{o}}s]{zqrid}
Raul Mur-Artal, J.~M.~M. Montiel, and Juan~D. Tard{\'{o}}s.
\newblock {ORB-SLAM}: A versatile and accurate monocular {SLAM} system.
\newblock \emph{TRO}, 2015.

\bibitem[Seitz and Dyer(1997)]{zqrmf}
Steven~M. Seitz and Charles~R. Dyer.
\newblock Photorealistic scene reconstruction by voxel coloring.
\newblock In \emph{CVPR}, 1997.

\bibitem[Furukawa and Ponce(2010)]{zqren}
Yasutaka Furukawa and Jean Ponce.
\newblock Accurate, dense, and robust multiview stereopsis.
\newblock \emph{PAMI}, 2010.

\bibitem[Sch{\"o}nberger et~al.(2016)Sch{\"o}nberger, Zheng, Frahm, and
  Pollefeys]{zqrjk}
Johannes~L. Sch{\"o}nberger, Enliang Zheng, Jan-Michael Frahm, and Marc
  Pollefeys.
\newblock Pixelwise view selection for unstructured multi-view stereo.
\newblock In \emph{ECCV}, 2016.

\bibitem[Curless and Levoy(1996)]{zqrbu}
Brian Curless and Marc Levoy.
\newblock A volumetric method for building complex models from range images.
\newblock In \emph{SIGGRAPH}, 1996.

\bibitem[Kazhdan et~al.(2006)Kazhdan, Bolitho, and Hoppe]{zqrfw}
Michael Kazhdan, Matthew Bolitho, and Hugues Hoppe.
\newblock Poisson surface reconstruction.
\newblock In \emph{SGP}, 2006.

\bibitem[Wang et~al.(2024)Wang, Leroy, Cabon, Chidlovskii, and
  Revaud]{zqrpn}
Shuzhe Wang, Vincent Leroy, Yohann Cabon, Boris Chidlovskii, and Jerome Revaud.
\newblock {DUSt3R}: Geometric {3D} vision made easy.
\newblock In \emph{CVPR}, 2024.

\bibitem[Leroy et~al.(2024)Leroy, Cabon, and Revaud]{zqrgq}
Vincent Leroy, Yohann Cabon, and Jérôme Revaud.
\newblock Grounding image matching in {3D} with {MASt3R}.
\newblock In \emph{ECCV}, 2024.

\bibitem[Wang et~al.(2025{\natexlab{a}})Wang, Zhang, Holynski, Efros, and
  Kanazawa]{zqrpr}
Qianqian Wang, Yifei Zhang, Aleksander Holynski, Alexei~A. Efros, and Angjoo
  Kanazawa.
\newblock Continuous {3D} perception model with persistent state.
\newblock In \emph{CVPR}, 2025{\natexlab{a}}.

\bibitem[Wang et~al.(2025{\natexlab{b}})Wang, Chen, Karaev, Vedaldi, Rupprecht,
  and Novotny]{zqrpu}
Jianyuan Wang, Minghao Chen, Nikita Karaev, Andrea Vedaldi, Christian
  Rupprecht, and David Novotny.
\newblock {VGGT}: Visual geometry grounded transformer.
\newblock In \emph{CVPR}, 2025{\natexlab{b}}.

\bibitem[Lin et~al.(2026)Lin, Chen, Liew, Chen, Li, Zhao, Peng, Guo, Zhou, Shi,
  Feng, and Kang]{zqrhd}
Haotong Lin, Sili Chen, Jun~Hao Liew, Donny~Y. Chen, Zhenyu Li, Yang Zhao, Sida
  Peng, Hengkai Guo, Xiaowei Zhou, Guang Shi, Jiashi Feng, and Bingyi Kang.
\newblock {Depth Anything 3}: Recovering the visual space from any views.
\newblock In \emph{ICLR}, 2026.

\bibitem[Keetha et~al.(2026)Keetha, M{\"{u}}ller, Sch{\"{o}}nberger, Porzi,
  Zhang, Fischer, Knapitsch, Zauss, Weber, Antunes, Luiten, Lopez-Antequera,
  {Rota Bul{\`{o}}}, Richardt, Ramanan, Scherer, and
  Kontschieder]{zqrfy}
Nikhil Keetha, Norman M{\"{u}}ller, Johannes Sch{\"{o}}nberger, Lorenzo Porzi,
  Yuchen Zhang, Tobias Fischer, Arno Knapitsch, Duncan Zauss, Ethan Weber,
  Nelson Antunes, Jonathon Luiten, Manuel Lopez-Antequera, Samuel {Rota
  Bul{\`{o}}}, Christian Richardt, Deva Ramanan, Sebastian Scherer, and Peter
  Kontschieder.
\newblock {MapAnything}: Universal feed-forward metric {3D} reconstruction.
\newblock In \emph{3DV}, 2026.

\bibitem[Wang et~al.(2025)Wang, Xu, Dong, Deng, Xiang, Lv, Sun, Tong, and
  Yang]{zqrps}
Ruicheng Wang, Sicheng Xu, Yue Dong, Yu Deng, Jianfeng Xiang, Zelong Lv,
  Guangzhong Sun, Xin Tong, and Jiaolong Yang.
\newblock {MoGe}-2: Accurate monocular geometry with metric scale and sharp
  details.
\newblock In \emph{NeurIPS}, 2025.

\bibitem[Chen and Williams(1993)]{zqrbe}
Shenchang~Eric Chen and Lance Williams.
\newblock View interpolation for image synthesis.
\newblock In \emph{SIGGRAPH}, 1993.

\bibitem[McMillan and Bishop(1995)]{zqrhs}
Leonard McMillan and Gary Bishop.
\newblock Plenoptic modeling: An image-based rendering system.
\newblock In \emph{SIGGRAPH}, 1995.

\bibitem[Levoy and Hanrahan(1996)]{zqrgr}
Marc Levoy and Pat Hanrahan.
\newblock Light field rendering.
\newblock In \emph{SIGGRAPH}, 1996.

\bibitem[Gortler et~al.(1996)Gortler, Grzeszczuk, Szeliski, and
  Cohen]{zqrev}
Steven~J. Gortler, Radek Grzeszczuk, Richard Szeliski, and Michael~F. Cohen.
\newblock The {Lumigraph}.
\newblock In \emph{SIGGRAPH}, 1996.

\bibitem[Sitzmann et~al.(2019)Sitzmann, Thies, Heide, Nie{\ss}ner, Wetzstein,
  and Zollh{\"{o}}fer]{zqrmj}
Vincent Sitzmann, Justus Thies, Felix Heide, Matthias Nie{\ss}ner, Gordon
  Wetzstein, and Michael Zollh{\"{o}}fer.
\newblock {DeepVoxels}: Learning persistent {3D} feature embeddings.
\newblock In \emph{CVPR}, 2019.

\bibitem[Mildenhall et~al.(2020)Mildenhall, Srinivasan, Tancik, Barron,
  Ramamoorthi, and Ng]{zqrhx}
Ben Mildenhall, Pratul~P. Srinivasan, Matthew Tancik, Jonathan~T. Barron, Ravi
  Ramamoorthi, and Ren Ng.
\newblock {NeRF}: Representing scenes as neural radiance fields for view
  synthesis.
\newblock In \emph{ECCV}, 2020.

\bibitem[Barron et~al.(2022)Barron, Mildenhall, Verbin, Srinivasan, and
  Hedman]{zqro}
Jonathan~T. Barron, Ben Mildenhall, Dor Verbin, Pratul~P. Srinivasan, and Peter
  Hedman.
\newblock Mip-{NeRF} 360: Unbounded anti-aliased neural radiance fields.
\newblock In \emph{CVPR}, 2022.

\bibitem[Kerbl et~al.(2023)Kerbl, Kopanas, Leimk{\"{u}}hler, and
  Drettakis]{zqrfz}
Bernhard Kerbl, Georgios Kopanas, Thomas Leimk{\"{u}}hler, and George
  Drettakis.
\newblock {3D} {Gaussian} splatting for real-time radiance field rendering.
\newblock \emph{ACM Trans. on Graphics}, 2023.

\bibitem[Sitzmann et~al.(2019)Sitzmann, Zollh{\"{o}}fer, and
  Wetzstein]{zqrmk}
Vincent Sitzmann, Michael Zollh{\"{o}}fer, and Gordon Wetzstein.
\newblock Scene representation networks: Continuous {3D}-structure-aware neural
  scene representations.
\newblock In \emph{NeurIPS}, 2019.

\bibitem[Yu et~al.(2021)Yu, Ye, Tancik, and Kanazawa]{zqrqz}
Alex Yu, Vickie Ye, Matthew Tancik, and Angjoo Kanazawa.
\newblock {pixelNeRF}: Neural radiance fields from one or few images.
\newblock In \emph{CVPR}, 2021.

\bibitem[Wang et~al.(2021)Wang, Wang, Genova, Srinivasan, Zhou, Barron,
  Martin-Brualla, Snavely, and Funkhouser]{zqrpm}
Qianqian Wang, Zhicheng Wang, Kyle Genova, Pratul Srinivasan, Howard Zhou,
  Jonathan~T. Barron, Ricardo Martin-Brualla, Noah Snavely, and Thomas
  Funkhouser.
\newblock {IBRNet}: Learning multi-view image-based rendering.
\newblock In \emph{CVPR}, 2021.

\bibitem[Charatan et~al.(2024)Charatan, Li, Tagliasacchi, and
  Sitzmann]{zqrbd}
David Charatan, Sizhe~Lester Li, Andrea Tagliasacchi, and Vincent Sitzmann.
\newblock {pixelSplat}: {3D} {Gaussian} splats from image pairs for scalable
  generalizable {3D} reconstruction.
\newblock In \emph{CVPR}, 2024.

\bibitem[Chen et~al.(2025)Chen, Tan, Zhang, Bi, Luan, Hong, Li, and
  Xu]{zqrbk}
Ziwen Chen, Hao Tan, Kai Zhang, Sai Bi, Fujun Luan, Yicong Hong, Fuxin Li, and
  Zexiang Xu.
\newblock Long-{LRM}: Long-sequence large reconstruction model for
  wide-coverage {Gaussian} splats.
\newblock In \emph{ICCV}, 2025.

\bibitem[Flynn et~al.(2016)Flynn, Neulander, Philbin, and
  Snavely]{zqrel}
John Flynn, Ivan Neulander, James Philbin, and Noah Snavely.
\newblock {DeepStereo}: Learning to predict new views from the world's imagery.
\newblock In \emph{CVPR}, 2016.

\bibitem[Hedman et~al.(2018)Hedman, Philip, Price, Frahm, Drettakis, and
  Brostow]{zqrey}
Peter Hedman, Julien Philip, True Price, Jan-Michael Frahm, George Drettakis,
  and Gabriel Brostow.
\newblock Deep blending for free-viewpoint image-based rendering.
\newblock \emph{ACM Trans. on Graphics}, 2018.

\bibitem[Sajjadi et~al.(2022)Sajjadi, Meyer, Pot, Bergmann, Greff, Radwan,
  Vora, Lu{\v{c}}i{\'{c}}, Duckworth, Dosovitskiy, Uszkoreit, Funkhouser, and
  Tagliasacchi]{zqrjh}
Mehdi S.~M. Sajjadi, Henning Meyer, Etienne Pot, Urs Bergmann, Klaus Greff,
  Noha Radwan, Suhani Vora, Mario Lu{\v{c}}i{\'{c}}, Daniel Duckworth, Alexey
  Dosovitskiy, Jakob Uszkoreit, Thomas Funkhouser, and Andrea Tagliasacchi.
\newblock Scene representation transformer: Geometry-free novel view synthesis
  through set-latent scene representations.
\newblock In \emph{CVPR}, 2022.

\bibitem[Jin et~al.(2025)Jin, Jiang, Tan, Zhang, Bi, Zhang, Luan, Snavely, and
  Xu]{zqrft}
Haian Jin, Hanwen Jiang, Hao Tan, Kai Zhang, Sai Bi, Tianyuan Zhang, Fujun
  Luan, Noah Snavely, and Zexiang Xu.
\newblock {LVSM}: A large view synthesis model with minimal {3D} inductive
  bias.
\newblock In \emph{ICLR}, 2025.

\bibitem[Szymanowicz et~al.(2026)Szymanowicz, Chen, Wang, Rupprecht, and
  Vedaldi]{zqrmu}
Stanislaw Szymanowicz, Minghao Chen, Jianyuan Wang, Christian Rupprecht, and
  Andrea Vedaldi.
\newblock {LagerNVS}: Latent geometry for fully neural real-time novel view
  synthesis.
\newblock In \emph{CVPR}, 2026.

\bibitem[Liu et~al.(2023)Liu, Wu, Van~Hoorick, Tokmakov, Zakharov, and
  Vondrick]{zqrhj}
Ruoshi Liu, Rundi Wu, Basile Van~Hoorick, Pavel Tokmakov, Sergey Zakharov, and
  Carl Vondrick.
\newblock Zero-1-to-3: Zero-shot one image to {3D} object.
\newblock In \emph{ICCV}, 2023.

\bibitem[Chan et~al.(2023)Chan, Nagano, Chan, Bergman, Park, Levy, Aittala,
  Mello, Karras, and Wetzstein]{zqrbc}
Eric~R. Chan, Koki Nagano, Matthew~A. Chan, Alexander~W. Bergman, Jeong~Joon
  Park, Axel Levy, Miika Aittala, Shalini~De Mello, Tero Karras, and Gordon
  Wetzstein.
\newblock Generative novel view synthesis with {3D}-aware diffusion models.
\newblock In \emph{ICCV}, 2023.

\bibitem[Kong et~al.(2024)Kong, Liu, Lyu, Taher, Qi, and
  Davison]{zqrgg}
Xin Kong, Shikun Liu, Xiaoyang Lyu, Marwan Taher, Xiaojuan Qi, and Andrew~J.
  Davison.
\newblock {EscherNet}: A generative model for scalable view synthesis.
\newblock In \emph{CVPR}, 2024.

\bibitem[Cheng et~al.(2026)Cheng, Wang, Zhang, Yang, and
  Hwang]{zqrbq}
Jen-Hao Cheng, Yipeng Wang, Hao Zhang, Gengshan Yang, and Jenq-Neng Hwang.
\newblock {Flex4DHuman}: Flexible multi-view video diffusion for {4D} human
  reconstruction.
\newblock \emph{arXiv preprint arXiv:2606.13655}, 2026.

\bibitem[Ho et~al.(2022)Ho, Salimans, Gritsenko, Chan, Norouzi, and
  Fleet]{zqrfd}
Jonathan Ho, Tim Salimans, Alexey Gritsenko, William Chan, Mohammad Norouzi,
  and David~J. Fleet.
\newblock Video diffusion models.
\newblock In \emph{NeurIPS}, 2022.

\bibitem[Blattmann et~al.(2023)Blattmann, Dockhorn, Kulal, Mendelevitch,
  Kilian, Lorenz, Levi, English, Voleti, Letts, Jampani, and
  Rombach]{zqrt}
Andreas Blattmann, Tim Dockhorn, Sumith Kulal, Daniel Mendelevitch, Maciej
  Kilian, Dominik Lorenz, Yam Levi, Zion English, Vikram Voleti, Adam Letts,
  Varun Jampani, and Robin Rombach.
\newblock Stable video diffusion: Scaling latent video diffusion models to
  large datasets.
\newblock \emph{arXiv preprint arXiv:2311.15127}, 2023.

\bibitem[Brooks et~al.(2024)Brooks, Peebles, Holmes, DePue, Guo, Jing, Schnurr,
  Taylor, Luhman, Luhman, Ng, Wang, and Ramesh]{zqrw}
Tim Brooks, Bill Peebles, Connor Holmes, Will DePue, Yufei Guo, Li Jing, David
  Schnurr, Joe Taylor, Troy Luhman, Eric Luhman, Clarence Ng, Ricky Wang, and
  Aditya Ramesh.
\newblock Video generation models as world simulators.
\newblock OpenAI technical report,
  \url{https://openai.com/index/video-generation-models-as-world-simulators/},
  2024.

\bibitem[{Google DeepMind}(2025)]{zqreu}
{Google DeepMind}.
\newblock Veo 3 tech report.
\newblock Technical report,
  \url{https://storage.googleapis.com/deepmind-media/veo/Veo-3-Tech-Report.pdf},
  2025.

\bibitem[{Team Wan} et~al.(2025){Team Wan}, Wang, Ai, Wen, Mao, Xie, Chen, Yu,
  Zhao, Yang, Zeng, Wang, Zhang, Zhou, Wang, Chen, Zhu, Zhao, Yan, Huang, Feng,
  Zhang, Li, Wu, Chu, Feng, Zhang, Sun, Fang, Wang, Gui, Weng, Shen, Lin, Wang,
  Wang, Zhou, Wang, Shen, Yu, Shi, Huang, Xu, Kou, Lv, Li, Liu, Wang, Zhang,
  Huang, Li, Wu, Liu, Pan, Zheng, Hong, Shi, Feng, Jiang, Han, Wu, and
  Liu]{zqrpj}
{Team Wan}, Ang Wang, Baole Ai, Bin Wen, Chaojie Mao, Chen-Wei Xie, Di Chen,
  Feiwu Yu, Haiming Zhao, Jianxiao Yang, Jianyuan Zeng, Jiayu Wang, Jingfeng
  Zhang, Jingren Zhou, Jinkai Wang, Jixuan Chen, Kai Zhu, Kang Zhao, Keyu Yan,
  Lianghua Huang, Mengyang Feng, Ningyi Zhang, Pandeng Li, Pingyu Wu, Ruihang
  Chu, Ruili Feng, Shiwei Zhang, Siyang Sun, Tao Fang, Tianxing Wang, Tianyi
  Gui, Tingyu Weng, Tong Shen, Wei Lin, Wei Wang, Wei Wang, Wenmeng Zhou, Wente
  Wang, Wenting Shen, Wenyuan Yu, Xianzhong Shi, Xiaoming Huang, Xin Xu, Yan
  Kou, Yangyu Lv, Yifei Li, Yijing Liu, Yiming Wang, Yingya Zhang, Yitong
  Huang, Yong Li, You Wu, Yu Liu, Yulin Pan, Yun Zheng, Yuntao Hong, Yupeng
  Shi, Yutong Feng, Zeyinzi Jiang, Zhen Han, Zhi-Fan Wu, and Ziyu Liu.
\newblock {Wan}: Open and advanced large-scale video generative models.
\newblock \emph{arXiv preprint arXiv:2503.20314}, 2025.

\bibitem[{NVIDIA} et~al.(2025){NVIDIA}, Agarwal, Ali, Bala, Balaji, Barker,
  Cai, Chattopadhyay, Chen, Cui, Ding, et~al.]{zqrif}
{NVIDIA}, Niket Agarwal, Arslan Ali, Maciej Bala, Yogesh Balaji, Erik Barker,
  Tiffany Cai, Prithvijit Chattopadhyay, Yongxin Chen, Yin Cui, Yifan Ding,
  et~al.
\newblock Cosmos world foundation model platform for physical {AI}.
\newblock \emph{arXiv preprint arXiv:2501.03575}, 2025.

\bibitem[He et~al.(2025)He, Xu, Guo, Wetzstein, Dai, Li, and
  Yang]{zqrex}
Hao He, Yinghao Xu, Yuwei Guo, Gordon Wetzstein, Bo Dai, Hongsheng Li, and
  Ceyuan Yang.
\newblock {CameraCtrl}: Enabling camera control for video diffusion models.
\newblock In \emph{ICLR}, 2025.

\bibitem[Wang et~al.(2024)Wang, Yuan, Wang, Li, Chen, Xia, Luo, and
  Shan]{zqrpo}
Zhouxia Wang, Ziyang Yuan, Xintao Wang, Yaowei Li, Tianshui Chen, Menghan Xia,
  Ping Luo, and Ying Shan.
\newblock {MotionCtrl}: A unified and flexible motion controller for video
  generation.
\newblock In \emph{SIGGRAPH}, 2024.

\bibitem[Yu et~al.(2025)Yu, Xing, Yuan, Hu, Li, Huang, Gao, Wong, Shan, and
  Tian]{zqrrb}
Wangbo Yu, Jinbo Xing, Li Yuan, Wenbo Hu, Xiaoyu Li, Zhipeng Huang, Xiangjun
  Gao, Tien-Tsin Wong, Ying Shan, and Yonghong Tian.
\newblock {ViewCrafter}: Taming video diffusion models for high-fidelity novel
  view synthesis.
\newblock \emph{PAMI}, 2025.

\bibitem[Bai et~al.(2025)Bai, Xia, Fu, Wang, Mu, Cao, Liu, Hu, Bai, Wan, and
  Zhang]{zqrn}
Jianhong Bai, Menghan Xia, Xiao Fu, Xintao Wang, Lianrui Mu, Jinwen Cao, Zuozhu
  Liu, Haoji Hu, Xiang Bai, Pengfei Wan, and Di Zhang.
\newblock {ReCamMaster}: Camera-controlled generative rendering from a single
  video.
\newblock In \emph{ICCV}, 2025.

\bibitem[Bruce et~al.(2024)Bruce, Dennis, Edwards, Parker-Holder, Shi, Hughes,
  Lai, Mavalankar, Steigerwald, Apps, Aytar, Bechtle, Behbahani, Chan, Heess,
  Gonzalez, Osindero, Ozair, Reed, Zhang, Zolna, Clune, de~Freitas, Singh, and
  Rockt{\"a}schel]{zqry}
Jake Bruce, Michael Dennis, Ashley Edwards, Jack Parker-Holder, Yuge Shi,
  Edward Hughes, Matthew Lai, Aditi Mavalankar, Richie Steigerwald, Chris Apps,
  Yusuf Aytar, Sarah Bechtle, Feryal Behbahani, Stephanie Chan, Nicolas Heess,
  Lucy Gonzalez, Simon Osindero, Sherjil Ozair, Scott Reed, Jingwei Zhang,
  Konrad Zolna, Jeff Clune, Nando de Freitas, Satinder Singh, and Tim
  Rockt{\"a}schel.
\newblock Genie: Generative interactive environments.
\newblock In \emph{ICML}, 2024.

\bibitem[Parker-Holder and Fruchter(2025)]{zqriq}
Jack Parker-Holder and Shlomi Fruchter.
\newblock {Genie 3}: A new frontier for world models.
\newblock Google DeepMind Blog,
  \url{https://deepmind.google/blog/genie-3-a-new-frontier-for-world-models/},
  2025.

\bibitem[Huang et~al.(2025)Huang, Zheng, Wang, Liu, Wang, Wu, Jiang, Li, Lau,
  Zuo, and Guo]{zqrfk}
Tianyu Huang, Wangguandong Zheng, Tengfei Wang, Yuhao Liu, Zhenwei Wang, Junta
  Wu, Jie Jiang, Hui Li, Rynson W.~H. Lau, Wangmeng Zuo, and Chunchao Guo.
\newblock Voyager: Long-range and world-consistent video diffusion for
  explorable {3D} scene generation.
\newblock \emph{ACM Trans. on Graphics}, 2025.

\bibitem[Sun et~al.(2026)Sun, Zhang, Wang, Wu, Wang, Wang, Wang, Zhang, Wang,
  and Guo]{zqrmr}
Wenqiang Sun, Haiyu Zhang, Haoyuan Wang, Junta Wu, Zehan Wang, Zhenwei Wang,
  Yunhong Wang, Jun Zhang, Tengfei Wang, and Chunchao Guo.
\newblock {WorldPlay}: Towards long-term geometric consistency for real-time
  interactive world modeling.
\newblock In \emph{ICML}, 2026.

\bibitem[Qian et~al.(2026)Qian, Wang, Zhang, Zou, Yu, Li, Liu, Li, Kang, Huang,
  An, Zhang, Jiang, Wang, Sun, Liu, and Li]{zqrja}
Runjia Qian, Zile Wang, Jihai Zhang, Kai Zou, Wei Yu, Jiaxing Li, Zexiang Liu,
  Yaokun Li, Fei Kang, Kaichen Huang, Mengyin An, Haobo Zhang, Biao Jiang,
  Jiahua Wang, Haofeng Sun, Yang Liu, and Yangguang Li.
\newblock {Matrix-Game 3.5}: Enhancing real-time streaming interactive world
  models with patch memory.
\newblock \emph{arXiv preprint arXiv:2608.29910}, 2026.

\bibitem[{Sand AI} et~al.(2025){Sand AI}, Teng, Jia, Sun, Li, Li, Tang, Han,
  Zhang, Zhang, Luo, Kang, Sun, Cao, Huang, Lin, Fang, Tao, Zhang, Wang, Liu,
  Shi, Su, Sun, Pan, Wang, Sheng, Cui, Hu, Yan, Yin, Zhang, Liu, Yin, Yang,
  Song, Hu, Zhang, and Li]{zqrb}
{Sand AI}, Hansi Teng, Hongyu Jia, Lei Sun, Lingzhi Li, Maolin Li, Mingqiu
  Tang, Shuai Han, Tianning Zhang, W.~Q. Zhang, Weifeng Luo, Xiaoyang Kang,
  Yuchen Sun, Yue Cao, Yunpeng Huang, Yutong Lin, Yuxin Fang, Zewei Tao, Zheng
  Zhang, Zhongshu Wang, Zixun Liu, Dai Shi, Guoli Su, Hanwen Sun, Hong Pan, Jie
  Wang, Jiexin Sheng, Min Cui, Min Hu, Ming Yan, Shucheng Yin, Siran Zhang,
  Tingting Liu, Xianping Yin, Xiaoyu Yang, Xin Song, Xuan Hu, Yankai Zhang, and
  Yuqiao Li.
\newblock {MAGI}-1: Autoregressive video generation at scale.
\newblock \emph{arXiv preprint arXiv:2505.13211}, 2025.

\bibitem[Lu et~al.(2026)Lu, Fang, Lim, Wu, Wang, Chen, Qian, Liao, Chow, Kong,
  Huang, Yang, Yang, Huang, Liang, Wang, Wang, Li, Chen, Wang, Ooi, Shou, and
  Yan]{zqrhr}
Dongyue Lu, Guian Fang, Hur Lim, Yonggang Wu, Yanrong Wang, Hongshan Chen,
  Shengju Qian, Yue Liao, Wei Chow, Lingdong Kong, Tianxin Huang, Yu Yang,
  Hongji Yang, Junchao Huang, Ao Liang, Yihao Wang, Zihan Wang, Rong Li, Hanlin
  Chen, Xin Wang, Wei~Tsang Ooi, Mike~Zheng Shou, and Shuicheng Yan.
\newblock Orbia: Do generated videos form a consistent {3D} world?
\newblock \emph{arXiv preprint arXiv:2610.20693}, 2026.

\bibitem[Zhou and Tulsiani(2023)]{zqrru}
Zhizhuo Zhou and Shubham Tulsiani.
\newblock {SparseFusion}: Distilling view-conditioned diffusion for {3D}
  reconstruction.
\newblock In \emph{CVPR}, 2023.

\bibitem[Sargent et~al.(2024)Sargent, Li, Shah, Herrmann, Yu, Zhang, Chan,
  Lagun, Fei-Fei, Sun, and Wu]{zqrji}
Kyle Sargent, Zizhang Li, Tanmay Shah, Charles Herrmann, Hong-Xing Yu, Yunzhi
  Zhang, Eric~Ryan Chan, Dmitry Lagun, Li Fei-Fei, Deqing Sun, and Jiajun Wu.
\newblock {ZeroNVS}: Zero-shot 360-degree view synthesis from a single image.
\newblock In \emph{CVPR}, 2024.

\bibitem[Schwarz et~al.(2025)Schwarz, M{\"{u}}ller, and
  Kontschieder]{zqrjn}
Katja Schwarz, Norman M{\"{u}}ller, and Peter Kontschieder.
\newblock Generative {Gaussian} splatting: Generating {3D} scenes with video
  diffusion priors.
\newblock In \emph{ICCV}, 2025.

\bibitem[Le et~al.(2025)Le, Pham, Nguyen, Kong, Xie, and Mandt]{zqrgm}
Thanh-Tung Le, Tuan Pham, Tung Nguyen, Deying Kong, Xiaohui Xie, and Stephan
  Mandt.
\newblock {UMAMI}: Unifying masked autoregressive models and deterministic
  rendering for view synthesis.
\newblock In \emph{NeurIPS}, 2025.

\bibitem[{\c{C}}elen et~al.(2026){\c{C}}elen, Jung, Tombari, Pollefeys, Hong,
  Niemeyer, and Barath]{zqrba}
Ata {\c{C}}elen, Jaewoo Jung, Federico Tombari, Marc Pollefeys, Sunghwan Hong,
  Michael Niemeyer, and Daniel Barath.
\newblock {GenRec}: Knowing where to reconstruct and where to generate.
\newblock \emph{arXiv preprint arXiv:2608.17832}, 2026.

\bibitem[Lang et~al.(2026)Lang, Kang, Huang, and Wang]{zqrgl}
Xiaolei Lang, Ze Kang, Zehao Huang, and Naiyan Wang.
\newblock {RoGe}: Novel view synthesis via end-to-end implicit reconstruction
  and generation.
\newblock \emph{arXiv preprint arXiv:2609.02847}, 2026.

\bibitem[{Team HY-World} et~al.(2026){Team HY-World}, Cao, Zuo, Wang, Zhang,
  Wu, Liu, Gong, Liu, Yuan, Zhang, Li, Guo, Yang, Zhang, Cao, Zhu, Lin, Xiao,
  Zhang, Yu, Wang, Wang, Wang, {Linus}, Chen, He, Zhao, Chen, Chen, Shao, Liu,
  Qin, Niu, Yuan, Sun, Tang, Sun, Lian, Tan, Liu, Yin, Min, Wang, and
  Guo]{zqrfm}
{Team HY-World}, Chenjie Cao, Xuhui Zuo, Zhenwei Wang, Yisu Zhang, Junta Wu,
  Zhenyang Liu, Yuning Gong, Yang Liu, Bo Yuan, Chao Zhang, Coopers Li,
  Dongyuan Guo, Fan Yang, Haiyu Zhang, Hang Cao, Jianchen Zhu, Jiaxin Lin, Jie
  Xiao, Jihong Zhang, Junlin Yu, Lei Wang, Lifu Wang, Lilin Wang, {Linus},
  Minghui Chen, Peng He, Penghao Zhao, Qi Chen, Rui Chen, Rui Shao, Sicong Liu,
  Wangchen Qin, Xiaochuan Niu, Xiang Yuan, Yi Sun, Yifei Tang, Yifu Sun, Yihang
  Lian, Yonghao Tan, Yuhong Liu, Yuyang Yin, Zhiyuan Min, Tengfei Wang, and
  Chunchao Guo.
\newblock {HY-World 2.0}: A multi-modal world model for reconstructing,
  generating, and simulating {3D} worlds.
\newblock \emph{arXiv preprint arXiv:2604.14268}, 2026.

\bibitem[Rezende et~al.(2016)Rezende, Eslami, Mohamed, Battaglia, Jaderberg,
  and Heess]{zqrjd}
Danilo~Jimenez Rezende, S.~M.~Ali Eslami, Shakir Mohamed, Peter Battaglia, Max
  Jaderberg, and Nicolas Heess.
\newblock Unsupervised learning of {3D} structure from images.
\newblock In \emph{NeurIPS}, 2016.

\bibitem[Eslami et~al.(2018)Eslami, Rezende, Besse, Viola, Morcos, Garnelo,
  Ruderman, Rusu, Danihelka, Gregor, Reichert, Buesing, Weber, Vinyals,
  Rosenbaum, Rabinowitz, King, Hillier, Botvinick, Wierstra, Kavukcuoglu, and
  Hassabis]{zqrce}
S.~M.~Ali Eslami, Danilo~Jimenez Rezende, Frederic Besse, Fabio Viola, Ari~S.
  Morcos, Marta Garnelo, Avraham Ruderman, Andrei~A. Rusu, Ivo Danihelka, Karol
  Gregor, David~P. Reichert, Lars Buesing, Theophane Weber, Oriol Vinyals, Dan
  Rosenbaum, Neil Rabinowitz, Helen King, Chloe Hillier, Matt Botvinick, Daan
  Wierstra, Koray Kavukcuoglu, and Demis Hassabis.
\newblock Neural scene representation and rendering.
\newblock \emph{Science}, 2018.

\bibitem[Kosiorek et~al.(2021)Kosiorek, Strathmann, Zoran, Moreno, Schneider,
  Mokr{\'{a}}, and Rezende]{zqrgj}
Adam~R. Kosiorek, Heiko Strathmann, Daniel Zoran, Pol Moreno, Rosalia
  Schneider, So{\v{n}}a Mokr{\'{a}}, and Danilo~J. Rezende.
\newblock {NeRF-VAE}: A geometry aware {3D} scene generative model.
\newblock In \emph{ICML}, 2021.

\bibitem[DeVries et~al.(2021)DeVries, Bautista, Srivastava, Taylor, and
  Susskind]{zqrbz}
Terrance DeVries, Miguel~Angel Bautista, Nitish Srivastava, Graham~W. Taylor,
  and Joshua~M. Susskind.
\newblock Unconstrained scene generation with locally conditioned radiance
  fields.
\newblock In \emph{ICCV}, 2021.

\bibitem[Anciukevi{\v{c}}ius et~al.(2023)Anciukevi{\v{c}}ius, Xu, Fisher,
  Henderson, Bilen, Mitra, and Guerrero]{zqrf}
Titas Anciukevi{\v{c}}ius, Zexiang Xu, Matthew Fisher, Paul Henderson, Hakan
  Bilen, Niloy~J. Mitra, and Paul Guerrero.
\newblock {RenderDiffusion}: Image diffusion for {3D} reconstruction,
  inpainting and generation.
\newblock In \emph{CVPR}, 2023.

\bibitem[Chen et~al.(2023)Chen, Gu, Chen, Tian, Tu, Liu, and
  Su]{zqrbi}
Hansheng Chen, Jiatao Gu, Anpei Chen, Wei Tian, Zhuowen Tu, Lingjie Liu, and
  Hao Su.
\newblock Single-stage diffusion {NeRF}: A unified approach to {3D} generation
  and reconstruction.
\newblock In \emph{ICCV}, 2023.

\bibitem[Szymanowicz et~al.(2023)Szymanowicz, Rupprecht, and
  Vedaldi]{zqrmt}
Stanislaw Szymanowicz, Christian Rupprecht, and Andrea Vedaldi.
\newblock Viewset diffusion: (0-)image-conditioned {3D} generative models from
  {2D} data.
\newblock In \emph{ICCV}, 2023.

\bibitem[Anciukevi{\v{c}}ius et~al.(2024)Anciukevi{\v{c}}ius, Manhardt,
  Tombari, and Henderson]{zqrg}
Titas Anciukevi{\v{c}}ius, Fabian Manhardt, Federico Tombari, and Paul
  Henderson.
\newblock Denoising diffusion via image-based rendering.
\newblock In \emph{ICLR}, 2024.

\bibitem[Ren et~al.(2025)Ren, Shen, Huang, Ling, Lu, Nimier-David, M{\"u}ller,
  Keller, Fidler, and Gao]{zqrjc}
Xuanchi Ren, Tianchang Shen, Jiahui Huang, Huan Ling, Yifan Lu, Merlin
  Nimier-David, Thomas M{\"u}ller, Alexander Keller, Sanja Fidler, and Jun Gao.
\newblock {GEN3C}: {3D}-informed world-consistent video generation with precise
  camera control.
\newblock In \emph{CVPR}, 2025.

\bibitem[Kong et~al.(2025)Kong, Watson, Str{\"u}mpler, Niemeyer, and
  Tombari]{zqrgh}
Xin Kong, Daniel Watson, Yannick Str{\"u}mpler, Michael Niemeyer, and Federico
  Tombari.
\newblock {CausNVS}: Autoregressive multi-view diffusion for flexible {3D}
  novel view synthesis.
\newblock \emph{arXiv preprint arXiv:2509.06579}, 2025.

\bibitem[Liu et~al.(2026)Liu, Ng, Jang, Guo, Han, Liu, Douratsos, P{\'e}rez,
  Zhou, Phung, Xiang, and P{\'e}rez-R{\'u}a]{zqrhl}
Shikun Liu, Kam~Woh Ng, Wonbong Jang, Jiadong Guo, Junlin Han, Haozhe Liu,
  Yiannis Douratsos, Juan~C. P{\'e}rez, Zijian Zhou, Chi Phung, Tao Xiang, and
  Juan-Manuel P{\'e}rez-R{\'u}a.
\newblock Scaling sequence-to-sequence generative neural rendering.
\newblock In \emph{ICLR}, 2026.

\bibitem[Wu et~al.(2026)Wu, Vuong, Jeon, Narasimhan, and
  Ramanan]{zqrqh}
Qi Wu, Khiem Vuong, Minsik Jeon, Srinivasa Narasimhan, and Deva Ramanan.
\newblock {FrameCrafter}: Novel view synthesis as video completion.
\newblock In \emph{ECCV}, 2026.

\bibitem[Yin et~al.(2025)Yin, Zhang, Zhang, Freeman, Durand, Shechtman, and
  Huang]{zqrqv}
Tianwei Yin, Qiang Zhang, Richard Zhang, William~T. Freeman, Fr{\'{e}}do
  Durand, Eli Shechtman, and Xun Huang.
\newblock From slow bidirectional to fast autoregressive video diffusion
  models.
\newblock In \emph{CVPR}, 2025.

\bibitem[Huang et~al.(2025)Huang, Li, He, Zhou, and Shechtman]{zqrfi}
Xun Huang, Zhengqi Li, Guande He, Mingyuan Zhou, and Eli Shechtman.
\newblock Self forcing: Bridging the train-test gap in autoregressive video
  diffusion.
\newblock In \emph{NeurIPS}, 2025.

\bibitem[Hu et~al.(2026)Hu, Hu, Song, Huang, Wang, Zhou, Liu, Ma, and
  Sun]{zqrff}
Jinyi Hu, Shengding Hu, Yuxuan Song, Yufei Huang, Mingxuan Wang, Hao Zhou,
  Zhiyuan Liu, Wei-Ying Ma, and Maosong Sun.
\newblock {ACDiT}: Interpolating autoregressive conditional modeling and
  diffusion transformer.
\newblock \emph{TMLR}, 2026.

\bibitem[Arriola et~al.(2025)Arriola, Gokaslan, Chiu, Yang, Qi, Han, Sahoo, and
  Kuleshov]{zqrj}
Marianne Arriola, Aaron Gokaslan, Justin~T. Chiu, Zhihan Yang, Zhixuan Qi,
  Jiaqi Han, Subham~Sekhar Sahoo, and Volodymyr Kuleshov.
\newblock Block diffusion: Interpolating between autoregressive and diffusion
  language models.
\newblock In \emph{ICLR}, 2025.

\bibitem[Liu et~al.(2023)Liu, Gong, and Liu]{zqrhh}
Xingchao Liu, Chengyue Gong, and Qiang Liu.
\newblock Flow straight and fast: Learning to generate and transfer data with
  rectified flow.
\newblock In \emph{ICLR}, 2023.

\bibitem[Li and He(2026)]{zqrgu}
Tianhong Li and Kaiming He.
\newblock Back to basics: Let denoising generative models denoise.
\newblock In \emph{CVPR}, 2026.

\bibitem[Peebles and Xie(2023)]{zqrir}
William Peebles and Saining Xie.
\newblock Scalable diffusion models with transformers.
\newblock In \emph{ICCV}, 2023.

\bibitem[Zhou et~al.(2025)Zhou, Yu, Babu, Tirumala, Yasunaga, Shamis, Kahn, Ma,
  Zettlemoyer, and Levy]{zqrrw}
Chunting Zhou, Lili Yu, Arun Babu, Kushal Tirumala, Michihiro Yasunaga, Leonid
  Shamis, Jacob Kahn, Xuezhe Ma, Luke Zettlemoyer, and Omer Levy.
\newblock Transfusion: Predict the next token and diffuse images with one
  multi-modal model.
\newblock In \emph{ICLR}, 2025.

\bibitem[Pope et~al.(2023)Pope, Douglas, Chowdhery, Devlin, Bradbury, Levskaya,
  Heek, Xiao, Agrawal, and Dean]{zqriv}
Reiner Pope, Sholto Douglas, Aakanksha Chowdhery, Jacob Devlin, James Bradbury,
  Anselm Levskaya, Jonathan Heek, Kefan Xiao, Shivani Agrawal, and Jeff Dean.
\newblock Efficiently scaling transformer inference.
\newblock In \emph{MLSys}, 2023.

\bibitem[Chen et~al.(2024)Chen, {Mart{\'{i}} Mons{\'{o}}}, Du, Simchowitz,
  Tedrake, and Sitzmann]{zqrbj}
Boyuan Chen, Diego {Mart{\'{i}} Mons{\'{o}}}, Yilun Du, Max Simchowitz, Russ
  Tedrake, and Vincent Sitzmann.
\newblock Diffusion forcing: Next-token prediction meets full-sequence
  diffusion.
\newblock In \emph{NeurIPS}, 2024.

\bibitem[Williams and Zipser(1989)]{zqrqb}
Ronald~J. Williams and David Zipser.
\newblock A learning algorithm for continually running fully recurrent neural
  networks.
\newblock \emph{Neural Computation}, 1989.

\bibitem[Miyato et~al.(2024)Miyato, Jaeger, Welling, and Geiger]{zqrib}
Takeru Miyato, Bernhard Jaeger, Max Welling, and Andreas Geiger.
\newblock {GTA}: A geometry-aware attention mechanism for multi-view
  transformers.
\newblock In \emph{ICLR}, 2024.

\bibitem[Li et~al.(2025)Li, Yi, Liu, Gao, Ma, and Kanazawa]{zqrgv}
Ruilong Li, Brent Yi, Junchen Liu, Hang Gao, Yi Ma, and Angjoo Kanazawa.
\newblock Cameras as relative positional encoding.
\newblock In \emph{NeurIPS}, 2025.

\bibitem[Zhang et~al.(2026)Zhang, Li, Wei, Cao, Gambardella, Phung, and
  Cai]{zqrro}
Cheng Zhang, Boying Li, Meng Wei, Yan-Pei Cao, Camilo Gambardella, Dinh Phung,
  and Jianfei Cai.
\newblock Unified camera positional encoding for controlled video generation.
\newblock In \emph{CVPR}, 2026.

\bibitem[Wu et~al.(2026)Wu, Jeon, Chang, Tuzel, and Tulsiani]{zqrqi}
Yu Wu, Minsik Jeon, Jen-Hao~Rick Chang, Oncel Tuzel, and Shubham Tulsiani.
\newblock {RayRoPE}: Projective ray positional encoding for multi-view
  attention.
\newblock In \emph{ECCV}, 2026.

\bibitem[Su et~al.(2024)Su, Ahmed, Lu, Pan, Bo, and Liu]{zqrmp}
Jianlin Su, Murtadha Ahmed, Yu Lu, Shengfeng Pan, Wen Bo, and Yunfeng Liu.
\newblock {RoFormer}: Enhanced transformer with rotary position embedding.
\newblock \emph{Neurocomputing}, 2024.

\bibitem[Hartley and Zisserman(2004)]{zqrew}
Richard Hartley and Andrew Zisserman.
\newblock \emph{Multiple View Geometry in Computer Vision}.
\newblock Cambridge University Press, 2004.

\bibitem[Eigen et~al.(2014)Eigen, Puhrsch, and Fergus]{zqrcd}
David Eigen, Christian Puhrsch, and Rob Fergus.
\newblock Depth map prediction from a single image using a multi-scale deep
  network.
\newblock In \emph{NeurIPS}, 2014.

\bibitem[{Black Forest Labs}(2025)]{zqrek}
{Black Forest Labs}.
\newblock {FLUX.2}: Frontier visual intelligence.
\newblock \url{https://bfl.ai/blog/flux-2}, 2025.

\bibitem[Yang et~al.(2025)Yang, Li, Yang, Zhang, Hui, Zheng, Yu, Gao, Huang,
  Lv, Zheng, Liu, Zhou, Huang, Hu, Ge, Wei, Lin, Tang, Yang, Tu, Zhang, Yang,
  Yang, Zhou, Zhou, Lin, Dang, Bao, Yang, Yu, Deng, Li, Xue, Li, Zhang, Wang,
  Zhu, Men, Gao, Liu, Luo, Li, Tang, Yin, Ren, Wang, Zhang, Ren, Fan, Su,
  Zhang, Zhang, Wan, Liu, Wang, Cui, Zhang, Zhou, and Qiu]{zqrqs}
An Yang, Anfeng Li, Baosong Yang, Beichen Zhang, Binyuan Hui, Bo Zheng, Bowen
  Yu, Chang Gao, Chengen Huang, Chenxu Lv, Chujie Zheng, Dayiheng Liu, Fan
  Zhou, Fei Huang, Feng Hu, Hao Ge, Haoran Wei, Huan Lin, Jialong Tang, Jian
  Yang, Jianhong Tu, Jianwei Zhang, Jianxin Yang, Jiaxi Yang, Jing Zhou,
  Jingren Zhou, Junyang Lin, Kai Dang, Keqin Bao, Kexin Yang, Le Yu, Lianghao
  Deng, Mei Li, Mingfeng Xue, Mingze Li, Pei Zhang, Peng Wang, Qin Zhu, Rui
  Men, Ruize Gao, Shixuan Liu, Shuang Luo, Tianhao Li, Tianyi Tang, Wenbiao
  Yin, Xingzhang Ren, Xinyu Wang, Xinyu Zhang, Xuancheng Ren, Yang Fan, Yang
  Su, Yichang Zhang, Yinger Zhang, Yu Wan, Yuqiong Liu, Zekun Wang, Zeyu Cui,
  Zhenru Zhang, Zhipeng Zhou, and Zihan Qiu.
\newblock {Qwen3} technical report.
\newblock \emph{arXiv preprint arXiv:2505.09388}, 2025.

\bibitem[Wang and Komatsuzaki(2021)]{zqrpl}
Ben Wang and Aran Komatsuzaki.
\newblock {GPT-J-6B}: A 6 billion parameter autoregressive language model.
\newblock \url{https://github.com/kingoflolz/mesh-transformer-jax}, 2021.

\bibitem[Chowdhery et~al.(2023)Chowdhery, Narang, Devlin, Bosma, Mishra,
  Roberts, Barham, Chung, Sutton, Gehrmann, et~al.]{zqrbr}
Aakanksha Chowdhery, Sharan Narang, Jacob Devlin, Maarten Bosma, Gaurav Mishra,
  Adam Roberts, Paul Barham, Hyung~Won Chung, Charles Sutton, Sebastian
  Gehrmann, et~al.
\newblock {PaLM}: Scaling language modeling with pathways.
\newblock \emph{JMLR}, 2023.

\bibitem[Shazeer(2020)]{zqrmg}
Noam Shazeer.
\newblock {GLU} variants improve transformer.
\newblock \emph{arXiv preprint arXiv:2002.05202}, 2020.

\bibitem[Ainslie et~al.(2023)Ainslie, Lee-Thorp, De~Jong, Zemlyanskiy,
  Lebr{\'o}n, and Sanghai]{zqrc}
Joshua Ainslie, James Lee-Thorp, Michiel De~Jong, Yury Zemlyanskiy, Federico
  Lebr{\'o}n, and Sumit Sanghai.
\newblock {GQA}: Training generalized multi-query transformer models from
  multi-head checkpoints.
\newblock In \emph{EMNLP}, 2023.

\bibitem[Yang et~al.(2021)Yang, Hu, Babuschkin, Sidor, Liu, Farhi, Ryder,
  Pachocki, Chen, and Gao]{zqrqr}
Ge Yang, Edward Hu, Igor Babuschkin, Szymon Sidor, Xiaodong Liu, David Farhi,
  Nick Ryder, Jakub Pachocki, Weizhu Chen, and Jianfeng Gao.
\newblock Tuning large neural networks via zero-shot hyperparameter transfer.
\newblock In \emph{NeurIPS}, 2021.

\bibitem[Xu et~al.(2026)Xu, Barath, Geiger, and Pollefeys]{zqrqq}
Haofei Xu, Daniel Barath, Andreas Geiger, and Marc Pollefeys.
\newblock {ReSplat}: Learning recurrent {Gaussian} splatting.
\newblock In \emph{ECCV}, 2026.

\bibitem[Wang et~al.(2026)Wang, Tan, Yifan, Chen, Liu, Sunkavalli, Bi, Liu, and
  Hu]{zqrpw}
Chen Wang, Hao Tan, Wang Yifan, Zhiqin Chen, Yuheng Liu, Kalyan Sunkavalli, Sai
  Bi, Lingjie Liu, and Yiwei Hu.
\newblock {tttLRM}: Test-time training for long context and autoregressive {3D}
  reconstruction.
\newblock In \emph{CVPR}, 2026.

\bibitem[Zhang et~al.(2026)Zhang, Bi, Hong, Zhang, Luan, Yang, Sunkavalli,
  Freeman, and Tan]{zqrrl}
Tianyuan Zhang, Sai Bi, Yicong Hong, Kai Zhang, Fujun Luan, Songlin Yang,
  Kalyan Sunkavalli, William~T. Freeman, and Hao Tan.
\newblock Test-time training done right.
\newblock In \emph{ICLR}, 2026.

\bibitem[Kannala and Brandt(2006)]{zqrfv}
Juho Kannala and Sami~S. Brandt.
\newblock A generic camera model and calibration method for conventional,
  wide-angle, and fish-eye lenses.
\newblock \emph{PAMI}, 2006.

\bibitem[Brown(1966)]{zqrx}
Duane~C. Brown.
\newblock Decentering distortion of lenses.
\newblock \emph{Photogrammetric Engineering}, 1966.

\bibitem[Zhao et~al.(2023)Zhao, Gu, Varma, Luo, Huang, Xu, Wright, Shojanazeri,
  Ott, Shleifer, Desmaison, Balioglu, Damania, Nguyen, Chauhan, Hao, Mathews,
  and Li]{zqrrr}
Yanli Zhao, Andrew Gu, Rohan Varma, Liang Luo, Chien-Chin Huang, Min Xu, Less
  Wright, Hamid Shojanazeri, Myle Ott, Sam Shleifer, Alban Desmaison, Can
  Balioglu, Pritam Damania, Bernard Nguyen, Geeta Chauhan, Yuchen Hao, Ajit
  Mathews, and Shen Li.
\newblock {PyTorch} {FSDP}: Experiences on scaling fully sharded data parallel.
\newblock \emph{PVLDB}, 2023.

\bibitem[Jacobs et~al.(2023)Jacobs, Tanaka, Zhang, Zhang, Song, Rajbhandari,
  and He]{zqrfo}
Sam~Ade Jacobs, Masahiro Tanaka, Chengming Zhang, Minjia Zhang, Shuaiwen~Leon
  Song, Samyam Rajbhandari, and Yuxiong He.
\newblock {DeepSpeed Ulysses}: System optimizations for enabling training of
  extreme long sequence transformer models.
\newblock \emph{arXiv preprint arXiv:2309.14509}, 2023.

\bibitem[Rouhani et~al.(2023)Rouhani, Zhao, More, Hall, Khodamoradi, Deng,
  Choudhary, Cornea, Dellinger, Denolf, et~al.]{zqrjg}
Bita~Darvish Rouhani, Ritchie Zhao, Ankit More, Mathew Hall, Alireza
  Khodamoradi, Summer Deng, Dhruv Choudhary, Marius Cornea, Eric Dellinger,
  Kristof Denolf, et~al.
\newblock Microscaling data formats for deep learning.
\newblock \emph{arXiv preprint arXiv:2310.10537}, 2023.

\bibitem[Kheradmand et~al.(2024)Kheradmand, Rebain, Sharma, Sun, Tseng, Isack,
  Kar, Tagliasacchi, and Yi]{zqrgb}
Shakiba Kheradmand, Daniel Rebain, Gopal Sharma, Weiwei Sun, Yang-Che Tseng,
  Hossam Isack, Abhishek Kar, Andrea Tagliasacchi, and Kwang~Moo Yi.
\newblock {3D} {Gaussian} splatting as {Markov} chain {Monte} {Carlo}.
\newblock In \emph{NeurIPS}, 2024.

\bibitem[Yu et~al.(2024)Yu, Chen, Huang, Sattler, and
  Geiger]{zqrra}
Zehao Yu, Anpei Chen, Binbin Huang, Torsten Sattler, and Andreas Geiger.
\newblock {Mip-Splatting}: Alias-free {3D} {Gaussian} splatting.
\newblock In \emph{CVPR}, 2024.

\bibitem[Barron et~al.(2023)Barron, Mildenhall, Verbin, Srinivasan, and
  Hedman]{zqrp}
Jonathan~T. Barron, Ben Mildenhall, Dor Verbin, Pratul~P. Srinivasan, and Peter
  Hedman.
\newblock Zip-{NeRF}: Anti-aliased grid-based neural radiance fields.
\newblock In \emph{ICCV}, 2023.

\bibitem[Zhuang et~al.(2026)Zhuang, Zhang, Bian, Li, Luo, Liu, Jin, Zhang, He,
  Zhang, Li, Huang, Xue, and Duan]{zqrsc}
Junhao Zhuang, Shiyi Zhang, Yuxuan Bian, Yaowei Li, Yawen Luo, Yijun Liu,
  Weiyang Jin, Songchun Zhang, Xianglong He, Xuying Zhang, Haoran Li, Haoyang
  Huang, Zeyue Xue, and Nan Duan.
\newblock Self gradient forcing: Native long video extrapolation.
\newblock \emph{arXiv preprint arXiv:2607.20368}, 2026.

\bibitem[Ling et~al.(2024)Ling, Sheng, Tu, Zhao, Xin, Wan, Yu, Guo, Yu, Lu, Li,
  Sun, Ashok, Mukherjee, Kang, Kong, Hua, Zhang, Benes, and
  Bera]{zqrhg}
Lu Ling, Yichen Sheng, Zhi Tu, Wentian Zhao, Cheng Xin, Kun Wan, Lantao Yu,
  Qianyu Guo, Zixun Yu, Yawen Lu, Xuanmao Li, Xingpeng Sun, Rohan Ashok,
  Aniruddha Mukherjee, Hao Kang, Xiangrui Kong, Gang Hua, Tianyi Zhang, Bedrich
  Benes, and Aniket Bera.
\newblock {DL3DV-10K}: A large-scale scene dataset for deep learning-based {3D}
  vision.
\newblock In \emph{CVPR}, 2024.

\bibitem[Zhang et~al.(2018)Zhang, Isola, Efros, Shechtman, and
  Wang]{zqrri}
Richard Zhang, Phillip Isola, Alexei~A. Efros, Eli Shechtman, and Oliver Wang.
\newblock The unreasonable effectiveness of deep features as a perceptual
  metric.
\newblock In \emph{CVPR}, 2018.

\bibitem[{MiniMax}(2026)]{zqrhy}
{MiniMax}.
\newblock {MiniMax H3}: An open model breaking the boundaries between tasks and
  modalities.
\newblock Official model release, \url{https://www.minimax.io/blog/minimax-h3},
  2026.

\bibitem[{Tencent Hunyuan Foundation Model Team}(2025)]{zqroy}
{Tencent Hunyuan Foundation Model Team}.
\newblock {HunyuanVideo 1.5} technical report.
\newblock \emph{arXiv preprint arXiv:2511.18870}, 2025.

\bibitem[{NVIDIA}(2026)]{zqrig}
{NVIDIA}.
\newblock Cosmos 3 model reference.
\newblock Official model documentation,
  \url{https://docs.nvidia.com/cosmos/latest/cosmos3/model_reference.html},
  2026.

\bibitem[{Kling AI}(2026)]{zqrge}
{Kling AI}.
\newblock {Kling Video 3.0}.
\newblock Official model release,
  \url{https://kling.ai/dev/model-release/video-3-omni}, 2026.

\bibitem[{ByteDance Seed}(2026)]{zqrz}
{ByteDance Seed}.
\newblock One-take creation, flexible referencing: Introducing {Seedance 2.5}.
\newblock Official model release,
  \url{https://seed.bytedance.com/en/blog/one-take-creation-flexible-referencing-introducing-seedance-2-5},
  2026.

\bibitem[{Alibaba}(2026)]{zqrd}
{Alibaba}.
\newblock {Happy Oyster}: Real-time world model for interactive creation.
\newblock Official product page, \url{https://www.happyoyster.com/}, 2026.

\bibitem[Gao et~al.(2026)Gao, Wang, Zhu, Chen, Liu, Bai, Wang, Yuan, Wang, Lu,
  Cheng, Zhang, Gao, Feng, Liu, Yao, Xu, Zhu, Shen, and
  Ouyang]{zqrer}
Zelin Gao, Qiuyu Wang, Jiapeng Zhu, Jingye Chen, Zichen Liu, Qingyan Bai,
  Jiahao Wang, Yufeng Yuan, Hanlin Wang, Yichong Lu, Ka~Leong Cheng, Haojie
  Zhang, Jian Gao, Tianrui Feng, Yuzheng Liu, Yao Yao, Yinghao Xu, Xing Zhu,
  Yujun Shen, and Hao Ouyang.
\newblock Infinite worlds with versatile interactions.
\newblock \emph{arXiv preprint arXiv:2607.07534}, 2026.

\bibitem[Shen et~al.(2026)Shen, Bahmani, He, Srinivasan, Cao, Ren, Li, Wang,
  Sharp, Gojcic, Fidler, Huang, Ling, Gao, and Ren]{zqrmh}
Tianchang Shen, Sherwin Bahmani, Kai He, Sangeetha~Grama Srinivasan, Tianshi
  Cao, Jiawei Ren, Ruilong Li, Zian Wang, Nicholas Sharp, Zan Gojcic, Sanja
  Fidler, Jiahui Huang, Huan Ling, Jun Gao, and Xuanchi Ren.
\newblock Lyra 2.0: Explorable generative {3D} worlds.
\newblock In \emph{SIGGRAPH Asia}, 2026.

\bibitem[Huang et~al.(2026)Huang, Fang, Qian, Kong, Zhao, Huang, Du, Zhang,
  Cui, Gu, Chen, Hu, He, Shi, Tian, Wang, Shou, and Jiang]{zqrfl}
Junchao Huang, Guian Fang, Shengju Qian, Xianghao Kong, Zhuoran Zhao, Wei
  Huang, Yihua Du, Zixin Zhang, Justin Cui, Yuchao Gu, Yukang Chen, Xinting Hu,
  Tianyu He, Shaoshuai Shi, Zhuotao Tian, Xin Wang, Mike~Zheng Shou, and Li
  Jiang.
\newblock {SolarWM}: Open data and scalable training for long-horizon video
  world models.
\newblock \emph{arXiv preprint arXiv:2609.02886}, 2026.

\bibitem[Yu et~al.(2026)Yu, Liu, Hu, Yuan, Feng, Zhou, Huang, Wang, Zhao, Luo,
  and Shan]{zqrrg}
Wangbo Yu, Kunhao Liu, Wenbo Hu, Shenghai Yuan, Chaoran Feng, Haiyang Zhou,
  Yukun Huang, Yiran Wang, Wang Zhao, Yingmin Luo, and Ying Shan.
\newblock {WorldCrafter}: Consistent video world model with implicit {3D}-aware
  memory.
\newblock \emph{arXiv preprint arXiv:2609.24984}, 2026.

\bibitem[Jensen et~al.(2014)Jensen, Dahl, Vogiatzis, Tola, and
  Aan{\ae}s]{zqrfq}
Rasmus Jensen, Anders Dahl, George Vogiatzis, Engin Tola, and Henrik Aan{\ae}s.
\newblock Large scale multi-view stereopsis evaluation.
\newblock In \emph{CVPR}, 2014.

\bibitem[Sch{\"o}ps et~al.(2017)Sch{\"o}ps, Sch{\"o}nberger, Galliani, Sattler,
  Schindler, Pollefeys, and Geiger]{zqrjl}
Thomas Sch{\"o}ps, Johannes~L. Sch{\"o}nberger, Silvano Galliani, Torsten
  Sattler, Konrad Schindler, Marc Pollefeys, and Andreas Geiger.
\newblock A multi-view stereo benchmark with high-resolution images and
  multi-camera videos.
\newblock In \emph{CVPR}, 2017.

\bibitem[Geiger et~al.(2012)Geiger, Lenz, and Urtasun]{zqres}
Andreas Geiger, Philip Lenz, and Raquel Urtasun.
\newblock Are we ready for autonomous driving? {The KITTI} vision benchmark
  suite.
\newblock In \emph{CVPR}, 2012.

\bibitem[Azinovi{\'c} et~al.(2022)Azinovi{\'c}, Martin-Brualla, Goldman,
  Nie{\ss}ner, and Thies]{zqrk}
Dejan Azinovi{\'c}, Ricardo Martin-Brualla, Dan~B. Goldman, Matthias
  Nie{\ss}ner, and Justus Thies.
\newblock Neural {RGB-D} surface reconstruction.
\newblock In \emph{CVPR}, 2022.

\bibitem[Shotton et~al.(2013)Shotton, Glocker, Zach, Izadi, Criminisi, and
  Fitzgibbon]{zqrmi}
Jamie Shotton, Ben Glocker, Christopher Zach, Shahram Izadi, Antonio Criminisi,
  and Andrew Fitzgibbon.
\newblock Scene coordinate regression forests for camera relocalization in
  {RGB-D} images.
\newblock In \emph{CVPR}, 2013.

\bibitem[Knapitsch et~al.(2017)Knapitsch, Park, Zhou, and
  Koltun]{zqrgf}
Arno Knapitsch, Jaesik Park, Qian-Yi Zhou, and Vladlen Koltun.
\newblock {Tanks and Temples}: Benchmarking large-scale scene reconstruction.
\newblock \emph{ACM Trans. on Graphics}, 2017.

\bibitem[Dai et~al.(2017)Dai, Chang, Savva, Halber, Funkhouser, and
  Nie{\ss}ner]{zqrbv}
Angela Dai, Angel~X. Chang, Manolis Savva, Maciej Halber, Thomas Funkhouser,
  and Matthias Nie{\ss}ner.
\newblock {ScanNet}: Richly-annotated {3D} reconstructions of indoor scenes.
\newblock In \emph{CVPR}, 2017.

\bibitem[Ding et~al.(2022)Ding, Ma, Wang, and Simoncelli]{zqrca}
Keyan Ding, Kede Ma, Shiqi Wang, and Eero~P. Simoncelli.
\newblock Image quality assessment: Unifying structure and texture similarity.
\newblock \emph{PAMI}, 2022.

\bibitem[Yu et~al.(2026)Yu, Wang, Hu, Gong, Wu, Zhou, Bao, Wang, Guo, and
  Peng]{zqrrf}
Hao Yu, Zhenwei Wang, Yongzhen Hu, Yuning Gong, Junta Wu, Xiaowei Zhou, Hujun
  Bao, Tengfei Wang, Chunchao Guo, and Sida Peng.
\newblock {SplatAnything}: Gaussian spacing normalization for feed-forward
  {3DGS} across arbitrary scenes.
\newblock \emph{arXiv preprint arXiv:2611.08264}, 2026.

\bibitem[Ke et~al.(2024)Ke, Obukhov, Huang, Metzger, Daudt, and
  Schindler]{zqrfx}
Bingxin Ke, Anton Obukhov, Shengyu Huang, Nando Metzger, Rodrigo~Caye Daudt,
  and Konrad Schindler.
\newblock Repurposing diffusion-based image generators for monocular depth
  estimation.
\newblock In \emph{CVPR}, 2024.

\bibitem[Xu et~al.(2025)Xu, Ge, Liu, Fan, Xie, Zhao, Chen, and
  Shen]{zqrqp}
Guangkai Xu, Yongtao Ge, Mingyu Liu, Chengxiang Fan, Kangyang Xie, Zhiyue Zhao,
  Hao Chen, and Chunhua Shen.
\newblock What matters when repurposing diffusion models for general dense
  perception tasks?
\newblock In \emph{ICLR}, 2025.

\bibitem[Duisterhof et~al.(2026)Duisterhof, Ramanan, Ichnowski, Johnson, and
  Park]{zqrcc}
Bardienus~Pieter Duisterhof, Deva Ramanan, Jeffrey Ichnowski, Justin Johnson,
  and Keunhong Park.
\newblock Modality forcing for scalable spatial generation.
\newblock \emph{arXiv preprint arXiv:2606.13676}, 2026.

\bibitem[Huang et~al.(2026)Huang, Jeong, Chen, Gryaditskaya, Wang, Lasenby, and
  Huang]{zqrfj}
Zhening Huang, Hyeonho Jeong, Xuelin Chen, Yulia Gryaditskaya, Tuanfeng~Y.
  Wang, Joan Lasenby, and Chun-Hao Huang.
\newblock {SpaceTimePilot}: Generative rendering of dynamic scenes across space
  and time.
\newblock In \emph{CVPR}, 2026.

\bibitem[Yoon et~al.(2020)Yoon, Kim, Gallo, Park, and Kautz]{zqrqy}
Jae~Shin Yoon, Kihwan Kim, Orazio Gallo, Hyun~Soo Park, and Jan Kautz.
\newblock Novel view synthesis of dynamic scenes with globally coherent depths
  from a monocular camera.
\newblock In \emph{CVPR}, 2020.

\bibitem[Gao et~al.(2022)Gao, Li, Tulsiani, Russell, and
  Kanazawa]{zqreo}
Hang Gao, Ruilong Li, Shubham Tulsiani, Bryan Russell, and Angjoo Kanazawa.
\newblock Monocular dynamic view synthesis: A reality check.
\newblock In \emph{NeurIPS}, 2022.

\bibitem[Van~Hoorick et~al.(2026)Van~Hoorick, Chen, Iwase, Tokmakov, Irshad,
  Vasiljevic, Gupta, Cheng, Zakharov, and Guizilini]{zqrpg}
Basile Van~Hoorick, Dian Chen, Shun Iwase, Pavel Tokmakov, Muhammad~Zubair
  Irshad, Igor Vasiljevic, Swati Gupta, Fangzhou Cheng, Sergey Zakharov, and
  Vitor~Campagnolo Guizilini.
\newblock {AnyView}: Synthesizing any novel view in dynamic scenes.
\newblock In \emph{ECCV}, 2026.

\bibitem[Berthet et~al.(2026)Berthet, Wu, Crepy, Elie, Greff, and
  Sander]{zqrr}
Quentin Berthet, Yu-Han Wu, Cl{\'{e}}ment Crepy, Romuald Elie, Klaus Greff, and
  Michael~E. Sander.
\newblock {MIND}: {Monge Inception Distance} for generative models evaluation.
\newblock In \emph{NeurIPS}, 2026.

\bibitem[Xu et~al.(2025)Xu, Li, Dong, Zhou, Newcombe, and Lv]{zqrqo}
Zhen Xu, Zhengqin Li, Zhao Dong, Xiaowei Zhou, Richard Newcombe, and Zhaoyang
  Lv.
\newblock {4DGT}: Learning a {4D} {Gaussian} transformer using real-world
  monocular videos.
\newblock In \emph{NeurIPS}, 2025.

\bibitem[Lei et~al.(2025)Lei, Weng, Harley, Guibas, and
  Daniilidis]{zqrgo}
Jiahui Lei, Yijia Weng, Adam Harley, Leonidas Guibas, and Kostas Daniilidis.
\newblock {MoSca}: Dynamic {Gaussian} fusion from casual videos via {4D} motion
  scaffolds.
\newblock In \emph{CVPR}, 2025.

\bibitem[Wang et~al.(2025)Wang, Ye, Gao, Zeng, Austin, Li, and
  Kanazawa]{zqrpp}
Qianqian Wang, Vickie Ye, Hang Gao, Weijia Zeng, Jake Austin, Zhengqi Li, and
  Angjoo Kanazawa.
\newblock Shape of motion: {4D} reconstruction from a single video.
\newblock In \emph{ICCV}, 2025.

\bibitem[Lin et~al.(2026)Lin, Lin, Pan, Yu, Hu, Yan, Fragkiadaki, and
  Mu]{zqrhe}
Chenguo Lin, Yuchen Lin, Panwang Pan, Yifan Yu, Tao Hu, Honglei Yan, Katerina
  Fragkiadaki, and Yadong Mu.
\newblock {MoVieS}: Motion-aware {4D} dynamic view synthesis in one second.
\newblock In \emph{CVPR}, 2026.

\bibitem[Wizadwongsa et~al.(2026)Wizadwongsa, Nam, Suwajanakorn, and
  Park]{zqrqc}
Suttisak Wizadwongsa, Hyelin Nam, Supasorn Suwajanakorn, and Jeong~Joon Park.
\newblock {SierpinskiCam}: Camera-controlled video retaking with {Sierpinski}
  triangle pattern cues.
\newblock In \emph{NeurIPS}, 2026.

\bibitem[Lan et~al.(2026)Lan, Jiang, Namekata, Pan, Zheng, and
  Vedaldi]{zqrgk}
Yushi Lan, Zeren Jiang, Koichi Namekata, Xingang Pan, Chuanxia Zheng, and
  Andrea Vedaldi.
\newblock {Holo4D}: Holistic {4D} reconstruction as geometric control for video
  diffusion.
\newblock In \emph{NeurIPS}, 2026.

\bibitem[Lin et~al.(2026)Lin, Liu, Salamanca, Kant, Burgert, Xu, Namekata,
  Zhao, Zhou, Goldblum, et~al.]{zqrhf}
Kuan~Heng Lin, Zhizheng Liu, Pablo Salamanca, Yash Kant, Ryan Burgert,
  Yuancheng Xu, Koichi Namekata, Yiwei Zhao, Bolei Zhou, Micah Goldblum, et~al.
\newblock {Vista4D}: Video reshooting with {4D} point clouds.
\newblock In \emph{CVPR}, 2026.

\bibitem[Park et~al.(2026)Park, Kim, Chung, and Ye]{zqrip}
Byeongjun Park, Byung-Hoon Kim, Hyungjin Chung, and Jong~Chul Ye.
\newblock {ReDirector}: Creating any-length video retakes with rotary camera
  encoding.
\newblock In \emph{CVPR}, 2026.

\bibitem[Kim et~al.(2026)Kim, Kim, Jin, Hyung, and Choo]{zqrgc}
Min-Jung Kim, Jeongho Kim, Hoiyeong Jin, Junha Hyung, and Jaegul Choo.
\newblock Infinite-homography as robust conditioning for camera-controlled
  video generation.
\newblock In \emph{ECCV}, 2026.

\bibitem[Sitzmann et~al.(2021)Sitzmann, Rezchikov, Freeman, Tenenbaum, and
  Durand]{zqrml}
Vincent Sitzmann, Semon Rezchikov, William~T. Freeman, Joshua~B. Tenenbaum, and
  Fr{\'{e}}do Durand.
\newblock Light field networks: Neural scene representations with
  single-evaluation rendering.
\newblock In \emph{NeurIPS}, 2021.

\bibitem[Xiang et~al.(2026)Xiang, Liu, Zhang, Yang, Fang, Wang, Wang, Zou, Su,
  and Zhu]{zqrqj}
Chendong Xiang, Jiajun Liu, Jintao Zhang, Xiao Yang, Zhengwei Fang, Shizun
  Wang, Zijun Wang, Yingtian Zou, Hang Su, and Jun Zhu.
\newblock Consistent video world model with geometry-aware rotary position
  embedding.
\newblock In \emph{ICLR Workshops}, 2026.

\bibitem[Xie et~al.(2026)Xie, Meng, Peng, Hu, Herau, Tomizuka, and
  Zhan]{zqrqm}
Yichen Xie, Depu Meng, Chensheng Peng, Yihan Hu, Quentin Herau, Masayoshi
  Tomizuka, and Wei Zhan.
\newblock {URoPE}: Universal relative position embedding across geometric
  spaces.
\newblock In \emph{ECCV}, 2026.

\bibitem[Qiao et~al.(2026)Qiao, Wang, Chen, Huang, Li, Chou, Wang, and
  Shen]{zqrjb}
Zhijian Qiao, Xinjiang Wang, Jiajie Chen, Haoming Huang, Meng Li, Chih-Chung
  Chou, Jing Wang, and Shaojie Shen.
\newblock {MeRoPE}: Metric rotary position embedding for camera-controlled
  video generation.
\newblock \emph{arXiv preprint arXiv:2609.01252}, 2026.

\bibitem[Zadouri et~al.(2026)Zadouri, Hoehnerbach, Shah, Liu, Thakkar, and
  Dao]{zqrrh}
Ted Zadouri, Markus Hoehnerbach, Jay Shah, Timmy Liu, Vijay Thakkar, and Tri
  Dao.
\newblock Flash{A}ttention-4: Algorithm and kernel pipelining co-design for
  asymmetric hardware scaling.
\newblock In \emph{MLSys}, 2026.

\bibitem[Cousineau(2005)]{zqrbs}
Denis Cousineau.
\newblock Confidence intervals in within-subject designs: A simpler solution to
  {Loftus} and {Masson}'s method.
\newblock \emph{Tutorials in Quantitative Methods for Psychology}, 2005.

\bibitem[Morey(2008)]{zqric}
Richard~D. Morey.
\newblock Confidence intervals from normalized data: A correction to
  {Cousineau} (2005).
\newblock \emph{Tutorials in Quantitative Methods for Psychology}, 2008.

\bibitem[Zhang and Sennrich(2019)]{zqrrj}
Biao Zhang and Rico Sennrich.
\newblock Root mean square layer normalization.
\newblock In \emph{NeurIPS}, 2019.

\bibitem[Henry et~al.(2020)Henry, Dachapally, Pawar, and Chen]{zqrfa}
Alex Henry, Prudhvi~Raj Dachapally, Shubham~Shantaram Pawar, and Yuxuan Chen.
\newblock Query-key normalization for transformers.
\newblock In \emph{Findings of EMNLP}, 2020.

\bibitem[Esser et~al.(2024)Esser, Kulal, Blattmann, Entezari, M{\"u}ller,
  Saini, Levi, Lorenz, Sauer, Boesel, et~al.]{zqrcf}
Patrick Esser, Sumith Kulal, Andreas Blattmann, Rahim Entezari, Jonas
  M{\"u}ller, Harry Saini, Yam Levi, Dominik Lorenz, Axel Sauer, Frederic
  Boesel, et~al.
\newblock Scaling rectified flow transformers for high-resolution image
  synthesis.
\newblock In \emph{ICML}, 2024.

\bibitem[Vaswani et~al.(2017)Vaswani, Shazeer, Parmar, Uszkoreit, Jones, Gomez,
  Kaiser, and Polosukhin]{zqrph}
Ashish Vaswani, Noam Shazeer, Niki Parmar, Jakob Uszkoreit, Llion Jones,
  Aidan~N. Gomez, {\L}ukasz Kaiser, and Illia Polosukhin.
\newblock Attention is all you need.
\newblock In \emph{NeurIPS}, 2017.

\bibitem[Chen et~al.(2024)Chen, Yu, Ge, Yao, Xie, Wu, Wang, Kwok, Luo, Lu, and
  Li]{zqrbn}
Junsong Chen, Jincheng Yu, Chongjian Ge, Lewei Yao, Enze Xie, Yue Wu, Zhongdao
  Wang, James Kwok, Ping Luo, Huchuan Lu, and Zhenguo Li.
\newblock {PixArt}-$\alpha$: Fast training of diffusion transformer for
  photorealistic text-to-image synthesis.
\newblock In \emph{ICLR}, 2024.

\bibitem[Ho and Salimans(2022)]{zqrfc}
Jonathan Ho and Tim Salimans.
\newblock Classifier-free diffusion guidance.
\newblock \emph{arXiv preprint arXiv:2207.12598}, 2022.

\bibitem[Veicht et~al.(2024)Veicht, Sarlin, Lindenberger, and
  Pollefeys]{zqrpi}
Alexander Veicht, Paul-Edouard Sarlin, Philipp Lindenberger, and Marc
  Pollefeys.
\newblock {GeoCalib}: Learning single-image calibration with geometric
  optimization.
\newblock In \emph{ECCV}, 2024.

\bibitem[Zhang et~al.(2026)Zhang, Wu, Jia, Lin, and Zhai]{zqrrk}
Zicheng Zhang, Haoning Wu, Ziheng Jia, Weisi Lin, and Guangtao Zhai.
\newblock {Q-SiT}: Teaching {LMMs} for image quality scoring and interpreting.
\newblock \emph{PAMI}, 2026.

\bibitem[Lin et~al.(2024)Lin, Liu, Li, and Yang]{zqrha}
Shanchuan Lin, Bingchen Liu, Jiashi Li, and Xiao Yang.
\newblock Common diffusion noise schedules and sample steps are flawed.
\newblock In \emph{WACV}, 2024.

\bibitem[Ansel et~al.(2024)Ansel, Yang, He, Gimelshein, Jain, Voznesensky, Bao,
  Bell, Berard, Burovski, et~al.]{zqrh}
Jason Ansel, Edward Yang, Horace He, Natalia Gimelshein, Animesh Jain, Michael
  Voznesensky, Bin Bao, Peter Bell, David Berard, Evgeni Burovski, et~al.
\newblock {PyTorch} 2: Faster machine learning through dynamic {Python}
  bytecode transformation and graph compilation.
\newblock In \emph{ASPLOS}, 2024.

\bibitem[Bradbury et~al.(2018)Bradbury, Frostig, Hawkins, Johnson, Katariya,
  Leary, Maclaurin, Necula, Paszke, VanderPlas, Wanderman-Milne, and
  Zhang]{zqrv}
James Bradbury, Roy Frostig, Peter Hawkins, Matthew~James Johnson, Yash
  Katariya, Chris Leary, Dougal Maclaurin, George Necula, Adam Paszke, Jake
  VanderPlas, Skye Wanderman-Milne, and Qiao Zhang.
\newblock {JAX}: Composable transformations of {Python}+{NumPy} programs.
\newblock \url{https://github.com/jax-ml/jax}, 2018.

\bibitem[{The JAX Authors}(2026)]{zqrfp}
{The JAX Authors}.
\newblock Control flow and logical operators with \texttt{jit}.
\newblock JAX documentation,
  \url{https://docs.jax.dev/en/latest/201/control-flow.html}, 2026.

\bibitem[Polyak et~al.(2024)Polyak, Zohar, Brown, Tjandra, Sinha, Lee, Vyas,
  Shi, Ma, Chuang, et~al.]{zqrit}
Adam Polyak, Amit Zohar, Andrew Brown, Andros Tjandra, Animesh Sinha, Ann Lee,
  Apoorv Vyas, Bowen Shi, Chih-Yao Ma, Ching-Yao Chuang, et~al.
\newblock {Movie Gen}: A cast of media foundation models.
\newblock \emph{arXiv preprint arXiv:2410.13720}, 2024.

\bibitem[Loshchilov and Hutter(2019)]{zqrhp}
Ilya Loshchilov and Frank Hutter.
\newblock Decoupled weight decay regularization.
\newblock In \emph{ICLR}, 2019.

\bibitem[Song et~al.(2023)Song, Dhariwal, Chen, and
  Sutskever]{zqrmn}
Yang Song, Prafulla Dhariwal, Mark Chen, and Ilya Sutskever.
\newblock Consistency models.
\newblock In \emph{ICML}, 2023.

\bibitem[Yin et~al.(2024)Yin, Gharbi, Zhang, Shechtman, Durand, Freeman, and
  Park]{zqrqu}
Tianwei Yin, Micha\"el Gharbi, Richard Zhang, Eli Shechtman, Fredo Durand,
  William~T. Freeman, and Taesung Park.
\newblock One-step diffusion with distribution matching distillation.
\newblock In \emph{CVPR}, 2024.

\bibitem[Lefaudeux et~al.(2022)Lefaudeux, Massa, Liskovich, Xiong, Caggiano,
  Naren, Xu, Hu, Tintore, Zhang, Labatut, Haziza, Wehrstedt, Reizenstein, and
  Sizov]{zqrgn}
Benjamin Lefaudeux, Francisco Massa, Diana Liskovich, Wenhan Xiong, Vittorio
  Caggiano, Sean Naren, Min Xu, Jieru Hu, Marta Tintore, Susan Zhang, Patrick
  Labatut, Daniel Haziza, Luca Wehrstedt, Jeremy Reizenstein, and Grigory
  Sizov.
\newblock {xFormers}: A modular and hackable {Transformer} modelling library.
\newblock \url{https://github.com/facebookresearch/xformers}, 2022.

\bibitem[{DeepSeek-AI}(2024)]{zqrbx}
{DeepSeek-AI}.
\newblock {DeepSeek-V3} technical report.
\newblock \emph{arXiv preprint arXiv:2412.19437}, 2024.

\bibitem[Mishra et~al.(2025)Mishra, Stosic, Layton, and
  Micikevicius]{zqrhz}
Asit Mishra, Dusan Stosic, Simon Layton, and Paulius Micikevicius.
\newblock Recipes for pre-training {LLMs} with {MXFP8}.
\newblock \emph{arXiv preprint arXiv:2506.08027}, 2025.

\bibitem[Thakkar et~al.(2023)Thakkar, Ramani, Cecka, Shivam, Lu, Yan, Kosaian,
  Hoemmen, Wu, Kerr, Nicely, Merrill, Blasig, Atluri, Qiao, Majcher, Springer,
  Hoehnerbach, Wang, and Gupta]{zqroz}
Vijay Thakkar, Pradeep Ramani, Cris Cecka, Aniket Shivam, Honghao Lu, Ethan
  Yan, Jack Kosaian, Mark Hoemmen, Haicheng Wu, Andrew Kerr, Matt Nicely, Duane
  Merrill, Dustyn Blasig, Aditya Atluri, Fengqi Qiao, Piotr Majcher, Paul
  Springer, Markus Hoehnerbach, Jin Wang, and Manish Gupta.
\newblock {CUTLASS}.
\newblock \url{https://github.com/NVIDIA/cutlass}, 2023.

\bibitem[Sul(2025)]{zqrmq}
Stuart Sul.
\newblock 1.5x faster {MoE} training with custom {MXFP8} kernels.
\newblock Cursor Blog, \url{https://cursor.com/blog/kernels}, 2025.

\bibitem[Chen et~al.(2016)Chen, Xu, Zhang, and Guestrin]{zqrbf}
Tianqi Chen, Bing Xu, Chiyuan Zhang, and Carlos Guestrin.
\newblock Training deep nets with sublinear memory cost.
\newblock \emph{arXiv preprint arXiv:1604.06174}, 2016.

\bibitem[Korthikanti et~al.(2023)Korthikanti, Casper, Lym, McAfee, Andersch,
  Shoeybi, and Catanzaro]{zqrgi}
Vijay Korthikanti, Jared Casper, Sangkug Lym, Lawrence McAfee, Michael
  Andersch, Mohammad Shoeybi, and Bryan Catanzaro.
\newblock Reducing activation recomputation in large transformer models.
\newblock In \emph{MLSys}, 2023.

\bibitem[Tao and Huang(2025)]{zqrov}
Zewei Tao and Yunpeng Huang.
\newblock {MagiAttention}: A distributed attention towards linear scalability
  for ultra-long context, heterogeneous mask training.
\newblock \url{https://github.com/SandAI-org/MagiAttention}, 2025.

\bibitem[Roberts(1963)]{zqrje}
Lawrence~G. Roberts.
\newblock \emph{{Machine perception of three-dimensional solids}}.
\newblock PhD thesis, Massachusetts Institute of Technology, 1963.

\bibitem[Girdhar et~al.(2016)Girdhar, Fouhey, Rodriguez, and
  Gupta]{zqret}
Rohit Girdhar, David~F. Fouhey, Mikel Rodriguez, and Abhinav Gupta.
\newblock Learning a predictable and generative vector representation for
  objects.
\newblock In \emph{ECCV}, 2016.

\bibitem[Henderson and Ferrari(2018)]{zqrez}
Paul Henderson and Vittorio Ferrari.
\newblock Learning to generate and reconstruct {3D} meshes with only {2D}
  supervision.
\newblock In \emph{BMVC}, 2018.

\bibitem[Chen and Zhang(2019)]{zqrbg}
Zhiqin Chen and Hao Zhang.
\newblock Learning implicit fields for generative shape modeling.
\newblock In \emph{CVPR}, 2019.

\bibitem[Zhou et~al.(2021)Zhou, Du, and Wu]{zqrrt}
Linqi Zhou, Yilun Du, and Jiajun Wu.
\newblock {3D} shape generation and completion through point-voxel diffusion.
\newblock In \emph{ICCV}, 2021.

\bibitem[Mittal et~al.(2022)Mittal, Cheng, Singh, and
  Tulsiani]{zqria}
Paritosh Mittal, Yen-Chi Cheng, Maneesh Singh, and Shubham Tulsiani.
\newblock {AutoSDF}: Shape priors for {3D} completion, reconstruction and
  generation.
\newblock In \emph{CVPR}, 2022.

\bibitem[Melas-Kyriazi et~al.(2023)Melas-Kyriazi, Laina, Rupprecht, and
  Vedaldi]{zqrhu}
Luke Melas-Kyriazi, Iro Laina, Christian Rupprecht, and Andrea Vedaldi.
\newblock {RealFusion}: 360{\textdegree} reconstruction of any object from a
  single image.
\newblock In \emph{CVPR}, 2023.

\bibitem[Deng et~al.(2023)Deng, Jiang, Qi, Yan, Zhou, Guibas, and
  Anguelov]{zqrby}
Congyue Deng, Chiyu~``Max'' Jiang, Charles~R. Qi, Xinchen Yan, Yin Zhou,
  Leonidas Guibas, and Dragomir Anguelov.
\newblock {NeRDi}: Single-view {NeRF} synthesis with language-guided diffusion
  as general image priors.
\newblock In \emph{CVPR}, 2023.

\bibitem[Qian et~al.(2024)Qian, Mai, Hamdi, Ren, Siarohin, Li, Lee,
  Skorokhodov, Wonka, Tulyakov, and Ghanem]{zqriz}
Guocheng Qian, Jinjie Mai, Abdullah Hamdi, Jian Ren, Aliaksandr Siarohin, Bing
  Li, Hsin-Ying Lee, Ivan Skorokhodov, Peter Wonka, Sergey Tulyakov, and
  Bernard Ghanem.
\newblock {Magic123}: One image to high-quality {3D} object generation using
  both {2D} and {3D} diffusion priors.
\newblock In \emph{ICLR}, 2024.

\bibitem[Xu et~al.(2024)Xu, Shi, Yifan, Chen, Yang, Peng, Shen, and
  Wetzstein]{zqrqn}
Yinghao Xu, Zifan Shi, Wang Yifan, Hansheng Chen, Ceyuan Yang, Sida Peng, Yujun
  Shen, and Gordon Wetzstein.
\newblock {GRM}: Large {Gaussian} reconstruction model for efficient {3D}
  reconstruction and generation.
\newblock In \emph{ECCV}, 2024.

\bibitem[Chen et~al.(2024)Chen, Xu, Zheng, Zhuang, Pollefeys, Geiger, Cham, and
  Cai]{zqrbl}
Yuedong Chen, Haofei Xu, Chuanxia Zheng, Bohan Zhuang, Marc Pollefeys, Andreas
  Geiger, Tat-Jen Cham, and Jianfei Cai.
\newblock {MVSplat}: Efficient {3D} {Gaussian} splatting from sparse multi-view
  images.
\newblock In \emph{ECCV}, 2024.

\bibitem[Kang et~al.(2026)Kang, Yang, Nam, Lee, Kim, and Park]{zqrfu}
Gyeongjin Kang, Seungkwon Yang, Seungtae Nam, Younggeun Lee, Jungwoo Kim, and
  Eunbyung Park.
\newblock Multi-view pyramid transformer: Look coarser to see broader.
\newblock In \emph{CVPR}, 2026.

\bibitem[Imtiaz et~al.(2025)Imtiaz, Chai, Heal, Luo, Park, Dy, and
  Flynn]{zqrfn}
Tooba Imtiaz, Lucy Chai, Kathryn Heal, Xuan Luo, Jungyeon Park, Jennifer Dy,
  and John Flynn.
\newblock {LVT}: Large-scale scene reconstruction via local view transformers.
\newblock In \emph{SIGGRAPH Asia}, 2025.

\bibitem[Sun et~al.(2026)Sun, Choe, Chen, Hachiuma, and Wang]{zqrms}
Cheng Sun, Jaesung Choe, Min-Hung Chen, Ryo Hachiuma, and Yu-Chiang~Frank Wang.
\newblock {DVSM}: Decoder-only view synthesis model done right.
\newblock \emph{arXiv preprint arXiv:2605.29891}, 2026.

\bibitem[Wewer et~al.(2024)Wewer, Raj, Ilg, Schiele, and
  Lenssen]{zqrqa}
Christopher Wewer, Kevin Raj, Eddy Ilg, Bernt Schiele, and Jan~Eric Lenssen.
\newblock {latentSplat}: Autoencoding variational {Gaussians} for fast
  generalizable {3D} reconstruction.
\newblock In \emph{ECCV}, 2024.

\bibitem[Chen et~al.(2024)Chen, Zheng, Xu, Zhuang, Vedaldi, Cham, and
  Cai]{zqrbm}
Yuedong Chen, Chuanxia Zheng, Haofei Xu, Bohan Zhuang, Andrea Vedaldi, Tat-Jen
  Cham, and Jianfei Cai.
\newblock {MVSplat360}: Feed-forward 360 scene synthesis from sparse views.
\newblock In \emph{NeurIPS}, 2024.

\bibitem[Lu et~al.(2025)Lu, Zhang, Fang, Nahmias, Tsin, Quan, Cao, Yao, and
  Li]{zqrhq}
Yuanxun Lu, Jingyang Zhang, Tian Fang, Jean-Daniel Nahmias, Yanghai Tsin, Long
  Quan, Xun Cao, Yao Yao, and Shiwei Li.
\newblock {Matrix3D}: Large photogrammetry model all-in-one.
\newblock In \emph{CVPR}, 2025.

\bibitem[Chen et~al.(2020)Chen, Radford, Child, Wu, Jun, Luan, and
  Sutskever]{zqrbh}
Mark Chen, Alec Radford, Rewon Child, Jeffrey Wu, Heewoo Jun, David Luan, and
  Ilya Sutskever.
\newblock Generative pretraining from pixels.
\newblock In \emph{ICML}, 2020.

\bibitem[Bai et~al.(2024)Bai, Geng, Mangalam, Bar, Yuille, Darrell, Malik, and
  Efros]{zqrl}
Yutong Bai, Xinyang Geng, Karttikeya Mangalam, Amir Bar, Alan~L. Yuille, Trevor
  Darrell, Jitendra Malik, and Alexei~A. Efros.
\newblock Sequential modeling enables scalable learning for large vision
  models.
\newblock In \emph{CVPR}, 2024.

\bibitem[Li et~al.(2024)Li, Tian, Li, Deng, and He]{zqrgt}
Tianhong Li, Yonglong Tian, He Li, Mingyang Deng, and Kaiming He.
\newblock Autoregressive image generation without vector quantization.
\newblock In \emph{NeurIPS}, 2024.

\bibitem[Cui et~al.(2026)Cui, Wu, Li, Yang, Li, Wang, Bai, Ban, and
  Hsieh]{zqrbt}
Justin Cui, Jie Wu, Ming Li, Tao Yang, Xiaojie Li, Rui Wang, Andrew Bai,
  Yuanhao Ban, and Cho-Jui Hsieh.
\newblock {Self-Forcing++}: Towards minute-scale high-quality video generation.
\newblock In \emph{ICLR}, 2026.

\bibitem[Liu et~al.(2026)Liu, Hu, Xu, Shan, and Lu]{zqrhn}
Kunhao Liu, Wenbo Hu, Jiale Xu, Ying Shan, and Shijian Lu.
\newblock Rolling forcing: Autoregressive long video diffusion in real time.
\newblock In \emph{ICLR}, 2026.

\bibitem[Zhu et~al.(2026)Zhu, Zhao, He, Su, Li, and Zhu]{zqrrz}
Hongzhou Zhu, Min Zhao, Guande He, Hang Su, Chongxuan Li, and Jun Zhu.
\newblock Causal forcing: Autoregressive diffusion distillation done right for
  high-quality real-time interactive video generation.
\newblock In \emph{ICML}, 2026.

\bibitem[Lin et~al.(2025)Lin, Yang, He, Jiang, Ren, Xia, Zhao, Xiao, and
  Jiang]{zqrhc}
Shanchuan Lin, Ceyuan Yang, Hao He, Jianwen Jiang, Yuxi Ren, Xin Xia, Yang
  Zhao, Xuefeng Xiao, and Lu Jiang.
\newblock Autoregressive adversarial post-training for real-time interactive
  video generation.
\newblock In \emph{NeurIPS}, 2025.

\bibitem[Yin et~al.(2026)Yin, Lu, Hu, Zhao, Shan, and Han]{zqrqx}
Minghao Yin, Jiahao Lu, Wenbo Hu, Wang Zhao, Ying Shan, and Kai Han.
\newblock {SCoPE}: Sightline-coordinate positional encoding for video diffusion
  transformers.
\newblock \emph{arXiv preprint arXiv:2606.27345}, 2026.

\bibitem[Pumarola et~al.(2021)Pumarola, Corona, Pons-Moll, and
  Moreno-Noguer]{zqriy}
Albert Pumarola, Enric Corona, Gerard Pons-Moll, and Francesc Moreno-Noguer.
\newblock {D-NeRF}: Neural radiance fields for dynamic scenes.
\newblock In \emph{CVPR}, 2021.

\bibitem[Park et~al.(2021)Park, Sinha, Barron, Bouaziz, Goldman, Seitz, and
  Martin-Brualla]{zqrio}
Keunhong Park, Utkarsh Sinha, Jonathan~T. Barron, Sofien Bouaziz, Dan~B.
  Goldman, Steven~M. Seitz, and Ricardo Martin-Brualla.
\newblock Nerfies: Deformable neural radiance fields.
\newblock In \emph{ICCV}, 2021.

\bibitem[Wu et~al.(2024)Wu, Yi, Fang, Xie, Zhang, Wei, Liu, Tian, and
  Wang]{zqrqe}
Guanjun Wu, Taoran Yi, Jiemin Fang, Lingxi Xie, Xiaopeng Zhang, Wei Wei, Wenyu
  Liu, Qi Tian, and Xinggang Wang.
\newblock {4D} {Gaussian} splatting for real-time dynamic scene rendering.
\newblock In \emph{CVPR}, 2024.

\bibitem[Liang et~al.(2025)Liang, Ren, Mirzaei, Torralba, Liu, Gilitschenski,
  Fidler, Oztireli, Ling, Gojcic, and Huang]{zqrgy}
Hanxue Liang, Jiawei Ren, Ashkan Mirzaei, Antonio Torralba, Ziwei Liu, Igor
  Gilitschenski, Sanja Fidler, Cengiz Oztireli, Huan Ling, Zan Gojcic, and
  Jiahui Huang.
\newblock Feed-forward bullet-time reconstruction of dynamic scenes from
  monocular videos.
\newblock In \emph{NeurIPS}, 2025.

\bibitem[Zhu et~al.(2026)Zhu, Huang, Mazumdar, Li, Gojcic, Wetzstein, Armeni,
  De~Mello, and Trevithick]{zqrsb}
Liyuan Zhu, Shengyu Huang, Amrita Mazumdar, Tianye Li, Zan Gojcic, Gordon
  Wetzstein, Iro Armeni, Shalini De~Mello, and Alex Trevithick.
\newblock World from motion: Generative dynamic {Gaussian} reconstruction from
  monocular video.
\newblock In \emph{NeurIPS}, 2026.

\bibitem[Xiao et~al.(2025)Xiao, Ouyang, Zhou, Yang, Yang, Si, and
  Pan]{zqrqk}
Zeqi Xiao, Wenqi Ouyang, Yifan Zhou, Shuai Yang, Lei Yang, Jianlou Si, and
  Xingang Pan.
\newblock Trajectory attention for fine-grained video motion control.
\newblock In \emph{ICLR}, 2025.

\bibitem[YU et~al.(2025)YU, Hu, Xing, and Shan]{zqrrd}
Mark YU, Wenbo Hu, Jinbo Xing, and Ying Shan.
\newblock {TrajectoryCrafter}: Redirecting camera trajectory for monocular
  videos via diffusion models.
\newblock In \emph{ICCV}, 2025.

\bibitem[Hu et~al.(2025)Hu, Peng, Liu, and Ma]{zqrfg}
Tao Hu, Haoyang Peng, Xiao Liu, and Yuewen Ma.
\newblock {EX-4D}: {EXtreme} viewpoint {4D} video synthesis via depth
  watertight mesh.
\newblock \emph{arXiv preprint arXiv:2506.05554}, 2025.

\bibitem[Chen et~al.(2025)Chen, Khurana, and Ramanan]{zqrbo}
Kaihua Chen, Tarasha Khurana, and Deva Ramanan.
\newblock Reconstruct, inpaint, test-time finetune: Dynamic novel-view
  synthesis from monocular videos.
\newblock In \emph{NeurIPS}, 2025.

\bibitem[Yang et~al.(2026)Yang, Fan, Shi, Peng, Wang, and
  Zhang]{zqrqt}
Yuxue Yang, Lue Fan, Ziqi Shi, Junran Peng, Feng Wang, and Zhaoxiang Zhang.
\newblock {NeoVerse}: Enhancing {4D} world model with in-the-wild monocular
  videos.
\newblock In \emph{CVPR}, 2026.

\bibitem[Van~Hoorick et~al.(2024)Van~Hoorick, Wu, Ozguroglu, Sargent, Liu,
  Tokmakov, Dave, Zheng, and Vondrick]{zqrpf}
Basile Van~Hoorick, Rundi Wu, Ege Ozguroglu, Kyle Sargent, Ruoshi Liu, Pavel
  Tokmakov, Achal Dave, Changxi Zheng, and Carl Vondrick.
\newblock Generative camera dolly: Extreme monocular dynamic novel view
  synthesis.
\newblock In \emph{ECCV}, 2024.

\bibitem[Li et~al.(2026)Li, Zeng, Cheng, Zhu, Wang, Wang, Meng, Ouyang, Wang,
  Yu, et~al.]{zqrgx}
Yixuan Li, Yanhong Zeng, Ka~Leong Cheng, Jiayi Zhu, Hanlin Wang, Wen Wang,
  Yihao Meng, Hao Ouyang, Qiuyu Wang, Yue Yu, et~al.
\newblock {CameraAnything}: Refilming videos with arbitrary camera control.
\newblock In \emph{ECCV}, 2026.

\bibitem[Wang et~al.(2026)Wang, Zhang, Cai, Wu, Ackermann, Kuang, Zheng,
  Raji{\'c}, Tang, and Wetzstein]{zqrpq}
Yiming Wang, Qihang Zhang, Shengqu Cai, Tong Wu, Jan Ackermann, Zhengfei Kuang,
  Yang Zheng, Frano Raji{\'c}, Siyu Tang, and Gordon Wetzstein.
\newblock {BulletTime}: Decoupled control of time and camera pose for video
  generation.
\newblock In \emph{CVPR}, 2026.

\bibitem[Yu et~al.(2024)Yu, Duan, Hur, Sargent, Rubinstein, Freeman, Cole, Sun,
  Snavely, Wu, and Herrmann]{zqrrc}
Hong-Xing Yu, Haoyi Duan, Junhwa Hur, Kyle Sargent, Michael Rubinstein,
  William~T. Freeman, Forrester Cole, Deqing Sun, Noah Snavely, Jiajun Wu, and
  Charles Herrmann.
\newblock {WonderJourney}: Going from anywhere to everywhere.
\newblock In \emph{CVPR}, 2024.

\bibitem[Yu et~al.(2025)Yu, Duan, Herrmann, Freeman, and Wu]{zqrre}
Hong-Xing Yu, Haoyi Duan, Charles Herrmann, William~T. Freeman, and Jiajun Wu.
\newblock {WonderWorld}: Interactive {3D} scene generation from a single image.
\newblock In \emph{CVPR}, 2025.

\bibitem[Zhang et~al.(2026)Zhang, Cao, Wang, Zuo, Wu, Zhu, and
  Guo]{zqrrp}
Yisu Zhang, Chenjie Cao, Tengfei Wang, Xuhui Zuo, Junta Wu, Jianke Zhu, and
  Chunchao Guo.
\newblock {WorldStereo}: Bridging camera-guided video generation and scene
  reconstruction via {3D} geometric memories.
\newblock In \emph{CVPR}, 2026.

\bibitem[Li et~al.(2025)Li, Torr, Vedaldi, and Jakab]{zqrgw}
Runjia Li, Philip Torr, Andrea Vedaldi, and Tomas Jakab.
\newblock {VMem}: Consistent interactive video scene generation with
  surfel-indexed view memory.
\newblock In \emph{ICCV}, 2025.

\bibitem[Xiao et~al.(2025)Xiao, Lan, Zhou, Ouyang, Yang, Zeng, and
  Pan]{zqrql}
Zeqi Xiao, Yushi Lan, Yifan Zhou, Wenqi Ouyang, Shuai Yang, Yanhong Zeng, and
  Xingang Pan.
\newblock {WorldMem}: Long-term consistent world simulation with memory.
\newblock In \emph{NeurIPS}, 2025.

\bibitem[{AlayaWorld Team} et~al.(2026){AlayaWorld Team}, Zhang, Li, Zhan, Ge,
  Yin, Tan, He, Fan, Zhai, Liu, Xu, Chu, Li, Lin, Wang, Meng, and
  Gao]{zqrow}
{AlayaWorld Team}, Kaipeng Zhang, Chuanhao Li, Yifan Zhan, Yongtao Ge, Yuanyang
  Yin, Jiaming Tan, Kang He, Liaoyuan Fan, Mingliang Zhai, Ruicong Liu, Xiaojie
  Xu, Xuangeng Chu, Zhen Li, Zhengyuan Lin, Zhixiang Wang, Zian Meng, and Zihui
  Gao.
\newblock {AlayaWorld}: Interactive long-horizon world modeling -- full
  technical report.
\newblock \emph{arXiv preprint arXiv:2607.18367}, 2026.

\bibitem[Yin et~al.(2026)Yin, Wang, Zhan, Li, Zhang, and Zhao]{zqrqw}
Yuanyang Yin, Gongxuan Wang, Yifan Zhan, Chuanhao Li, Kaipeng Zhang, and Feng
  Zhao.
\newblock Alaya-{EVOKE}: From linear-scaling supervision to endless world.
\newblock \emph{arXiv preprint arXiv:2608.13546}, 2026.

\bibitem[{DreamX Team} et~al.(2026){DreamX Team}, Bai, Chen, Chu, Dang, Dou,
  Gao, Gu, Hong, Lei, Li, Li, Lin, Shi, Song, Sun, Tang, Tian, Wang, Wu, Zhang,
  Zhang, and Zhu]{zqrox}
{DreamX Team}, Yancheng Bai, Rui Chen, Xiangxiang Chu, Rujing Dang, Hao Dou,
  Bingjie Gao, Qiwen Gu, Siyu Hong, Jiachen Lei, Geng Li, Jifan Li, Ruimin Lin,
  Qingfeng Shi, Bingze Song, Lei Sun, Jing Tang, Ruitian Tian, Jun Wang,
  Jiahong Wu, Pengfei Zhang, Shen Zhang, and Jiashu Zhu.
\newblock {DreamX-World 1.0}: A general-purpose interactive world model.
\newblock \emph{arXiv preprint arXiv:2606.16993}, 2026.

\bibitem[Alonso et~al.(2024)Alonso, Jelley, Micheli, Kanervisto, Storkey,
  Pearce, and Fleuret]{zqre}
Eloi Alonso, Adam Jelley, Vincent Micheli, Anssi Kanervisto, Amos Storkey, Tim
  Pearce, and Fran{\c{c}}ois Fleuret.
\newblock Diffusion for world modeling: Visual details matter in {Atari}.
\newblock In \emph{NeurIPS}, 2024.

\bibitem[Valevski et~al.(2025)Valevski, Leviathan, Arar, and
  Fruchter]{zqrpe}
Dani Valevski, Yaniv Leviathan, Moab Arar, and Shlomi Fruchter.
\newblock Diffusion models are real-time game engines.
\newblock In \emph{ICLR}, 2025.

\bibitem[{Robbyant Team} et~al.(2026){Robbyant Team}, Gao, Wang, Zeng, Zhu,
  Cheng, Li, Wang, Xu, Ma, Chen, Liu, Cheng, Yao, Zhu, Meng, Zheng, Bai, Chen,
  Shen, Yu, Zhu, Shen, and Ouyang]{zqreq}
{Robbyant Team}, Zelin Gao, Qiuyu Wang, Yanhong Zeng, Jiapeng Zhu, Ka~Leong
  Cheng, Yixuan Li, Hanlin Wang, Yinghao Xu, Shuailei Ma, Yihang Chen, Jie Liu,
  Yansong Cheng, Yao Yao, Jiayi Zhu, Yihao Meng, Kecheng Zheng, Qingyan Bai,
  Jingye Chen, Zehong Shen, Yue Yu, Xing Zhu, Yujun Shen, and Hao Ouyang.
\newblock Advancing open-source world models.
\newblock \emph{arXiv preprint arXiv:2601.20540}, 2026.

\bibitem[Zhu et~al.(2026)Zhu, Feng, Zheng, Gao, Tao, Wan, Zhou, and
  Lu]{zqrry}
Yixuan Zhu, Jiaqi Feng, Wenzhao Zheng, Yuan Gao, Xin Tao, Pengfei Wan, Jie
  Zhou, and Jiwen Lu.
\newblock Astra: General interactive world model with autoregressive denoising.
\newblock In \emph{ICLR}, 2026.

\bibitem[Jiang et~al.(2026)Jiang, Sun, Wang, Zhu, Wang, Zhang, Liu, Wang,
  Zheng, Sun, Ni, Pan, Sun, Yu, Ge, Du, Fan, Sun, Liu, {Yongchang}, Zhu, Wang,
  Ying, Xuan, Yang, Liu, Gao, Xu, Sui, Yang, Lai, Liu, Liu, Zhou, Peng, Cao,
  Sheng, Cai, Lu, Xu, and Guo]{zqrfs}
Fan Jiang, Zhaoxu Sun, Mengchao Wang, Ziyu Zhu, Chiyu Wang, Yunpeng Zhang,
  Wenlin Liu, Yun Wang, Xue Zheng, Rui Sun, Junfeng Ni, Hongyu Pan, Zhongxu
  Sun, Fei Yu, Zengye Ge, Mengmeng Du, Nianfei Fan, Mingchao Sun, Yu Liu,
  {Yongchang}, Yanqing Zhu, Jiahang Wang, Ning Ying, Yuze Xuan, Di Yang,
  Zhicheng Liu, Zhe Gao, Tingbing Xu, Jiacheng Sui, Wenjin Yang, Junnan Lai,
  Shufeng Liu, Yuan Liu, Zheng Zhou, Yingliang Peng, Dawei Cao, Kaifeng Sheng,
  Yuxiang Cai, Fei Lu, Mu Xu, and Ning Guo.
\newblock {ABot-World-0}: Infinite interactive world rollout on a single
  desktop {GPU}.
\newblock \emph{arXiv preprint arXiv:2607.19191}, 2026.

\bibitem[Zhu et~al.(2026)Zhu, Liu, Zhao, Ye, Chen, Yu, He, Han, and
  Xie]{zqrsa}
Haoyi Zhu, Haozhe Liu, Yuyang Zhao, Tian Ye, Junsong Chen, Jincheng Yu, Tong
  He, Song Han, and Enze Xie.
\newblock {SANA-WM}: Efficient minute-scale world modeling with hybrid linear
  diffusion transformer.
\newblock \emph{arXiv preprint arXiv:2605.15178}, 2026.

\bibitem[Zhang et~al.(2026)Zhang, Li, Zhuang, Jin, Wang, Lu, Sun, Zhang, Li,
  Ma, Li, Liu, Su, Ma, Wu, Su, Ma, Zhang, Huang, Xue, Rao, and
  Duan]{zqrrn}
Songchun Zhang, Yaowei Li, Junhao Zhuang, Weiyang Jin, Haoyu Wang, Xin Lu,
  Yilang Sun, Shiyi Zhang, Haoran Li, Xiaoxiao Ma, Yuming Li, Yijun Liu,
  Yaofeng Su, Yanwen Ma, Haoyu Wu, Zihan Su, Yue Ma, Lvmin Zhang, Haoyang
  Huang, Zeyue Xue, Anyi Rao, and Nan Duan.
\newblock {EchoWM}: Open and enterable omnimodal world models.
\newblock \emph{arXiv preprint arXiv:2608.23189}, 2026.

\bibitem[Liu et~al.(2026)Liu, Lin, Li, Yang, Wang, Sunkavalli, Hold-Geoffroy,
  Tan, Zhang, Xie, Shi, and Hu]{zqrhm}
Yuheng Liu, Xin Lin, Xinke Li, Baihan Yang, Chen Wang, Kalyan Sunkavalli,
  Yannick Hold-Geoffroy, Hao Tan, Kai Zhang, Xiaohui Xie, Zifan Shi, and Yiwei
  Hu.
\newblock {OmniRoam}: World wandering via long-horizon panoramic video
  generation.
\newblock In \emph{SIGGRAPH}, 2026.

\bibitem[Zhou et~al.(2026)Zhou, Bul{\`o}, Rozumny, Zauss, Hedman, Keetha, Torr,
  Rupprecht, Vedaldi, and Kontschieder]{zqrrx}
Jensen~(Jinghao) Zhou, Samuel~Rota Bul{\`o}, Denis Rozumny, Duncan Zauss, Peter
  Hedman, Nikhil Keetha, Philip Torr, Christian Rupprecht, Andrea Vedaldi, and
  Peter Kontschieder.
\newblock Autoregressive view model.
\newblock \emph{arXiv preprint arXiv:2611.23417}, 2026.

\bibitem[Zhang et~al.(2026)Zhang, Liu, Chen, Wang, Bei, Gong, Wetzstein, Wang,
  and Fan]{zqrrm}
Jian Zhang, Bangya Liu, Nuo Chen, Hao Wang, Sisong Bei, Xinyu Gong, Gordon
  Wetzstein, Yipeng Wang, and Zhiwen Fan.
\newblock Diffusion-based view synthesis revisited.
\newblock \url{https://github.com/phai-lab/ViewNext}, 2026.

\bibitem[Kiruga et~al.(2026)Kiruga, Li, Cai, Lillemark, Wu, Tewari, and
  Du]{zqrgd}
Amani Kiruga, Zhiyi Li, Ruojin Cai, Hansen Lillemark, Xiaoshan Wu, Ayush
  Tewari, and Yilun Du.
\newblock {UGG}: Unified generative geometry model.
\newblock In \emph{NeurIPS}, 2026.

\bibitem[Wang et~al.(2004)Wang, Bovik, Sheikh, and Simoncelli]{zqrpk}
Zhou Wang, Alan~C. Bovik, Hamid~R. Sheikh, and Eero~P. Simoncelli.
\newblock Image quality assessment: From error visibility to structural
  similarity.
\newblock \emph{TIP}, 2004.

\bibitem[Heusel et~al.(2017)Heusel, Ramsauer, Unterthiner, Nessler, and
  Hochreiter]{zqrfb}
Martin Heusel, Hubert Ramsauer, Thomas Unterthiner, Bernhard Nessler, and Sepp
  Hochreiter.
\newblock {GANs} trained by a two time-scale update rule converge to a local
  {Nash} equilibrium.
\newblock In \emph{NeurIPS}, 2017.

\bibitem[Liu et~al.(2025)Liu, Sun, Chen, Wang, and Feng]{zqrhk}
Rong Liu, Dylan Sun, Meida Chen, Yue Wang, and Andrew Feng.
\newblock Deformable beta splatting.
\newblock In \emph{SIGGRAPH}, 2025.

\bibitem[Blau and Michaeli(2018)]{zqru}
Yochai Blau and Tomer Michaeli.
\newblock The perception-distortion tradeoff.
\newblock In \emph{CVPR}, 2018.

\bibitem[{Meituan LongCat Team} et~al.(2025){Meituan LongCat Team}, Cai, Huang,
  Kang, Li, Liang, Ma, Ren, Wei, Xie, and Zhang]{zqrht}
{Meituan LongCat Team}, Xunliang Cai, Qilong Huang, Zhuoliang Kang, Hongyu Li,
  Shijun Liang, Liya Ma, Siyu Ren, Xiaoming Wei, Rixu Xie, and Tong Zhang.
\newblock {LongCat-Video} technical report.
\newblock \emph{arXiv preprint arXiv:2510.22200}, 2025.

\bibitem[{Lightricks}(2026)]{zqrgz}
{Lightricks}.
\newblock {LTX-2.5}.
\newblock Official model card, \url{https://huggingface.co/Lightricks/LTX-2.5},
  2026.

\bibitem[Dai et~al.(2026)Dai, Jiang, Wang, Xu, and Qi]{zqrcg}
Yixiang Dai, Fan Jiang, Chiyu Wang, Mu Xu, and Yonggang Qi.
\newblock {FantasyWorld}: Geometry-consistent world modeling via unified video
  and {3D} prediction.
\newblock In \emph{ICLR}, 2026.

\bibitem[Chen et~al.(2026)Chen, Cheng, Deng, Hang, Hou, Li, Liu, Lu, Tang,
  Tang, Teng, Tian, Wang, Wang, Wang, Wu, Yang, Yu, Zhao, Cao, Chen, Duan, Han,
  Han, Jiang, Li, Liang, Ma, Wang, Wang, Wu, Xing, Ying, Yu, Zhang, Zhou, Zhou,
  and Zou]{zqrbp}
Qiaoling Chen, Jiaxiang Cheng, Xueqing Deng, Tiankai Hang, Ji Hou, Jiaqi Li,
  Yifan Liu, Tao Lu, Junshu Tang, Yu Tang, Yao Teng, Yu Tian, Heng Wang, Weizhi
  Wang, Xiyao Wang, Xilun Wu, Mingyu Yang, Yangbin Yu, Rui Zhao, Longjun Cao,
  Linghao Chen, Haoyi Duan, Jiaming Han, Mingji Han, Enhua Jiang, Shunkai Li,
  Yanzhe Liang, Qinwei Ma, Cong Wang, Lei Wang, Bing Wu, Ke Xing, Ray Ying,
  Zhentao Yu, Key Zhang, Yuan Zhou, Zhengguang Zhou, and Kai Zou.
\newblock {Hy-Nomas}: Towards free-form interactive world generation.
\newblock \emph{arXiv preprint arXiv:2610.36729}, 2026.

\bibitem[Bengio et~al.(2015)Bengio, Vinyals, Jaitly, and
  Shazeer]{zqrq}
Samy Bengio, Oriol Vinyals, Navdeep Jaitly, and Noam Shazeer.
\newblock Scheduled sampling for sequence prediction with recurrent neural
  networks.
\newblock In \emph{NeurIPS}, 2015.

\bibitem[Mihaylova and Martins(2019)]{zqrhw}
Tsvetomila Mihaylova and Andr{\'e} F.~T. Martins.
\newblock Scheduled sampling for transformers.
\newblock In \emph{ACL Student Research Workshop}, 2019.

\bibitem[Duckworth et~al.(2019)Duckworth, Neelakantan, Goodrich, Kaiser, and
  Bengio]{zqrcb}
Daniel Duckworth, Arvind Neelakantan, Ben Goodrich, Lukasz Kaiser, and Samy
  Bengio.
\newblock Parallel scheduled sampling.
\newblock \emph{arXiv preprint arXiv:1906.04331}, 2019.

\bibitem[Kerssies et~al.(2025)Kerssies, Cavagnero, Hermans, Norouzi, Averta,
  Leibe, Dubbelman, and {de Geus}]{zqrga}
Tommie Kerssies, Niccol{\`{o}} Cavagnero, Alexander Hermans, Narges Norouzi,
  Giuseppe Averta, Bastian Leibe, Gijs Dubbelman, and Daan {de Geus}.
\newblock Your {ViT} is secretly an image segmentation model.
\newblock In \emph{CVPR}, 2025.

\bibitem[Wang et~al.(2026)Wang, Zhao, Yang, Guo, Dong, Zhang, and
  Shen]{zqrpv}
Yifan Wang, Weiguang Zhao, Ni Yang, Haoyu Guo, Junting Dong, Weinan Zhang, and
  Chunhua Shen.
\newblock $\pi^4$: A foundation model for {4D} scene geometry and motion.
\newblock \emph{arXiv preprint arXiv:2611.23144}, 2026.

\bibitem[Zhou et~al.(2018)Zhou, Tucker, Flynn, Fyffe, and
  Snavely]{zqrrs}
Tinghui Zhou, Richard Tucker, John Flynn, Graham Fyffe, and Noah Snavely.
\newblock Stereo magnification: Learning view synthesis using multiplane
  images.
\newblock \emph{ACM Trans. on Graphics}, 2018.

\bibitem[Jiang et~al.(2025)Jiang, Han, Mao, Zhang, Pan, and Liu]{zqrfr}
Zeyinzi Jiang, Zhen Han, Chaojie Mao, Jingfeng Zhang, Yulin Pan, and Yu Liu.
\newblock {VACE}: All-in-one video creation and editing.
\newblock In \emph{ICCV}, 2025.

\bibitem[Tschannen et~al.(2025)Tschannen, Gritsenko, Wang, Naeem,
  Alabdulmohsin, Parthasarathy, Evans, Beyer, Xia, Mustafa, H{\'e}naff,
  Harmsen, Steiner, and Zhai]{zqrpc}
Michael Tschannen, Alexey Gritsenko, Xiao Wang, Muhammad~Ferjad Naeem, Ibrahim
  Alabdulmohsin, Nikhil Parthasarathy, Talfan Evans, Lucas Beyer, Ye Xia, Basil
  Mustafa, Olivier H{\'e}naff, Jeremiah Harmsen, Andreas Steiner, and Xiaohua
  Zhai.
\newblock {SigLIP 2}: Multilingual vision-language encoders with improved
  semantic understanding, localization, and dense features.
\newblock \emph{arXiv preprint arXiv:2502.14786}, 2025.

\bibitem[Lin et~al.(2024)Lin, Pathak, Li, Li, Xia, Neubig, Zhang, and
  Ramanan]{zqrhb}
Zhiqiu Lin, Deepak Pathak, Baiqi Li, Jiayao Li, Xide Xia, Graham Neubig,
  Pengchuan Zhang, and Deva Ramanan.
\newblock Evaluating text-to-visual generation with image-to-text generation.
\newblock In \emph{ECCV}, 2024.

\bibitem[Bai et~al.(2025)Bai, Chen, Liu, Wang, Ge, Song, Dang, Wang, Wang,
  Tang, et~al.]{zqrm}
Shuai Bai, Keqin Chen, Xuejing Liu, Jialin Wang, Wenbin Ge, Sibo Song, Kai
  Dang, Peng Wang, Shijie Wang, Jun Tang, et~al.
\newblock {Qwen2.5-VL} technical report.
\newblock \emph{arXiv preprint arXiv:2502.13923}, 2025.

\bibitem[Fu et~al.(2023)Fu, Tamir, Sundaram, Chai, Zhang, Dekel, and
  Isola]{zqrem}
Stephanie Fu, Netanel Tamir, Shobhita Sundaram, Lucy Chai, Richard Zhang, Tali
  Dekel, and Phillip Isola.
\newblock {DreamSim}: Learning new dimensions of human visual similarity using
  synthetic data.
\newblock In \emph{NeurIPS}, 2023.

\bibitem[Piccinelli et~al.(2024)Piccinelli, Yang, Sakaridis, Segu, Li, Gool,
  and Yu]{zqris}
Luigi Piccinelli, Yung-Hsu Yang, Christos Sakaridis, Mattia Segu, Siyuan Li,
  Luc~Van Gool, and Fisher Yu.
\newblock {UniDepth}: Universal monocular metric depth estimation.
\newblock In \emph{CVPR}, 2024.

\end{thebibliography}
}

\clearpage
\appendix
\crefalias{section}{appendix}\crefalias{subsection}{appendix}\crefalias{subsubsection}{appendix} %
\def\zqf{}
\counterwithin*{figure}{section}\counterwithin*{table}{section}\counterwithin*{equation}{section}\counterwithin*{ricetheorem}{section}
\renewcommand{\thefigure}{\thesection\arabic{figure}}
\renewcommand{\thetable}{\thesection\arabic{table}}
\renewcommand{\theequation}{\thesection\arabic{equation}}\renewcommand{\theHequation}{app.\thesection\arabic{equation}}
\renewcommand{\thericetheorem}{\thesection\arabic{ricetheorem}}\renewcommand{\theHricetheorem}{app.\thesection\arabic{ricetheorem}}
\addtocontents{toc}{\protect\setcounter{tocdepth}{2}} %
\def\zqbb#1{\zqbc[#1]{\texorpdfstring{\hskip -1em.~}{}#1}}
\def\zqbg#1{\zqbh[#1]{\texorpdfstring{\hskip -1em.~}{}#1}}
\def\zqbi#1{\zqbj[#1]{\texorpdfstring{\hskip -1em.~}{}#1}}
{\hypersetup{linkcolor=black}\tableofcontents}
\raggedbottom %
\clubpenalty=10000 \widowpenalty=10000 %
\makeatletter
\patchcmd{\@doclearpage}{\global \@colht \textheight}{\global\@colht\textheight \global\@colroom\@colht}
  {}{\errmessage{The \string\clearpage\space patch in t054.tex no longer applies}}
\setlength{\@fptop}{0pt}\setlength{\@dblfptop}{0pt}
\makeatother
\clearpage
\section{\method}
\label{zqrli}
\method is an autoregressive diffusion model (\cref{zqrjx}).
It operates on a sequence of \emph{blocks} $\vb_1, \ldots, \vb_{N+M}$, each of which is text, a set of scale anchors, or a view, i.e., an image or a depth map that may carry a camera pose and a timestamp.
The first $N$ blocks are inputs, and \method generates the remaining $M$ one at a time.
To generate $\vb_i$, \method starts from Gaussian noise $\vz_1$ and denoises it with a network $f_\theta$, which predicts the clean block $\hat{\vx} = f_\theta(\vz_t, t, \vb_{1:i-1})$ from the noisy block $\vz_t$, its noise level $t$, and the blocks before it.
When $t$ reaches zero, \method appends the block to the sequence, and all later blocks condition on it.

We now describe $f_\theta$.
We start with the architecture (\cref{zqrkn}): what a token carries, how blocks attend to each other, and what one layer computes.
We then describe how text, scale anchors, and views become tokens (\cref{zqrlj}), how \method conditions on cameras and time (\cref{zqrkx}), how scale anchors work (\cref{zqrkm}), and the order and context in which \method generates views in a rollout (\cref{zqrlg}).

\input{t027.tex} %
\suppressfloats[t] %

\subsection{Architecture}
\label{zqrkn}
\providecommand{\zqbz}{\mbox{\method-5B}}
\providecommand{\zqby}{\mbox{\method-14B}}

The network $f_\theta$ is a single-stream diffusion transformer (DiT)~\cite{zqrir} (\cref{zqrdw}).
All modalities, including text, scale anchors, and views, become tokens in one sequence.
\method defines tasks through the sequence composition alone, and the single-stream design allows different tasks, resolutions, and sequence lengths to be mixed.

\zqbx{Tokens.}
Each token has an embedding of width $d$ that represents its content: a patch of a view, a part of the text, or a scale anchor (\cref{zqrdz,zqrlj}).
A token has up to four \emph{attributes}: noise level $t$, position (row and column), timestamp, and camera ray frame (\cref{zqrjy}).

\zqbx{Conditioning.}
\method conditions tokens in two ways (\cref{zqrdx}).
\emph{Modulation-based} conditioning computes a scale, shift, and gate from the conditioning signal and applies them in every layer, as in adaptive layer normalization (adaLN)~\cite{zqrir}.
We use it for the noise level. DiT gives all tokens one timestep; \method gives each block its own noise level. An input view is a block with $t = 0$, so any view can serve as an input or an output.
\emph{Attention-based} conditioning transforms the queries and keys of attention, as in rotary position embeddings (RoPE)~\cite{zqrmp}.
We use RoPE for positions and timestamps and our camera encoding, \zql, for ray frames (\cref{zqrkx}). Position, time, and pose then enter attention only as relative quantities between two tokens, so the same network runs at different resolutions and aspect ratios without learned position embeddings.

\zqbx{Global and local layers.}
Block-causal attention (\cref{zqrjx}) lets each token attend to its own block and to all prior blocks, so its cost grows quadratically with the number of views.
We therefore use it in only every other layer.
The layers alternate between \emph{global} attention, which is block-causal, and \emph{local} attention, in which a token attends only to its own block and whose cost grows linearly. The first layer is global.
Text and other views thus influence a view only through the $L/2$ global layers.
\method trains with a native context length of 460K tokens, which corresponds to 128 views at $720{\times}1280$. At this length the local layers account for only 12.6\% of the forward FLOPs (as in \cref{zqri}).
During training we use teacher forcing (\cref{zqrjt}), in which every output block but the last has a clean and a noisy copy, and each noisy copy attends to the clean copies of the blocks before it (\cref{zqrcl}).
This doubles a training sequence to up to 920K tokens.

\begin{figure}[t]
\centering
\input{t034.tex}
\begin{prebuilt}{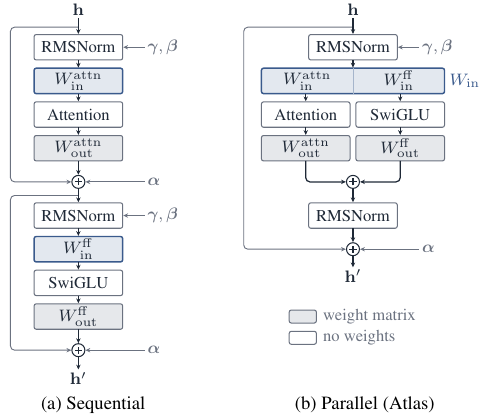}\end{prebuilt}
\caption{\textbf{Sequential and parallel layers.}
A sequential layer (a) runs attention, then the feedforward network.
Our parallel layer (b) runs both on one input through a joint projection $W_{\mathrm{in}}$.}
\label{zqrdv}
\end{figure}
\zqbx{Parallel layer.}
We run attention and the feedforward network of each layer in parallel (\cref{zqrdv}b), as in GPT-J and PaLM~\cite{zqrpl,zqrbr}: both take the same normalized input, and their outputs are added.
A sequential layer (\cref{zqrdv}a) feeds attention's output to the feedforward network, and each has its own normalization and modulation. In our layer, the feedforward network sees attention's output one layer late.
In exchange, we can overlap communication with computation in distributed training. A long sequence is split across GPUs, and attention must exchange tokens between them (\cref{zqrlm}). The feedforward network does not wait for attention, so we run its matrix multiplications during this exchange.
The parallel layer has the same weight matrices and matrix-multiplication FLOPs as a sequential one.

Because both branches take the same input, we merge their first linear layers into one matrix $W_{\mathrm{in}}$, the joint projection.
Let $\mathbf{h}$ be the hidden state of a token (a row vector), and let $\bm{\gamma}$, $\bm{\beta}$, and $\bm{\alpha}$ be its adaLN scale, shift, and gate.
The layer computes
\begin{align}
\bar{\mathbf{h}} &= \operatorname{RMSNorm}(\mathbf{h}) \odot \bm{\gamma} + \bm{\beta}, \notag\\
\bar{\mathbf{h}}\, W_{\mathrm{in}} &= [\vq,\, \vk,\, \vu,\, \mathbf{f}_1,\, \mathbf{f}_2], \notag\\
\mathbf{o} &= \operatorname{Attn}(\vq, \vk, \vu)\, W^{\mathrm{attn}}_{\mathrm{out}} \label{eq:supp-layer}\\
&\quad + \bigl(\mathbf{f}_1 \odot \operatorname{SiLU}(\mathbf{f}_2)\bigr)\, W^{\mathrm{ff}}_{\mathrm{out}}, \notag\\
\mathbf{h}' &= \sqrt{1 - 2/L}\;\mathbf{h} + \sqrt{2/L}\;\bm{\alpha} \odot \operatorname{RMSNorm}(\mathbf{o}), \notag
\end{align}
where $W_{\mathrm{in}} = [\,W^{\mathrm{attn}}_{\mathrm{in}} \;\; W^{\mathrm{ff}}_{\mathrm{in}}\,]$; $\vq$, $\vk$, and $\vu$ are the queries, keys, and values; and $\mathbf{f}_1$ and $\mathbf{f}_2$, each of width $3d$, are the two inputs of the feedforward network, a SwiGLU~\cite{zqrmg}.
The linear layers have no biases, and RMSNorm~\cite{zqrrj} has no learned scale.
The squares of the two residual weights sum to one, so the variance of the residual stream stays roughly constant with depth if the updates are uncorrelated with it.

\zqbx{Attention.}
We use grouped-query attention (GQA)~\cite{zqrc} with query-key normalization (QK-norm)~\cite{zqrfa}.
Each layer has $d/128$ query heads of dimension $d_h = 128$ and 8 key and value heads, each shared by a group of query heads (6 in \zqby). Sharing them keeps the key-value cache small.
QK-norm applies RMSNorm to the queries and keys of each head, as in SD3~\cite{zqrcf}, so the attention logits do not grow with the magnitude of the activations.
We then apply the attention-based conditioning above, RoPE to 108 of the 128 channels and \zql to the other 20 (\cref{zqrln}).
With the resulting queries $\tilde{\vq}_i$ and keys $\tilde{\vk}_j$, the logit between tokens $i$ and $j$ is
\begin{equation}
s_{ij} = \frac{\tau}{d_h}\, \tilde{\vq}_i\, \tilde{\vk}_j^\top,
\end{equation}
where $\tau$ is a constant logit scale (\cref{zqrjr}).
For two tokens without a position, a timestamp, or a ray frame, the logit is $\tau$ times the cosine similarity of the query and the key.

\zqbx{Modulation.}
We compute the adaLN modulation of a token, the scale $\bm{\gamma}$, shift $\bm{\beta}$, and gate $\bm{\alpha}$ of \cref{eq:supp-layer}, from its noise level $t$.
We encode $1000\,t$ with 256 sinusoidal features~\cite{zqrph} and pass them through a two-layer MLP and a linear layer with three outputs of width $d$.
We set $\bm{\gamma}$ to one plus the $\tanh$ of the first output, $\bm{\beta}$ to the second, and $\bm{\alpha}$ to the $\tanh$ of the third.
Tokens without a noise level, such as text, keep $\bm{\gamma} = \mathbf{1}$, $\bm{\beta} = \mathbf{0}$, and $\bm{\alpha} = \mathbf{1}$.
We compute the modulation once and share it across all $L$ layers, as in the adaLN-single of PixArt-$\alpha$~\cite{zqrbn}, but without its learned per-layer offsets.
This saves parameters. DiT gives every layer its own projection from the timestep embedding to the modulation; in \zqby{} that would add $3d^2 = 113$M parameters per layer, about a quarter of the layer.

\zqbx{Key-value cache.}
The block-causal mask permits key-value (KV) caching (\cref{zqrjx}), because the keys and values of a generated block do not depend on later blocks.
Once a block has been denoised, we run it through the network one more time as a clean block ($t = 0$) and store its keys and values for later blocks to reuse.
We cache only the global layers, since no token in a local layer attends outside its block.
We store the keys and values after QK-norm, RoPE, and \zql, none of which depends on the query (\cref{zqrlt}).
The cache holds 8 key and value heads, or $2 \times 8 \times 128 = 2048$ numbers per token and global layer, in both models; without GQA, it would be six times as large in \zqby{}.

\zqbx{Output.}
\method uses $\vx$-prediction (\cref{zqrjx}): a final linear layer maps each noisy token to the prediction $\hat{\vx}$ (\cref{zqrdy}), with no bias or preceding normalization or modulation.

\begin{table}[t]
\caption{\textbf{Model architectures.} The two architectures differ only in size; values that span both columns are shared.
The 128 channels of an attention head split between RoPE and \zql, and RoPE measures time in seconds from the earliest view of a sequence.
We count tokens per view at $256{\times}256$, $512{\times}512$, and $720{\times}1280$.}
\label{zqrny}\label{zqrng}
\centering
\small
\setlength{\tabcolsep}{4pt}
\begin{tabular}{@{}cl*{2}{>{\centering\arraybackslash}p{4.8em}}@{}}
\toprule
 & & \zqbz & \zqby \\
\midrule
\multirow{7}{*}{\rotatebox[origin=c]{90}{\scriptsize\textit{Size}}} & Layers $L$               & 28     & 32 \\
 & Width $d$                & 4096   & 6144 \\
 & Query heads              & 32     & 48 \\
 & Key and value heads      & 8      & 8 \\
 & Feedforward width $3d$   & 12,288 & 18,432 \\
 & Parameters per layer     & 193M   & 428M \\
 & Parameters in all layers & 5.40B  & 13.7B \\
\midrule
\multirow{4}{*}{\rotatebox[origin=c]{90}{\scriptsize\textit{Network}}} & Attention                & \multicolumn{2}{c}{global and local, alternating} \\
 & Layer                    & \multicolumn{2}{c}{parallel attention and SwiGLU} \\
 & Normalization            & \multicolumn{2}{c}{RMSNorm and QK-norm} \\
 & Timestep embedding       & \multicolumn{2}{c}{sinusoidal (256), MLP, adaLN} \\
\midrule
\multirow{4}{*}{\rotatebox[origin=c]{90}{\scriptsize\textit{Channels}}} & RoPE, time               & \multicolumn{2}{c}{28} \\
 & RoPE, rows               & \multicolumn{2}{c}{40} \\
 & RoPE, columns            & \multicolumn{2}{c}{40} \\
 & \zql{}                & \multicolumn{2}{c}{20} \\
\midrule
\multirow{6}{*}{\rotatebox[origin=c]{90}{\scriptsize\textit{Inputs}}} & Image autoencoder        & \multicolumn{2}{c}{FLUX.2 VAE} \\
 & Latent grid              & \multicolumn{2}{c}{$H/16 \times W/16$, 128 channels} \\
 & Tokens per view          & \multicolumn{2}{c}{256, 1024, and 3600} \\
 & Text encoder             & \multicolumn{2}{c}{Qwen3-4B-FP8, layer 35 of 36} \\
 & Caption tokens           & \multicolumn{2}{c}{up to 1024, 2560 channels} \\
 & Scale anchors            & \multicolumn{2}{c}{log depth, sinusoidal (64), MLP} \\
\bottomrule
\end{tabular}
\end{table}
\zqbx{Model sizes.}
Our final model is \zqby{}; ablations use \zqbz{} (\cref{zqrny}).

\zqbx{Initialization and muP.}
We use the maximal update parametrization (muP)~\cite{zqrqr} so that hyperparameters tuned on a narrow model transfer to the full models (\cref{zqrjr}).
We zero-initialize three sets of weights: the part of the joint projection that produces the queries, the linear layer that produces the modulation, and the output layer.
At initialization, attention is therefore uniform over the tokens that the mask allows, the gate $\bm{\alpha}$ is zero for every token with a noise level, and the network predicts zero.

\subsection{Modalities}
\label{zqrlj}

We describe how each modality becomes tokens (\cref{zqrdz}).

\zqbx{Views.}
\method encodes each view with the frozen FLUX.2 VAE~\cite{zqrek}, which reduces an $H{\times}W$ image to a latent of size $H/16 \times W/16$ with 128 channels.
Each latent pixel becomes one token, so a view has $HW/256$ tokens, e.g., 256 tokens at $256{\times}256$, 1024 at $512{\times}512$, and 3600 at $720{\times}1280$.
A linear layer embeds a token from the clean latent of an input view ($t = 0$) or the noisy latent of an output view.

A view token has all four attributes: the noise level and timestamp of its view, its row and column in the latent grid, and the ray frame of its patch.
If a view has no camera, we replace the ray frame with the null operator of \cref{zqrlk}.

\zqbx{Text.}
We encode the text with a frozen Qwen3-4B-FP8~\cite{zqrqs} and use the hidden states of its second-to-last layer, which gives a 2560-dimensional vector for each of up to 1024 tokens.
To map these vectors to the width of the network, we add a learned bias, apply RMSNorm, and then apply a two-layer MLP.
Text tokens have no attributes, not even a position, since the hidden states of the text encoder already encode the order of the words.

\zqbx{Scale anchors.}
\label{zqrkl}
A scale anchor specifies the depth $z$ of a pixel in one of the views, in the units of the camera poses (\cref{zqrjy}).
To tell the network which pixel it refers to, an anchor carries the timestamp of its view and the position and ray frame of its pixel, as if it were a view token at that pixel.
The pixel need not lie at the center of a patch.
We embed an anchor by encoding $\log z$ with 64 sinusoidal features and applying a two-layer MLP.
Anchors have no noise level and are not modulated.
We explain why scale needs explicit control and how we choose anchors in \cref{zqrkm}.

\zqbx{Depth maps.}
\method-3D also uses posed depth maps as views and predicts Gaussian splats (\cref{zqrks}).

\subsection{Conditioning on cameras and time}
\label{zqrkx}

\subsubsection{\zql: \zqy}
\label{zqrku}
\method generates each view from the views before it, and each new view must agree with them.
Its content should depend on where its camera sits relative to the views it attends to, never on where the camera sits in the world.
Encodings that feed the absolute pose via world-space rays, such as raymaps~\cite{zqrep} and Pl\"ucker raymaps~\cite{zqrml}, ask the model to learn invariance from the data, and they break when the camera leaves the training distribution.

We designed \zql to meet three requirements.
First, the encoding should act inside attention, where views are compared, and depend only on the relative geometry of two tokens, so that moving the whole scene rigidly leaves attention unchanged (SE(3) invariance).
Second, its unit of geometry should be the ray of a patch rather than the whole camera.
A ray is defined for any lens, resolution, or aspect ratio, so one encoding covers pinhole, distorted, and fisheye views and frees the model from the intrinsics it was trained on.
Third, it should transform each token independently of the token it is compared with.
Attention then keeps its standard form and runs on any fused kernel.
We cache the keys and values of past views once and reuse them for every later view; an encoding that depends on the query camera would re-encode the whole history at every step.

\zql encodes camera geometry in attention through a local coordinate frame attached to each image patch, its \emph{ray frame}.
The frame originates at the camera center and points along the patch's viewing ray; the camera's vertical axis fixes its orientation around that ray.
Let $T_i$ be the homogeneous transform from patch $i$'s ray frame to world coordinates.
The relative transform $T_i^{-1}T_j$ then describes the pose of patch $j$'s frame as seen from patch $i$.

\zql transforms queries and keys separately:
\[
  \tilde{\vq}_i=\vq_i T_i^{-1},
  \qquad
  \tilde{\vk}_j=\vk_j T_j^\top.
\]
Here and below, $\vq_i T_i^{-1}$ multiplies each group of four \zql channels of $\vq_i$ by $T_i^{-1}$.
Their dot product becomes
\[
  \tilde{\vq}_i\tilde{\vk}_j^\top
  =\vq_i\left(T_i^{-1}T_j\right)\vk_j^\top,
\]
so attention depends jointly on patch content and the relative
geometry of the viewing rays.

As in GTA~\cite{zqrib}, \zql can also transform values into world coordinates before aggregation and map the result back into the query's ray frame.
For attention among camera-conditioned patches,
\[
  \begin{aligned}
  \tilde{\vu}_j&=\vu_j T_j^\top,\\
  \tilde{\mathbf o}_i
  &=\Bigl(\sum_j a_{ij}\tilde{\vu}_j\Bigr)T_i^{-\top}\\
  &=\sum_j a_{ij}\,\vu_j\left(T_i^{-1}T_j\right)^{\!\top},
  \end{aligned}
\]
where $a_{ij}$ is the attention weight from query $i$ to key $j$.
The transported value also depends only on relative ray frames.
\zqby{} omits this value transform (\cref{zqrmy}).
UCPE~\cite{zqrro} uses the same ray frames but can encode absolute pitch and roll, which breaks invariance to global rotations.

Each head applies RoPE~\cite{zqrmp} and \zql to separate channels
(\cref{zqrln}); the camera operator $I_m\otimes T_i$
repeats $T_i$ across the $m$ groups of four \zql channels. The transformed queries and
keys enter the attention of \cref{zqrkn}.

\subsubsection{Geometric and computational properties}
\label{zqrlt}

We show that \zql is invariant to the world coordinate system and,
since it transforms each token independently,
keeps the standard dot-product form of attention.

\begin{ricetheorem}[Global SE(3) invariance]\leavevmode
\label{zqrpb}%
For attention among camera-conditioned tokens with fixed features and RoPE
coordinates, a common rigid transformation $G\in\mathrm{SE}(3)$ of all ray frames leaves
attention logits and transported outputs unchanged.
\end{ricetheorem}

\begin{proof}
Under $T_i\mapsto GT_i$,
\[
M'_{ij}=(GT_i)^{-1}(GT_j)=M_{ij}.
\]
Thus attention weights are unchanged, and each group of value channels satisfies
\[
\tilde{\mathbf o}'_i=\Bigl(\sum_j a_{ij}\vu_j(GT_j)^\top\Bigr)(GT_i)^{-\top}
=\tilde{\mathbf o}_i.\qedhere
\]
\end{proof}

\zqbx{Within-view geometry.}
\zql encodes relative ray-frame orientations, including the angle between viewing rays within a view.
PRoPE's camera operator~\cite{zqrgv} is the identity within a view, where only RoPE encodes position.

\begin{riceproposition}[Per-token factorization]\leavevmode
\label{zqrix}%
Let $\mathbf T_i=I_m\otimes T_i$. The camera contribution factorizes as
\[
  \vq_i\mathbf T_i^{-1}\mathbf T_j\vk_j^\top
  =\left(\vq_i\mathbf T_i^{-1}\right)
   \left(\vk_j\mathbf T_j^\top\right)^{\!\top}.
\]
Each transformed query, key, and value depends only on its own token. After
these transformations, the layer can be evaluated with one standard fused
attention call, followed by the output transformation $\mathbf T_i^{-\top}$.
Transformed keys and values can be cached and reused across queries.
\end{riceproposition}

\begin{proof}
The score identity follows by transposing $\vk_j\mathbf T_j^\top$.
Linearity gives the corresponding value transport:
\[
  \Bigl(\sum_j a_{ij}\vu_j\mathbf T_j^\top\Bigr)\mathbf T_i^{-\top}
  =\sum_j a_{ij}\,\vu_j\left(I_m\otimes M_{ij}\right)^{\!\top}.
\]
Neither $\vk_j\mathbf T_j^\top$ nor $\vu_j\mathbf T_j^\top$ depends on the querying token,
so both can be reused across queries.
\end{proof}

In MeRoPE~\cite{zqrjb}, RayRoPE~\cite{zqrqi}, and
URoPE~\cite{zqrqm}, by contrast, the key encodings depend on the query camera.

\subsubsection{Non-pinhole cameras}
\label{zqrky}

\begin{figure*}[t]
\centering
\zqcd{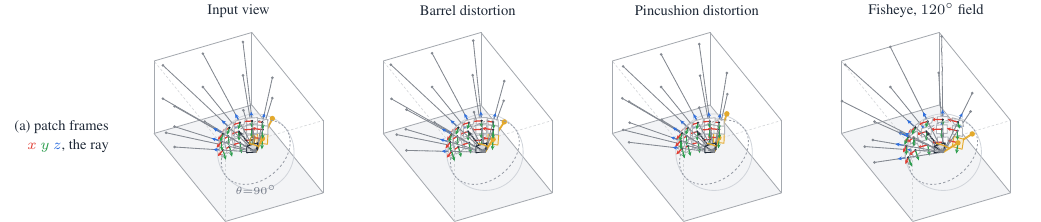}%
\includegraphics[width=\textwidth]{f008.pdf}\\[1pt]
\resizebox{\textwidth}{!}{%
\begin{tikzpicture}[x=1cm, y=1cm]
\definecolor{pair}{HTML}{E3A92C}
\path (-0.15,0) -- (17.47,0);
\node[anchor=east, align=right, inner sep=0pt, font=\scriptsize] at (1.70,-0.984) {(b) garage};
\node[inner sep=0pt] at (3.89,-0.984) {\includegraphics[width=3.5cm]{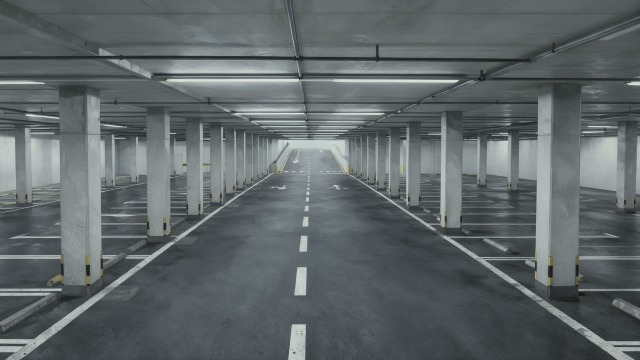}};
\draw[pair, line width=0.8pt] (4.940,-1.969) rectangle (5.640,-1.312); \fill[pair] (5.290,-1.641) circle (1.4pt);
\node[inner sep=0pt] at (7.77,-0.984) {\includegraphics[width=3.5cm]{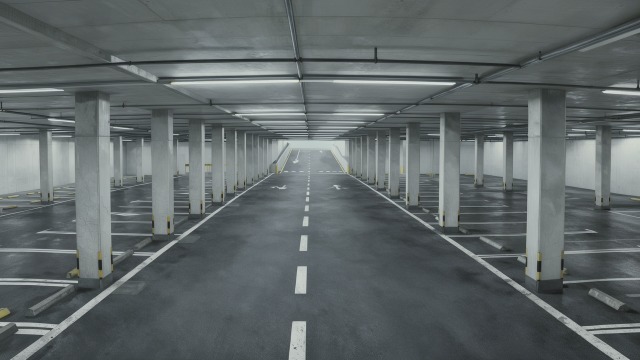}};
\draw[pair, line width=0.8pt] (8.820,-1.969) rectangle (9.520,-1.312); \fill[pair] (9.170,-1.641) circle (1.4pt);
\node[inner sep=0pt] at (11.65,-0.984) {\includegraphics[width=3.5cm]{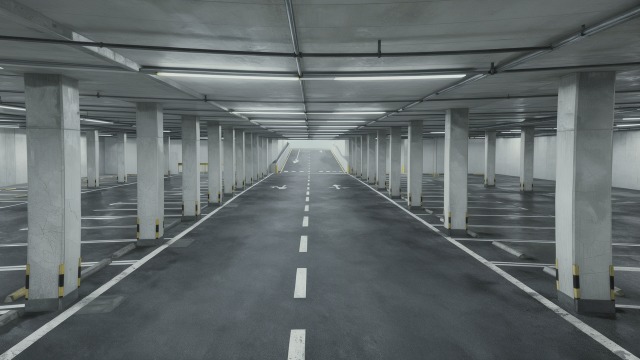}};
\draw[pair, line width=0.8pt] (12.700,-1.969) rectangle (13.400,-1.312); \fill[pair] (13.050,-1.641) circle (1.4pt);
\node[inner sep=0pt] at (15.53,-0.984) {\includegraphics[width=3.5cm]{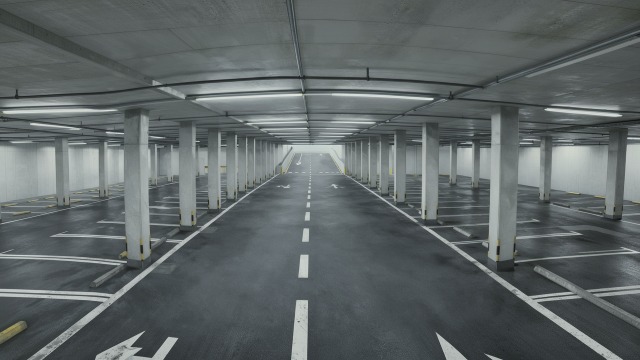}};
\draw[pair, line width=0.8pt] (16.580,-1.969) rectangle (17.280,-1.312); \fill[pair] (16.930,-1.641) circle (1.4pt);
\node[anchor=east, align=right, inner sep=0pt, font=\scriptsize] at (1.70,-3.103) {(c) lobby};
\node[inner sep=0pt] at (3.89,-3.103) {\includegraphics[width=3.5cm]{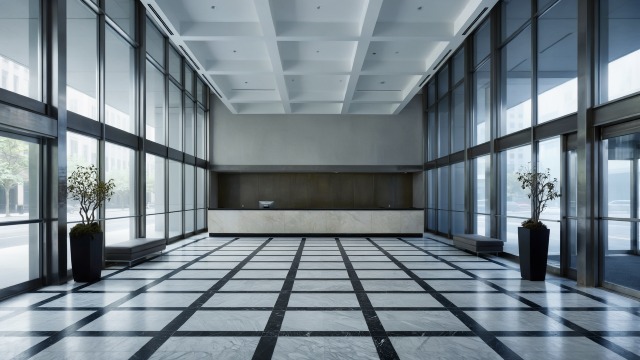}};
\draw[pair, line width=0.8pt] (4.940,-4.088) rectangle (5.640,-3.431); \fill[pair] (5.290,-3.759) circle (1.4pt);
\node[inner sep=0pt] at (7.77,-3.103) {\includegraphics[width=3.5cm]{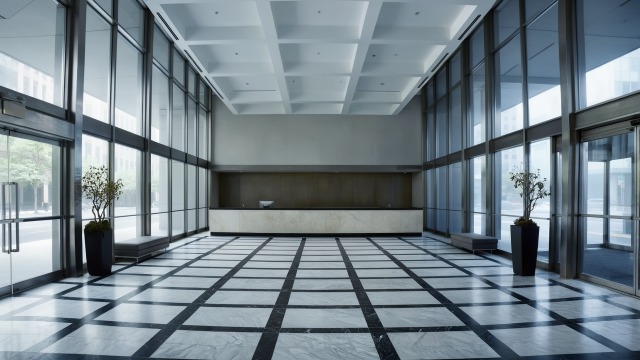}};
\draw[pair, line width=0.8pt] (8.820,-4.088) rectangle (9.520,-3.431); \fill[pair] (9.170,-3.759) circle (1.4pt);
\node[inner sep=0pt] at (11.65,-3.103) {\includegraphics[width=3.5cm]{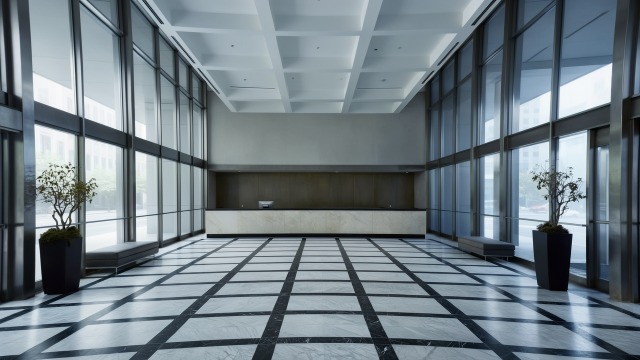}};
\draw[pair, line width=0.8pt] (12.700,-4.088) rectangle (13.400,-3.431); \fill[pair] (13.050,-3.759) circle (1.4pt);
\node[inner sep=0pt] at (15.53,-3.103) {\includegraphics[width=3.5cm]{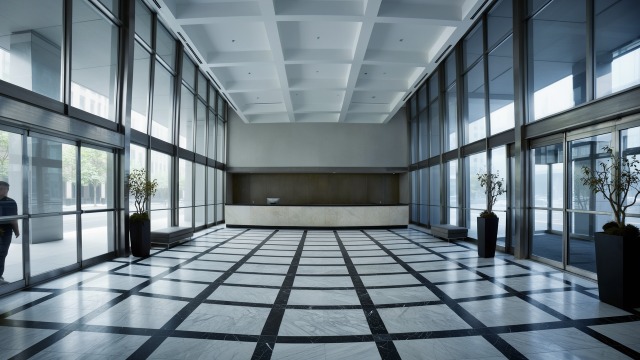}};
\draw[pair, line width=0.8pt] (16.580,-4.088) rectangle (17.280,-3.431); \fill[pair] (16.930,-3.759) circle (1.4pt);
\end{tikzpicture}}
\caption{\textbf{\zql handles any central camera.}
(a)~Each patch's ray, with its frame drawn on the unit sphere: \textcolor{rice-axz}{$z$} along the ray,
\textcolor{rice-axx}{$x$} and \textcolor{rice-axy}{$y$} tangent to it.
(b,~c)~Views \method generates at the input view's pose through each camera; gold marks the patch whose ray is gold in~(a).
The barrel lens moves the image corners 12\% of their radius inward and the pincushion lens 25\% outward; the fisheye is equidistant.}
\label{zqrdj}\label{zqrdk}
\end{figure*}

\zql accommodates different central camera models through their pixel-to-ray maps.
We unproject each patch center to a viewing ray and construct its ray frame as described above (\cref{zqrdj}).
Changing the lens changes only the pixel-to-ray map, so the same encoding supports pinhole cameras, radial distortion, and equidistant and Kannala--Brandt~\cite{zqrfv} fisheye models.
\Cref{zqrdk} shows views that \method generates at one camera pose through different lenses.

\subsubsection{Missing cameras and classifier-free guidance}
\label{zqrlk}

During training, we replace camera conditioning with a null operator on 10\%
of samples to enable camera classifier-free guidance. The null operator must
distinguish missing camera information from valid camera geometry.

For two patches with cameras, \zql scores each group of four channels
through the relative transform
\[
M_{ij}=T_i^{-1}T_j=
\begin{bmatrix}
R_i^\top R_j & R_i^\top(\mathbf c_j-\mathbf c_i)\\
\mathbf 0^\top & 1
\end{bmatrix},
\]
where $R_i$ and $\mathbf c_i$ denote the orientation and camera center of patch $i$'s
frame. All ray frames use the same handedness, so $M_{ij}$ is a rigid
transform with determinant $+1$. We denote the set of such transforms by
\[
\mathcal E=\left\{
\begin{bmatrix} A&\mathbf p\\ \mathbf 0^\top&1\end{bmatrix}
:A\in\mathrm{SO}(3),\;\mathbf p\in\mathbb R^3\right\}.
\]

Identity is a valid relative transform: it relates identical ray frames, such as the same patch seen by a static camera.
Leaving the queries and keys of tokens without cameras unchanged would also give $I_4$, so a missing camera would be indistinguishable from identical ray frames.

\zql instead applies an \textbf{asymmetric transformation} to tokens whose
cameras are missing: queries are left unchanged, and keys are multiplied by
\[
S=\operatorname{diag}(1,1,1,-1)\in\mathbb R^{4\times4}.
\]
For a single group, two such tokens contribute
\[
\tilde{\vq}_i\tilde{\vk}_j^\top=\vq_i S\vk_j^\top
\]
to the attention score. Since $\det S=-1$, no pair of real
ray frames produces this operator (Theorem~\ref{zqrpa}).

The placement must be one-sided: applying $S$ to both queries and keys
would cancel it (Lemma~\ref{zqrgp}b).
We also apply $S$ to values, as \zql treats keys and values alike,
and leave the output map unchanged.

Let the camera slice contain $m\ge1$ groups of four channels, for a
total of $4m$ channels. For any operator $B\in\mathbb R^{4\times4}$, define
its block-diagonal repetition as
\[
\mathbf B=I_m\otimes B\in\mathbb R^{4m\times4m}.
\]
The null transformations on the full camera slice are
\begin{equation}
\tilde{\vq}=\vq,\quad
\tilde{\vk}=\vk\mathbf S,\quad
\tilde{\vu}=\vu\mathbf S,\quad
\tilde{\mathbf o}=\mathbf o.
\label{eq:supp-rice-null}
\end{equation}
A null--null pair therefore scores $\vq_i\mathbf S\vk_j^\top$, and a query whose
keys are all dropped receives
\[
\tilde{\mathbf o}_i=\Bigl(\sum_j a_{ij}\vu_j\Bigr)\mathbf S.
\]
We drop the cameras of a whole sample at once, so dropout never pairs a posed token with a null one.

\begin{ricetheorem}[Unreachability with margin]\leavevmode
\label{zqrpa}%
For every
$M=\bigl[\begin{smallmatrix}A&\mathbf p\\\mathbf 0^\top&1\end{smallmatrix}\bigr]
\in\mathcal E$,
we have
\[
\|M-S\|_F^2=\|A-I_3\|_F^2+\|\mathbf p\|_2^2+4\ge4,
\]
with equality if and only if $A=I_3$ and $\mathbf p=\mathbf 0$. Consequently, no sequence
of real camera-pair operators approaches $S$. For $m$ repeated groups,
\[
\inf_{M\in\mathcal E}\|\mathbf M-\mathbf S\|_F=2\sqrt m.
\]
\end{ricetheorem}

\begin{proof}
Entrywise, $M-S$ contains $A-I_3$ in its upper-left block, $\mathbf p$ in its
upper-right column, zeros in its bottom-left row, and $1-(-1)=2$ in its
bottom-right entry. Summing the squared entries gives the first identity.
For the tiled operator,
\[
\begin{aligned}
\|\mathbf M-\mathbf S\|_F^2
&=\|I_m\otimes(M-S)\|_F^2\\
&=m\|M-S\|_F^2\ge4m.
\end{aligned}
\]
Equality holds precisely when $M=I_4$.
\end{proof}

\begin{ricelemma}[Properties of $S$]\leavevmode
\label{zqrgp}%
The null operator satisfies $S=S^\top=S^{-1}$, is orthogonal, and has
determinant $-1$ and signature $(3,1)$. Its repeated operator satisfies
$\mathbf S^\top\mathbf S=I_{4m}$. Consequently:
\begin{enumerate}[label=(\alph*),leftmargin=2em]
\item Since $\mathbf S$ is orthogonal, null keys and values, and the gradients that pass through the null transformation, retain their norms, and null scores satisfy $|\vq\mathbf S\vk^\top|\le\|\vq\|_2\|\vk\|_2$, the same bound as real intra-view pairs.
\item Placement must be one-sided. General null transformations
$\tilde{\vq}=\vq\mathbf N_q^{-1}$ and $\tilde{\vk}=\vk\mathbf N_k^\top$,
with $N_q$ invertible, produce the per-group pair operator $N_q^{-1}N_k$.
Setting $N_q=N_k=S$ gives $S^{-1}S=I_4$, which recovers pass-through.
Placing $S$ on the key side also allows the value path, which shares the
key operator, to carry the null transformation.
\end{enumerate}
\end{ricelemma}

\begin{proof}
The matrix $S$ is diagonal with entries $\pm1$, so $S^\top S=I_4$. Therefore,
$\mathbf S^\top\mathbf S=I_m\otimes(S^\top S)=I_{4m}$.
Norm preservation for features and gradients follows, and the bound in (a) is Cauchy--Schwarz. For part (b),
\[
(\vq\mathbf N_q^{-1})(\vk\mathbf N_k^\top)^\top
=\vq(I_m\otimes N_q^{-1}N_k)\vk^\top.\qedhere
\]
\end{proof}

\begin{riceproposition}[Pass-through and zero are worse]
\label{zqriw}
\leavevmode
\begin{enumerate}[label=(\alph*),leftmargin=2em]
\item \textbf{Pass-through}, $N_q=N_k=I_4$, gives the pair operator $I_4$.
Under a per-view relative encoding, identity occurs for every intra-view pair
and for matching views from a static camera with fixed intrinsics. Under ray
frames, identity occurs for identical ray frames and is a limit of
intra-view operators as the focal length increases:
$R_p^\top R_r\longrightarrow I_3$.
Thus, $\operatorname{dist}(I_4,\{M_{ij}\})=0$.
\item \textbf{Zero}, $N_k=0_{4\times4}$, is separated from the real set, but
annihilates both $\tilde{\vk}$ and $\tilde{\vu}$. Dropped samples therefore
send no gradient through these paths to the camera-slice columns of the key and
value projections, and the $4m$ camera channels are inactive along the key and value paths.
\end{enumerate}
\end{riceproposition}

\begin{proof}
For (a), a per-view relative operator satisfies $D_iD_j^{-1}=I$ whenever
$D_i=D_j$. For ray frames,
\[
\begin{aligned}
\|R_p^\top R_r-I_3\|_F^2
&=6-2\operatorname{tr}(R_p^\top R_r)\\
&=8\sin^2(\phi_{pr}/2),
\end{aligned}
\]
where $\phi_{pr}$ is the rotation angle of $R_p^\top R_r$. For fixed patch
locations in one view, the ray frames converge as the focal length tends
to infinity, so this quantity tends to zero.

For (b), every real homogeneous transform has bottom-right entry $1$, so its
distance from the zero matrix is at least $1$ per group. Multiplication by
zero has a zero Jacobian, so these key and value features and
their gradients vanish.
\end{proof}

\begin{center}
\small
\setlength{\tabcolsep}{3pt}
\begin{tabularx}{\linewidth}{@{}>{\raggedright\arraybackslash}Xccc@{}}
\toprule
\textbf{Property} &
\textbf{Zero} &
\makecell{\textbf{Pass-through}\\$I_4$} &
\makecell{\textbf{Null operator}\\$S$} \\
\midrule
Distance to real set, per group & $\ge1$ & $0$ & $2$ \\
Key and value norms & Lost & Kept & Kept \\
Gradient through key/value transform & None & Full & Full \\
Pose-free probe, per group & None & None & $\pm1$ \\
\bottomrule
\end{tabularx}
\end{center}

\zqbx{Camera classifier-free guidance.}
\label{zqrkw}
At inference we apply classifier-free guidance~\cite{zqrfc} to the cameras, with the camera-dropped prediction as the unconditional one.

\subsubsection{Positional encoding}
\label{zqrln}

Each attention head has 128 channels: RoPE uses 28 for time in seconds, 40 for rows, and 40 for columns; \zql uses the other 20.
Rows and columns count from the center of each image, so views of different resolutions share an origin.

\zqbx{Channel allocation.}
Each RoPE band occupies two channels.
For an axis with $B$ bands and base $\Theta>1$, we count a band as active if half its wavelength fits in the extent $P$ of the axis:
\begin{equation}
\begin{aligned}
\ell_k&=2\pi\Theta^{k/B},\qquad k=0,\ldots,B-1,\\
\ell_k\le2P&\iff k\le\frac{B\ln(P/\pi)}{\ln\Theta},\\
K_{\mathrm{active}}
&=\min\!\left(B,\max\!\left(0,
\left\lfloor\frac{B\ln(P/\pi)}{\ln\Theta}\right\rfloor+1\right)\right).
\end{aligned}
\label{eq:supp-rice-active-bands}
\end{equation}
For the spatial axes, $B=20$ and $\Theta=10^4$ give 4 active bands at $P=16$ and 10 at $P=256$, corresponding to 256-pixel and 4096-pixel axes at 16 pixels per patch.
This count only guides the split; we set it by the ablation in \cref{zqrnz}.

\begin{center}
\begin{minipage}{\linewidth}
\captionsetup{type=table}\caption{\textbf{Channel allocation.} We compare splits on text-to-image generation at
256p, each trained for 85k steps. The 108-channel RoPE / 20-channel \zql split
has the lowest training loss; a larger \zql allocation does not improve it.}
\label{zqrnz}
\centering
\footnotesize
\setlength{\tabcolsep}{2pt}
\begin{tabularx}{\linewidth}{@{}lc>{\raggedright\arraybackslash}Xr@{}}
\toprule
\makecell{\textbf{RoPE channels}\\\textbf{(time, row, col)}} &
\makecell{\textbf{\zql}\\\textbf{channels}} &
\textbf{Application} &
\makecell{\textbf{Training}\\\textbf{loss} $\downarrow$} \\
\midrule
$(32,48,48)$ & 0 & RoPE only & .7176 \\
$(28,40,40)$ & 20 & Separate channels & \zqcm.7156 \\
$(32,48,48)$ & 120 & After RoPE & \zqco.7165 \\
$(24,36,36)$ & 32 & Separate channels & \zqcn.7160 \\
\bottomrule
\end{tabularx}
\end{minipage}
\end{center}

\subsection{Scale grounding}
\label{zqrkm}
We explain why \method needs scale anchors (\cref{zqrjy}; \cref{zqrdz}) and how we choose them.

\zqbx{Scale ambiguity.}
Images determine a scene only up to scale~\cite{zqrew}: scaling all camera centers and depths by $\lambda$ changes no pixel.
A dollhouse filmed with a 3\,cm baseline looks like a house filmed with a 3\,m one.
We call the ratio of camera motion to depth the scene's scale.
Structure-from-motion (SfM) poses share this ambiguity, and their units vary across scenes by orders of magnitude.

\zqbx{Explicit control of scale.}
Anchors let the user fix how far the camera moves relative to the scene.
With one input image, a requested camera step of one unit could be a small shift or a walk across the room, and without anchors the model must guess which.
They also let the user combine views captured or reconstructed independently, possibly of different scenes, without a visible jump.
Each such view has its own arbitrary units, and anchors on each view express them all in one scale.

\zqbx{Normalization and scale augmentation.}
To keep inputs well conditioned, we recenter each training sequence and scale it so that its 90th-percentile disparity is 1, which puts near depths at $O(1)$.
All scenes then have about the same scale, so an anchor's depth would be nearly the same in every scene and tell the model little.
We therefore rescale each scene at random,
\begin{equation}
\mathbf{c}_i \leftarrow \lambda\,\mathbf{c}_i,
\quad
z \leftarrow \lambda\,z,
\qquad
\log_2 \lambda \sim \mathcal{U}(-3, 3).
\label{eq:supp-scale-aug}
\end{equation}
The pixels do not change, so the anchors become the only signal of how far the cameras move relative to the scene.
We sample $\lambda$ log-uniformly so that halving and doubling the scene are equally likely.
After normalization, the median depth still varies by about $3\times$ across training scenes (10th to 90th percentile); the $64\times$ range of $\lambda$ is much wider, so this residual variation cannot reveal the scale.

\zqbx{Anchors.}
An anchor is a triple $(u, v, z)$: a pixel on one view and its z-depth in that view's camera frame.
During training the depth comes from SfM bundle adjustment, which solves for camera poses and keypoint depths jointly, so $z$ and the camera centers share units.
We store the keypoint depths in the view's depth map, and every geometric transform, including the normalization and augmentation above, scales it with the cameras, so anchors stay in camera units.
We draw anchors last, from the views the model sees.

\zqbx{Filtering by uncertainty.}
Our internal SfM pipeline reports a variance for the inverse depth of each keypoint.
A wrong anchor misstates the scale of the whole scene, so we keep only keypoints whose inverse-depth variance is at most $10^{-2}$, and a video with fewer than 32 such keypoints carries no anchors.
We also discard depths outside $(10^{-3}, 10^{3})$.

\zqbx{Farthest-point sampling.}
On each view with anchors, we select them by farthest-point sampling in image space.
The most confident keypoints cluster on a few textured objects, such as a sign or a patterned wall, so the top $k$ by confidence would be near-duplicates in one region.
From up to 2048 valid pixels, we start at a random pixel and repeatedly add the pixel farthest from those already chosen, up to 16 anchors.
We then keep a prefix of uniformly random length between 1 and 16.
Because the selection is greedy, every prefix is itself well spread, and training on 1 to 16 anchors per view lets inference supply any number up to 16.

\zqbx{Tokens.}
Each anchor is a separate token, not part of a patch, with the position and ray frame of pixel $(u, v)$ and an embedding of $\log z$ (\cref{zqrkl}); attention then relates its depth to the ray along which it was measured.
Under \cref{eq:supp-scale-aug}, $\log z$ shifts by $\log \lambda$, which is uniform, so the augmentation reaches the network as an additive offset over a fixed range.
The anchors form one block between the text and the first view, so every view attends to them and the text does not.

\zqbx{Inference.}
Anchors can come from any source.
For a single input image, we predict metric depth and intrinsics with MoGe-2~\cite{zqrps} and GeoCalib~\cite{zqrpi}, express the requested cameras in the units of this depth, normalize both as in training, and sample 16 anchors on the input view with the training sampler.
Anchors matter most with one input view.
With several, each view can carry its own, but parallax among the inputs already fixes the scale (\cref{zqrnb}).

\subsection{Rollouts}
\label{zqrlg}

Given a set of target views, \method can generate them in any order and condition each on any subset of the inputs and the previously generated views.
A \emph{rollout strategy} fixes the order of generation and the context of each view.

\begin{table}[t]
\caption{\textbf{Impact of rollout order.} We compare sequential and bit-reversal order with every prior view in context. One input view and a 360\textdegree{} orbit that ends at the input camera, on the five outdoor Mip-NeRF~360 scenes; rotation and translation error are from VGGT-$\Omega$ poses of all generated views. Gap is the mean Q-SiT of the first quarter of the orbit minus that of the last quarter, floored at zero. Bit reversal is unaffected by the number of views; sequential order degrades along the path.}
\label{zqrob}
\centering
\footnotesize
\adjustbox{max width=\linewidth}{
\setlength{\tabcolsep}{3pt}
\begin{tabular}{cl||cccc}
\toprule
Views & Order & Rot.$\downarrow$ & Trans.$\downarrow$ & Q-SiT$\uparrow$ & Gap$\downarrow$ \\ \hline
\multirow{2}{*}{64} & Sequential & .578 & .00279 & .879 & .0431 \\
 & Bit reversal & \zqcm.395 & \zqcm.00160 & \zqcm.976 & \zqcm.000 \\
\hline
\multirow{2}{*}{128} & Sequential & 1.14 & .00504 & .657 & .350 \\
 & Bit reversal & \zqcm.389 & \zqcm.00160 & \zqcm.975 & \zqcm.00208 \\
\bottomrule
\end{tabular}
}
\end{table}

\zqbx{Rollout order.}
A \emph{sequential} rollout generates the views in their temporal order, as video models do, and each view attends to the views generated before it.
Novel view synthesis, however, typically generates a set of views with no such order.
A \emph{bit-reversal} rollout generates them from coarse to fine, in the order of the bit-reversal permutation; \eg, the order for eight views is 0, 4, 2, 6, 1, 5, 3, 7.
The first views are far apart and fix the content of the scene, and each later view lies between two views that already exist, so it interpolates rather than extrapolates.
We can combine this order with the hierarchical rollout below.

\zqbx{Impact of rollout order.} 
We compare the two orders on orbits of 64 and 128 views around the central object of each outdoor Mip-NeRF 360 scene, generated from one input image, and report camera following, visual quality under Q-SiT~\cite{zqrrk}, and visual drift (\cref{zqrob}).
Bit-reversal order is better on every metric at both lengths.
Its visual quality does not drift along the orbit; sequential order loses visual quality toward the end, more so with 128 views.

\begin{table}[t]
\caption{\textbf{Impact of rollout context.} We compare three contexts on orbits longer than the 128 views \method is trained on, all in bit-reversal order: every prior view, the 64 most recently generated views, and 64 keyframes. One input view and a 360\textdegree{} orbit that ends at the input camera, on the five outdoor Mip-NeRF~360 scenes; rotation and translation error are from VGGT-$\Omega$ poses of all generated views. Ctx.\ is the mean number of views a generated view attends to, Commits the number of views committed to the KV cache per generated view, and s/view the time per view.}
\label{zqroa}
\centering
\footnotesize
\adjustbox{max width=\linewidth}{
\setlength{\tabcolsep}{3pt}
\begin{tabular}{cl||ccc|ccc}
\toprule
Views & Context & Rot.$\downarrow$ & Trans.$\downarrow$ & Q-SiT$\uparrow$ & Ctx. & Commits & s/view \\ \hline
\multirow{3}{*}{256} & Full context & .483 & .00202 & \zqcm.973 & 128 & 1.00 & .886 \\
 & Sliding window & \zqcm.408 & \zqcm.00166 & \zqcn.962 & 56.9 & 48.0 & 1.86 \\
 & Hierarchical & \zqcn.417 & \zqcn.00168 & \zqcm.973 & 57.6 & 1.00 & .514 \\
\hline
\multirow{3}{*}{512} & Full context & 3.13 & .0102 & .808 & 256 & 1.00 & 1.46 \\
 & Sliding window & \zqcn.437 & \zqcn.00184 & \zqcn.907 & 60.9 & 56.0 & 2.07 \\
 & Hierarchical & \zqcm.416 & \zqcm.00166 & \zqcm.971 & 63.6 & 1.00 & .567 \\
\hline
\multirow{3}{*}{1024} & Full context & 69.2 & .166 & .718 & 512 & 1.00 & 2.60 \\
 & Sliding window & \zqcn.493 & \zqcn.00220 & \zqcn.771 & 63.0 & 60.0 & 2.17 \\
 & Hierarchical & \zqcm.463 & \zqcm.00191 & \zqcm.970 & 69.6 & 1.00 & .580 \\
\bottomrule
\end{tabular}
}
\end{table}

\zqbx{Rollout context.}
Memory and the cost of generation decide which of three context strategies to use.

\vspace{4pt}
\noindent \textbf{\textit{Full context.}}
The simplest context caches every prior view, so no view is forgotten and each is written once.
The cache and attention grow with the rollout, and a rollout of more than 128 views exceeds the training sequences.

\vspace{4pt}
\noindent \textbf{\textit{Sliding window.}}
A sliding window (\cref{zqrjo}) bounds the context and suits the sequential order, since the views nearest to the current one are the most recent ones.
Evicting a view invalidates the remaining views' cached keys and values, which we computed with it in context, and recomputing them makes inference much slower.

\vspace{4pt}
\noindent \textbf{\textit{Hierarchical rollout.}}
A hierarchical rollout first generates keyframes spread evenly over the path, and then the views of each segment between two consecutive keyframes.
Each view attends to the input views, all keyframes, and the prior views of its own segment.
Since segments do not attend to each other, they can be generated in any order or in parallel, and one segment can be regenerated without the others.
The context of a view is chosen by its position on the path, not by recency, so every view is bracketed by keyframes on both sides, and its context grows more slowly than the rollout.
The keyframes form a prefix of the cache that is never evicted, so each view is written once, as with full context.

\zqbx{Impact of rollout context. }
We compare the three context strategies on orbits of 256 to 1024 views in \cref{zqroa}, all in bit-reversal order. 
Since our model was only trained with a maximum context length of 128 views, all these settings extend well beyond the model's training.
Full context deteriorates quickly: its rotation error rises from .483\textdegree{} at 256 views to 3.13\textdegree{} at 512, and at 1024 views it no longer follows the cameras.
Its time per view also grows with the rollout, so the cost of a rollout is quadratic in its length.
A sliding window keeps the cameras accurate, but its image quality drops as the orbit grows (Q-SiT .962 at 256 views and .771 at 1024).
Furthermore, as the window slides, the KV cache is continuously invalidated resulting in many more commits and slowing down inference. 
The hierarchical rollout keeps both at every length, with a Q-SiT of .970 to .973, at the lowest cost per view.
\Cref{zqroc} varies the size of the context at 1024 views: a window of 64 views improves on one of 32 at twice the cost, whereas 32 keyframes do as well as 64.

\begin{table}[t]
\caption{\textbf{Window and keyframe count.} Sliding windows of 32 and 64 views and hierarchical rollouts with 32 and 64 keyframes on 1024-view orbits, as in \cref{zqroa}. A larger window helps but costs twice as much; the number of keyframes matters little.}
\label{zqroc}
\centering
\footnotesize
\adjustbox{max width=\linewidth}{
\setlength{\tabcolsep}{3pt}
\begin{tabular}{l||ccc|ccc}
\toprule
Context & Rot.$\downarrow$ & Trans.$\downarrow$ & Q-SiT$\uparrow$ & Ctx. & Commits & s/view \\ \hline
Sliding window, 32 & .597 & .00256 & \zqco.677 & 32.5 & 31.0 & .992 \\
Sliding window, 64 & \zqco.493 & \zqco.00220 & \zqcn.771 & 63.0 & 60.0 & 2.17 \\
Hierarchical, 32 & \zqcn.477 & \zqcm.00190 & \zqcm.970 & 47.5 & 1.00 & .472 \\
Hierarchical, 64 & \zqcm.463 & \zqcn.00191 & \zqcm.970 & 69.6 & 1.00 & .580 \\
\bottomrule
\end{tabular}
}
\end{table}

\zqbx{Interactive generation.}
Hierarchical and bit-reversal rollouts need all views in advance, so they do not suit interactive settings, in which future views are unknown.
A long interactive rollout can instead use a sliding window or a context chosen by covisibility or spatial proximity.

\clearpage
\providecommand{\zqd}{3}

\section{Training}
\label{zqrmc}
\subsection{Training objective}
\label{zqrjt}

We train \method with rectified flow and teacher forcing (\cref{zqrjx}); \cref{zqrne} collects the settings.

\newcommand{\zqcl}[1]{%
\begin{table}[#1]
\caption{\textbf{Training settings.} We list the settings of \zqby{} and, under Phases, the training phases in which each holds.
The crop side (\cref{zqrjs}) is relative to the largest crop of the target aspect ratio that fits the frame.}
\label{zqrne}
\centering
\small
\setlength{\tabcolsep}{4pt}
\begin{tabular}{@{}clll@{}}
\toprule
 & Setting & Value & Phases \\
\midrule
\multirow{4}{*}{\rotatebox[origin=c]{90}{\scriptsize\textit{Objective}}} & Prediction target        & clean latent & all \\
 & Loss                     & velocity MSE, $t_{\min} = .05$ & all \\
 & Timestep distribution    & logit-normal, shift $\mu(n)$ & all \\
 & Probability of $t = 1$   & .1 & 1--\zqd \\
\midrule
\multirow{3}{*}{\rotatebox[origin=c]{90}{\scriptsize\textit{Dropout}}} & Caption                  & .1 & all \\
 & Cameras                  & .1 & all \\
 & Scale anchors            & .3 & 2--\zqd \\
\midrule
\multirow{4}{*}{\rotatebox[origin=c]{90}{\scriptsize\textit{Anchors}}} & Anchors per view         & 1--16 & 2--\zqd \\
 & Views with anchors       & 1 & 2 \\
 & & 1--16 & \zqd \\
 & Scene rescaling          & $\log_2 \lambda \sim \mathcal{U}(-3, 3)$ & 2--\zqd \\
\midrule
\multirow{2}{*}{\rotatebox[origin=c]{90}{\scriptsize\textit{Views}}} & Keyframes before fill    & 2--8 & 1--\zqd \\
 & Crop side                & .8--1.0 & 1--2 \\
\bottomrule
\end{tabular}
\end{table}}
\zqcl{b}

\zqbx{Training sequences.}
A training sequence consists of a caption and $V$ \emph{views}, which are images with a camera pose and a timestamp.
The caption and optional scale anchors are inputs, and the views are the output blocks $\vb_1, \ldots, \vb_V$ of \cref{eq:factorization}.
We train in the latent space of the frozen VAE (\cref{zqrlj}), in which an $H{\times}W$ view has $n = HW/256$ tokens with $d_z = 128$ channels.
We write $\vx_i \in \mathbb{R}^{n_i \times d_z}$ for the clean latent of view~$i$.
Each image token carries the camera pose, the timestamp, and the pixel position of its view, which enter through attention, not through separate camera tokens.

Training proceeds in phases that raise the number of views and the resolution, from single images at $256{\times}256$ in phase~0 to up to 128 views at up to $720{\times}1280$ in phase~\zqd{} (\cref{zqrju}).
From phase~1 on, we pack sequences with different numbers of views, and in phase~\zqd{} also with different resolutions, into fixed-length packs (\cref{zqrlm}); phase~0 trains on batches of single images.
A setting holds for all phases unless noted.

\zqbx{Rectified flow matching.}
As in \cref{zqrjx}, each view is noised independently along a straight path,
\begin{equation}
    \vz_i = (1 - t_i)\,\vx_i + t_i\,\veps_i,
    \qquad \veps_i \sim \mathcal{N}(\mathbf{0}, \mathbf{I}),
    \label{eq:appendix_path}
\end{equation}
so $t_i = 0$ is clean data and $t_i = 1$ is pure noise.
The network predicts the clean block $\hat{\vx}_i = f_\theta(\vz_i, t_i, \vb_{1:i-1})$, where the context $\vb_{1:i-1}$ includes the inputs.
This prediction corresponds to the velocity $\hat{\vv}_i = (\vz_i - \hat{\vx}_i)/t_i$, and with the target velocity $\vv_i = \veps_i - \vx_i$ we have $\hat{\vv}_i - \vv_i = (\vx_i - \hat{\vx}_i)/t_i$.
We minimize the velocity MSE,
\begin{equation}
    \mathcal{L} = \frac{1}{\lvert\mathcal{F}\rvert}
    \sum_{i \in \mathcal{F}}
    \frac{\lVert \vx_i - \hat{\vx}_i \rVert_F^2}
         {n_i d_z \, \max(t_i, t_{\min})^2},
    \label{eq:appendix_loss}
\end{equation}
where $t_{\min} = .05$ and $\mathcal{F}$ is the set of noisy views of all sequences in one pack (\cref{zqrlm}).
Averaging over the tokens of a view first weights every view equally, regardless of resolution.
We use no auxiliary losses.

\zqbx{Timestep sampling.}
As in SD3~\cite{zqrcf}, we draw timesteps from a logit-normal distribution whose shift grows with resolution, since larger views retain more signal at a given noise level.
Timesteps are drawn independently per view,
\begin{equation}
    t_i = \operatorname{sigmoid}\bigl(\mu(n_i) + s_i\bigr),
    \qquad s_i \sim \mathcal{N}(0, 1),
    \label{eq:appendix_timestep}
\end{equation}
with $\mu(n) = 1.1 + \tfrac{1}{2} \ln (n / 256)$ for a view of $n$ tokens, i.e., $\mu = 1.10$ at $256{\times}256$, $1.79$ at $512{\times}512$, and $2.42$ at $720{\times}1280$.
When a sequence mixes resolutions (phase~\zqd), each view uses the shift of its own resolution.

We also set $t_i = 1$ with probability~.1, which lowers the validation loss at $t = 1$ and improves generation (\cref{zqrna}).
Otherwise the pure noise $\vz_1$ from which every view starts at inference would go unsupervised, since the logit-normal distribution almost never reaches this endpoint~\cite{zqrha}.

\begin{figure}[t]
\centering
\begin{prebuilt}{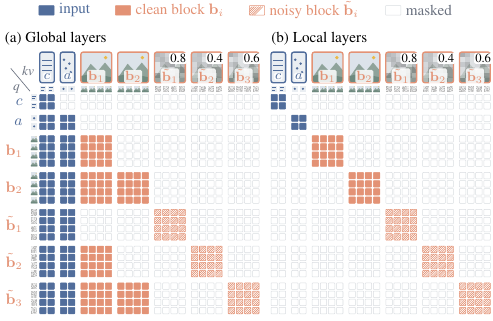}\end{prebuilt}%
\begingroup\phantomsubcaption\label{zqrcm}\phantomsubcaption\label{zqrcn}\endgroup
\caption{\textbf{Attention masks in training.}
We show the masks for a caption $c$, scale anchors $a$, and three views. Rows are queries; columns are keys.
Numbers give the noise level of each noisy copy.}
\label{zqrcl}
\end{figure}

\zqbx{Teacher forcing.}
We train with teacher forcing on a double sequence (\cref{zqrcv}), as in ACDiT~\cite{zqrff}.
We lay out a sequence with $V$ views as the caption tokens, the scale-anchor tokens, the clean copies $\vb_1, \ldots, \vb_{V-1}$, and the noisy copies $\tilde{\vb}_1, \ldots, \tilde{\vb}_V$, $2V - 1$ view copies in all.
The clean copy of the last view is omitted, since no block attends to it.
In global layers (\cref{zqrcl}), the noisy copy $\tilde{\vb}_i$ attends to the inputs, to the clean copies $\vb_{1:i-1}$, and to itself, but neither to $\vb_i$ nor to any other noisy copy.
The clean copy $\vb_i$ attends to the inputs and to $\vb_{1:i}$, as in block-causal inference (\cref{zqrcu}).
In local layers, every input and every view copy attends only to itself.
All $V$ views are outputs and receive a loss, including the keyframes and other conditioning views at the start of a sequence (\cref{zqrcq}).
One sequence thus trains \method both to generate such views and to condition on them.

\subsection{Sequence layouts}
\label{zqrlh}

Within a training phase, every step of \method runs through one compiled graph of the forward and backward pass, whatever sequences it holds.
A single step can contain text-to-image samples, sparse sets of views, and long video-like sequences, with different numbers of views and different resolutions (\cref{zqrjq}).
\texttt{torch.compile}~\cite{zqrh} specializes the graph to the tensor shapes and control flow it observes and recompiles whenever either changes.

A step keeps the same graph as long as it has the same form: a fixed-length sequence of token vectors, an attention pattern stored as a fixed-size tensor of query and key ranges, and the same operations on every token.
We keep the network of \cref{zqrkn} generic and move what differs between sequences into its inputs.
Layouts, packing, and per-token flags bring every step into this form.
\Cref{zqrlm} covers the kernels and other optimizations that make this graph fast.

\zqbx{Layouts.}
A layout describes a sequence as an ordered list of blocks (\cref{zqrjx}): the caption, the scale anchors, and each view.
For each block it records the shape (e.g., the token grid of a view), the place in the autoregressive order, and the role: input, clean output, or noisy output.
The two output roles realize the double sequence of teacher forcing (\cref{zqrjt}).
A layout contains no tensors.
Each task has its own layout; text-to-image is a text block, then one noisy view.

\zqbx{Masks from layouts.}
The attention pattern follows from the layout by two rules.
Each token attends to its own block and, in global layers, to every non-noisy block earlier in the autoregressive order.
A teacher-forcing layout gives the teacher-forcing mask. A layout whose earlier blocks are all clean gives the block-causal mask used at inference (\cref{zqrcu}).
A new kind of sequence needs only a new layout.

The network receives each mask as a list of pairs, each pairing a range of queries with the range of keys they attend to, padded to a fixed length.
A dense matrix over all the tokens of a training step would be far too large.
Because the list is an ordinary tensor, a different mask is different data.

\zqbx{Packing.}
We concatenate the tokens of all sequences in a training step into one flat sequence, which we call a \emph{pack}, and pad it to a fixed number of tokens; the network has no batch dimension.
The mask keeps the sequences apart: no pair in the list connects tokens of two sequences.
Sequences with different numbers of views and different resolutions can then share a pack, and the tensors that enter the network have the same shapes at every step.

\begin{figure}[t]
\input{t034.tex}
\newcommand{\zqba}[2]{\par\vspace{5pt}\noindent{\footnotesize #1\enspace{\color{zqdk}#2}}\par\vspace{2pt}}
\zqba{\textbf{Token flags.}}{One integer per token, one bit per operation.}
\begin{lstlisting}[style=pytorch]
class Flags(IntFlag):
    MODULATION  = 0b0001
    ROPE        = 0b0010
    CAMERA      = 0b0100
    NULL_CAMERA = 0b1000
\end{lstlisting}
\zqba{\textbf{(a) Branch.}}{The compiled graph depends on the data.}
\begin{lstlisting}[style=pytorch]
def rope(queries, angles, flags):
    cos, sin = angles.cos(), angles.sin()
    if flags & Flags.ROPE:  # branch on tensor data
        return rotate(queries, cos, sin)
    return queries
\end{lstlisting}
\zqba{\textbf{(b) Branchless, with flags (ours).}}{One compiled graph serves every token.}
\begin{lstlisting}[style=pytorch]
def rope(queries, angles, flags):
    has_rope = (flags & Flags.ROPE) > 0
    # flag unset: cos = 1, sin = 0 (identity)
    cos = torch.where(has_rope, angles.cos(), 1.0)
    sin = torch.where(has_rope, angles.sin(), 0.0)
    return rotate(queries, cos, sin)
\end{lstlisting}
\caption{\textbf{Branchless evaluation.}
We show the RoPE function in PyTorch-like pseudocode, with one row of \texttt{queries} and \texttt{angles} per token.
(a) skips the rotation for tokens without the flag; (b) rotates them by an angle of zero.}
\label{zqrdi}
\end{figure}

\newcommand{\zqck}{%
\begin{table}[t]
\caption{\textbf{Token flags.} Operations that take effect per kind of token. A dash marks an operation that runs with neutral parameters.}
\label{zqrnf}
\centering
\small
\begin{tabular}{@{}lccc@{}}
\toprule
Token & Modulation & RoPE & \zql \\
\midrule
Text & -- & -- & -- \\
Scale anchor & -- & \checkmark & \checkmark \\
View & \checkmark & \checkmark & \checkmark \\
View without camera & \checkmark & \checkmark & reflection $S$ \\
\bottomrule
\end{tabular}
\end{table}}
\zqck

\zqbx{Branchless evaluation.}
Different kinds of tokens need different operations (\cref{zqrnf}).
For example, text tokens have no 2D pixel position, so 2D RoPE should not apply.
One could branch on the kind of token (\cref{zqrdi}a), but the control flow and the tensor shapes would then depend on the mix of tokens in each pack, and \texttt{torch.compile} recompiles whenever either changes~\cite{zqrh}.
We instead use \emph{branchless evaluation}, in which every token runs the same operations and a select (\texttt{where}) on the data chooses the result.
This practice is common in traced code such as JAX~\cite{zqrv,zqrfp} and lets a single compiled graph serve any mix of tokens.

We implement branchless evaluation with per-token \emph{flags}.
Each token carries an integer with one bit per operation, and each operation uses the token's own parameters if its bit is set and neutral parameters otherwise.
Because we select parameters rather than results, each operation runs only once.
For example, RoPE uses a zero angle for tokens whose flag is unset (\cref{zqrdi}b), the modulation by the noise level uses $\bm{\gamma} = \mathbf{1}$, $\bm{\beta} = \mathbf{0}$, and $\bm{\alpha} = \mathbf{1}$ (\cref{eq:supp-layer}), and \zql uses the identity in place of the camera matrix.
A fourth flag marks views without a camera, for which \zql multiplies the keys by the reflection $S$ (\cref{zqrlk}); unposed training data and camera guidance both use it.
A new operation or kind of token needs new flags but no change to the network.

\zqbx{Compilation.}
We compile the training step once and reuse it for every step of a training phase.
All GPUs then execute the same operations in the same order regardless of which sequences they hold, so their communication calls in distributed training always match.
At inference, we likewise pad the caption, the scale anchors, and views below the largest served resolution to fixed sizes, preallocate the key-value cache, and compile one graph per target resolution.
The network then never processes padding tokens in the view it generates, and a rollout runs without recompilation.

\subsection{Data and curriculum}
\label{zqrjq}

We organize the training mixture as a set of \emph{lanes}, because its sources differ in what they show and which tasks they can pose.
Thanks to sequence packing, \method learns jointly from captioned images, panoramas, posed videos, and multi-view captures.
Each lane combines one data source, one lane type (a rule for selecting and ordering views, described below), and one number of views.
Every training sequence is drawn from a lane chosen at random, and the lane probabilities change over the curriculum.

\zqbx{Data sources.}\label{zqrjv}
We group the sources into seven families.
\emph{Images} are captioned still images, used for text-to-image generation.
\emph{Panoramas} are captioned $360^\circ$ panoramas, which we render on the fly into cubemaps and perspective views with known relative rotation.
\emph{Internet video} shows dynamic scenes with estimated camera poses and per-frame timestamps; most clips are posed for a subset of frames (\emph{sparsely posed}), some for all frames at a fixed frame rate (\emph{densely posed}), and a few come from static cameras.
\emph{Static-time scene captures} show static scenes, sparsely or densely posed, including DL3DV~\cite{zqrhg}.
\emph{$360^\circ$ videos} provide gravity-leveled perspective crops.
\emph{Synthetic renders} show static and dynamic scenes with exact cameras.
\emph{Multi-camera and frozen-scene captures} show a scene from many viewpoints: camera rigs at one instant, multi-camera recordings of dynamic scenes over time, and frozen-scene videos, in which the scene holds still while the camera moves.

\zqbx{Captions.}
All captions come from open-source vision-language models and follow our own structured format.
For videos and multi-view captures, we produce captions hierarchically for windows of increasing length, and a training sequence uses the caption that best matches its views.

\begin{figure}[t]
\centering
\input{t003.tex}%
\begin{prebuilt}{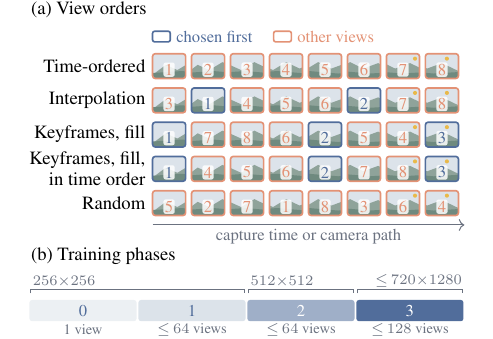}\end{prebuilt}%
\begingroup\phantomsubcaption\label{zqrcq}\phantomsubcaption\label{zqrcp}\endgroup
\caption{\textbf{View orders and training phases.} (a) The five orders of
view-generation lanes for eight views of one scene. Numbers give the position
of each view in the sequence.
Interpolation starts with randomly chosen views; both keyframe orders start with keyframes of minimal mutual overlap.
The fill views follow greedily by overlap, and \emph{Keyframes, fill, in time order} sorts both groups by time.
(b) Bar widths are not to scale.}
\label{zqrco}
\end{figure}
\begin{figure}[t]
\centering
\begin{prebuilt}{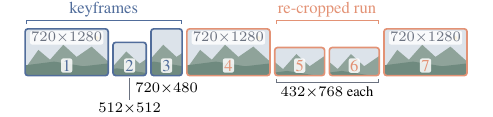}\end{prebuilt}
\caption{\textbf{Variable resolution in phase~\zqd.} We draw one training sequence of seven views to scale, with shapes given as height by width.
We first bring all views to a base shape, here $720{\times}1280$.
We then re-crop each leading keyframe independently with probability .5, and with probability .7 one contiguous run of the remaining views to a common shape.
Re-crop shapes come from a pool of 18, and re-crops never upsample.}
\label{zqrcr}
\end{figure}

\zqbx{Data lanes.}\label{zqrjs}
The type of a lane fixes which views of its source \method sees and in which order.
The order matters because \method generates views autoregressively.
\emph{Image} lanes show one captioned image, and \emph{panorama} lanes show eight perspective views of one panorama.
All other lanes, the \emph{view-generation} lanes, show several views of one scene in one of the five orders of \cref{zqrcq}; in \emph{dense} lanes, the fill is a window of regularly spaced video frames.
We split each data source among the lanes that suit its content.
In phases 1 and 2, we crop the views of posed sources at random and independently per view (\cref{zqrne}); phase~\zqd{} crops as in \cref{zqrcr}.

\zqbx{Covisibility sampling.}\label{zqrjp}
Our structure-from-motion pipeline outputs a covisibility matrix $C$ for each clip, where $C_{ij} \in [0, 1]$ measures how much frames $i$ and $j$ overlap.
We symmetrize it by taking the elementwise maximum, $\bar{C} = \max(C, C^\top)$.
We then build a graph on the frames of the clip, with an edge between frames $i$ and $j$ when they overlap, but by at most half: $0 < \bar{C}_{ij} \le 0.5$.
In the view-generation lanes, we sample the $V$ views as a simple path in this graph, found by randomized depth-first search from a random frame.
For the dense lanes and the keyframe orders of \cref{zqrcq}, we instead pick keyframes by farthest-point sampling: starting from a random frame, we repeatedly add the frame least covisible with the keyframes $\mathcal{K}$ chosen so far, $\arg\min_{j \notin \mathcal{K}} \max_{i \in \mathcal{K}} \bar{C}_{ij}$.

\zqbx{Curriculum.}\label{zqrju}
As is common for video diffusion models~\cite{zqrit,zqrpj}, \method spends most of its training steps at low resolution, where steps are cheap, and raises the resolution and the number of views over four phases (\cref{zqrcp}).
Each phase starts from a checkpoint of the previous one.
Phase~0 trains \method from scratch as a text-to-image model at $256{\times}256$, with a single view per sequence.
Phase~1 adds multi-view generation at $256{\times}256$, with up to 64 views per sequence.
Phase~2 raises the resolution to $512{\times}512$ and adds scale anchors (\cref{zqrkm}).
Phase~\zqd{} raises the number of views to 128 and makes the resolution variable, up to $720{\times}1280$ and also within one sequence (\cref{zqrcr}).
It also switches to centered RoPE, whose coordinates count from the center of a view rather than from its top-left corner, and keeps the lens model of the cameras instead of undistorting views to pinhole images; inference must match both.

\zqbx{\zqbz.}
\zqbz{} has the architecture of \zqby{} at a smaller size (\cref{zqrng}) and follows the same data and curriculum, with two exceptions: its rotary coordinates count from the top-left corner in all phases, and its cameras keep their lens model from late in phase~2 on.

\subsection{Hyperparameters}
\label{zqrjr}

\label{zqrnh}
\Cref{zqrng} lists the architectures of \zqby{} and \zqbz, and \cref{zqrne} the settings of the objective, the conditioning signals, and view selection.
All phases use AdamW~\cite{zqrhp} with $(\beta_1, \beta_2) = (.9, .95)$, weight decay .01 on all parameters except biases and normalization weights, gradient clipping at a global norm of 1, and an exponential moving average of the weights.
The learning rate warms up at the start of each phase and is otherwise piecewise constant.
It drops from phase~0 to phase~1, drops again with a new warmup late in phase~2, and decays linearly to zero at the end of phase~\zqd.
We tuned the learning rate, attention logit scale, and initialization scale of each model in a sweep on a narrower model of the same depth (\cref{zqrkn}).

\subsection{Few-step distillation}
\label{zqrlb}

We distill \method into a few-step student with self-gradient forcing (SGF)~\cite{zqrsc}.
The teacher, critic, and student start from \method after phase~\zqd.
We change the reference implementation in four ways: a causal teacher and critic, a guided teacher, growing rollouts, and an adversarial loss.

\zqbx{Data.}
Training sequences have 64 views and come from the view-generation lanes of phase~\zqd.
The views that a lane selects first, such as keyframes, become \emph{conditioning views}: the student receives them as clean inputs and conditions on them and on the views it has already generated.

\zqbx{Training step.}
Each training step has two passes.
First, the student generates a sequence autoregressively, without gradients, with an eight-step consistency sampler~\cite{zqrmn}.
For each update we draw one exit step uniformly from 1 to 8 and share it among all views and sequences; after that many sampling steps, a view jumps to its clean estimate.
We record the generated latents and the noisy input of each exit jump.
Second, a parallel replay pass recomputes the student's forward pass over the recorded sequence and takes a distribution-matching distillation (DMD)~\cite{zqrqu} step.
Gradients flow through the recomputed keys and values of the context but not into the recorded latents.
The student thus trains on its own rollouts without backpropagating through sequential generation.

\zqbx{Causal teacher and critic.}
The teacher and the critic are block-causal like the student and score its views conditioned on its generated history, as at inference.

\zqbx{Guidance distillation.}
The teacher applies classifier-free guidance with scale 2.5 to the caption and cameras, so the student learns the guided distribution and needs no guidance.

\zqbx{Length schedule.}
We cap the number of generated views per sequence at 16 and raise the cap to 32, 48, and 64 at regular intervals.
Conditioning views are always kept, and a sequence has at most 64 views in total.

\zqbx{Adversarial loss.}
We add a logistic adversarial loss to the DMD loss of the student, $\mathcal{L}_{G} = \mathcal{L}_{\mathrm{DMD}} + \lambda_{\mathrm{adv}}\,\mathcal{L}_{\mathrm{adv}}$ with $\lambda_{\mathrm{adv}} = .003$.
Its discriminator is a head on the critic.
The head reads the features of the critic after its 12th, 16th, and 20th layers and averages each over the tokens of all generated views of a sequence.
We normalize each averaged vector with a LayerNorm without learnable parameters, concatenate the three vectors, and map the result to one real/fake logit per sequence with a zero-initialized linear layer.
The discriminator distinguishes real training sequences from student rollouts under the same conditioning and noise levels; for real sequences, the critic is conditioned on the real views instead of the generated history.
The student uses the non-saturating logistic generator objective.
Discriminator gradients update the head and the critic, whose loss is its denoising loss plus .01 times the discriminator loss.
Conditioning views are excluded from the DMD loss and from the pooling of the head but remain context for both objectives.

\zqbx{Optimization.}
Every training step updates the critic, and every fifth step also updates the student.
The learning rates are constant: $2\times10^{-6}$ for the student, $4\times10^{-7}$ for the critic, and $10^{-4}$ for the adversarial head.
We use Adam with $\beta_1 = 0$ and keep no moving average of the student weights.

\clearpage
\ifdefined\zqf\stepcounter{section}\fi
\twocolumn[{%
\captionsetup{type=table}\caption{\textbf{Optimizations, memory, and MFU per phase.}
T2I is text-to-image pretraining (phase~0), and the suffixes a and b mark the earlier and later parts of phases 1 and 2.
By default, we enable activation checkpointing only in phase~\zqd{} and all other optimizations in every phase.
Phases without Ulysses have no all-to-all exchange to overlap.}
\label{zqrnx}
\centering
\footnotesize
\begin{tabular}{@{}lcccccc@{}}
\toprule
Phase & T2I & 1a & 1b & 2a & 2b & \zqd \\
\midrule
Tokens per GPU                            & 12,800 & 24,320 & 20,736 & 20,736 & 20,736 & 38,400 \\

HSDP with Ulysses (GPUs per pack)         & -- & -- & 8 & 8 & 8 & 24 \\

MFU (\%)                             & 61 & 43 & 46 & 47 & 46 & 47 \\
Memory per GPU (GiB)                 & 91 & 147 & 139 & 136 & 136 & 145 \\
\bottomrule
\end{tabular}
\vspace{\baselineskip}
}]
\ifdefined\zqf\addtocounter{section}{-1}\fi
\section{Training efficiency}

\label{zqrlm}

We describe the optimizations that reduce the memory or the step time of training.
\Cref{zqrnx} lists the optimizations, the model FLOPs utilization (MFU)~\cite{zqrbr}, and the peak allocated memory per GPU of each phase.
We report MFU relative to the BF16 peak of a B200, also for MXFP8 matmuls, and exclude recomputed FLOPs.

\zqbx{HSDP with Ulysses.}
From phase~1b on, we split each pack across GPUs with Ulysses~\cite{zqrfo} along the sharding dimension of HSDP~\cite{zqrrr}.
The largest packs have $N_{\mathrm{tok}}=921{,}600$ tokens (\cref{zqrnx}), which do not fit on a single GPU.

\zqbx{SwiGLU recomputation.}
For the backward pass, a compiled BF16 graph retains three tensors of width $d_{\mathrm{ff}}$
in each SwiGLU (\cref{zqri}): the two halves of the input projection and their product.
As in xFormers and DeepSeek-V3~\cite{zqrgn,zqrbx}, we retain only the two halves and recompute the product in the backward pass.
This cuts the retained SwiGLU tensors from $6\,d_{\mathrm{ff}}$ to $4\,d_{\mathrm{ff}}$ bytes per token and layer, or from 3.375 to 2.25\,MiB per token across all layers.
With MXFP8 matmuls, the kernel that quantizes the product also computes it, so recomputation adds no measurable step time.

\zqbx{MXFP8 matmuls.}
We use MXFP8~\cite{zqrjg} for the matmuls with weights in each layer~\cite{zqrhz}, in the forward pass and for both gradients.
Attention stays in BF16.
We adapt a block-scaled GEMM from CUTLASS~\cite{zqroz} and fuse quantization with the SwiGLU product and across the two matmuls that each gradient feeds~\cite{zqrmq}.
The forward GEMMs of a layer of \method are $1.6\times$ to $1.8\times$ faster than cuBLAS in BF16, including the quantization of both operands.
In short test runs of phase~2b on 1024~GPUs, MXFP8 increases MFU from 35\% to 45\%.
MXFP8 also reduces memory because an input needed only for a weight gradient can be retained in 8 bits~\cite{zqrbx}.
In test runs of phase~2b, memory drops from 141 to 136\,GiB with SwiGLU recomputation enabled.
Their training loss remains at most .2\% above that of BF16.

\zqbx{Activation checkpointing.}
We recompute local layers in the backward pass~\cite{zqrbf,zqrgi} in phase~\zqd{} of \zqbz{} and during distillation (\cref{zqrlb}).
Local layers retain as much memory as global layers but account for only 12.6\% of the forward FLOPs of \method for 128 views at $720{\times}1280$ (counted as in \cref{zqri}), so recomputing them adds 4.2\% to the FLOPs of such a training step.
When we also evaluate the loss only on each GPU's own tokens, as phase~\zqd{} does, a pack fits on 24~GPUs instead of 48.
Halving the GPUs doubles the tokens and query heads per GPU and increases the phase~\zqd{} MFU in \cref{zqrnx} to 47\%.

\zqbx{Range-based attention.}
As in MagiAttention~\cite{zqrov}, our masks (\cref{zqrcl}) are lists of ranges, each pairing a range of queries with a range of keys.
FA4~\cite{zqrrh} instead takes lists of key tiles per query tile.
On B200 GPUs, MagiAttention converts ranges to these lists with a table of $4N_{\mathrm{tok}}(2R+1)$ bytes for $R$ ranges.
With one range per attended block, a caption and $V$ views give $R=V^2+2V$, so 128 views would need 114\,GiB.
We merge adjacent key ranges, which reduces this to $R=3V$ and 2.6\,GiB.
We extend the FA4 forward and backward kernels to read ranges directly, which removes the conversion, its memory, and its CPU synchronization.

\zqbx{Overlapping communication and computation.}
With parallel layers~\cite{zqrpl,zqrbr}, attention and SwiGLU read the same input, so SwiGLU depends on neither all-to-all exchange of a layer.
PaLM fuses their input projections into one matmul for roughly 15\% faster training.
For our compute-bound matmuls, we estimated the gain of this fusion at .2\% of a step.
We instead evaluate the joint projection as two matmuls and issue both exchanges without blocking, so the SwiGLU matmuls run during one exchange in each pass.
This overlap reduces step time by up to 5\%.

\clearpage
\section{Extended related work}
\label{zqrld}

\zqbx{3D reconstruction.}
Many 3D shapes can explain a single image.
Early methods resolved this ambiguity by assuming that objects were made of geometric primitives~\cite{zqrje} or belonged to a family of shapes learned from examples, as in morphable face models~\cite{zqrs}.
Later work learned shape priors over voxels and meshes~\cite{zqrqd,zqret,zqrez} or represented surfaces implicitly~\cite{zqrin,zqrhv,zqrbg}.
Generative shape models make the ambiguity explicit by sampling plausible completions of a partial observation~\cite{zqrrt,zqria}.

Image generation also provides priors for reconstruction.
A pretrained diffusion model can guide the optimization of a 3D object from a single image~\cite{zqrhu,zqrby,zqriz} or generate additional views for a feedforward reconstructor~\cite{zqrhi,zqrqn}.
We instead train \method to predict posed views and post-train it to estimate depth and 3D Gaussians (\cref{zqrka}).

\zqbw{Novel view synthesis.}
Early image-based rendering methods synthesized novel views by interpolating between captured images~\cite{zqrbe,zqrhs,zqrgr,zqrev}.
Another approach fits a representation to each scene, such as a feature volume~\cite{zqrmj}, a radiance field~\cite{zqrhx,zqro,zqrp}, or a set of Gaussians~\cite{zqrfz,zqrra,zqrgb}.
With dense coverage, the same surface is constrained by observations from several viewpoints. With sparse inputs, a target view may reveal surfaces that appear in none of the inputs.

Methods trained across scenes can learn priors for this setting.
Some predict a radiance field~\cite{zqrqz} or 3D Gaussians~\cite{zqrbd,zqrbl,zqrfu,zqrfn}, and others predict target images directly~\cite{zqrjh,zqrft,zqrmu,zqrrl}.
DVSM~\cite{zqrms} is particularly close to our architecture.
It shares weights between input encoding and target rendering and stores the input views in a key-value cache.
We also cache input views, but add each sampled view to the cache so that later predictions can condition on newly generated image content.

\zqbw{Unifying reconstruction and generation.}
One line of work incorporates generation into a reconstruction pipeline. Diffusion priors can guide per-scene optimization~\cite{zqrru,zqrji,zqrqg}, and CAT3D~\cite{zqrep} generates additional views before fitting a radiance field.
Feedforward approaches such as latentSplat~\cite{zqrqa} and MVSplat360~\cite{zqrbm} instead predict 3D features from the inputs, render them at the target camera, and use a generative decoder to synthesize the image.

Closer to our approach are methods that treat reconstruction as conditional generation.
The Generative Query Network~\cite{zqrce} samples a target view conditioned on a set of posed observations.
Viewset Diffusion~\cite{zqrmt} uses the same model to generate a scene unconditionally or reconstruct it given one or more clean views.
We share the idea that varying the observations lets one model address both tasks.
Viewset Diffusion uses a 3D representation inside its denoiser; we model the conditional distribution of posed images directly.

Matrix3D~\cite{zqrhq} extends conditional generation across modalities with one masked diffusion transformer for pose estimation, depth prediction, and novel view synthesis.
\method-3D puts images and depth maps in one autoregressive sequence, so it can generate views of an unobserved region and then predict their geometry (\cref{zqrka}).

Generative pretraining also provides a starting point for depth estimation. Marigold~\cite{zqrfx} adapts a pretrained image diffusion model to predict depth, and Modality Forcing~\cite{zqrcc} post-trains an image generator on sparse depth data for joint image and depth generation.
In our 5B ablation, adding view synthesis after text-to-image pretraining improves downstream depth estimation (\cref{zqrck}).

\zqbw{Autoregressive diffusion.}
\method builds on autoregressive models of images and video~\cite{zqrbh,zqrl,zqrgt,zqrrw,zqrb}.
Diffusion forcing~\cite{zqrbj} conditions each frame on noisy earlier frames, with a noise level drawn independently per frame, and ACDiT~\cite{zqrff} and block diffusion~\cite{zqrj} condition each block on clean earlier blocks.
\method adopts the latter scheme, known as teacher forcing~\cite{zqrqb,zqrfi}.

Other work distills a bidirectional model into a causal one~\cite{zqrqv,zqrfi,zqrbt,zqrhn,zqrrz}, usually with distribution matching~\cite{zqrqu}.
Self Forcing~\cite{zqrfi} trains the student on its own rollouts to close the gap between training and inference, and later work extends this to long videos~\cite{zqrbt,zqrhn,zqrsc}.
Causal Forcing~\cite{zqrrz} adds an autoregressive teacher to initialize the student but keeps the bidirectional teacher for the distillation itself.
Adversarial post-training replaces the teacher with an adversarial objective~\cite{zqrhc}.
We instead train \method autoregressively from scratch and distill it from a causal teacher with self-gradient forcing~\cite{zqrsc} (\cref{zqrlb}).
Closest to our approach are CausNVS~\cite{zqrgh}, which adds relative camera conditioning, a cached context, and arbitrary orders of query poses, and Kaleido~\cite{zqrhl}, which adds video pretraining.
We build on the same idea but train with teacher forcing, extend the sequences with text and depth, compare training methods and rollout orders (\cref{zqrjo}), and evaluate from sparse to dense inputs and over rollouts of thousands of frames (\cref{zqrdd}).

\zqbw{Camera conditioning.}
Camera-conditioned models often take a camera pose or a map of pixel rays in a chosen world frame, given as ray origins and directions~\cite{zqrep} or as Pl\"ucker coordinates~\cite{zqrml,zqrex}.
Such inputs depend on an arbitrary choice of world frame; the model must learn invariance to it from data.
A second family encodes cameras directly in attention.
CaPE~\cite{zqrgg} and GTA~\cite{zqrib} encode the camera extrinsics, and PRoPE~\cite{zqrgv} also encodes the intrinsics of each pinhole camera.
These encodings act per view, so they say nothing about the geometric relationship between patches of the same image.
Ray-based encodings close this gap by capturing geometric relationships between patches both within and across views~\cite{zqrqi,zqrqm,zqrjb,zqrqx}.
Because they express each key in the camera of the query, keys and values must be re-encoded for each query view and cannot be cached across views.
Closest to our approach is UCPE~\cite{zqrro}, which combines relative ray geometry with absolute orientation cues to control pitch and roll.
\zql assigns a local frame to each patch ray and encodes the relative transform between ray frames.
This makes the encoding invariant to a common rigid change of world coordinates.
The same construction applies to pinhole and fisheye cameras through their pixel-to-ray maps.
We use a dedicated encoding for missing cameras, both when training on unposed images and when dropping cameras for classifier-free guidance~\cite{zqrfc}.

\zqbw{Dynamic scenes.}
Synthesizing a dynamic scene from new cameras at chosen times draws on two lines of work: reconstruction, which fits or predicts a time-varying 3D representation, and generation, which samples target views from a generative model.
Generative methods either use recovered geometry to guide synthesis at target cameras or condition generation on the cameras without explicit scene reconstruction.
We compare with 4D reconstruction, warping, and direct methods in \cref{zqrkg}.
4D reconstruction methods optimize~\cite{zqriy,zqrio,zqrqe,zqrpp,zqrgo} or predict~\cite{zqrgy,zqrqo,zqrhe} scene representations across time, but can struggle to recover unobserved content; views generated by a video model can help complete this content during reconstruction refinement~\cite{zqrsb}.
Warping methods~\cite{zqrqk,zqrrd,zqrjc,zqrfg,zqrbo,zqrqt,zqrqc,zqrhf,zqrgk} guide generation with target-view renderings or projected trajectories derived from recovered geometry, which makes them susceptible to errors in that geometry.
Direct methods~\cite{zqrpf,zqrn,zqrpg,zqrgc,zqrip,zqrgx} avoid dependence on explicitly reconstructed scene geometry but must infer scene structure implicitly from the video; InfCam~\cite{zqrgc} additionally uses depth-free homography warping to account for camera rotation.
Some generative models control camera and time separately~\cite{zqrpz,zqrqf,zqrpq,zqrfj}; CAT4D~\cite{zqrqf} also fits a 4D representation to the generated views.
\method, a direct method, encodes pose and time separately for each view, so one model handles static and dynamic scenes.

\zqbw{Interactive world models.}
Scene expansion methods grow a scene from an initial view and keep it persistent with explicit geometry~\cite{zqrrc,zqrre,zqrrb,zqrjc,zqrmh,zqrfk,zqrfm,zqrrp} or a memory of earlier views~\cite{zqrgw,zqrql,zqrrg,zqrja,zqrow,zqrqw,zqrox}.
Interactive video models generate frames in response to actions or camera commands~\cite{zqre,zqrpe,zqry,zqriq,zqrmr,zqreq,zqrer,zqrry,zqrfs,zqrfl,zqrsa,zqrrn,zqrhm}.
Since the actions arrive online, they generate frames in temporal order and in real time.
Errors can then accumulate over long rollouts~\cite{zqrhr}, which recent models counter by keeping a memory of earlier views~\cite{zqrql,zqrrg,zqrja} and by training on their own rollouts~\cite{zqrfi,zqrbt}.
As presented here, \method is not interactive: it generates views for camera poses given in advance, and we do not study real-time response to actions.
Knowing the path lets \method generate views in any order, which permits hierarchical rollouts that reduce drift (\cref{zqrdd}).
A sequential rollout, as interactive use requires, remains possible (\cref{zqrlg}).

\zqbw{Concurrent work.}
AVM~\cite{zqrrx} also generates a scene as a stream of posed views without an explicit 3D representation, in clips that follow the camera path and are each conditioned on a bounded set of retrieved views.
ViewNeXt~\cite{zqrrm} generates anchor views along a camera path before the views between them.
Both fine-tune a pretrained video diffusion model; we pretrain an autoregressive model from scratch.
\method generates views in any order and, after post-training, also predicts depth and 3D Gaussians.
UGG~\cite{zqrgd} denoises RGB, depth, and camera rays jointly over a fixed-length video.
\method is autoregressive, so its number of views is not fixed.
\method-3D outperforms UGG on depth estimation and depth-to-views generation (\cref{zqrla,zqrkz}).

\clearpage
\section{Reconstruction}
\label{zqrlr}
\begin{table*}[t]
\caption{\textbf{Reconstruction benchmark.} We follow standard practice~\cite{zqrfz,zqro,zqrbk} for dataset splits and SSO training resolution.}
\label{zqroi}
\centering
\footnotesize
\setlength{\tabcolsep}{3pt}%
\begin{tabularx}{\linewidth}{@{}>{\raggedright\arraybackslash\hsize=.6\hsize}X||c c >{\raggedright\arraybackslash\hsize=1.25\hsize}X c >{\raggedright\arraybackslash\hsize=1.15\hsize}X}
\toprule
Dataset & Scenes & Test views & Source images & Scoring size & SSO training resolution \\
\hline
Mip-NeRF 360 & 9 & 246 & released \texttt{images\_4} & 512$\times$768 & \texttt{images\_4} outdoor, \texttt{images\_2} indoor \\
DL3DV-140 & 140 & 6,187 & released \texttt{images\_2}, rectified & 540$\times$960 & 540$\times$960 \\
Tanks and Temples & 2 & 70 & as released by~\cite{zqrfz} (546$\times$979, 545$\times$980) & 540$\times$960 & as released by~\cite{zqrfz} \\
\bottomrule
\end{tabularx}
\end{table*}
This section details the datasets, protocol, and baselines of the reconstruction benchmark in \cref{zqrei} and reports additional results.
We normalize the cameras of each sample by recentering them on the mean pose of its input and test cameras and scaling them so that the 90th-percentile disparity of the input views, predicted by VGGT-$\Omega$ with the given cameras, is 1.
Methods that expect a different convention re-normalize these cameras with their own upstream procedure, without access to test pixels.

\subsection{Benchmark}
\zqbx{Datasets.}
Our benchmark combines standard evaluation datasets for dense and sparse reconstruction (\cref{zqroi}). Following related work~\cite{zqro,zqrfz,zqrbk}, we use all nine scenes of Mip-NeRF 360~\cite{zqro}, the \textit{train} and \textit{truck} scenes of Tanks and Temples~\cite{zqrgf}, and the 140 benchmark scenes of DL3DV-140~\cite{zqrhg}.
We use the released frames and COLMAP cameras of each dataset~\cite{zqrfz,zqrhg} and discard frames without a released camera. 
For Mip-NeRF 360, single scene optimization (SSO) methods train on the released \texttt{images\_2} frames for indoor scenes and \texttt{images\_4} frames for outdoor scenes, following common practice~\cite{zqro,zqrfz}.
For DL3DV-140, we rectify the released \texttt{images\_2} frames (1080$\times$1920 for 139 scenes, 540$\times$960 for one) onto the released pinhole cameras. 

\zqbx{Test views.}
We select every eighth frame of a capture in file-name order, starting from the first, as a test view.
A method receives the camera of each test view, never its pixels, and the caption and scene scale come from the input views alone.

\zqbx{Input views.}
Let $\mathcal{C}$ be the set of candidates for input views (\cref{zqrke}) and $C_{ij}$ the covisibility of candidates $i$ and $j$, the fraction of $i$ visible in $j$.
We define the overlap of two candidates as their covisibility averaged over both directions, $O_{ij} = \tfrac{1}{2}(C_{ij} + C_{ji})$.
The first input $s_1$ is the candidate with the largest mean overlap with all candidates,
\begin{equation}
  s_1 = \operatorname*{arg\,max}_{k \in \mathcal{C}} \frac{1}{|\mathcal{C}|} \sum_{i \in \mathcal{C}} O_{ki}.
\end{equation}
Each remaining input is chosen given the previously selected inputs $\mathcal{S}_{t-1} = \{s_1, \dots, s_{t-1}\}$.
We define the coverage of a candidate $i$ by a set of views $\mathcal{S}$ as its highest overlap with any view in the set, $\max_{j \in \mathcal{S}} O_{ij}$.
A candidate is eligible only if its covisibility with at least one selected input is at least 20\% in both directions,
\begin{equation}
  \mathcal{E}(\mathcal{S}_{t-1}) = \bigl\{ k \in \mathcal{C} \setminus \mathcal{S}_{t-1} : \max_{j \in \mathcal{S}_{t-1}} \min(C_{kj}, C_{jk}) \ge .2 \bigr\}.
\end{equation}
The $t$-th input is the eligible candidate that maximizes the mean coverage of all candidates,
\begin{equation}
  s_t = \operatorname*{arg\,max}_{k \in \mathcal{E}(\mathcal{S}_{t-1})} \frac{1}{|\mathcal{C}|} \sum_{i \in \mathcal{C}} \max_{j \in \mathcal{S}_{t-1} \cup \{k\}} O_{ij}.
\end{equation}
Selection stops after 128 inputs or when no candidate is eligible.
Two Mip-NeRF 360 scenes have fewer than 128 candidates, \textit{stump} with 109 and \textit{treehill} with 123, so their 128-view sets contain every candidate.
In practice, we compute covisibility from the depth that VGGT-$\Omega$~\cite{zqrpx} predicts with the ground-truth cameras: we project points with confident depth of view $i$ into view $j$ and count a pixel as visible if it lands inside $j$, in front of its camera, and within 5\% of the inverse depth that $j$ predicts there.
A depth is confident if its confidence exceeds 1.05 in both views.
 
\subsection{Protocol}
\label{zqrlq}
\zqbx{Image sizes.}
We run each method at a size it supports: the size its checkpoint was trained at, or one that the authors' configurations, scripts, or documentation use.
Inputs follow the preprocessing of the official code releases, and SSO methods train at their own resolution (\cref{zqroi}).
SSO methods and the feedforward Gaussian splat predictors render each test view directly at the scoring size.
Every other method uses its supported output size closest to the scoring size, at or above it when one exists, so that scoring does not enlarge its output.
LagerNVS, FrameCrafter, RoGe, and, outside Mip-NeRF 360, GenRec and LaCT support no output that reaches the scoring size, so scoring enlarges their outputs.

\zqbx{Context sizes.}
Every method receives the same $N \in \{2,4,8\dots,128\}$ input views.
tttLRM and LagerNVS fit all of them in their context and always use all of them, like the methods listed in \cref{zqrke}.
\begin{table}[t]
\caption{\textbf{Context selection for FrameCrafter and GenRec.} We compare context rules on Mip-NeRF 360 and Tanks and Temples when a method receives more input views than it was trained on. $^\dagger$~marks each method's best rule, which we report in \cref{zqrei}.}
\label{zqroh}
\centering
\footnotesize
\setlength{\tabcolsep}{3pt}%
\adjustbox{max width=\linewidth}{%
\begin{tabular}{@{}l@{\hspace{3pt}}l||cc|cc|cc|cc}
\toprule
 & & \multicolumn{4}{c|}{Mip-NeRF 360 (9 scenes)} & \multicolumn{4}{c}{T\&T (2 scenes)} \\
 & & \multicolumn{2}{c|}{16 views} & \multicolumn{2}{c|}{32 views} & \multicolumn{2}{c|}{16 views} & \multicolumn{2}{c}{32 views} \\
 & Context rule & LPIPS$\downarrow$ & DISTS$\downarrow$ & LPIPS$\downarrow$ & DISTS$\downarrow$ & LPIPS$\downarrow$ & DISTS$\downarrow$ & LPIPS$\downarrow$ & DISTS$\downarrow$ \\
\hline
\multirow{2}{*}{GenRec~\cite{zqrba}} & All, 3 targets$^\dagger$ & .441{\tiny\scalebox{.7}{$\pm$}\kern-.05em.063} & .167{\tiny\scalebox{.7}{$\pm$}\kern-.05em.053} & .451{\tiny\scalebox{.7}{$\pm$}\kern-.05em.069} & .171{\tiny\scalebox{.7}{$\pm$}\kern-.05em.050} & .411 & .116 & .408 & .114 \\
 & 2 nearest, 6 targets & .443{\tiny\scalebox{.7}{$\pm$}\kern-.05em.052} & .200{\tiny\scalebox{.7}{$\pm$}\kern-.05em.056} & .441{\tiny\scalebox{.7}{$\pm$}\kern-.05em.059} & .217{\tiny\scalebox{.7}{$\pm$}\kern-.05em.080} & .479 & .184 & .483 & .185 \\
\hline
\multirow{3}{*}{FrameCrafter~\cite{zqrqh}} & All & .405{\tiny\scalebox{.7}{$\pm$}\kern-.05em.057} & .103{\tiny\scalebox{.7}{$\pm$}\kern-.05em.019} & .376{\tiny\scalebox{.7}{$\pm$}\kern-.05em.066} & .0897{\tiny\scalebox{.7}{$\pm$}\kern-.05em.0205} & .397 & .100 & .365 & .0872 \\
 & 6 nearest & .422{\tiny\scalebox{.7}{$\pm$}\kern-.05em.050} & .108{\tiny\scalebox{.7}{$\pm$}\kern-.05em.019} & .398{\tiny\scalebox{.7}{$\pm$}\kern-.05em.055} & .0963{\tiny\scalebox{.7}{$\pm$}\kern-.05em.0214} & .385 & .0989 & .340 & .0819 \\
 & 9 nearest$^\dagger$ & .405{\tiny\scalebox{.7}{$\pm$}\kern-.05em.053} & .102{\tiny\scalebox{.7}{$\pm$}\kern-.05em.019} & .372{\tiny\scalebox{.7}{$\pm$}\kern-.05em.060} & .0871{\tiny\scalebox{.7}{$\pm$}\kern-.05em.0197} & .375 & .0943 & .324 & .0767 \\
\bottomrule
\end{tabular}%
}
\end{table}MVP requires $N$ to be divisible by four, so at $N=2$ we repeat the two input views; at $N=128$ on Mip-NeRF 360, \textit{stump} and \textit{treehill} have only 109 and 123 input views, so we drop the last 1 and 3 frames for MVP.
Long-LRM uses all input views up to $N{=}32$, the most its checkpoint was trained on; for $N > 32$, we cluster the camera centers into chunks of 32, and each test view uses the chunk that holds most of its 16 nearest input views.
SEVA's official code generates 21-frame windows: below 21 inputs, a window holds every input view and up to $21{-}N$ of the test views closest to them; from 21 inputs on, it holds five consecutive test views and the 16 input views closest to them.
Neither FrameCrafter nor GenRec specifies how to use more input views than they were trained with, so we compare context rules and report the best (\cref{zqroh}): FrameCrafter performs best with the 9 input views closest to the test view's camera center, and GenRec with all of them.

\zqbx{Scoring.}
Each test view is scored on a centered crop at the standard aspect of its dataset and a fixed resolution: $3{:}2$ at $512\times768$ pixels for Mip-NeRF 360, and $16{:}9$ at $540\times960$ pixels for DL3DV-140 and Tanks and Temples.
The ground truth is the largest centered region of the source frame with this aspect, resampled once with an antialiased Lanczos3 filter.
Most methods render the test view directly and need no cropping.
LagerNVS, FrameCrafter, GenRec, and LaCT instead render an image with a wider field of view that covers the full test view, and we crop the test view from it.
Because of slight aspect mismatches and rounding of inference resolutions, cropping removes at most 2.9\% of the image, except for LaCT on Mip-NeRF 360: LaCT requires a $16{:}9$ inference resolution, so its $3{:}2$ test view is cropped from a $16{:}9$ output.
Each output is then resampled once to the scoring size with the same filter.
Outputs are not aligned or color-corrected to the ground truth, and not post-processed.

\zqbx{Metrics.}
LPIPS with VGG features~\cite{zqrri} is our primary metric.
We also report PSNR, SSIM~\cite{zqrpk}, and DISTS~\cite{zqrca}.
We compute DISTS on VGG16 features of images shrunk to a 256-pixel short side, as in its official implementation.

Beyond these paired metrics, we report MIND~\cite{zqrr}, which compares the distribution of all predicted test views of a dataset with that of their ground truth. Similar in spirit to FID~\cite{zqrfb}, MIND computes a projected Monge distance on Inception~V3 features, but it does not estimate a feature covariance and therefore needs far fewer samples. MIND yields one value per dataset and number of input views.

\zqbx{Statistics.}
Each method runs once, with seed 0.
For the paired metrics, a scene's score is the mean over its test views and a dataset's score is the mean over its scenes, so every scene counts equally.
We report each mean with the half-width of its 95\% $t$ interval over scenes, which reflects the choice of scenes, not seed variation.
Tanks and Temples has two scenes, so we report only its means (\cref{zqrol}).

\subsection{Baselines}
\label{zqrls}
\zqbx{\method.}
\method generates every test view of a sample in one autoregressive rollout in bit-reversal order, conditioned on all input views, with 8 consistency steps and no guidance.
Results are generated at 704$\times$1056 for $3{:}2$ scenes and 576$\times$1024 for $16{:}9$ scenes.
Its view cache holds every input and test view of the sample, so at 128 inputs it runs on more views than its 128-frame training sequences.

\zqbx{SSO methods.}
We run the official code of 3DGS~\cite{zqrfz}, Mip-Splatting~\cite{zqrra}, 3DGS-MCMC~\cite{zqrgb}, DBS~\cite{zqrhk}, and Zip-NeRF~\cite{zqrp}.
Splatting methods train for 30,000 iterations, following standard practice~\cite{zqrfz,zqrra}.
The published defaults initialize from SfM points over all images, including the held-out test views.
We instead triangulate points from the input views alone, with the poses fixed and two-view tracks kept.
When this gives fewer than 1,000 points, the method starts from 100,000 random points in the bounds of the scene's VGGT-$\Omega$ depth.
Sparse inputs often give too few points: with 2 inputs almost every scene starts from random points, and with 16 inputs almost none does.
3DGS-MCMC and DBS take the final Gaussian count of 3DGS on the same sample as their budget. 3DGS-MCMC uses opacity regularization .01, following the official code release. Mip-Splatting keeps its default filter size of .1.
Zip-NeRF trains with its released \texttt{360.gin} configuration at the paper's setting of 25{,}000 steps with a batch of 65{,}536 rays.

\zqbx{Regression methods.}
\begin{table}[t]
\caption{\textbf{Input and output resolutions.} Sizes are height$\times$width. On Mip-NeRF 360, GenRec keeps the \texttt{images\_4} size ($520\times776$ to $824\times1240$); on Tanks and Temples (T\&T), Long-LRM takes $544\times976$. $^{c}$Canvas: scoring crops the test view from a larger image. $^{\dagger}$Sizing differs from the public release.}
\label{zqrof}
\centering
\footnotesize
\setlength{\tabcolsep}{2pt}%
\begin{tabularx}{\linewidth}{@{}c@{\hspace{3pt}}X||cc|cc}
\toprule
 & & \multicolumn{2}{c|}{Mip-NeRF 360} & \multicolumn{2}{c}{DL3DV-140, T\&T} \\
 & Method & Input & Output & Input & Output \\
\hline
\multirow{6}{*}{\rotatebox[origin=c]{90}{\scriptsize\textit{Regression}}}
 & LaCT~\cite{zqrrl} & 536$\times$960 & 536$\times$960$^{c}$ & 536$\times$960 & 536$\times$960$^{c}$ \\
 & tttLRM~\cite{zqrpw} & 536$\times$960 & 512$\times$768 & 536$\times$960 & 540$\times$960 \\
 & Long-LRM$^{\dagger}$~\cite{zqrbk} & 544$\times$816 & 512$\times$768 & 544$\times$960 & 540$\times$960 \\
 & MVP$^{\dagger}$~\cite{zqrfu} & 544$\times$960 & 512$\times$768 & 544$\times$960 & 540$\times$960 \\
 & LagerNVS$^{\dagger}$~\cite{zqrmu} & 336$\times$512 & 336$\times$512$^{c}$ & 288$\times$512 & 288$\times$512$^{c}$ \\
 & ReSplat~\cite{zqrqq} & 576$\times$960 & 512$\times$768 & 512$\times$960 & 540$\times$960 \\
\hline
\multirow{5}{*}{\rotatebox[origin=c]{90}{\scriptsize\textit{Diffusion}}}
 & SEVA~\cite{zqrrv} & 576$\times$896 & 576$\times$896 & 576$\times$1024 & 576$\times$1024 \\
 & FrameCrafter$^{\dagger}$~\cite{zqrqh} & 480$\times$832 & 480$\times$832$^{c}$ & 480$\times$832 & 480$\times$832$^{c}$ \\
 & RoGe~\cite{zqrgl} & 480$\times$832 & 480$\times$832 & 480$\times$832 & 480$\times$832 \\
 & GenRec~\cite{zqrba} & \texttt{images\_4} & same$^{c}$ & 344$\times$616 & 344$\times$616$^{c}$ \\
\cline{2-6}
 & \method (ours) & 704$\times$1056 & 704$\times$1056 & 576$\times$1024 & 576$\times$1024 \\
\bottomrule
\end{tabularx}%
\end{table}
We run the official code and released checkpoints: LaCT~\cite{zqrrl} with its 536$\times$960 scene checkpoint, tttLRM~\cite{zqrpw} with its DL3DV checkpoint, Long-LRM~\cite{zqrbk} with its 32-view DL3DV checkpoint and its aspect-augmented one on Mip-NeRF 360, MVP~\cite{zqrfu}, the General512 v2 checkpoint of LagerNVS~\cite{zqrmu}, and the 8-view DL3DV checkpoint of ReSplat~\cite{zqrqq}.
Each method gets the inputs at its supported resolution, preprocessed as in its official release; \cref{zqrof} lists the input and output resolutions of each method and marks our adjustments with $\dagger$.
Our Long-LRM wrapper accepts the aspect of Tanks and Temples, which is up to 2\% wider than upstream's $16{:}9$ limit, and our Long-LRM and MVP wrappers downsample input images with an area filter to avoid aliasing.
LagerNVS is trained with identical intrinsics for input and output views, so cropping the input frames, as its official loader does, would cut off the edges of the scored region.
We resize the full input frames instead, which stretches them by at most 1.7\% on Mip-NeRF 360 and 1.1\% on Tanks and Temples, and not at all on DL3DV-140.
Details on context selection for each baseline are given in~\cref{zqrlq}.

\zqbx{Diffusion methods.}
SEVA~\cite{zqrrv}, FrameCrafter~\cite{zqrqh}, and RoGe~\cite{zqrgl} stretch their inputs to their generation size, following the official releases (\cref{zqrof}).
Like LagerNVS, FrameCrafter was trained with one set of intrinsics shared by all views, so we keep its official stretch of the inputs but render each test view with the input intrinsics instead of those that match the scoring region exactly; scoring then crops the test view from the output.
RoGe generates 81 test views per call, with 40 steps and no guidance; GenRec~\cite{zqrba} generates three test views per call, and FrameCrafter one.
On Mip-NeRF 360, GenRec runs at the \texttt{images\_4} size, as its own Mip-NeRF 360 evaluation does.

\subsection{Checking the baselines}
\label{zqrlp}

\begin{table}[t]
\caption{\textbf{Reproducing published DL3DV-140 numbers.} We run each method in its paper's setting, with K-means input views at the paper's resolution in one pass, and report our mean and 95\% confidence interval over scenes.}
\label{zqrog}
\centering
\footnotesize
\setlength{\tabcolsep}{2pt}%
\newcommand{\ci}[1]{{\tiny\scalebox{.7}{$\pm$}\kern-.05em#1}}
\adjustbox{max width=\linewidth}{%
\begin{tabular}{@{}lc||ccc|ccc}
\toprule
 & & \multicolumn{3}{c|}{Ours, paper setting} & \multicolumn{3}{c}{Published} \\
Method & Views & PSNR$\uparrow$ & SSIM$\uparrow$ & LPIPS$\downarrow$ & PSNR$\uparrow$ & SSIM$\uparrow$ & LPIPS$\downarrow$ \\
\hline
LaCT~\cite{zqrrl} & 64 & 28.4\ci{.6} & .860\ci{.016} & .167\ci{.011} & 28.3 & .857 & .169 \\
tttLRM~\cite{zqrpw} & 64 & 25.9\ci{.5} & .846\ci{.014} & .195\ci{.010} & 26.0 & .844 & .195 \\
Long-LRM~\cite{zqrbk} & 32 & 23.8\ci{.4} & .777\ci{.017} & .271\ci{.011} & 24.1 & .783 & .254 \\
MVP~\cite{zqrfu} & 128 & 28.7\ci{.5} & .897\ci{.011} & .142\ci{.008} & 29.0 & .903 & .134 \\
\bottomrule
\end{tabular}%
}
\end{table}

We validate our wrappers by running each in its own paper's DL3DV-140 setting and comparing with the published numbers (\cref{zqrog}).
LaCT, tttLRM, Long-LRM, and MVP all select their inputs by K-means over the camera poses and test on every 8th frame.
Long-LRM is 0.3~dB below its paper; its authors' unmodified evaluation code gives the same result as our wrapper on the same machine, and its output varies by as much between machines.
\Cref{zqrni} compares \method with the numbers that LVT~\cite{zqrfn} reports, in LVT's setting.

\begin{table}[t]
\caption{\textbf{DL3DV-140 in LVT's setting.} Every 8th frame is a test view, every 8th of the remaining frames is an input view (34 to 48 inputs). $^\dagger$Reported by LVT.
}
\label{zqrni}
\centering
\footnotesize
\setlength{\tabcolsep}{2pt}%
\begin{tabular}{@{}l||ccc}
\toprule
 & \multicolumn{3}{c}{DL3DV-140} \\
Method & {\scriptsize PSNR$\uparrow$} & {\scriptsize SSIM$\uparrow$} & {\scriptsize LPIPS$\downarrow$} \\
\hline
LVT$^\dagger$ & \zqcn{27.6} & \zqcn{.883} & \zqcm{.133} \\
\hline
\method (ours) & \zqcm{27.9} & \zqcm{.884} & \zqcn{.138} \\
\bottomrule
\end{tabular}%
\end{table}
\subsection{Results}
\begin{table*}[t]
\caption{\textbf{Reconstruction from sparse to dense views.} We report LPIPS$\downarrow$ as the mean and 95\% confidence interval over scenes. \method has the lowest LPIPS in every setting but one: with all views on Mip-NeRF 360, Zip-NeRF is lower. SSO: single scene optimization.}
\label{zqrom}
\centering
\footnotesize
\setlength{\tabcolsep}{3pt}%
\adjustbox{max width=\linewidth}{%
\begin{tabular}{@{}c@{\hspace{3pt}}l||cccccccc|cccccccc}
\toprule
 & & \multicolumn{8}{c|}{Mip-NeRF 360 (9 scenes)} & \multicolumn{8}{c}{DL3DV-140 (140 scenes)} \\
 & Input views & 2 & 4 & 8 & 16 & 32 & 64 & 128 & all & 2 & 4 & 8 & 16 & 32 & 64 & 128 & all \\
\hline
\multirow{5}{*}{\rotatebox[origin=c]{90}{\scriptsize\textit{SSO}}} & 3DGS~\cite{zqrfz} & .712{\tiny\scalebox{.7}{$\pm$}\kern-.05em.015} & .681{\tiny\scalebox{.7}{$\pm$}\kern-.05em.016} & .616{\tiny\scalebox{.7}{$\pm$}\kern-.05em.039} & .439{\tiny\scalebox{.7}{$\pm$}\kern-.05em.095} & .330{\tiny\scalebox{.7}{$\pm$}\kern-.05em.087} & .271{\tiny\scalebox{.7}{$\pm$}\kern-.05em.084} & .216{\tiny\scalebox{.7}{$\pm$}\kern-.05em.057} & .174{\tiny\scalebox{.7}{$\pm$}\kern-.05em.059} & .661{\tiny\scalebox{.7}{$\pm$}\kern-.05em.005} & .578{\tiny\scalebox{.7}{$\pm$}\kern-.05em.012} & .457{\tiny\scalebox{.7}{$\pm$}\kern-.05em.019} & .331{\tiny\scalebox{.7}{$\pm$}\kern-.05em.017} & .246{\tiny\scalebox{.7}{$\pm$}\kern-.05em.014} & .196{\tiny\scalebox{.7}{$\pm$}\kern-.05em.012} & .170{\tiny\scalebox{.7}{$\pm$}\kern-.05em.011} & .153{\tiny\scalebox{.7}{$\pm$}\kern-.05em.010} \\
 & Mip-Splatting~\cite{zqrra} & .704{\tiny\scalebox{.7}{$\pm$}\kern-.05em.015} & .678{\tiny\scalebox{.7}{$\pm$}\kern-.05em.016} & .614{\tiny\scalebox{.7}{$\pm$}\kern-.05em.040} & .434{\tiny\scalebox{.7}{$\pm$}\kern-.05em.094} & \zqco.300{\tiny\scalebox{.7}{$\pm$}\kern-.05em.082} & \zqcn.218{\tiny\scalebox{.7}{$\pm$}\kern-.05em.064} & \zqcn.162{\tiny\scalebox{.7}{$\pm$}\kern-.05em.043} & \zqco.145{\tiny\scalebox{.7}{$\pm$}\kern-.05em.045} & .663{\tiny\scalebox{.7}{$\pm$}\kern-.05em.006} & .586{\tiny\scalebox{.7}{$\pm$}\kern-.05em.013} & .466{\tiny\scalebox{.7}{$\pm$}\kern-.05em.019} & .341{\tiny\scalebox{.7}{$\pm$}\kern-.05em.017} & .252{\tiny\scalebox{.7}{$\pm$}\kern-.05em.015} & .195{\tiny\scalebox{.7}{$\pm$}\kern-.05em.013} & .162{\tiny\scalebox{.7}{$\pm$}\kern-.05em.011} & .146{\tiny\scalebox{.7}{$\pm$}\kern-.05em.010} \\
 & 3DGS-MCMC~\cite{zqrgb} & .703{\tiny\scalebox{.7}{$\pm$}\kern-.05em.014} & .679{\tiny\scalebox{.7}{$\pm$}\kern-.05em.019} & .615{\tiny\scalebox{.7}{$\pm$}\kern-.05em.055} & .418{\tiny\scalebox{.7}{$\pm$}\kern-.05em.107} & \zqcn.296{\tiny\scalebox{.7}{$\pm$}\kern-.05em.086} & \zqco.230{\tiny\scalebox{.7}{$\pm$}\kern-.05em.071} & .182{\tiny\scalebox{.7}{$\pm$}\kern-.05em.047} & .148{\tiny\scalebox{.7}{$\pm$}\kern-.05em.048} & .647{\tiny\scalebox{.7}{$\pm$}\kern-.05em.006} & .569{\tiny\scalebox{.7}{$\pm$}\kern-.05em.015} & .431{\tiny\scalebox{.7}{$\pm$}\kern-.05em.022} & .292{\tiny\scalebox{.7}{$\pm$}\kern-.05em.017} & .213{\tiny\scalebox{.7}{$\pm$}\kern-.05em.014} & \zqcn.173{\tiny\scalebox{.7}{$\pm$}\kern-.05em.012} & .155{\tiny\scalebox{.7}{$\pm$}\kern-.05em.010} & \zqco.144{\tiny\scalebox{.7}{$\pm$}\kern-.05em.010} \\
 & DBS~\cite{zqrhk} & .711{\tiny\scalebox{.7}{$\pm$}\kern-.05em.016} & .686{\tiny\scalebox{.7}{$\pm$}\kern-.05em.017} & .625{\tiny\scalebox{.7}{$\pm$}\kern-.05em.048} & .425{\tiny\scalebox{.7}{$\pm$}\kern-.05em.107} & \zqco.300{\tiny\scalebox{.7}{$\pm$}\kern-.05em.092} & .233{\tiny\scalebox{.7}{$\pm$}\kern-.05em.081} & \zqco.175{\tiny\scalebox{.7}{$\pm$}\kern-.05em.050} & .152{\tiny\scalebox{.7}{$\pm$}\kern-.05em.051} & .659{\tiny\scalebox{.7}{$\pm$}\kern-.05em.007} & .581{\tiny\scalebox{.7}{$\pm$}\kern-.05em.015} & .442{\tiny\scalebox{.7}{$\pm$}\kern-.05em.022} & .301{\tiny\scalebox{.7}{$\pm$}\kern-.05em.017} & .221{\tiny\scalebox{.7}{$\pm$}\kern-.05em.014} & \zqco.176{\tiny\scalebox{.7}{$\pm$}\kern-.05em.011} & \zqco.152{\tiny\scalebox{.7}{$\pm$}\kern-.05em.010} & \zqcn.139{\tiny\scalebox{.7}{$\pm$}\kern-.05em.009} \\
 & Zip-NeRF~\cite{zqrp} & .693{\tiny\scalebox{.7}{$\pm$}\kern-.05em.028} & .661{\tiny\scalebox{.7}{$\pm$}\kern-.05em.039} & .620{\tiny\scalebox{.7}{$\pm$}\kern-.05em.053} & .546{\tiny\scalebox{.7}{$\pm$}\kern-.05em.116} & .405{\tiny\scalebox{.7}{$\pm$}\kern-.05em.141} & .262{\tiny\scalebox{.7}{$\pm$}\kern-.05em.073} & .218{\tiny\scalebox{.7}{$\pm$}\kern-.05em.045} & \zqcm.135{\tiny\scalebox{.7}{$\pm$}\kern-.05em.038} & .636{\tiny\scalebox{.7}{$\pm$}\kern-.05em.008} & .573{\tiny\scalebox{.7}{$\pm$}\kern-.05em.012} & .475{\tiny\scalebox{.7}{$\pm$}\kern-.05em.019} & .338{\tiny\scalebox{.7}{$\pm$}\kern-.05em.022} & .220{\tiny\scalebox{.7}{$\pm$}\kern-.05em.017} & \zqcn.173{\tiny\scalebox{.7}{$\pm$}\kern-.05em.014} & \zqcn.147{\tiny\scalebox{.7}{$\pm$}\kern-.05em.011} & \zqcn.139{\tiny\scalebox{.7}{$\pm$}\kern-.05em.012} \\
\hline
\multirow{6}{*}{\rotatebox[origin=c]{90}{\scriptsize\textit{Regression}}} & LaCT~\cite{zqrrl} & .695{\tiny\scalebox{.7}{$\pm$}\kern-.05em.027} & .617{\tiny\scalebox{.7}{$\pm$}\kern-.05em.065} & .518{\tiny\scalebox{.7}{$\pm$}\kern-.05em.072} & .425{\tiny\scalebox{.7}{$\pm$}\kern-.05em.070} & .361{\tiny\scalebox{.7}{$\pm$}\kern-.05em.066} & .340{\tiny\scalebox{.7}{$\pm$}\kern-.05em.070} & .326{\tiny\scalebox{.7}{$\pm$}\kern-.05em.068} & .274{\tiny\scalebox{.7}{$\pm$}\kern-.05em.064} & .608{\tiny\scalebox{.7}{$\pm$}\kern-.05em.012} & .475{\tiny\scalebox{.7}{$\pm$}\kern-.05em.017} & \zqco.325{\tiny\scalebox{.7}{$\pm$}\kern-.05em.017} & \zqcn.236{\tiny\scalebox{.7}{$\pm$}\kern-.05em.014} & \zqcn.199{\tiny\scalebox{.7}{$\pm$}\kern-.05em.012} & .185{\tiny\scalebox{.7}{$\pm$}\kern-.05em.011} & .182{\tiny\scalebox{.7}{$\pm$}\kern-.05em.011} & .157{\tiny\scalebox{.7}{$\pm$}\kern-.05em.010} \\
 & tttLRM~\cite{zqrpw} & .706{\tiny\scalebox{.7}{$\pm$}\kern-.05em.025} & .595{\tiny\scalebox{.7}{$\pm$}\kern-.05em.048} & .475{\tiny\scalebox{.7}{$\pm$}\kern-.05em.056} & \zqco.399{\tiny\scalebox{.7}{$\pm$}\kern-.05em.059} & .351{\tiny\scalebox{.7}{$\pm$}\kern-.05em.059} & .328{\tiny\scalebox{.7}{$\pm$}\kern-.05em.063} & .304{\tiny\scalebox{.7}{$\pm$}\kern-.05em.057} & .258{\tiny\scalebox{.7}{$\pm$}\kern-.05em.067} & .611{\tiny\scalebox{.7}{$\pm$}\kern-.05em.010} & .452{\tiny\scalebox{.7}{$\pm$}\kern-.05em.015} & .334{\tiny\scalebox{.7}{$\pm$}\kern-.05em.014} & .270{\tiny\scalebox{.7}{$\pm$}\kern-.05em.012} & .234{\tiny\scalebox{.7}{$\pm$}\kern-.05em.011} & .215{\tiny\scalebox{.7}{$\pm$}\kern-.05em.010} & .213{\tiny\scalebox{.7}{$\pm$}\kern-.05em.009} & .190{\tiny\scalebox{.7}{$\pm$}\kern-.05em.010} \\
 & LagerNVS~\cite{zqrmu} & .556{\tiny\scalebox{.7}{$\pm$}\kern-.05em.043} & \zqco.500{\tiny\scalebox{.7}{$\pm$}\kern-.05em.056} & \zqco.452{\tiny\scalebox{.7}{$\pm$}\kern-.05em.064} & .414{\tiny\scalebox{.7}{$\pm$}\kern-.05em.065} & .390{\tiny\scalebox{.7}{$\pm$}\kern-.05em.066} & .379{\tiny\scalebox{.7}{$\pm$}\kern-.05em.067} & .372{\tiny\scalebox{.7}{$\pm$}\kern-.05em.063} & .353{\tiny\scalebox{.7}{$\pm$}\kern-.05em.064} & .502{\tiny\scalebox{.7}{$\pm$}\kern-.05em.012} & .442{\tiny\scalebox{.7}{$\pm$}\kern-.05em.012} & .401{\tiny\scalebox{.7}{$\pm$}\kern-.05em.011} & .369{\tiny\scalebox{.7}{$\pm$}\kern-.05em.010} & .351{\tiny\scalebox{.7}{$\pm$}\kern-.05em.010} & .345{\tiny\scalebox{.7}{$\pm$}\kern-.05em.009} & .355{\tiny\scalebox{.7}{$\pm$}\kern-.05em.009} & .340{\tiny\scalebox{.7}{$\pm$}\kern-.05em.009} \\
 & ReSplat~\cite{zqrqq} & .655{\tiny\scalebox{.7}{$\pm$}\kern-.05em.057} & .564{\tiny\scalebox{.7}{$\pm$}\kern-.05em.054} & .467{\tiny\scalebox{.7}{$\pm$}\kern-.05em.067} & \zqcn.398{\tiny\scalebox{.7}{$\pm$}\kern-.05em.080} & .343{\tiny\scalebox{.7}{$\pm$}\kern-.05em.086} & .329{\tiny\scalebox{.7}{$\pm$}\kern-.05em.093} & .338{\tiny\scalebox{.7}{$\pm$}\kern-.05em.086} & .267{\tiny\scalebox{.7}{$\pm$}\kern-.05em.083} & .516{\tiny\scalebox{.7}{$\pm$}\kern-.05em.016} & \zqcn.404{\tiny\scalebox{.7}{$\pm$}\kern-.05em.016} & \zqcn.320{\tiny\scalebox{.7}{$\pm$}\kern-.05em.015} & \zqco.259{\tiny\scalebox{.7}{$\pm$}\kern-.05em.013} & .225{\tiny\scalebox{.7}{$\pm$}\kern-.05em.012} & .215{\tiny\scalebox{.7}{$\pm$}\kern-.05em.010} & .240{\tiny\scalebox{.7}{$\pm$}\kern-.05em.010} & .227{\tiny\scalebox{.7}{$\pm$}\kern-.05em.010} \\
 & Long-LRM~\cite{zqrbk} & .745{\tiny\scalebox{.7}{$\pm$}\kern-.05em.017} & .683{\tiny\scalebox{.7}{$\pm$}\kern-.05em.025} & .600{\tiny\scalebox{.7}{$\pm$}\kern-.05em.048} & .492{\tiny\scalebox{.7}{$\pm$}\kern-.05em.060} & .430{\tiny\scalebox{.7}{$\pm$}\kern-.05em.066} & .365{\tiny\scalebox{.7}{$\pm$}\kern-.05em.071} & .323{\tiny\scalebox{.7}{$\pm$}\kern-.05em.064} & .310{\tiny\scalebox{.7}{$\pm$}\kern-.05em.065} & .678{\tiny\scalebox{.7}{$\pm$}\kern-.05em.006} & .599{\tiny\scalebox{.7}{$\pm$}\kern-.05em.009} & .483{\tiny\scalebox{.7}{$\pm$}\kern-.05em.013} & .351{\tiny\scalebox{.7}{$\pm$}\kern-.05em.012} & .296{\tiny\scalebox{.7}{$\pm$}\kern-.05em.011} & .253{\tiny\scalebox{.7}{$\pm$}\kern-.05em.009} & .228{\tiny\scalebox{.7}{$\pm$}\kern-.05em.008} & .246{\tiny\scalebox{.7}{$\pm$}\kern-.05em.010} \\
 & MVP~\cite{zqrfu} & .745{\tiny\scalebox{.7}{$\pm$}\kern-.05em.025} & .643{\tiny\scalebox{.7}{$\pm$}\kern-.05em.066} & .511{\tiny\scalebox{.7}{$\pm$}\kern-.05em.082} & .416{\tiny\scalebox{.7}{$\pm$}\kern-.05em.081} & .348{\tiny\scalebox{.7}{$\pm$}\kern-.05em.083} & .302{\tiny\scalebox{.7}{$\pm$}\kern-.05em.085} & .255{\tiny\scalebox{.7}{$\pm$}\kern-.05em.071} & .233{\tiny\scalebox{.7}{$\pm$}\kern-.05em.064} & .599{\tiny\scalebox{.7}{$\pm$}\kern-.05em.013} & .445{\tiny\scalebox{.7}{$\pm$}\kern-.05em.016} & .340{\tiny\scalebox{.7}{$\pm$}\kern-.05em.015} & .262{\tiny\scalebox{.7}{$\pm$}\kern-.05em.014} & \zqco.211{\tiny\scalebox{.7}{$\pm$}\kern-.05em.012} & .181{\tiny\scalebox{.7}{$\pm$}\kern-.05em.010} & .162{\tiny\scalebox{.7}{$\pm$}\kern-.05em.009} & .183{\tiny\scalebox{.7}{$\pm$}\kern-.05em.011} \\
\hline
\multirow{4}{*}{\rotatebox[origin=c]{90}{\scriptsize\textit{Diffusion}}} & RoGe~\cite{zqrgl} & .589{\tiny\scalebox{.7}{$\pm$}\kern-.05em.021} & .569{\tiny\scalebox{.7}{$\pm$}\kern-.05em.028} & .549{\tiny\scalebox{.7}{$\pm$}\kern-.05em.035} & .532{\tiny\scalebox{.7}{$\pm$}\kern-.05em.044} & .528{\tiny\scalebox{.7}{$\pm$}\kern-.05em.053} & .531{\tiny\scalebox{.7}{$\pm$}\kern-.05em.054} & .559{\tiny\scalebox{.7}{$\pm$}\kern-.05em.054} & .303{\tiny\scalebox{.7}{$\pm$}\kern-.05em.057} & \zqco.492{\tiny\scalebox{.7}{$\pm$}\kern-.05em.013} & .442{\tiny\scalebox{.7}{$\pm$}\kern-.05em.013} & .411{\tiny\scalebox{.7}{$\pm$}\kern-.05em.013} & .390{\tiny\scalebox{.7}{$\pm$}\kern-.05em.012} & .380{\tiny\scalebox{.7}{$\pm$}\kern-.05em.012} & .389{\tiny\scalebox{.7}{$\pm$}\kern-.05em.011} & .411{\tiny\scalebox{.7}{$\pm$}\kern-.05em.012} & .203{\tiny\scalebox{.7}{$\pm$}\kern-.05em.009} \\
 & FrameCrafter~\cite{zqrqh} & .649{\tiny\scalebox{.7}{$\pm$}\kern-.05em.024} & .524{\tiny\scalebox{.7}{$\pm$}\kern-.05em.023} & .458{\tiny\scalebox{.7}{$\pm$}\kern-.05em.045} & .405{\tiny\scalebox{.7}{$\pm$}\kern-.05em.053} & .372{\tiny\scalebox{.7}{$\pm$}\kern-.05em.060} & .353{\tiny\scalebox{.7}{$\pm$}\kern-.05em.069} & .330{\tiny\scalebox{.7}{$\pm$}\kern-.05em.069} & .319{\tiny\scalebox{.7}{$\pm$}\kern-.05em.064} & .558{\tiny\scalebox{.7}{$\pm$}\kern-.05em.011} & .432{\tiny\scalebox{.7}{$\pm$}\kern-.05em.013} & .353{\tiny\scalebox{.7}{$\pm$}\kern-.05em.013} & .290{\tiny\scalebox{.7}{$\pm$}\kern-.05em.012} & .246{\tiny\scalebox{.7}{$\pm$}\kern-.05em.010} & .217{\tiny\scalebox{.7}{$\pm$}\kern-.05em.009} & .194{\tiny\scalebox{.7}{$\pm$}\kern-.05em.008} & .215{\tiny\scalebox{.7}{$\pm$}\kern-.05em.010} \\
 & SEVA~\cite{zqrrv} & \zqco.554{\tiny\scalebox{.7}{$\pm$}\kern-.05em.028} & .509{\tiny\scalebox{.7}{$\pm$}\kern-.05em.036} & .478{\tiny\scalebox{.7}{$\pm$}\kern-.05em.059} & .443{\tiny\scalebox{.7}{$\pm$}\kern-.05em.070} & .434{\tiny\scalebox{.7}{$\pm$}\kern-.05em.080} & .423{\tiny\scalebox{.7}{$\pm$}\kern-.05em.085} & .426{\tiny\scalebox{.7}{$\pm$}\kern-.05em.088} & .330{\tiny\scalebox{.7}{$\pm$}\kern-.05em.074} & .496{\tiny\scalebox{.7}{$\pm$}\kern-.05em.012} & .433{\tiny\scalebox{.7}{$\pm$}\kern-.05em.012} & .377{\tiny\scalebox{.7}{$\pm$}\kern-.05em.012} & .324{\tiny\scalebox{.7}{$\pm$}\kern-.05em.012} & .276{\tiny\scalebox{.7}{$\pm$}\kern-.05em.011} & .251{\tiny\scalebox{.7}{$\pm$}\kern-.05em.011} & .251{\tiny\scalebox{.7}{$\pm$}\kern-.05em.011} & .221{\tiny\scalebox{.7}{$\pm$}\kern-.05em.011} \\
 & GenRec~\cite{zqrba} & \zqcn.469{\tiny\scalebox{.7}{$\pm$}\kern-.05em.038} & \zqcn.426{\tiny\scalebox{.7}{$\pm$}\kern-.05em.039} & \zqcn.427{\tiny\scalebox{.7}{$\pm$}\kern-.05em.051} & .441{\tiny\scalebox{.7}{$\pm$}\kern-.05em.063} & .451{\tiny\scalebox{.7}{$\pm$}\kern-.05em.069} & .471{\tiny\scalebox{.7}{$\pm$}\kern-.05em.072} & .499{\tiny\scalebox{.7}{$\pm$}\kern-.05em.076} & .399{\tiny\scalebox{.7}{$\pm$}\kern-.05em.063} & \zqcn.471{\tiny\scalebox{.7}{$\pm$}\kern-.05em.011} & \zqco.405{\tiny\scalebox{.7}{$\pm$}\kern-.05em.011} & .374{\tiny\scalebox{.7}{$\pm$}\kern-.05em.011} & .363{\tiny\scalebox{.7}{$\pm$}\kern-.05em.011} & .369{\tiny\scalebox{.7}{$\pm$}\kern-.05em.012} & .383{\tiny\scalebox{.7}{$\pm$}\kern-.05em.014} & .398{\tiny\scalebox{.7}{$\pm$}\kern-.05em.015} & .337{\tiny\scalebox{.7}{$\pm$}\kern-.05em.011} \\
\cline{2-18}
 & \method (ours) & \zqcm.437{\tiny\scalebox{.7}{$\pm$}\kern-.05em.034} & \zqcm.354{\tiny\scalebox{.7}{$\pm$}\kern-.05em.046} & \zqcm.284{\tiny\scalebox{.7}{$\pm$}\kern-.05em.054} & \zqcm.232{\tiny\scalebox{.7}{$\pm$}\kern-.05em.052} & \zqcm.196{\tiny\scalebox{.7}{$\pm$}\kern-.05em.049} & \zqcm.172{\tiny\scalebox{.7}{$\pm$}\kern-.05em.047} & \zqcm.149{\tiny\scalebox{.7}{$\pm$}\kern-.05em.040} & \zqcn.143{\tiny\scalebox{.7}{$\pm$}\kern-.05em.040} & \zqcm.355{\tiny\scalebox{.7}{$\pm$}\kern-.05em.013} & \zqcm.273{\tiny\scalebox{.7}{$\pm$}\kern-.05em.013} & \zqcm.217{\tiny\scalebox{.7}{$\pm$}\kern-.05em.011} & \zqcm.174{\tiny\scalebox{.7}{$\pm$}\kern-.05em.009} & \zqcm.146{\tiny\scalebox{.7}{$\pm$}\kern-.05em.008} & \zqcm.128{\tiny\scalebox{.7}{$\pm$}\kern-.05em.007} & \zqcm.114{\tiny\scalebox{.7}{$\pm$}\kern-.05em.006} & \zqcm.127{\tiny\scalebox{.7}{$\pm$}\kern-.05em.007} \\
\bottomrule
\end{tabular}%
}
\end{table*}

\begin{table*}[t]
\caption{\textbf{Mip-NeRF 360.} We report PSNR, SSIM, and DISTS in the setting of \cref{zqrom}, as means over the nine scenes.}
\label{zqrok}
\centering
\footnotesize
\setlength{\tabcolsep}{1.5pt}%
\adjustbox{max width=\linewidth}{%
\begin{tabular}{@{}c@{\hspace{3pt}}l||cccccccc|cccccccc|cccccccc}
\toprule
 & & \multicolumn{8}{c|}{PSNR$\uparrow$} & \multicolumn{8}{c|}{SSIM$\uparrow$} & \multicolumn{8}{c}{DISTS$\downarrow$} \\
 & Input views & 2 & 4 & 8 & 16 & 32 & 64 & 128 & all & 2 & 4 & 8 & 16 & 32 & 64 & 128 & all & 2 & 4 & 8 & 16 & 32 & 64 & 128 & all \\
\hline
\multirow{5}{*}{\rotatebox[origin=c]{90}{\scriptsize\textit{SSO}}} & 3DGS~\cite{zqrfz} & 12.1 & 12.4 & 13.7 & 17.5 & 21.1 & 23.7 & 25.3 & 28.4 & .196 & .191 & .243 & .472 & .637 & .733 & .805 & .855 & .377 & .345 & .310 & .196 & .118 & .0859 & .0631 & .0446 \\
 & Mip-Splatting~\cite{zqrra} & 12.2 & 12.6 & 14.1 & 17.7 & 21.5 & \zqco24.7 & \zqcn27.5 & 28.4 & .191 & .191 & .241 & .469 & .646 & \zqcm.762 & \zqcm.847 & \zqco.865 & .383 & .354 & .320 & .201 & .114 & \zqco.0691 & \zqco.0435 & \zqco.0384 \\
 & 3DGS-MCMC~\cite{zqrgb} & 11.2 & 12.0 & 13.6 & 17.9 & 21.4 & 23.8 & 25.4 & \zqco28.9 & .139 & .173 & .241 & .490 & \zqcn.658 & \zqcn.761 & \zqco.827 & \zqcn.868 & .405 & .355 & .307 & .182 & .104 & .0721 & .0556 & .0390 \\
 & DBS~\cite{zqrhk} & 11.1 & 11.9 & 13.3 & 18.1 & \zqco22.2 & \zqcm25.3 & \zqcm27.6 & \zqcn29.0 & .156 & .184 & .241 & .486 & \zqco.656 & \zqcn.761 & \zqcn.837 & \zqco.865 & .399 & .348 & .310 & .182 & \zqco.103 & \zqcn.0660 & \zqcn.0433 & .0385 \\
 & Zip-NeRF~\cite{zqrp} & 13.2 & 13.7 & 14.2 & 15.5 & 18.3 & 20.9 & 20.8 & \zqcm29.6 & .251 & .261 & .273 & .357 & .525 & .710 & .768 & \zqcm.873 & .413 & .314 & .280 & .254 & .183 & .0948 & .0796 & \zqcn.0319 \\
\hline
\multirow{6}{*}{\rotatebox[origin=c]{90}{\scriptsize\textit{Regression}}} & LaCT~\cite{zqrrl} & 14.6 & 15.9 & 17.8 & 19.6 & 21.3 & 22.1 & 22.6 & 23.4 & .320 & .344 & .388 & .449 & .498 & .520 & .536 & .588 & .552 & .411 & .263 & .169 & .120 & .105 & .0972 & .0681 \\
 & tttLRM~\cite{zqrpw} & 8.11 & 14.4 & 18.7 & \zqcn20.9 & \zqcn22.3 & 23.0 & 23.3 & 24.8 & .262 & .351 & \zqco.446 & \zqco.514 & .564 & .596 & .636 & .686 & .460 & .330 & .212 & .152 & .120 & .113 & .0965 & .0775 \\
 & LagerNVS~\cite{zqrmu} & \zqcm16.8 & \zqcm18.4 & \zqcn19.7 & 20.7 & 21.4 & 21.7 & 21.7 & 22.4 & \zqcm.371 & \zqcn.404 & .438 & .462 & .476 & .481 & .481 & .507 & .301 & .230 & .182 & .149 & .130 & .120 & .113 & .102 \\
 & ReSplat~\cite{zqrqq} & 15.0 & \zqco17.4 & \zqco19.2 & \zqco20.8 & \zqco22.2 & 22.5 & 22.3 & 24.4 & \zqco.322 & \zqco.382 & \zqcn.461 & \zqcn.534 & .599 & .616 & .612 & .693 & .367 & .264 & .189 & .146 & .118 & .116 & .123 & .0850 \\
 & Long-LRM~\cite{zqrbk} & 5.77 & 8.52 & 13.8 & 19.1 & 21.1 & 22.5 & 23.4 & 23.8 & .232 & .262 & .337 & .434 & .492 & .563 & .612 & .628 & .542 & .473 & .370 & .229 & .169 & .126 & .100 & .0937 \\
 & MVP~\cite{zqrfu} & 13.3 & 16.1 & 18.5 & 20.3 & 22.0 & 23.3 & 24.7 & 25.4 & .315 & .364 & .445 & .513 & .581 & .635 & .699 & .728 & .531 & .369 & .246 & .172 & .130 & .105 & .0809 & .0703 \\
\hline
\multirow{4}{*}{\rotatebox[origin=c]{90}{\scriptsize\textit{Diffusion}}} & RoGe~\cite{zqrgl} & 14.7 & 15.6 & 16.2 & 16.9 & 16.9 & 16.7 & 16.0 & 19.8 & .286 & .302 & .319 & .336 & .333 & .333 & .317 & .426 & .252 & .234 & .212 & .201 & .202 & .203 & .226 & .0663 \\
 & FrameCrafter~\cite{zqrqh} & 12.2 & 15.3 & 17.0 & 17.7 & 18.3 & 18.7 & 19.1 & 19.3 & .225 & .287 & .327 & .350 & .367 & .376 & .387 & .393 & .277 & \zqcn.164 & \zqcn.127 & \zqcn.102 & \zqcn.0871 & .0781 & .0679 & .0642 \\
 & SEVA~\cite{zqrrv} & 14.1 & 15.3 & 15.9 & 16.5 & 16.9 & 17.2 & 17.2 & 19.5 & .274 & .295 & .307 & .317 & .331 & .341 & .353 & .410 & \zqco.206 & .170 & \zqco.145 & \zqco.126 & .133 & .130 & .141 & .0788 \\
 & GenRec~\cite{zqrba} & \zqcn16.1 & 17.3 & 17.6 & 17.3 & 17.2 & 16.7 & 16.3 & 19.5 & \zqcn.328 & .360 & .362 & .360 & .357 & .344 & .333 & .433 & \zqcn.205 & \zqco.165 & .163 & .167 & .171 & .188 & .207 & .115 \\
\cline{2-26}
 & \method (ours) & \zqco15.5 & \zqcn17.5 & \zqcm19.8 & \zqcm21.7 & \zqcm23.6 & \zqcn24.9 & \zqco26.4 & 27.0 & .309 & \zqcm.418 & \zqcm.539 & \zqcm.628 & \zqcm.691 & \zqco.734 & .777 & .788 & \zqcm.143 & \zqcm.109 & \zqcm.0827 & \zqcm.0633 & \zqcm.0497 & \zqcm.0414 & \zqcm.0331 & \zqcm.0310 \\
\bottomrule
\end{tabular}%
}
\end{table*}

\begin{table*}[t]
\caption{\textbf{DL3DV-140.} We report PSNR, SSIM, and DISTS in the setting of \cref{zqrom}, as means over the 140 scenes.}
\label{zqroj}
\centering
\footnotesize
\setlength{\tabcolsep}{1.5pt}%
\adjustbox{max width=\linewidth}{%
\begin{tabular}{@{}c@{\hspace{3pt}}l||cccccccc|cccccccc|cccccccc}
\toprule
 & & \multicolumn{8}{c|}{PSNR$\uparrow$} & \multicolumn{8}{c|}{SSIM$\uparrow$} & \multicolumn{8}{c}{DISTS$\downarrow$} \\
 & Input views & 2 & 4 & 8 & 16 & 32 & 64 & 128 & all & 2 & 4 & 8 & 16 & 32 & 64 & 128 & all & 2 & 4 & 8 & 16 & 32 & 64 & 128 & all \\
\hline
\multirow{5}{*}{\rotatebox[origin=c]{90}{\scriptsize\textit{SSO}}} & 3DGS~\cite{zqrfz} & 11.6 & 13.9 & 16.9 & 20.7 & 24.1 & 26.8 & 28.8 & 30.1 & .299 & .397 & .544 & .701 & .808 & .871 & .904 & .923 & .355 & .295 & .221 & .143 & .0924 & .0639 & .0501 & .0430 \\
 & Mip-Splatting~\cite{zqrra} & 11.7 & 13.8 & 16.8 & 20.4 & 23.7 & 26.5 & 28.7 & 30.2 & .300 & .385 & .534 & .690 & .798 & .867 & \zqco.906 & \zqco.926 & .356 & .303 & .230 & .154 & .103 & .0697 & .0502 & .0411 \\
 & 3DGS-MCMC~\cite{zqrgb} & 11.2 & 13.7 & 17.4 & 21.9 & \zqco25.5 & \zqcm28.1 & \zqco29.6 & \zqco30.4 & .269 & .387 & .562 & .734 & \zqcn.833 & \zqcm.889 & \zqcm.916 & \zqcn.929 & .365 & .296 & .201 & .116 & .0724 & .0518 & .0433 & .0400 \\
 & DBS~\cite{zqrhk} & 11.5 & 13.7 & 17.2 & 21.8 & 25.3 & \zqcn27.9 & \zqcn29.8 & \zqcn30.9 & .299 & .397 & .562 & .730 & \zqco.826 & \zqcn.884 & \zqcm.916 & \zqcm.931 & .351 & .288 & .200 & .115 & .0723 & .0507 & \zqcn.0407 & \zqcn.0368 \\
 & Zip-NeRF~\cite{zqrp} & 12.6 & 13.7 & 16.1 & 20.1 & 24.8 & \zqcn27.9 & \zqcm30.2 & \zqcm31.6 & .377 & .415 & .533 & .692 & .825 & \zqco.882 & \zqcn.913 & .925 & .301 & .263 & .223 & .149 & .0837 & .0567 & \zqco.0411 & \zqco.0371 \\
\hline
\multirow{6}{*}{\rotatebox[origin=c]{90}{\scriptsize\textit{Regression}}} & LaCT~\cite{zqrrl} & 14.6 & 16.9 & 20.6 & \zqcn23.9 & \zqcn25.9 & 27.0 & 27.5 & 29.1 & .478 & .543 & .668 & \zqco.762 & .806 & .824 & .828 & .864 & .407 & .259 & .137 & \zqco.0798 & \zqcn.0570 & \zqco.0498 & .0473 & .0461 \\
 & tttLRM~\cite{zqrpw} & 10.8 & 16.8 & \zqco20.7 & 22.9 & 24.2 & 24.9 & 24.4 & 26.2 & .441 & .576 & \zqco.686 & .749 & .787 & .810 & .819 & .842 & .397 & .245 & .139 & .0952 & .0762 & .0681 & .0690 & .0598 \\
 & LagerNVS~\cite{zqrmu} & \zqcm17.7 & \zqcn19.4 & \zqco20.7 & 21.7 & 22.3 & 22.2 & 21.3 & 22.5 & \zqcn.545 & .583 & .614 & .639 & .652 & .649 & .623 & .661 & .253 & .187 & .149 & .124 & .109 & .103 & .101 & .100 \\
 & ReSplat~\cite{zqrqq} & \zqco16.2 & \zqco19.0 & \zqcn21.3 & \zqco23.1 & 24.1 & 24.3 & 23.4 & 24.6 & \zqco.543 & \zqcn.632 & \zqcn.710 & \zqcn.768 & .802 & .815 & .796 & .809 & .259 & .169 & .118 & .0874 & .0723 & .0701 & .0833 & .0784 \\
 & Long-LRM~\cite{zqrbk} & 7.35 & 9.84 & 14.7 & 20.4 & 22.9 & 24.4 & 25.5 & 25.0 & .403 & .437 & .538 & .670 & .733 & .778 & .808 & .794 & .506 & .419 & .301 & .159 & .106 & .0825 & .0701 & .0855 \\
 & MVP~\cite{zqrfu} & 13.8 & 18.0 & 20.5 & 22.9 & 24.8 & 26.3 & 27.4 & 27.1 & .489 & \zqco.602 & \zqco.686 & .757 & .809 & .844 & .869 & .854 & .372 & .226 & .146 & .0973 & .0698 & .0553 & .0468 & .0616 \\
\hline
\multirow{4}{*}{\rotatebox[origin=c]{90}{\scriptsize\textit{Diffusion}}} & RoGe~\cite{zqrgl} & 16.1 & 17.9 & 19.1 & 20.0 & 20.3 & 19.9 & 19.2 & 23.4 & .484 & .531 & .565 & .589 & .596 & .584 & .560 & .733 & .187 & .157 & .140 & .129 & .124 & .129 & .143 & .0497 \\
 & FrameCrafter~\cite{zqrqh} & 13.1 & 15.9 & 18.0 & 19.8 & 21.1 & 22.1 & 23.0 & 22.6 & .382 & .467 & .535 & .594 & .642 & .678 & .708 & .692 & .189 & \zqcn.125 & \zqcn.0955 & \zqcn.0737 & \zqco.0589 & \zqcn.0491 & .0417 & .0493 \\
 & SEVA~\cite{zqrrv} & 14.4 & 15.7 & 16.9 & 18.1 & 19.6 & 20.7 & 21.1 & 22.9 & .431 & .461 & .496 & .536 & .591 & .628 & .642 & .701 & \zqco.165 & \zqco.131 & \zqco.106 & .0855 & .0699 & .0627 & .0641 & .0559 \\
 & GenRec~\cite{zqrba} & 16.0 & 18.2 & 19.2 & 19.4 & 19.2 & 18.7 & 18.2 & 20.6 & .494 & .556 & .582 & .589 & .582 & .570 & .559 & .631 & \zqcn.159 & \zqcn.125 & \zqco.106 & .0986 & .101 & .110 & .120 & .0902 \\
\cline{2-26}
 & \method (ours) & \zqcn17.4 & \zqcm20.0 & \zqcm22.3 & \zqcm24.5 & \zqcm26.3 & \zqco27.7 & 29.0 & 28.5 & \zqcm.547 & \zqcm.655 & \zqcm.738 & \zqcm.803 & \zqcm.846 & .874 & .894 & .877 & \zqcm.113 & \zqcm.0840 & \zqcm.0642 & \zqcm.0488 & \zqcm.0385 & \zqcm.0317 & \zqcm.0268 & \zqcm.0312 \\
\bottomrule
\end{tabular}%
}
\end{table*}

\begin{table*}[t]
\caption{\textbf{Tanks and Temples.} We report every metric as the mean over the two scenes.}
\label{zqrol}
\centering
\footnotesize
\setlength{\tabcolsep}{1.5pt}%
\adjustbox{max width=\linewidth}{%
\begin{tabular}{@{}c@{\hspace{3pt}}l||cccccccc|cccccccc|cccccccc|cccccccc}
\toprule
 & & \multicolumn{8}{c|}{LPIPS$\downarrow$} & \multicolumn{8}{c|}{PSNR$\uparrow$} & \multicolumn{8}{c|}{SSIM$\uparrow$} & \multicolumn{8}{c}{DISTS$\downarrow$} \\
 & Input views & 2 & 4 & 8 & 16 & 32 & 64 & 128 & all & 2 & 4 & 8 & 16 & 32 & 64 & 128 & all & 2 & 4 & 8 & 16 & 32 & 64 & 128 & all & 2 & 4 & 8 & 16 & 32 & 64 & 128 & all \\
\hline
\multirow{5}{*}{\rotatebox[origin=c]{90}{\scriptsize\textit{SSO}}} & 3DGS~\cite{zqrfz} & .683 & .652 & .615 & .469 & .357 & .271 & .231 & .201 & 9.43 & 10.6 & 11.8 & 14.9 & 17.5 & 20.2 & 22.2 & 23.8 & .225 & .251 & .281 & .492 & .641 & .755 & .813 & .853 & .371 & .327 & .327 & .220 & .141 & .0908 & .0676 & .0535 \\
 & Mip-Splatting~\cite{zqrra} & .680 & .651 & .614 & .485 & .357 & .261 & .216 & .185 & 9.38 & 10.5 & 11.8 & 14.5 & 17.3 & 20.0 & 22.0 & \zqco23.9 & .212 & .235 & .272 & .467 & .629 & .749 & .819 & .860 & .369 & .328 & .333 & .236 & .151 & .0947 & .0671 & .0505 \\
 & 3DGS-MCMC~\cite{zqrgb} & .685 & .653 & .626 & .438 & .314 & \zqco.230 & .197 & .171 & 8.84 & 10.0 & 11.1 & 15.3 & 18.2 & \zqcn21.2 & \zqcm23.4 & \zqcm24.8 & .192 & .242 & .261 & .511 & .667 & \zqcn.782 & \zqcm.840 & \zqcm.873 & .392 & .319 & .304 & .199 & .123 & .0734 & .0563 & .0452 \\
 & DBS~\cite{zqrhk} & .688 & .652 & .630 & .452 & .324 & .233 & \zqco.195 & \zqco.168 & 8.90 & 10.2 & 11.1 & 15.3 & 18.2 & \zqco21.0 & \zqcn23.0 & \zqcm24.8 & .213 & .258 & .270 & .515 & .661 & .776 & .832 & \zqcn.872 & .375 & .290 & .291 & .202 & .123 & \zqco.0723 & \zqcn.0535 & \zqco.0432 \\
 & Zip-NeRF~\cite{zqrp} & .654 & .635 & .599 & .490 & .335 & \zqcn.227 & \zqcn.183 & \zqcn.157 & 11.2 & 10.8 & 11.6 & 14.1 & 17.7 & 20.7 & \zqco22.9 & \zqcm24.8 & .344 & .313 & .337 & .484 & .653 & \zqco.779 & \zqco.834 & \zqco.868 & .384 & .283 & .281 & .242 & .147 & .0834 & .0587 & .0448 \\
\hline
\multirow{6}{*}{\rotatebox[origin=c]{90}{\scriptsize\textit{Regression}}} & LaCT~\cite{zqrrl} & .699 & .623 & .478 & \zqcn.347 & \zqcn.294 & .265 & .257 & .178 & 12.0 & 13.0 & 15.5 & 18.1 & \zqcn19.6 & 20.9 & 21.7 & \zqco23.9 & .414 & .427 & .492 & .594 & .648 & .684 & .699 & .789 & .512 & .399 & .254 & .137 & \zqco.0966 & .0801 & .0758 & \zqcn.0406 \\
 & tttLRM~\cite{zqrpw} & .677 & .597 & \zqco.429 & \zqco.355 & .305 & .271 & .256 & .196 & 8.62 & 12.9 & \zqco16.5 & \zqcn18.3 & \zqco19.4 & 20.3 & 20.6 & 22.3 & .366 & .425 & \zqcn.551 & .619 & .664 & .702 & .724 & .788 & .460 & .356 & .197 & .142 & .113 & .0975 & .0860 & .0594 \\
 & LagerNVS~\cite{zqrmu} & .581 & \zqco.515 & .457 & .421 & .395 & .383 & .390 & .343 & \zqcm14.4 & \zqcm15.7 & \zqcn17.1 & 18.1 & 18.7 & 18.9 & 18.4 & 20.1 & \zqcm.469 & \zqcn.484 & .514 & .536 & .551 & .553 & .537 & .594 & .371 & .262 & .194 & .163 & .137 & .123 & .118 & .0997 \\
 & ReSplat~\cite{zqrqq} & .650 & .564 & .444 & .356 & \zqco.299 & .261 & .257 & .216 & 12.1 & \zqco14.3 & 16.4 & \zqco18.2 & 19.2 & 19.9 & 20.0 & 21.4 & .417 & .464 & \zqco.549 & \zqcn.630 & \zqcn.684 & .718 & .728 & .770 & .364 & .279 & .177 & .127 & .104 & .0855 & .0847 & .0667 \\
 & Long-LRM~\cite{zqrbk} & .697 & .661 & .601 & .441 & .372 & .299 & .253 & .236 & 6.58 & 8.26 & 11.8 & 16.6 & 18.4 & 19.9 & 21.1 & 21.6 & .363 & .365 & .411 & .536 & .598 & .668 & .721 & .742 & .544 & .465 & .412 & .224 & .160 & .110 & .0849 & .0766 \\
 & MVP~\cite{zqrfu} & .694 & .603 & .457 & .359 & \zqco.299 & .243 & .210 & .179 & 11.8 & \zqco14.3 & 16.3 & 18.0 & 19.3 & 20.7 & 21.8 & 22.7 & \zqco.419 & \zqco.474 & .546 & \zqco.621 & \zqco.674 & .728 & .771 & .807 & .466 & .369 & .220 & .150 & .115 & .0851 & .0706 & .0555 \\
\hline
\multirow{4}{*}{\rotatebox[origin=c]{90}{\scriptsize\textit{Diffusion}}} & RoGe~\cite{zqrgl} & \zqco.578 & .531 & .496 & .476 & .457 & .461 & .497 & .225 & 12.7 & 13.7 & 15.1 & 15.9 & 16.5 & 16.4 & 15.3 & 19.5 & .383 & .411 & .447 & .472 & .491 & .487 & .455 & .628 & .250 & .213 & .189 & .176 & .162 & .164 & .190 & .0476 \\
 & FrameCrafter~\cite{zqrqh} & .633 & .530 & .457 & .375 & .324 & .278 & .257 & .244 & 10.7 & 12.6 & 14.2 & 16.0 & 17.0 & 17.9 & 18.4 & 18.8 & .307 & .362 & .408 & .465 & .502 & .541 & .551 & .569 & \zqco.224 & \zqco.161 & \zqcn.125 & \zqcn.0943 & \zqcn.0767 & \zqcn.0630 & \zqco.0544 & .0508 \\
 & SEVA~\cite{zqrrv} & \zqco.578 & .537 & .487 & .456 & .425 & .422 & .435 & .305 & 11.9 & 12.5 & 13.3 & 13.8 & 14.4 & 14.6 & 14.3 & 16.9 & .355 & .371 & .381 & .385 & .400 & .413 & .406 & .501 & \zqcn.201 & .163 & .132 & \zqco.112 & .100 & .108 & .114 & .0658 \\
 & GenRec~\cite{zqrba} & \zqcn.543 & \zqcn.465 & \zqcn.428 & .411 & .408 & .422 & .454 & .360 & \zqco13.0 & \zqcn14.9 & 15.9 & 16.3 & 16.4 & 15.8 & 14.8 & 17.5 & .406 & .464 & .487 & .502 & .504 & .490 & .466 & .558 & \zqcn.201 & \zqcn.151 & \zqco.126 & .116 & .114 & .119 & .136 & .0942 \\
\cline{2-34}
 & \method (ours) & \zqcm.432 & \zqcm.337 & \zqcm.255 & \zqcm.204 & \zqcm.168 & \zqcm.141 & \zqcm.123 & \zqcm.118 & \zqcn13.7 & \zqcm15.7 & \zqcm17.9 & \zqcm19.8 & \zqcm21.2 & \zqcm22.3 & \zqcm23.4 & \zqcn24.5 & \zqcn.424 & \zqcm.517 & \zqcm.624 & \zqcm.705 & \zqcm.760 & \zqcm.805 & \zqcn.836 & .851 & \zqcm.133 & \zqcm.0975 & \zqcm.0704 & \zqcm.0540 & \zqcm.0437 & \zqcm.0354 & \zqcm.0302 & \zqcm.0270 \\
\bottomrule
\end{tabular}%
}
\end{table*}

\input{t045.tex}
In addition to the 2 to 128 view setting of \cref{zqrei}, we report results with all available training images of each scene as an upper bound.
In this dense setting, SSO methods train on all input views.
Regression and diffusion methods have a limited context, so we assign each test view the 64 input views that see the most of it.
To rank the input views without test-view depth, we unproject the confident depth of every input view into a shared point cloud, keep only the points visible from the test camera, and score each input view by the fraction of these points that it also sees.
The ranking uses only the test camera, never test pixels, and ties go to the nearer camera.
Methods with a shorter context choose a subset of these 64 views (\cref{zqrlq}), and test views with the same set of 64 input views are grouped for inference.

\Cref{zqrom} contains the LPIPS values of the sparse-to-dense setting in~\cref{zqrei}, and \cref{zqrej} shows the same setting under MIND.
We also report PSNR, SSIM, and DISTS in \cref{zqrok,zqroj}, and every metric on Tanks and Temples in \cref{zqrol}.
PSNR rewards the mean of the plausible views~\cite{zqru}, so it orders the methods differently from the perceptual metrics: regression methods lead with 2 inputs, and SSO methods lead on PSNR and SSIM once the input views are dense.

\clearpage
\section{Generation}
\label{zqrlf}
\label{zqrll}

We evaluate generation on the Orbia benchmark~\cite{zqrhr}, which measures how well a model generates a 3D-consistent world.
Its six tiers are camera control, visual quality, input preservation, content persistence, 3D consistency, and temporal stability.
We compare \method with text-, action-, and camera-conditioned models on each tier.

\zqbx{Benchmark.}
Orbia consists of 720 cases that prompt the model with an input image, caption, and camera trajectory. The camera trajectory starts at the input image, leaves the input view to an unseen portion, and returns at the end. There are 480 short cases of 357 frames and 240 long cases of 961 frames, at 1280×720 and 16 frames per second.

\zqbx{Setup.}
\method generates each case with one hierarchical rollout (\cref{zqrde}) at the benchmark's resolution.
The input image is the only input view, every later pose of the trajectory is a target view, and the text is the case's caption.
The rollout has 16 keyframes, and it orders the keyframes and the views of each segment by bit reversal.
We estimate the metric depth of the input view with MoGe-2~\cite{zqrps}, which sets the scene units and provides 16 scale anchors.
Only the 330 Unreal Engine and ScanNet++ cases have metric poses, so we rescale the poses of the other cases to these units.
The video is the input image followed by one generated view per pose, and we score all 720 videos with Orbia's evaluator.

\zqbx{Baselines.}
We compare with the 29 models on the public Orbia leaderboard: 8 text-conditioned, 3 action-conditioned, and 18 camera-conditioned.
Orbia released the generated videos of 24 of them, and we score these videos with the same evaluator and settings as \method.
For the other five (Kling3.0, Seedance2.5, HappyOyster, Genie3, and Hy-Nomas), we report the leaderboard scores, marked with $^*$ in \cref{zqrnm}.

\zqbx{Re-scoring.}
Our scores for the 24 baselines differ from the leaderboard mainly because of one change to the evaluator.
One of the 3D consistency metrics reconstructs each video as Gaussian splats, renders held-out frames, and compares the renders with the video.
The leaderboard's evaluator rendered these frames with the benchmark's camera intrinsics, although the reconstruction was built with intrinsics estimated from the video.
When the two differ, the renders are misaligned with the frames they are compared with, and the metric penalizes a video that is consistent.
We reported this mismatch to the Orbia authors and contributed an option that renders with the estimated intrinsics, which is now part of the official evaluator; we use it for every video we score.
The public leaderboard has not been re-scored with this option at the time of writing, so its 3D consistency scores are lower than ours.
Compared with the leaderboard, the 24 baselines gain 2.0 to 5.1 points on 3D consistency and at most .7 overall, except EVOKE, which gains 1.2 overall.
Their other tiers change by at most .5, again except EVOKE, whose released videos appear to differ from its leaderboard entry (camera control rises by 2.9).
The five leaderboard scores predate the change, so their 3D consistency is likely underestimated.

\zqbx{\method gains most on control, persistence, and input preservation.}
\method has the highest camera control, content persistence, input preservation, and temporal stability of any model.
Its lead over the next model is 7.5 on camera control, 6.1 on content persistence, 5.4 on input preservation, and 4.3 on temporal stability.
\method is the most stable although it generates views out of temporal order, perhaps because every view attends to the input view and to the same keyframes, so errors do not accumulate along the trajectory.

\zqbx{\method trails on visual quality.}
Six of the eight text-conditioned models score higher, though \method is above every camera- and action-conditioned model except Hy-Nomas.
Text-conditioned models tend to lead this tier despite lower camera control and input preservation.

\zqbx{\method performs well on 3D consistency.}
\method performs well on 3D consistency but is outperformed by Cosmos3-Super, LTX2.5, and HunyuanVideo1.5.
Their videos do not follow the camera trajectory and usually cover a much smaller part of the scene.
Videos with less camera motion tend to score higher on 3D consistency, as the single-image baseline shows.

\zqbx{Single-image baseline.}
A single-image baseline (Static input) repeats the input frame for every video frame, as would a model that ignores the camera conditioning and shows a static scene throughout.
It outperforms all models on visual quality, content persistence, and 3D consistency.
This follows from how the tiers are scored, not from a bug: a single image is perfectly internally consistent.
The tiers should therefore be read together, and their aggregation and reporting could be improved to handle such videos.

\begin{table*}[b]
\centering
\caption{\textbf{Comparison on Orbia~\cite{zqrhr}.}
We group models by control signal and score each baseline with released videos using the same evaluator and settings as \method (\cref{zqrll}).
Ranks are over all rows, including the static baseline.
$^*$No videos were released, so we report the leaderboard score, which predates the estimated-intrinsics option and likely underestimates 3D consistency.
$^\dagger$The input image repeated for every frame of the requested trajectory.}
\label{zqrnm}
\footnotesize
\setlength{\tabcolsep}{4pt}%
\newcolumntype{Y}{>{\centering\arraybackslash}X}%
\begin{tabularx}{\linewidth}{@{}c@{\hspace{3pt}}l@{\hspace{6pt}}c||*{6}{Y}|Y}
\toprule
 & & & \multicolumn{6}{c|}{Evaluation Tiers} & \\ \cline{4-9}
 & Method & Size (B) & \makecell{Camera\\Control$\uparrow$} & \makecell{Visual\\Quality$\uparrow$} & \makecell{Input\\Preservation$\uparrow$} & \makecell{Content\\Persistence$\uparrow$} & \makecell{3D\\Consistency$\uparrow$} & \makecell{Temporal\\Stability$\uparrow$} & Overall$\uparrow$ \\ \hline
\multirow{8}{*}{\rotatebox[origin=c]{90}{\scriptsize\textit{Text}}} & LongCat~\cite{zqrht} & 13.6 & 23.7 & 77.3 & 59.0 & 47.8 & 68.0 & 73.8 & 57.5 \\
 & Wan2.7~\cite{zqrpj} & -- & 31.3 & 76.4 & 66.2 & 54.4 & 68.4 & 75.3 & 60.9 \\
 & LTX2.5~\cite{zqrgz} & 22 & 26.5 & 77.9 & 64.9 & 60.3 & \zqco76.2 & 77.0 & 61.6 \\
 & MiniMax-H3~\cite{zqrhy} & 33 & 32.4 & \zqco78.1 & 63.6 & 55.8 & 74.5 & 77.1 & 62.4 \\
 & HunyuanVideo1.5~\cite{zqroy} & 8.3 & 36.1 & 77.1 & 63.2 & 57.4 & 75.7 & 78.5 & 63.6 \\
 & Cosmos3-Super~\cite{zqrig} & 64 & 27.9 & \zqcn79.0 & 66.2 & 69.6 & \zqcn79.2 & 79.3 & 64.1 \\
 & Kling3.0$^*$~\cite{zqrge} & -- & 38.6 & 77.4 & 69.1 & 63.3 & 71.3 & 79.3 & 65.2 \\
 & Seedance2.5$^*$~\cite{zqrz} & -- & 43.2 & 77.0 & 72.8 & 67.7 & 72.5 & 80.4 & 67.4 \\
\hline
\multirow{3}{*}{\rotatebox[origin=c]{90}{\scriptsize\textit{Action}}} & ABot-World~\cite{zqrfs} & 5 & 46.9 & 67.0 & 57.7 & 45.1 & 50.4 & 76.4 & 59.1 \\
 & HappyOyster$^*$~\cite{zqrd} & -- & 60.5 & 68.8 & 58.2 & 46.3 & 59.2 & 78.3 & 64.3 \\
 & Genie3$^*$~\cite{zqriq} & -- & 55.3 & 74.4 & 61.0 & 54.4 & 61.3 & 83.2 & 66.7 \\
\hline
\multirow{18}{*}{\rotatebox[origin=c]{90}{\scriptsize\textit{Camera}}} & Astra~\cite{zqrry} & 1.3 & 28.5 & 61.3 & 59.4 & 44.7 & 62.1 & 67.4 & 52.6 \\
 & FantasyWorld~\cite{zqrcg} & 14 & 39.5 & 70.7 & 63.3 & 60.2 & 68.1 & 72.6 & 61.3 \\
 & DreamX-World~\cite{zqrox} & 5 & 49.1 & 74.9 & 61.3 & 48.7 & 51.8 & 74.9 & 62.2 \\
 & Voyager~\cite{zqrfk} & 13 & 60.5 & 68.0 & 58.8 & 43.4 & 48.6 & 78.0 & 62.8 \\
 & LingBot-World v1~\cite{zqreq} & 14 & 49.3 & 73.8 & 59.7 & 50.6 & 63.0 & 75.5 & 63.2 \\
 & Cosmos3-Nano~\cite{zqrig} & 16 & 35.8 & 74.2 & 67.0 & 66.4 & 73.9 & 74.7 & 63.2 \\
 & SANA-WM~\cite{zqrsa} & 2.6 & 59.5 & 73.2 & 63.4 & 51.9 & 57.1 & 75.0 & 65.4 \\
 & HY-WorldPlay~\cite{zqrmr} & 8 & 45.4 & 72.1 & 67.1 & 69.7 & 74.1 & 77.5 & 65.9 \\
 & LingBot-World v2~\cite{zqrer} & 14 & 58.2 & 75.3 & 61.7 & 52.1 & 60.3 & 77.3 & 66.2 \\
 & AlayaWorld~\cite{zqrow} & 15 & 61.5 & 71.0 & 70.5 & 56.3 & 62.2 & 76.3 & 67.3 \\
 & Hy-Nomas$^*$~\cite{zqrbp} & 8.6 & 58.2 & 77.4 & 62.1 & 57.3 & 62.3 & 78.4 & 67.8 \\
 & Matrix game 3.5~\cite{zqrja} & 5 & 64.3 & 74.0 & 67.3 & 60.9 & 58.0 & 76.5 & 68.5 \\
 & GEN3C~\cite{zqrjc} & 7 & 75.5 & 67.5 & 75.5 & 68.6 & 64.2 & 78.9 & 72.4 \\
 & Echo-WM~\cite{zqrrn} & 22 & 70.8 & 75.0 & 66.2 & 61.5 & 69.4 & 82.7 & 72.7 \\
 & EVOKE~\cite{zqrqw} & 14 & 69.4 & 76.3 & 69.6 & 67.3 & 70.8 & 83.4 & 73.9 \\
 & Lyra2~\cite{zqrmh} & 14 & \zqco81.6 & 71.3 & 68.9 & 70.2 & 65.4 & 82.3 & 75.1 \\
 & SolarWM-H3~\cite{zqrfl} & 33 & 80.1 & 74.7 & 69.5 & 70.3 & 72.7 & 84.1 & \zqco76.8 \\
 & WorldCrafter-Fast~\cite{zqrrg} & -- & \zqcn85.8 & 73.3 & \zqco78.2 & \zqco84.8 & 74.7 & \zqcn86.8 & \zqcn80.9 \\
\hline
 & Static input$^\dagger$ & -- & 19.0 & \zqcm80.2 & \zqcn81.0 & \zqcm98.9 & \zqcm93.0 & \zqco84.4 & 69.0 \\
\hline
 & \method (ours) & 14 & \zqcm93.3 & 77.0 & \zqcm83.6 & \zqcn90.9 & 75.3 & \zqcm91.1 & \zqcm85.8 \\
\bottomrule
\end{tabularx}
\end{table*}

\clearpage
\section{View synthesis as pretraining for 3D}
\label{zqrlc}
\renewcommand{\dblfloatpagefraction}{0.95}%
\begin{table}[t]
\caption{\textbf{Tasks of \method-3D as block sequences.}
The model takes the inputs and generates the outputs in order.
Every image and depth map carries its camera.}
\label{zqrns}
\centering
\footnotesize
\adjustbox{max width=\linewidth}{
\setlength{\tabcolsep}{4pt}
\begin{tabular}{@{}lll@{}}
\toprule
Task & Inputs & Outputs \\
\midrule
View synthesis & text, images, or both & images \\
Depth estimation & images & depth maps \\
Gaussian reconstruction & images & depth maps and per-pixel Gaussians \\
View densification & images & images, then Gaussians of all views \\
Depth to views & text and depth maps & images \\
\bottomrule
\end{tabular}
}
\end{table}

\begin{figure}[t]
\centering
\input{t034.tex}
\begin{prebuilt}{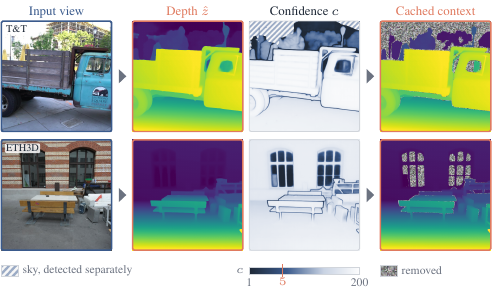}\end{prebuilt}
\input{t015.tex}
\label{zqrdl}
\end{figure}

\method-3D is our 14B \method model post-trained to predict depth maps and 3D Gaussians from posed images and to generate views from posed depth maps and text (\cref{zqrkd}).
It is a single multimodal model: text, images, and depth maps are blocks of one sequence, and the inputs and the order of the sequence define the task (\cref{zqrns}).
Depth maps can thus be outputs, as in reconstruction, or inputs, as in depth-conditioned generation.
Explicit 3D data are scarce, and we find that view synthesis is a strong pretraining task for 3D (\cref{zqrih}).
\Cref{zqrks} describes the model, and \cref{zqrki} evaluates it on depth estimation, Gaussian splat reconstruction, and depth to views.

\subsection{\method-3D}
\label{zqrks}
\method-3D adds depth maps as a new block type (\cref{zqrkd}).
Text encoding, image tokenization, camera conditioning, and the backbone are unchanged (\cref{zqrli}).

\subsubsection{Depth estimation}
\label{zqrkp}
We add depth input and output heads to the backbone and represent log-depth in pixel space, without a VAE.
Training at scale needs real depth from sensors and multi-view stereo, which is often sparse, and a VAE latent would mix valid pixels with invalid ones.
In pixel space, we leave invalid pixels out of the loss and replace them with noise in the input.
We split a depth map into $16\times16$ patches, so it has as many tokens as the image latent of its view.

For depth estimation, the sequence holds all posed images first, as clean inputs, and then the depth maps, one block each.
A depth map to be estimated enters as pure noise ($t = 1$) with its camera, as an image does at the start of sampling.
A light dense head regresses its depth and confidence in one step from the posed images and the preceding depth blocks.
More denoising steps do not improve depth (\cref{zqrij}).
We append the finished depth block to the sequence and KV-cache it, so later views see the geometry already reconstructed.
An error in one depth map can therefore propagate through the rest of the rollout.
Two-pass scheduled sampling during training and confidence filtering of the context at inference reduce this (\cref{zqrkq}).

\phantomsection\label{zqrii}\zqbx{Depth loss.}
We train depth with a confidence-weighted L1 loss in log-depth, following VGGT~\cite{zqrpu}.
The depth head predicts a confidence $c_i = 1 + \exp(s_i)$ from a logit $s_i$ at each pixel $i$.
With $r_i = \log\hat z_i - \log z_i$ the log-depth error of the predicted depth $\hat z_i$, $V$ the pixels with valid ground truth, and $P$ the pairs of horizontally or vertically adjacent pixels in $V$, the loss is
\begin{equation}
\begin{aligned}
\mathcal{L}_\text{conf} &= \frac{1}{|V|}\sum_{i \in V}\bigl(c_i\lvert r_i\rvert - \alpha\log c_i\bigr), \\
\mathcal{L}_\text{grad} &= \frac{1}{|P|}\sum_{(i,j) \in P}\frac{c_i + c_j}{2}\,\lvert r_i - r_j\rvert, \\
\mathcal{L}_\text{depth} &= \lambda\,(\mathcal{L}_\text{conf} + \beta\,\mathcal{L}_\text{grad}),
\end{aligned}
\label{eq:supp-conf-l1}
\end{equation}
with $\alpha = 0.2$, $\beta = 1$, and $\lambda = 0.15$.
The term $-\alpha\log c_i$ keeps the model from setting every confidence to its minimum.
$\mathcal{L}_\text{grad}$ is a gradient-matching term: since $r_i - r_j = (\log\hat z_i - \log\hat z_j) - (\log z_i - \log z_j)$, it compares the log-depth difference between neighboring pixels with that of the ground truth.
It penalizes blurred edges and uneven planes, which a per-pixel error barely registers.

\subsubsection{Gaussian reconstruction}
\label{zqrkr}
We unproject the predicted depth into 3D, and a Gaussian branch predicts per-pixel color, opacity, scale, rotation, and a position offset.
The offset is a bounded displacement along the pixel's camera ray, the scale is relative to the pixel footprint at the predicted depth, and the color is a residual on the pixel color.
A lightweight convolutional branch refines these Gaussians at full image resolution, with five $3\times3$ layers of up to 64 channels and about 84k parameters.
It takes the image, the predicted Gaussians, and the predicted depth with its spatial gradients and confidence, and outputs a residual on scale, rotation, opacity, and color.
The depth gradients mark discontinuities, which image edges alone do not separate from texture, and the confidence marks unreliable depth; both show where a Gaussian's shape and opacity should change.
The Gaussians of all input views form a scene that renders at novel cameras without per-scene optimization.
In training and at inference, we merge the Gaussians in each voxel (of side 0.002 in a frame normalized to unit scene size) into one: position, color, and rotation are opacity-weighted means, the scale matches their second moment, and the opacity is $1 - \prod_k (1 - \alpha_k)$.
Voxels whose Gaussian centers spread by more than half the side stay unmerged.

\phantomsection\label{zqrik}\zqbx{Gaussian loss.}
We render the predicted Gaussians at held-out views of the scene and at up to eight input views, and compare each render $\hat I_v$ with its image $I_v$.
For each group $G$ of rendered views of a scene, held-out or input, the image loss is
\begin{equation}
\begin{aligned}
\mathcal{L}_\text{img}^G = {}&\frac{1}{|M_G|}\sum_{p \in M_G}\bigl(\lvert\hat I_p - I_p\rvert + \operatorname{LPIPS}_p\bigr) \\
&+ \frac{\gamma}{|G|}\sum_{v \in G}\bigl(1 - \operatorname{SSIM}(\hat I_v, I_v)\bigr),
\end{aligned}
\label{eq:supp-gs-img}
\end{equation}
where $\lvert\hat I_p - I_p\rvert$ is averaged over the color channels, $\operatorname{LPIPS}_p$ is the spatial LPIPS map with VGG features~\cite{zqrri}, and $\gamma = 0.2$.
$M_G$ pools the supervised pixels of all views in $G$: pixels with valid ground-truth depth, at held-out views only those visible in at least one input view, as in scoring (\cref{zqrka}).
L1 and LPIPS therefore weight every supervised pixel of the group equally, whereas SSIM~\cite{zqrpk} weights every view equally.
We compute SSIM over the whole image, with the pixels outside $M_G$ set to the ground truth.

Two regularizers act on the Gaussians. Each scale is predicted as $e^{r}$ times the pixel footprint, and $\mathcal{L}_\text{scale}$ penalizes the distance of $r$ from $[-4, 2.5]$, so scales between 0.02 and 12 footprints are free. $\mathcal{L}_\text{vol}$ is the mean product of the three scales of a Gaussian in a frame normalized to unit scene size, which penalizes Gaussians that are large along every axis.
The Gaussian loss is
\begin{equation}
\mathcal{L}_\text{GS} = \mu\bigl(\tfrac12\,\mathcal{L}_\text{img}^\text{held} + \tfrac12\,\mathcal{L}_\text{img}^\text{in} + \beta_s\,\mathcal{L}_\text{scale} + \beta_v\,\mathcal{L}_\text{vol}\bigr),
\label{eq:supp-gs-loss}
\end{equation}
with $\mu = 0.1$, $\beta_s = 0.1$, and $\beta_v = 10^4$, where each term is averaged over the scenes of a batch.
Before weighting, we cap each term: a term $T$ above its cap $\tau$ is multiplied by $\tau/T$ under a stop-gradient, so it contributes $\tau$ and keeps its gradient direction.
The caps are $\tau = 1$ for each of L1, LPIPS, and $1 - \operatorname{SSIM}$, 5 for $\mathcal{L}_\text{scale}$, and .01 for $\mathcal{L}_\text{vol}$. They bound the update when the predicted scales of a few Gaussians diverge, without skipping it.
The gradient of $\mathcal{L}_\text{GS}$ trains the Gaussian branch at full strength but reaches the backbone scaled by 0.1, to limit its effect on depth.

\subsubsection{Depth to views}
\label{zqrko}
In depth to views, the inputs are a text prompt and the posed depth maps of the requested views, and the outputs are their images.
The model generates each image by diffusion as in view synthesis (\cref{zqrjx}), conditioned on the prompt, all depth maps, and the images generated before it.
The depth maps fix the geometry, the prompt sets the appearance, and the earlier images keep it consistent across views.
The task adds no parameters: depth enters through the input head used for reconstruction.

\subsubsection{Training and inference details}
\label{zqrkq}
\phantomsection\label{zqrkt}\zqbx{Post-training.}
We initialize the backbone from view-synthesis pretraining and train the reconstruction heads from scratch.
We train in four stages, with the depth loss (\cref{eq:supp-conf-l1}) on depth estimation throughout and the Gaussian loss (\cref{eq:supp-gs-loss}) on Gaussian reconstruction from the third stage on.
Depth supervision uses about 800k real and synthetic posed sequences from public and internal datasets.
They cover indoor and outdoor scenes, driving, and objects, with depth from sensors, multi-view stereo, or rendering.

\zqbx{Task mixture.}
Each batch holds sequences of one task.
The first stage trains on 80\% depth estimation and 20\% view synthesis, with ground-truth depth as context (teacher forcing), so that the model quickly learns to read and predict depth.
The second stage keeps this mixture and adds two-pass scheduled sampling (\cref{zqril}).
The third stage adds the Gaussian losses and the joint generation of images and depth maps: 60\% depth estimation, 20\% view synthesis, and 20\% joint generation.
The fourth stage adds depth to views: 42\% depth estimation, 30\% depth to views, 14\% view synthesis, and 14\% joint generation.

Depth estimation sequences have 4, 8, 16, or 32 views at 16 resolutions from $256\times256$ to $720\times1280$, and two thirds are at most 512 pixels on the long side.
Joint generation takes a caption and generates the images and depth maps of 9 to 24 views, alternating per view or per group of views. It supports real-time generation that alternates between modalities and is not evaluated in this paper.
View synthesis batches, which preserve the model's view synthesis (\cref{zqrkj}), replay the mixture of the last pretraining phase, text-to-image included, with the same data, view counts, and resolutions (\cref{zqrjq}).
Half of the depth-to-views batches hold posed sequences with their dataset depth: 8 to 32 views at the resolutions of depth estimation.
The other half hold single images with depth from MoGe-2~\cite{zqrps}, videos with depth predicted by an earlier checkpoint, and rendered dynamic scenes.
We drop their captions with probability .1 and train their images with teacher forcing as in view synthesis (\cref{zqrme}).

\zqbx{Optimization.}
We keep the optimizer, weight decay, and gradient clipping of pretraining (\cref{zqrnh}).
The peak learning rate is $1.4\times10^{-5}$ on batches with depth, for the backbone and the heads, and $2.6\times10^{-6}$ on view synthesis batches.
We train on 144 GPUs and keep an EMA of the weights with decay .9998.
Post-training takes about one week.

\phantomsection\label{zqril}\zqbx{Training with imperfect depth context.}
We train depth estimation with teacher forcing: all depth maps of a sequence are predicted in one pass, each from the ground-truth depth of the views before it.
At inference, later views see the model's own predictions, whose errors never appear in training.
We therefore also train on these predictions with two-pass scheduled sampling~\cite{zqrq,zqrhw,zqrcb} (\cref{zqrnc}).
On every depth batch, a first forward pass without gradients predicts all depth maps with teacher forcing, using the current weights and skipping the rendering losses.
We then tokenize the batch again and replace the context block of each predicted view with its predicted log-depth, independently with a fixed probability of .5.
The training pass runs on this sequence, so a view attends to a mix of ground-truth and predicted depth for the views before it.
We use a single first pass, so each prediction is made from ground-truth context and its error does not compound as in a full rollout.
The first pass adds one forward pass per depth batch.

\phantomsection\label{zqrim}\zqbx{Context filtering.}
At inference, before a predicted depth block is cached, we remove the pixels that are likely wrong.
Pixels with confidence (\cref{eq:supp-conf-l1}) below 5 and sky pixels, detected with EoMT~\cite{zqrga}, are replaced with noise, the same input the model receives for pixels without ground-truth depth during training. Later views therefore treat them as unknown rather than as wrong geometry (\cref{zqrdl}).
Sky is removed regardless of confidence: it has no ground-truth depth, so neither its depth nor its confidence is supervised.
The filtering changes only what later views condition on, not the predicted depth that is evaluated.

\subsection{Experiments}
\label{zqrki}
This section gives the protocols and complete results behind \cref{zqrnj,zqrmv,zqrck}.
The depth and Gaussian results use one checkpoint from the end of the third training stage (\cref{zqrkt}), which also generates the views for densification. The \method-3D$^\dagger$ row of \cref{zqrnj} uses an earlier checkpoint of the same stage.
The depth-to-views results use a checkpoint from the fourth stage, and the view-synthesis comparison another checkpoint from the third.

\subsubsection{Depth estimation}
\label{zqrla}
\begin{table*}[t]
\caption{\textbf{Depth estimation metrics.} We report threshold accuracy and relative-error AUC, which complement the AbsRel of \cref{zqrnj}.
With ground-truth cameras, \method-3D has the best average on all four metrics.
$\pi^4$ and UGG are not in \cref{zqrnj}; \cref{zqrla} gives their AbsRel.
}
\label{zqrnw}
\centering
\footnotesize
\adjustbox{max width=\linewidth}{%
\setlength{\tabcolsep}{3pt}%
\renewcommand{\arraystretch}{1.2}%
\begin{tabular}{@{}c@{\hspace{3pt}}l@{\hspace{5pt}}||ccccccc|c|ccccccc|c@{}}
\toprule
 & & \multicolumn{8}{c|}{$\bm{\delta_1}{\uparrow}$} & \multicolumn{8}{c}{$\bm{\delta_{1.15}}{\uparrow}$} \\
 & Method & DTU & ETH3D & KITTI & NRGBD & 7-Scenes & T\&T & ScanNet & Avg. & DTU & ETH3D & KITTI & NRGBD & 7-Scenes & T\&T & ScanNet & Avg. \\ \hline
\multirow{4}{*}{\rotatebox[origin=c]{90}{\fontsize{6}{6.5}\selectfont\itshape\shortstack{Without\\GT pose}}} & VGGT-$\Omega$ 1B~\cite{zqrpx} & \zqcn.986 & \zqcm.998 & .939 & \zqco.992 & .943 & \zqco.952 & .987 & .971 & \zqcn.981 & \zqcn.995 & .829 & .988 & .920 & \zqcn.942 & \zqco.977 & .947 \\
 & $\pi^3$~\cite{zqrpt} & \zqcm.987 & \zqcn.997 & .951 & \zqcn.993 & \zqcm.966 & \zqcn.953 & \zqcm.995 & \zqco.977 & \zqcm.982 & \zqco.993 & \zqco.872 & \zqco.990 & \zqcn.949 & \zqcn.942 & \zqcm.991 & \zqco.960 \\
 & $\pi^4$~\cite{zqrpv} & \zqcn.986 & \zqcm.998 & \zqco.953 & \zqco.992 & \zqco.963 & \zqcn.953 & \zqco.992 & \zqco.977 & \zqcm.982 & \zqco.993 & .866 & .988 & \zqco.944 & \zqcm.944 & \zqcn.987 & .958 \\
 & UGG~\cite{zqrgd} & .685 & .724 & .609 & .840 & .896 & .566 & .625 & .707 & .519 & .569 & .454 & .695 & .773 & .388 & .458 & .551 \\
\hline
\multirow{4}{*}{\rotatebox[origin=c]{90}{\fontsize{6}{6.5}\selectfont\itshape\shortstack{With\\GT pose}}} & MapAnything~\cite{zqrfy} & \zqcn.986 & .987 & .865 & .989 & .959 & \zqcn.953 & .984 & .961 & .978 & .968 & .718 & .983 & .938 & \zqco.940 & .970 & .928 \\
 & DA3~\cite{zqrhd} & \zqco.985 & \zqco.994 & .926 & .988 & .946 & .949 & .987 & .968 & \zqco.980 & .988 & .815 & .984 & .923 & .938 & \zqco.977 & .943 \\
 & $\pi^3$X~\cite{zqrpt} & \zqcn.986 & \zqcm.998 & \zqcn.959 & \zqcn.993 & \zqcn.965 & \zqcm.954 & \zqcn.994 & \zqcn.978 & \zqco.980 & \zqco.993 & \zqcn.907 & \zqcn.991 & \zqcm.951 & \zqcn.942 & \zqcm.991 & \zqcn.965 \\
\cline{2-18}
 & \method-3D (ours) & \zqcm.987 & \zqcm.998 & \zqcm.966 & \zqcm.994 & \zqcm.966 & \zqcn.953 & \zqcn.994 & \zqcm.980 & \zqcm.982 & \zqcm.997 & \zqcm.925 & \zqcm.992 & \zqcm.951 & \zqcm.944 & \zqcm.991 & \zqcm.969 \\
\bottomrule\noalign{\vskip 4pt}\toprule
 & & \multicolumn{8}{c|}{\textbf{AUC@3\%}${\uparrow}$} & \multicolumn{8}{c}{\textbf{AUC@30\%}${\uparrow}$} \\
 & Method & DTU & ETH3D & KITTI & NRGBD & 7-Scenes & T\&T & ScanNet & Avg. & DTU & ETH3D & KITTI & NRGBD & 7-Scenes & T\&T & ScanNet & Avg. \\ \hline
\multirow{4}{*}{\rotatebox[origin=c]{90}{\fontsize{6}{6.5}\selectfont\itshape\shortstack{Without\\GT pose}}} & VGGT-$\Omega$ 1B~\cite{zqrpx} & .784 & \zqco.591 & .162 & .698 & .420 & .491 & .434 & .511 & .963 & \zqcn.948 & .740 & .957 & .863 & .888 & .911 & .896 \\
 & $\pi^3$~\cite{zqrpt} & .631 & .454 & \zqco.183 & .565 & .376 & .421 & \zqco.579 & .458 & .948 & .919 & \zqco.772 & .943 & \zqcn.875 & .874 & \zqco.945 & .896 \\
 & $\pi^4$~\cite{zqrpv} & .607 & .563 & .158 & \zqco.704 & .383 & \zqcn.556 & .516 & .498 & .944 & .946 & .755 & \zqco.958 & .870 & \zqcn.902 & .933 & \zqco.901 \\
 & UGG~\cite{zqrgd} & .0689 & .0802 & .0668 & .105 & .123 & .0455 & .0578 & .0782 & .492 & .530 & .441 & .633 & .688 & .390 & .442 & .516 \\
\hline
\multirow{4}{*}{\rotatebox[origin=c]{90}{\fontsize{6}{6.5}\selectfont\itshape\shortstack{With\\GT pose}}} & MapAnything~\cite{zqrfy} & .631 & .392 & .118 & .580 & .409 & .460 & .354 & .421 & .942 & .891 & .656 & .935 & \zqco.874 & .879 & .887 & .866 \\
 & DA3~\cite{zqrhd} & \zqcn.852 & \zqcn.652 & .152 & \zqcn.797 & \zqcn.454 & .524 & .445 & \zqco.554 & \zqcn.969 & \zqco.947 & .724 & \zqcn.964 & .871 & .892 & .912 & .897 \\
 & $\pi^3$X~\cite{zqrpt} & \zqco.807 & .587 & \zqcn.220 & .681 & \zqcm.457 & \zqco.555 & \zqcn.619 & \zqcn.561 & \zqco.965 & .940 & \zqcn.810 & .957 & \zqcm.894 & \zqco.894 & \zqcn.950 & \zqcn.916 \\
\cline{2-18}
 & \method-3D (ours) & \zqcm.872 & \zqcm.772 & \zqcm.262 & \zqcm.821 & \zqco.452 & \zqcm.671 & \zqcm.642 & \zqcm.642 & \zqcm.973 & \zqcm.974 & \zqcm.832 & \zqcm.975 & \zqcm.894 & \zqcm.916 & \zqcm.954 & \zqcm.931 \\
\bottomrule
\end{tabular}%
}
\end{table*}

\begin{figure*}[tp]
\centering
\input{t034.tex}
\begin{prebuilt}{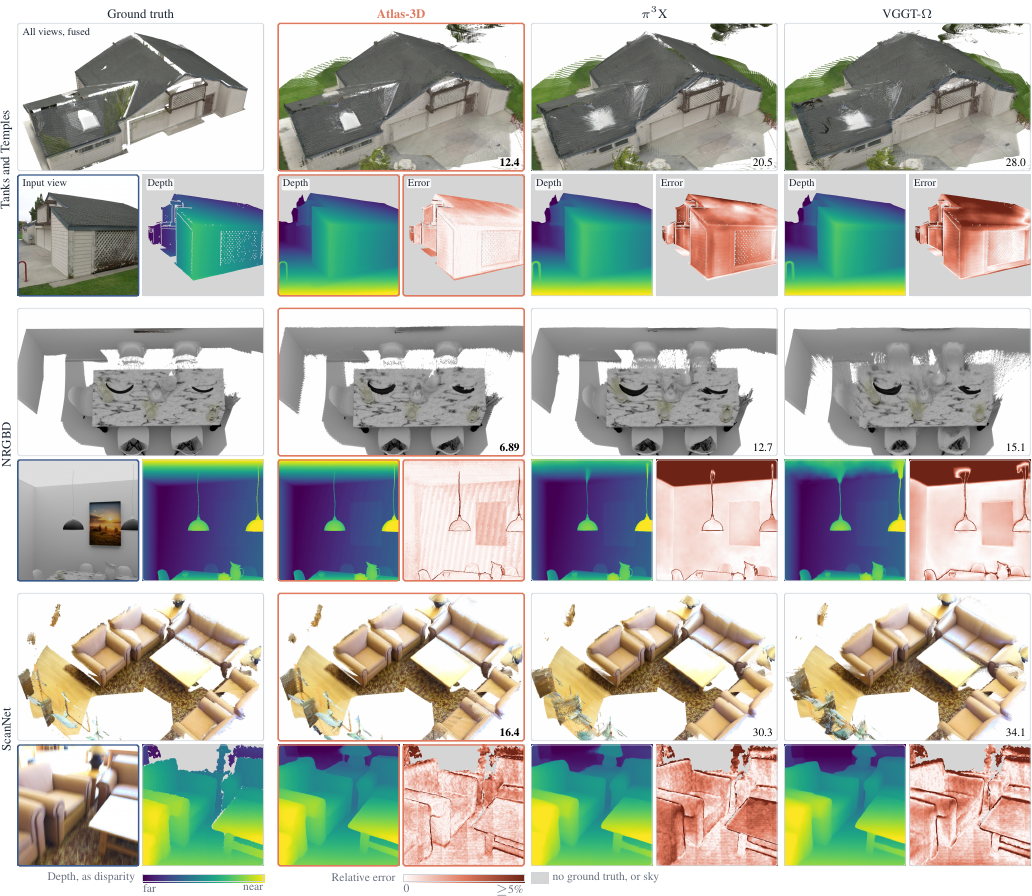}\end{prebuilt}
\input{t020.tex}
\label{zqrdp}
\end{figure*}

\zqbx{Benchmark.}
We evaluate on seven datasets: DTU~\cite{zqrfq}, ETH3D~\cite{zqrjl}, KITTI~\cite{zqres}, NRGBD~\cite{zqrk}, 7-Scenes~\cite{zqrmi}, Tanks and Temples~\cite{zqrgf}, and ScanNet~\cite{zqrbv}, with 22, 13, 11, 9, 18, 7, and 312 scenes.
Predictions are upsampled by nearest-neighbor interpolation to the native-resolution center crop.
Metrics are averaged over the scenes of each dataset, then over the datasets.

\zqbx{Metrics.}
Besides AbsRel, \cref{zqrnw} reports threshold accuracy and relative-error AUC.
Threshold accuracy is the fraction of valid pixels with $\max(\hat d/d, d/\hat d) < \tau$, for predicted depth $\hat d$ and ground truth $d$. We report $\delta_1$ ($\tau = 1.25$) and $\delta_{1.15}$ ($\tau = 1.15$).
AUC@3\% and AUC@30\% integrate the fraction of pixels below a relative-error threshold from 0 to .03 and .30, divided by the upper limit.

\zqbx{Methods.}
\method-3D, $\pi^3$X, Depth Anything 3 (DA3), and MapAnything receive ground-truth poses and intrinsics.
VGGT-$\Omega$, $\pi^3$, $\pi^4$~\cite{zqrpv}, and UGG~\cite{zqrgd} predict depth from the images alone, and \method-3D$^\dagger$ uses the cameras estimated by VGGT-$\Omega$.
\method-3D uses sequential rollout, context filtering at confidence 5 (\cref{zqrim}), and a fixed seed.
MapAnything is evaluated without assuming metric scale, and VGGT-$\Omega$ uses the reproduction checkpoint released for benchmarking.
UGG, a video diffusion model, takes the images at its $288\times384$ resolution with seed 0. Its default disparity clipping diverges on this benchmark, so we use the 10th percentile that its code suggests for outdoor scenes.
The baseline metrics in \cref{zqrnw} come from reruns under the same scoring protocol.

\zqbx{\method-3D has the lowest depth error.}
With ground-truth cameras, \method-3D has the lowest AbsRel on all seven datasets (\cref{zqrnj}) and the best average on the four other metrics (\cref{zqrnw}).
$\pi^3$X leads on Tanks and Temples in $\delta_1$, and $\pi^3$X and DA3 lead on 7-Scenes in AUC@3\%.
\Cref{zqrdp} compares depth maps, error maps, and the point clouds fused from all views on three scenes.

\zqbx{With estimated cameras, \method-3D$^\dagger$ has the lowest average error.}
Given cameras estimated by VGGT-$\Omega$, \method-3D$^\dagger$ has lower AbsRel than VGGT-$\Omega$ on all seven datasets and the lowest average among the methods without ground-truth cameras: 33.8, against 34.3 for $\pi^4$, 35.7 for $\pi^3$, 38.2 for VGGT-$\Omega$, and 229 for UGG.
The difference from $\pi^4$ is within noise: the 95\% paired-bootstrap interval of $\pi^4$ minus \method-3D$^\dagger$ over scenes is $[-1.3, 2.3]$.
$\pi^3$ is lower on KITTI, 7-Scenes, and ScanNet, and $\pi^4$ on 7-Scenes, Tanks and Temples, and ScanNet.

UGG also unifies 2D and 3D generation and reconstruction, but its average AbsRel is at least 4.8 times that of every specialized reconstruction model. \method-3D, also a single model for both, matches or exceeds them.
\begin{table}[t]
\caption{\textbf{Confidence filtering lowers depth error.}
We report AbsRel ($\times10^{-3}$)$\downarrow$ of \method-3D with ground-truth poses under two filters of the depth context (\cref{zqrim}).
The last row is the \method-3D row of \cref{zqrnj}.}
\label{zqrnv}
\centering
\footnotesize
\adjustbox{max width=\linewidth}{
\setlength{\tabcolsep}{3pt}
\begin{tabular}{@{}l||ccccccc|c@{}}
\toprule
Context filtering & DTU & ETH3D & KITTI & NRGBD & 7-Scenes & T\&T & ScanNet & Avg. \\ \hline
Sky only & \zqcn{9.30} & \zqcn{10.8} & \zqcn{58.6} & \zqcm{7.47} & \zqcn{38.8} & \zqcn{48.2} & \zqcm{14.7} & \zqcn{26.8} \\
Sky + confidence $<5$ & \zqcm{8.90} & \zqcm{8.60} & \zqcm{56.6} & \zqcn{7.73} & \zqcm{38.5} & \zqcm{42.9} & \zqcn{14.9} & \zqcm{25.5} \\
\bottomrule
\end{tabular}
}
\end{table}

\begin{table*}[tp]
\caption{\textbf{Depth training ablations.}
We compare 5B models post-trained with each recipe (\cref{zqrkh}).
Aux.\ counts post-training updates on auxiliary image tasks, and $a+b$ means $b$ updates continued from the view-synthesis checkpoint.
SS is two-pass scheduled sampling, and confidence L1 is the confidence-weighted L1 loss (\cref{eq:supp-conf-l1}).
Colors mark the three best values per group.
}
\label{zqrnc}
\centering
\footnotesize
\adjustbox{max width=\linewidth}{
\setlength{\tabcolsep}{3.3pt}
\begin{tabular}{c@{\hspace{3pt}}l||cc|ccccc|ccccc}
\toprule
 & & \multicolumn{2}{c|}{Updates} & \multicolumn{5}{c|}{AbsRel ($\times10^{-3}$)$\downarrow$} & \multicolumn{5}{c}{Average} \\
 & Variant & Depth & Aux. & DTU & ETH3D & KITTI & NRGBD & 7-Scenes & {\scriptsize AbsRel$\downarrow$} & {\scriptsize $\delta_1\uparrow$} & {\scriptsize $\delta_{1.15}\uparrow$} & {\scriptsize AUC@3\%$\uparrow$} & {\scriptsize AUC@30\%$\uparrow$} \\ \hline
\multirow{3}{*}{\rotatebox[origin=c]{90}{\scriptsize\textit{Pretrain}}} & Random & 80k & -- & \zqco{69.4} & \zqco{149} & \zqco{191} & \zqco{149} & \zqco{124} & \zqco{136} & \zqco{.811} & \zqco{.661} & \zqco{.101} & \zqco{.606} \\
 & Text-to-image & 80k & 20k & \zqcn{53.8} & \zqcn{102} & \zqcm{123} & \zqcn{75.7} & \zqcn{84.1} & \zqcn{87.7} & \zqcn{.925} & \zqcn{.834} & \zqcn{.158} & \zqcn{.738} \\
 & View synthesis & 80k & 20k & \zqcm{19.3} & \zqcm{26.1} & \zqcn{185} & \zqcm{28.5} & \zqcm{56.2} & \zqcm{63.0} & \zqcm{.926} & \zqcm{.877} & \zqcm{.363} & \zqcm{.820} \\
\hline
\multirow{3}{*}{\rotatebox[origin=c]{90}{\scriptsize\textit{Continue}}} & Continued training & 80k+80k & 20k+20k & \zqco{16.8} & \zqco{26.6} & \zqco{166} & \zqcn{23.7} & \zqco{51.0} & \zqco{56.8} & \zqco{.938} & \zqco{.891} & \zqcn{.401} & \zqco{.837} \\
 & Two-pass SS & 80k+80k & 20k+20k & \zqcn{16.1} & \zqcn{24.9} & \zqcn{143} & \zqco{25.7} & \zqcn{50.7} & \zqcn{52.0} & \zqcn{.952} & \zqcn{.908} & \zqco{.398} & \zqcn{.850} \\
 & Two-pass SS + confidence L1 & 80k+80k & 20k+20k & \zqcm{11.2} & \zqcm{16.8} & \zqcm{131} & \zqcm{15.0} & \zqcm{46.0} & \zqcm{43.9} & \zqcm{.958} & \zqcm{.922} & \zqcm{.513} & \zqcm{.876} \\
\bottomrule
\end{tabular}
}
\end{table*}

\begin{table}[t]
\caption{\textbf{One denoising step suffices for depth.}
We report AbsRel ($\times10^{-3}$)$\downarrow$ per dataset and the five-dataset averages (\cref{zqrij}).
Colors mark the three best values per column.
}
\label{zqrnd}
\centering
\footnotesize
\adjustbox{max width=\linewidth}{
\setlength{\tabcolsep}{3pt}
\begin{tabular}{c||ccccc|cc}
\toprule
Steps & DTU & ETH3D & KITTI & NRGBD & 7-Sc. & AbsRel$\downarrow$ & $\delta_1\uparrow$ \\ \hline
1 & \zqcm{12.0} & \zqcm{17.1} & \zqcm{129} & \zqcn{16.4} & \zqcn{46.8} & \zqcm{44.2} & \zqcm{.960} \\
4 & \zqcn{12.1} & \zqcn{18.8} & \zqcn{133} & \zqcm{16.0} & \zqcm{45.8} & \zqcn{45.2} & \zqcn{.957} \\
10 & \zqco{12.5} & \zqco{22.3} & \zqco{144} & \zqco{16.5} & \zqco{47.7} & \zqco{48.7} & \zqco{.953} \\
\bottomrule
\end{tabular}
}
\end{table}

\begin{figure}[t]
\centering
\input{t034.tex}
\begin{prebuilt}{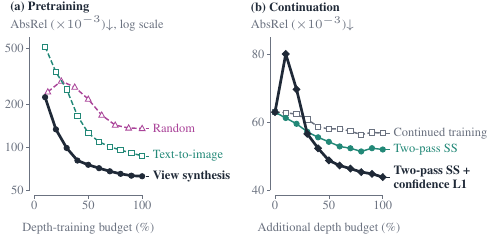}\end{prebuilt}
\caption{\textbf{Depth error during post-training.}
We show the five-dataset mean AbsRel of \cref{zqrnc} for (a) pretraining and (b) continuation (\cref{zqrkh}).
Markers are evaluated checkpoints.
}
\label{zqrdh}
\end{figure}

\begin{table*}[t]
\caption{\textbf{Gaussian reconstruction.}
We report PSNR (dB)$\uparrow$, SSIM$\uparrow$, LPIPS$\downarrow$, and DISTS$\downarrow$ at held-out views for the methods in \cref{zqrmv}, using only the posed input images.
Avg.\ weights datasets equally at each input-view count, where \method-3D is best on all four metrics.
}
\label{zqrnq}
\centering
\footnotesize
\adjustbox{max width=\linewidth}{%
\setlength{\tabcolsep}{4.5pt}%
\begin{tabular}{@{}c@{\hspace{3pt}}l@{\hspace{5pt}}||cccc|cccc|cccc@{}}
\toprule
 & & \multicolumn{4}{c|}{\textbf{4 views}} & \multicolumn{4}{c|}{\textbf{8 views}} & \multicolumn{4}{c}{\textbf{16 views}} \\
 & Method & PSNR$\uparrow$ & SSIM$\uparrow$ & LPIPS$\downarrow$ & DISTS$\downarrow$ & PSNR$\uparrow$ & SSIM$\uparrow$ & LPIPS$\downarrow$ & DISTS$\downarrow$ & PSNR$\uparrow$ & SSIM$\uparrow$ & LPIPS$\downarrow$ & DISTS$\downarrow$ \\
\hline
\multirow{6}{*}{\rotatebox[origin=c]{90}{\scriptsize\textit{DL3DV}}} & tttLRM~\cite{zqrpw} & 12.2 & .434 & .608 & .168 & 17.0 & \zqcn{.564} & .463 & .139 & \zqcn{20.0} & \zqcn{.659} & \zqcn{.350} & .107 \\
 & DA3-GS~\cite{zqrhd} & 14.4 & .424 & .586 & .138 & 16.2 & .479 & .513 & .134 & 17.3 & .502 & .453 & .128 \\
 & WorldMirror 2.0~\cite{zqrfm} & \zqcn{16.4} & \zqco{.496} & \zqco{.470} & \zqco{.0979} & \zqcn{17.7} & \zqco{.558} & .418 & .100 & \zqco{19.0} & \zqco{.611} & .371 & \zqco{.0963} \\
 & SplatAnything~\cite{zqrrf} & 15.6 & .485 & \zqcn{.458} & .100 & 16.9 & .549 & \zqcn{.404} & \zqco{.0995} & 18.0 & .596 & \zqco{.360} & \zqcn{.0942} \\
 & InfiniSplat v2~\cite{zqrfh} & \zqco{16.2} & \zqcn{.500} & .473 & \zqcn{.0978} & \zqco{17.4} & .549 & \zqco{.415} & \zqcn{.0966} & 18.3 & .592 & .373 & .0980 \\
\cline{2-14}
 & \method-3D (input views) & \zqcm{18.1} & \zqcm{.588} & \zqcm{.414} & \zqcm{.0804} & \zqcm{19.5} & \zqcm{.657} & \zqcm{.356} & \zqcm{.0796} & \zqcm{20.6} & \zqcm{.703} & \zqcm{.310} & \zqcm{.0748} \\
\hline
\multirow{6}{*}{\rotatebox[origin=c]{90}{\scriptsize\textit{ETH3D}}} & tttLRM~\cite{zqrpw} & 13.1 & .553 & .505 & .185 & 19.6 & .718 & .333 & .115 & \zqco{22.8} & \zqco{.779} & .296 & .0839 \\
 & DA3-GS~\cite{zqrhd} & 17.6 & .546 & .497 & .139 & 18.2 & .552 & .464 & .130 & 18.7 & .589 & .436 & .124 \\
 & WorldMirror 2.0~\cite{zqrfm} & \zqco{22.1} & .718 & .276 & \zqco{.0617} & \zqco{21.9} & .719 & .295 & .0706 & 21.8 & .728 & .300 & .0773 \\
 & SplatAnything~\cite{zqrrf} & \zqco{22.1} & \zqco{.723} & \zqco{.268} & .0631 & 21.7 & \zqco{.721} & \zqco{.282} & \zqco{.0700} & 21.7 & .733 & \zqco{.281} & \zqco{.0737} \\
 & InfiniSplat v2~\cite{zqrfh} & \zqcn{23.5} & \zqcn{.775} & \zqcn{.232} & \zqcn{.0549} & \zqcn{22.6} & \zqcn{.772} & \zqcn{.255} & \zqcn{.0678} & \zqcn{23.0} & \zqcn{.784} & \zqcn{.250} & \zqcn{.0667} \\
\cline{2-14}
 & \method-3D (input views) & \zqcm{24.6} & \zqcm{.833} & \zqcm{.205} & \zqcm{.0479} & \zqcm{23.9} & \zqcm{.833} & \zqcm{.206} & \zqcm{.0526} & \zqcm{24.3} & \zqcm{.859} & \zqcm{.199} & \zqcm{.0532} \\
\hline
\multirow{6}{*}{\rotatebox[origin=c]{90}{\scriptsize\textit{NRGBD}}} & tttLRM~\cite{zqrpw} & 13.5 & .607 & .540 & .226 & 20.7 & .769 & .357 & .166 & \zqco{26.0} & \zqco{.859} & .228 & .115 \\
 & DA3-GS~\cite{zqrhd} & 17.5 & .625 & .479 & .169 & 20.2 & .707 & .378 & .140 & 21.3 & .730 & .338 & .133 \\
 & WorldMirror 2.0~\cite{zqrfm} & \zqco{21.6} & .745 & .307 & \zqco{.105} & \zqco{23.5} & \zqco{.810} & .267 & .0983 & 25.8 & .849 & .223 & .0937 \\
 & SplatAnything~\cite{zqrrf} & 20.9 & \zqco{.754} & \zqco{.295} & .107 & 22.9 & .808 & \zqco{.248} & \zqco{.0969} & 25.2 & .850 & \zqco{.198} & \zqco{.0876} \\
 & InfiniSplat v2~\cite{zqrfh} & \zqcn{24.0} & \zqcn{.820} & \zqcn{.255} & \zqcn{.0808} & \zqcn{25.7} & \zqcn{.861} & \zqcn{.222} & \zqcn{.0771} & \zqcn{27.8} & \zqcn{.894} & \zqcn{.174} & \zqcn{.0681} \\
\cline{2-14}
 & \method-3D (input views) & \zqcm{25.5} & \zqcm{.857} & \zqcm{.249} & \zqcm{.0771} & \zqcm{26.8} & \zqcm{.882} & \zqcm{.220} & \zqcm{.0749} & \zqcm{28.8} & \zqcm{.912} & \zqcm{.169} & \zqcm{.0678} \\
\hline
\multirow{6}{*}{\rotatebox[origin=c]{90}{\scriptsize\textit{Mip-NeRF 360}}} & tttLRM~\cite{zqrpw} & 10.2 & .278 & .659 & .405 & 14.6 & \zqcn{.358} & .589 & .326 & \zqcm{17.4} & \zqcn{.439} & .488 & .235 \\
 & DA3-GS~\cite{zqrhd} & \zqcm{14.6} & \zqco{.283} & .635 & .297 & \zqco{14.8} & .297 & .612 & .277 & \zqcn{16.6} & .350 & .524 & .232 \\
 & WorldMirror 2.0~\cite{zqrfm} & 13.7 & \zqco{.283} & .548 & \zqco{.248} & 14.7 & .323 & .516 & .233 & 15.4 & .371 & \zqcn{.472} & \zqco{.205} \\
 & SplatAnything~\cite{zqrrf} & 13.1 & .278 & \zqco{.542} & \zqcm{.241} & 14.2 & .318 & \zqco{.508} & \zqco{.223} & 15.0 & .364 & \zqco{.476} & \zqcn{.198} \\
 & InfiniSplat v2~\cite{zqrfh} & \zqco{14.2} & \zqcn{.318} & \zqcn{.533} & \zqcm{.241} & \zqcn{15.1} & \zqco{.348} & \zqcn{.506} & \zqcn{.218} & \zqco{15.8} & \zqco{.391} & \zqcn{.472} & \zqcn{.198} \\
\cline{2-14}
 & \method-3D (input views) & \zqcn{14.4} & \zqcm{.367} & \zqcm{.515} & \zqcn{.245} & \zqcm{15.6} & \zqcm{.414} & \zqcm{.479} & \zqcm{.217} & \zqcn{16.6} & \zqcm{.487} & \zqcm{.427} & \zqcm{.184} \\
\hline
\multirow{6}{*}{\rotatebox[origin=c]{90}{\scriptsize\textit{RE10K}}} & tttLRM~\cite{zqrpw} & 12.5 & .610 & .447 & .288 & 19.0 & .772 & .272 & .171 & \zqco{23.7} & \zqcn{.854} & \zqcn{.187} & .107 \\
 & DA3-GS~\cite{zqrhd} & 16.7 & .590 & .436 & .193 & 18.0 & .608 & .384 & .151 & 18.4 & .616 & .356 & .132 \\
 & WorldMirror 2.0~\cite{zqrfm} & \zqco{18.9} & \zqco{.717} & \zqco{.269} & \zqco{.129} & \zqco{22.0} & \zqco{.794} & \zqco{.219} & \zqco{.0988} & 23.1 & .816 & .202 & \zqco{.0898} \\
 & SplatAnything~\cite{zqrrf} & 18.4 & .711 & .273 & .137 & 21.5 & .788 & .224 & .104 & 22.6 & .809 & .208 & .0954 \\
 & InfiniSplat v2~\cite{zqrfh} & \zqcm{20.4} & \zqcn{.763} & \zqcn{.257} & \zqcm{.123} & \zqcm{23.2} & \zqcn{.827} & \zqcn{.206} & \zqcn{.0925} & \zqcn{24.1} & \zqco{.845} & \zqco{.192} & \zqcn{.0879} \\
\cline{2-14}
 & \method-3D (input views) & \zqcn{19.3} & \zqcm{.765} & \zqcm{.249} & \zqcn{.126} & \zqcn{22.9} & \zqcm{.846} & \zqcm{.190} & \zqcm{.0909} & \zqcm{24.4} & \zqcm{.867} & \zqcm{.171} & \zqcm{.0815} \\
\hline
\multirow{6}{*}{\rotatebox[origin=c]{90}{\scriptsize\textit{DTU}}} & tttLRM~\cite{zqrpw} & 13.4 & .435 & .545 & .259 & 16.7 & .530 & .463 & .206 & \multicolumn{4}{c}{\multirow{6}{*}{\scriptsize\itshape\textcolor{gray}{no 16-view split}}} \\
 & DA3-GS~\cite{zqrhd} & 13.2 & .397 & .549 & .195 & 14.5 & .439 & .508 & .183 & \multicolumn{4}{c}{} \\
 & WorldMirror 2.0~\cite{zqrfm} & \zqco{16.7} & \zqco{.513} & .414 & .141 & \zqcn{17.7} & \zqcn{.569} & .392 & .136 & \multicolumn{4}{c}{} \\
 & SplatAnything~\cite{zqrrf} & 15.2 & .488 & \zqco{.366} & \zqco{.120} & 15.9 & .536 & \zqco{.335} & \zqcn{.110} & \multicolumn{4}{c}{} \\
 & InfiniSplat v2~\cite{zqrfh} & \zqcn{17.7} & \zqcn{.557} & \zqcn{.316} & \zqcm{.102} & \zqco{17.5} & \zqco{.555} & \zqcn{.323} & \zqco{.111} & \multicolumn{4}{c}{} \\
\cline{2-10}
 & \method-3D (input views) & \zqcm{19.4} & \zqcm{.674} & \zqcm{.310} & \zqcn{.114} & \zqcm{19.8} & \zqcm{.707} & \zqcm{.296} & \zqcm{.109} & \multicolumn{4}{c}{} \\
\hline
\multirow{6}{*}{\rotatebox[origin=c]{90}{\scriptsize\textit{Avg.}}} & tttLRM~\cite{zqrpw} & 12.5 & .486 & .551 & .255 & 17.9 & .619 & .413 & .187 & \zqcn{22.0} & \zqcn{.718} & .310 & .130 \\
 & DA3-GS~\cite{zqrhd} & 15.7 & .478 & .530 & .188 & 17.0 & .514 & .476 & .169 & 18.5 & .558 & .421 & .150 \\
 & WorldMirror 2.0~\cite{zqrfm} & \zqco{18.2} & \zqco{.579} & .381 & .130 & \zqco{19.6} & \zqco{.629} & .351 & .123 & 21.0 & .675 & .314 & .113 \\
 & SplatAnything~\cite{zqrrf} & 17.6 & .573 & \zqco{.367} & \zqco{.128} & 18.9 & .620 & \zqco{.334} & \zqco{.117} & 20.5 & .670 & \zqco{.305} & \zqco{.110} \\
 & InfiniSplat v2~\cite{zqrfh} & \zqcn{19.3} & \zqcn{.622} & \zqcn{.344} & \zqcn{.117} & \zqcn{20.3} & \zqcn{.652} & \zqcn{.321} & \zqcn{.111} & \zqco{21.8} & \zqco{.701} & \zqcn{.292} & \zqcn{.104} \\
\cline{2-14}
 & \method-3D (input views) & \zqcm{20.2} & \zqcm{.681} & \zqcm{.324} & \zqcm{.115} & \zqcm{21.4} & \zqcm{.723} & \zqcm{.291} & \zqcm{.104} & \zqcm{23.0} & \zqcm{.766} & \zqcm{.255} & \zqcm{.0922} \\
\bottomrule
\end{tabular}%
}
\end{table*}

\subsubsection{Depth ablations}
\label{zqrkh}
We test one inference choice on the final model and four training choices with short 5B runs.

\zqbx{Confidence filtering lowers depth error.}
Filtering the depth context by confidence (\cref{zqrim}) lowers the average AbsRel from 26.8 with sky filtering alone to 25.5 (\cref{zqrnv}). Only NRGBD and ScanNet get slightly worse.

\zqbx{Training setup.}
The four training ablations are scored on the 73 scenes of DTU, ETH3D, KITTI, NRGBD, and 7-Scenes, with the five datasets weighted equally. ScanNet was not evaluated, and Tanks and Temples used a different frame sampling.
All runs use the same posed inputs, sequential rollout, and scene-level scale alignment, without context filtering.
\Cref{zqrnc} reports final checkpoints.
The runs are short: 80k depth updates at matched FLOPs for the pretraining comparison, and 160k at matched updates for the continuations.
They are far from converged: with two-pass scheduled sampling and the confidence-weighted L1 loss, the average AbsRel is still improving at the last checkpoint (\cref{zqrdh}), so a 5B model can reach lower errors.

\phantomsection\label{zqrih}\zqbx{View-synthesis pretraining transfers best to depth.}
We post-train the same 5B backbone from view-synthesis pretraining, text-to-image pretraining, and random initialization (T2I+NVS, T2I, and None in \cref{zqrck}).
The pretrained runs spend 80\% of their 100k updates on depth and the rest on their pretraining tasks (Aux.\ in \cref{zqrnc}), and random initialization uses 80k depth-only updates.
View-synthesis pretraining reaches an average AbsRel of 63.0, 28.2\% below the 87.7 of text-to-image and 53.9\% below the 136 of random initialization.
It has lower AbsRel than text-to-image on all datasets but KITTI (\cref{zqrnc}).

\zqbx{Two-pass scheduled sampling lowers depth error.}
We continue the view-synthesis checkpoint for 100k updates with and without two-pass scheduled sampling (\cref{zqril}), with the same data mixture.
Scheduled sampling lowers the average AbsRel from 56.8 to 52.0, by 8.4\%, and raises mean $\delta_1$ from .938 to .952.
AbsRel is lower on four of the five datasets, all but NRGBD (25.7 against 23.7), and at all ten continuation checkpoints (\cref{zqrdh}).

\zqbx{The confidence-weighted L1 loss lowers depth error further.}
A third continuation adds the confidence-weighted L1 loss (\cref{eq:supp-conf-l1}) to two-pass scheduled sampling.
The other runs use a squared log-depth error with $\lambda = 1$, no confidence, and no gradient term, so the comparison measures the whole loss, not confidence weighting alone.
This continuation reaches an average AbsRel of 43.9 and a mean $\delta_1$ of .958, with the lowest AbsRel of the three continuations on all five datasets.
Its confidence head starts untrained, and from 30k updates on it has lower average AbsRel than two-pass scheduled sampling alone at all eight checkpoints (\cref{zqrdh}).

\phantomsection\label{zqrij}\zqbx{One denoising step suffices for depth.}
A model trained only at $t = 1$ never sees partially denoised depth, so we train a variant that samples depth noise levels from the shifted logit-normal prior of image targets, with 10\% of targets at pure noise.
Starting from the same view-synthesis checkpoint, it matches the last row of \cref{zqrnc}, with the confidence-weighted L1 loss (\cref{eq:supp-conf-l1}), except that we train it without two-pass scheduled sampling.
After 100k updates, we sample it with 1, 4, and 10 Euler steps on its training noise schedule, with all other settings fixed (\cref{zqrnd}).
More steps do not help: the average AbsRel rises from 44.2 with one step to 45.2 with four and 48.7 with ten, and mean $\delta_1$ falls from .960 to .957 and .953, mostly on KITTI and ETH3D. Four steps are slightly better on NRGBD and 7-Scenes.
Each step also adds one forward pass per view, so \method-3D predicts depth in one step.

\subsubsection{Gaussian splat reconstruction}
\label{zqrle}
\begin{figure*}[t]
\centering
\input{t034.tex}
\newlength{\zqbt}\setlength{\zqbt}{\dimexpr(\linewidth-17.5pt)*1000/8000\relax}
\newcommand{\labelfont}{\fontsize{6}{7}\selectfont}
\newcommand{\zqbv}{\fontsize{5.5}{6}\selectfont}
\newcommand{\photo}[2][\zqbt]{\includegraphics[width=#1]{#2}}
\newcommand{\zqch}[1]{\tikz[baseline=(l.center)]\node[rotate=90, inner sep=0pt, text height=4.5pt, text depth=1.5pt, font=\labelfont] (l) {#1};}
\newcommand{\inputs}[1]{\tikz[baseline=(current bounding box.center)]{
  \foreach \name [count=\i from 0] in {#1} {
    \pgfmathtruncatemacro{\col}{mod(\i, 2)}\pgfmathtruncatemacro{\row}{div(\i, 2)}
    \pgfmathsetmacro{\x}{\col + (\row == 1 ? 0 : 0)}
    \node[inner sep=0pt, draw=cin, line width=0.4pt, anchor=north west]
      at (\x * 0.515\zqbt, -\row * 0.515\zqbt) {\photo[0.485\zqbt]{\name}};}}}
\newcommand{\zqbr}[1]{\tikz[baseline=(p.center)]\node[inner sep=0pt] (p) {\photo{#1}};}
\newcommand{\result}[3]{\tikz[baseline=(p.center)]{
  \node[inner sep=0pt] (p) {\photo{#1}};
  \node[anchor=south east, inner sep=0.7pt, fill=white, fill opacity=0.8, text opacity=1, font=\zqbv] at (p.south east) {#2/#3};}}
\newcommand{\zqcb}[3]{\tikz[baseline=(p.center)]{
  \node[inner sep=0pt] (p) {\photo{#1}};
  \draw[zqcz, line width=0.7pt] ([shift={(0.35pt,0.35pt)}]p.south west) rectangle ([shift={(-0.35pt,-0.35pt)}]p.north east);
  \node[anchor=south east, inner sep=0.7pt, fill=white, fill opacity=0.8, text opacity=1, font=\zqbv] at ([shift={(-0.7pt,0.7pt)}]p.south east) {#2/#3};}}
\setlength{\tabcolsep}{0.5pt}
\begin{tabular}{c cc@{\hspace{3pt}}cccccc}
 & {\labelfont Inputs} & {\labelfont Ground truth} & {\labelfont \textcolor{zqcz}{\textbf{\method-3D}}} & {\labelfont InfiniSplat v2} & {\labelfont SplatAnything} & {\labelfont WorldMirror 2.0} & {\labelfont DA3-GS} & {\labelfont tttLRM} \\[1pt]
\zqch{DL3DV} &
\inputs{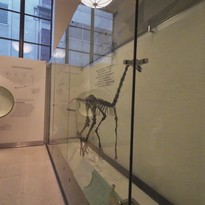,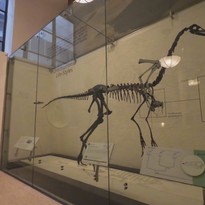,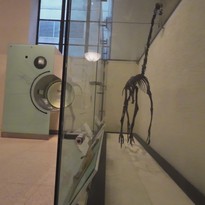,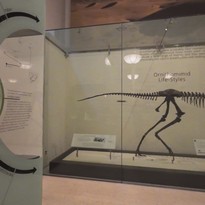} &
\zqbr{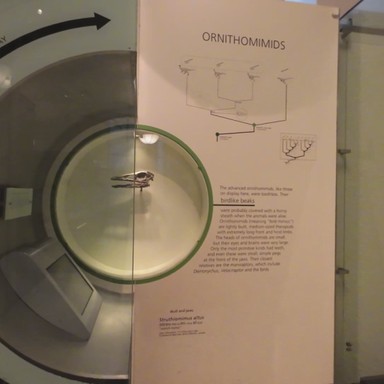} &
\zqcb{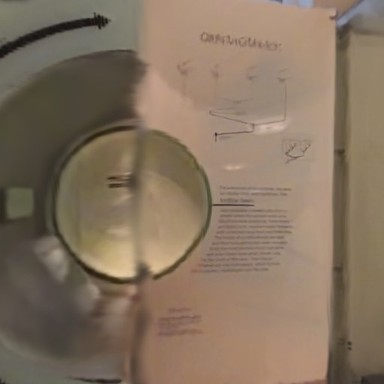}{\textbf{.357}}{\textbf{.081}} &
\result{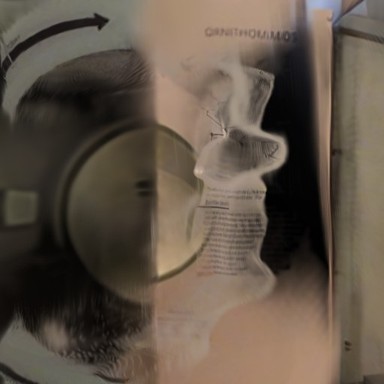}{.551}{.187} &
\result{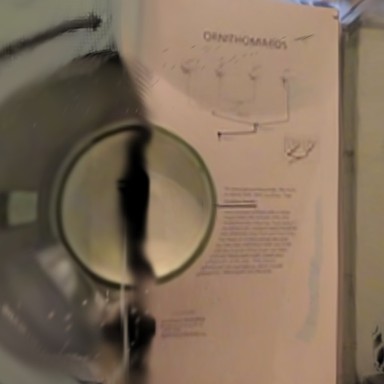}{.404}{.097} &
\result{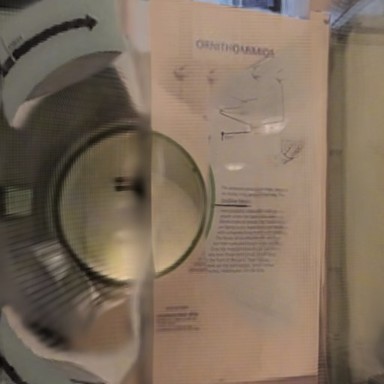}{.488}{.108} &
\result{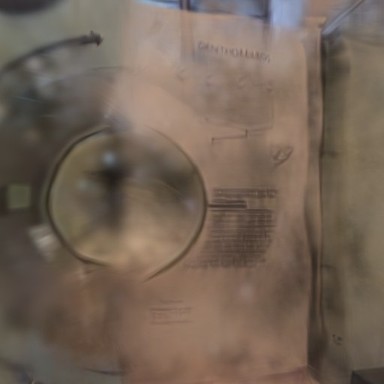}{.583}{.171} &
\result{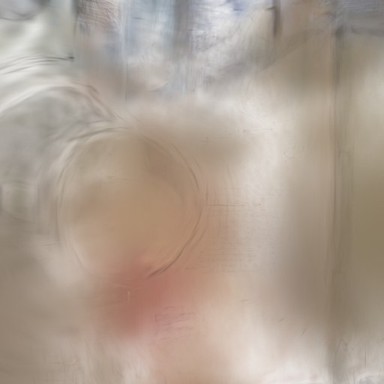}{.607}{.196} \\[1pt]
\zqch{ETH3D} &
\inputs{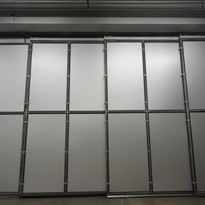,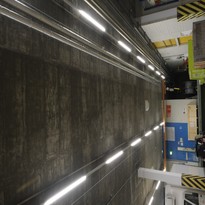,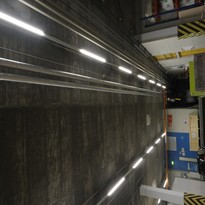,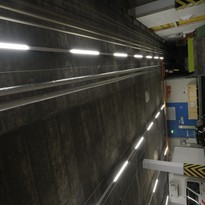} &
\zqbr{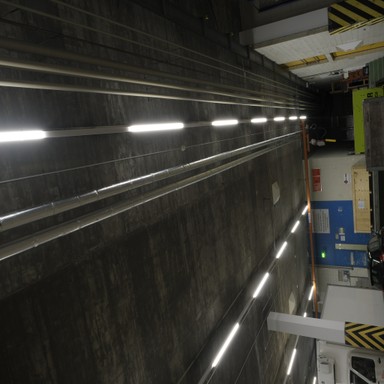} &
\zqcb{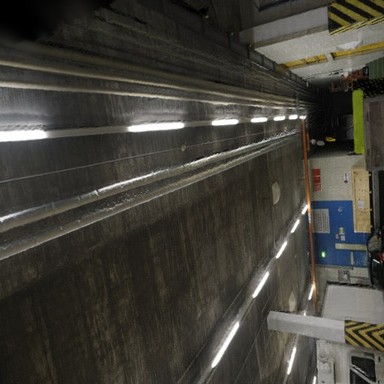}{\textbf{.252}}{\textbf{.055}} &
\result{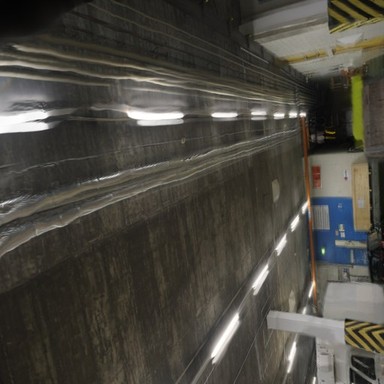}{.362}{.103} &
\result{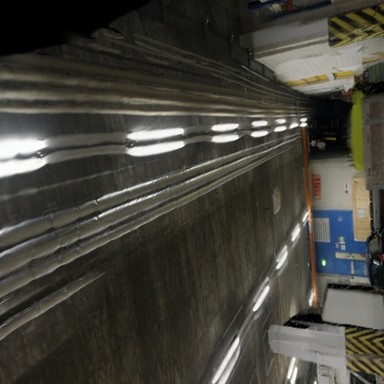}{.506}{.144} &
\result{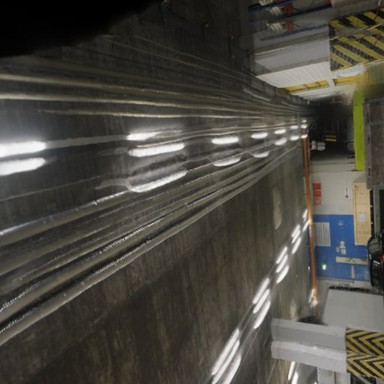}{.533}{.159} &
\result{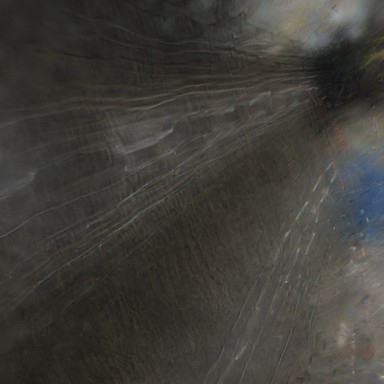}{.574}{.209} &
\result{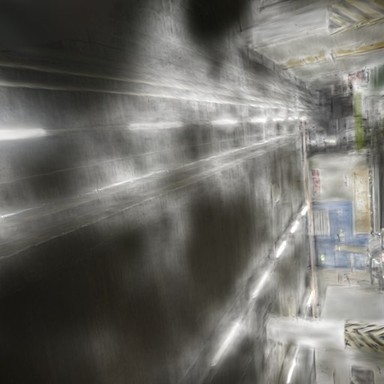}{.450}{.202} \\[1pt]
\zqch{NRGBD} &
\inputs{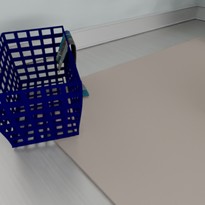,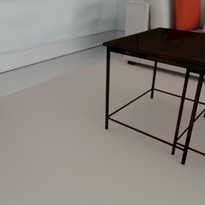,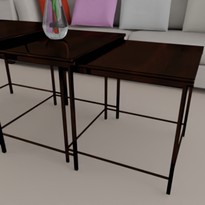,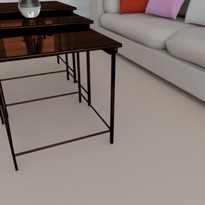} &
\zqbr{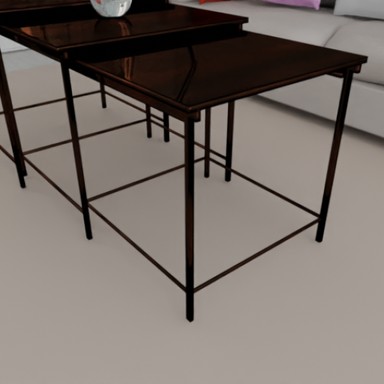} &
\zqcb{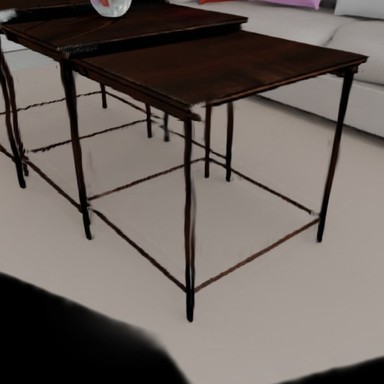}{\textbf{.186}}{\textbf{.092}} &
\result{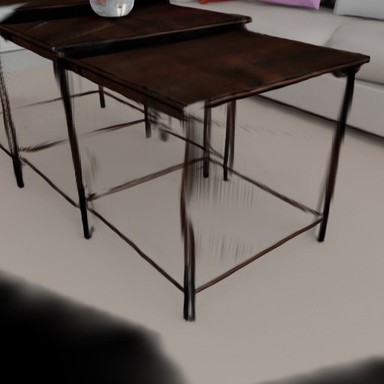}{.234}{.117} &
\result{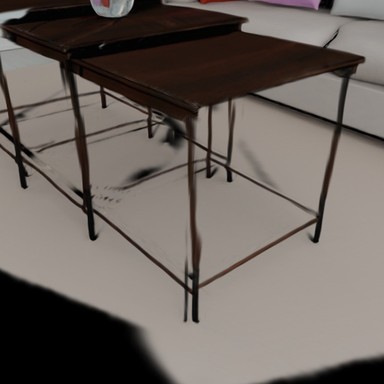}{.235}{.121} &
\result{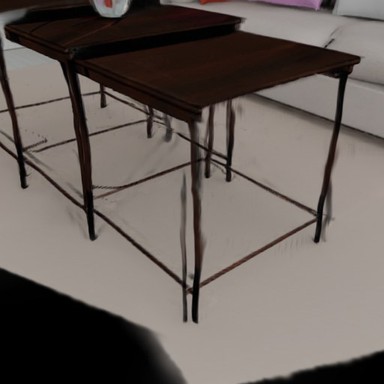}{.252}{.124} &
\result{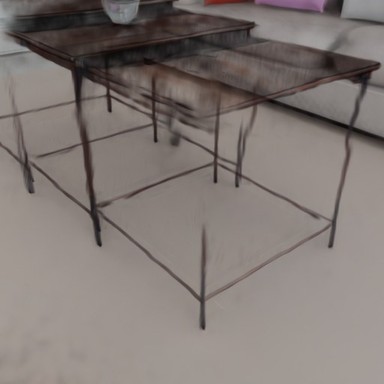}{.368}{.196} &
\result{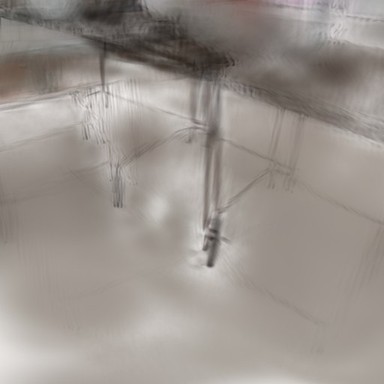}{.536}{.252} \\[1pt]
\zqch{Mip-NeRF 360} &
\inputs{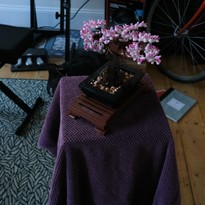,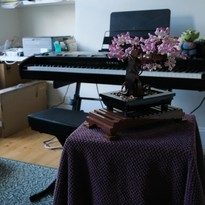,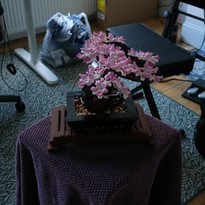,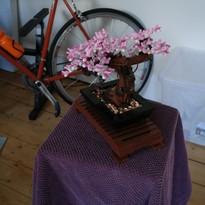} &
\zqbr{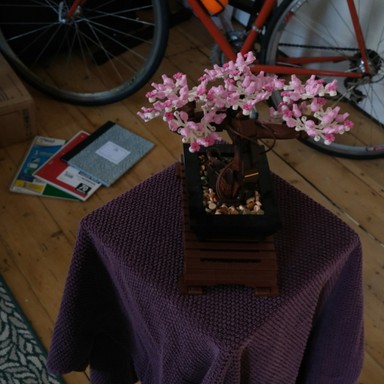} &
\zqcb{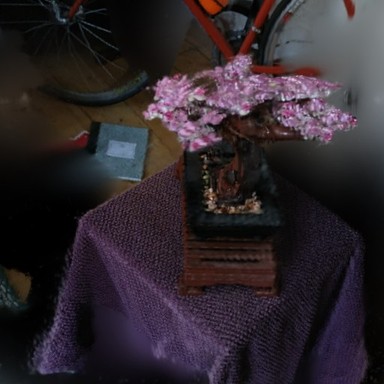}{\textbf{.497}}{\textbf{.222}} &
\result{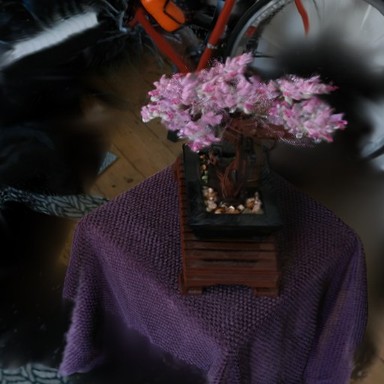}{.540}{.244} &
\result{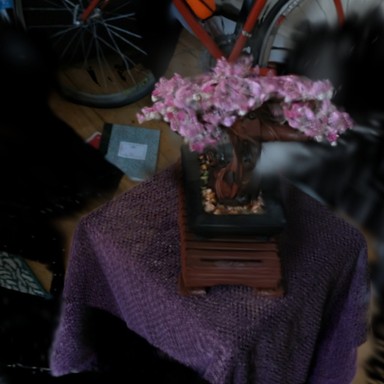}{.556}{.236} &
\result{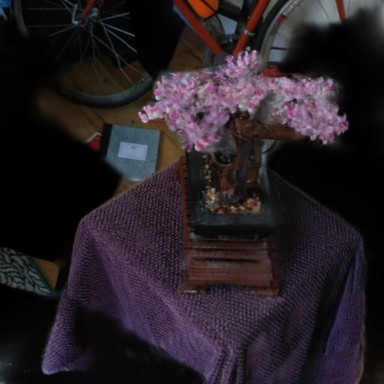}{.533}{.237} &
\result{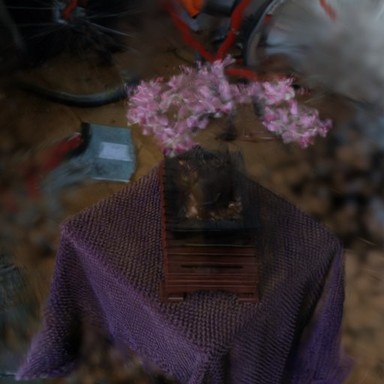}{.608}{.271} &
\result{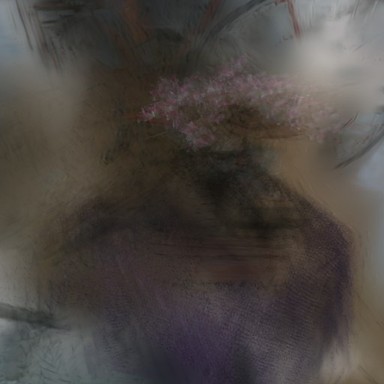}{.681}{.488} \\[1pt]
\zqch{RE10K} &
\inputs{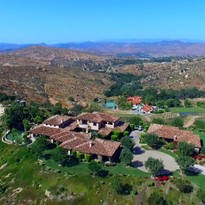,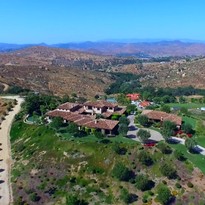,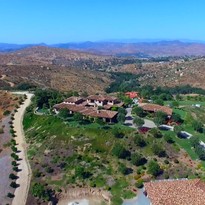,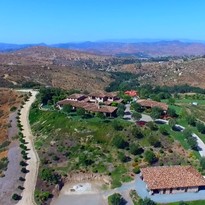} &
\zqbr{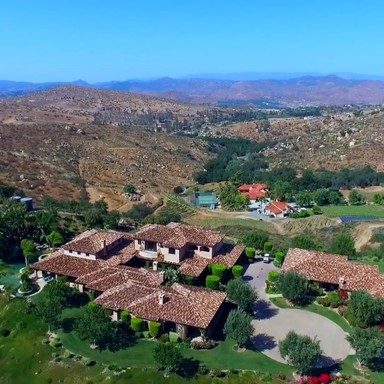} &
\zqcb{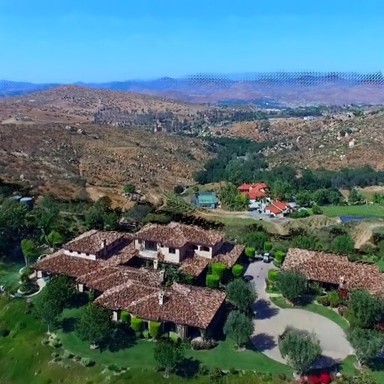}{\textbf{.231}}{\textbf{.072}} &
\result{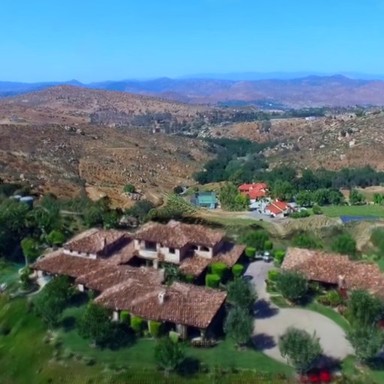}{.328}{.124} &
\result{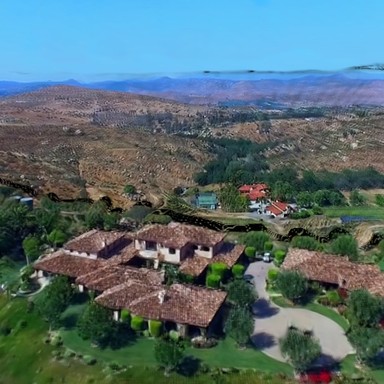}{.346}{.109} &
\result{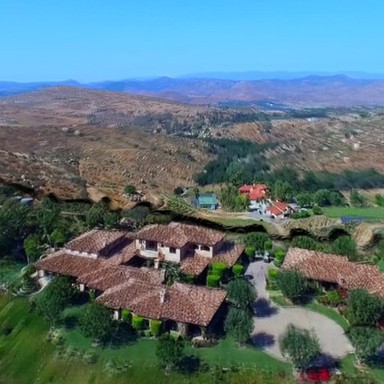}{.370}{.125} &
\result{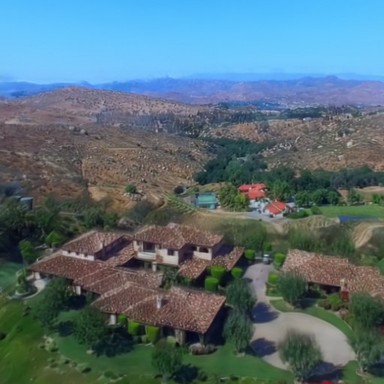}{.389}{.130} &
\result{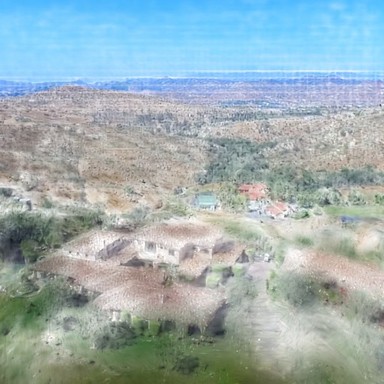}{.473}{.279} \\[1pt]
\zqch{DTU} &
\inputs{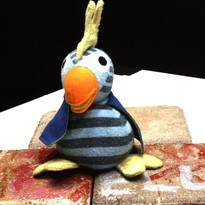,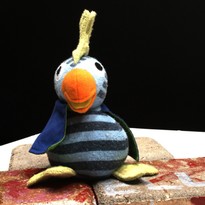,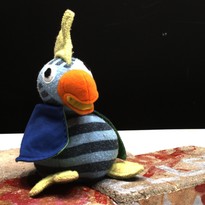,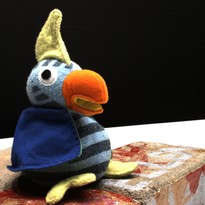} &
\zqbr{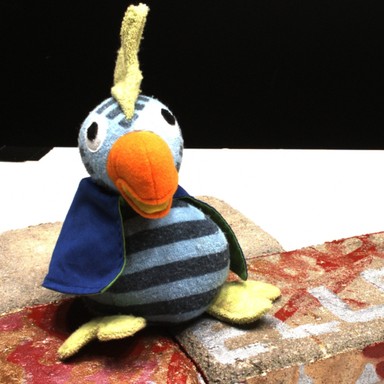} &
\zqcb{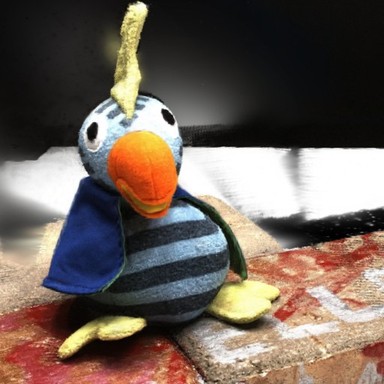}{\textbf{.232}}{\textbf{.041}} &
\result{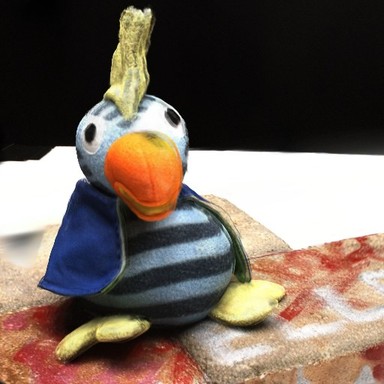}{.375}{.099} &
\result{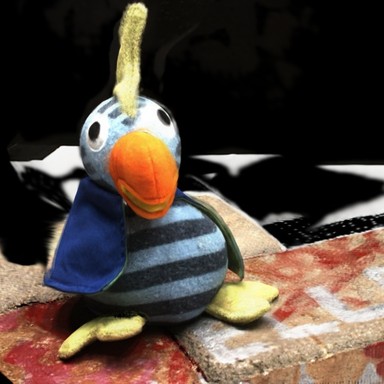}{.329}{.100} &
\result{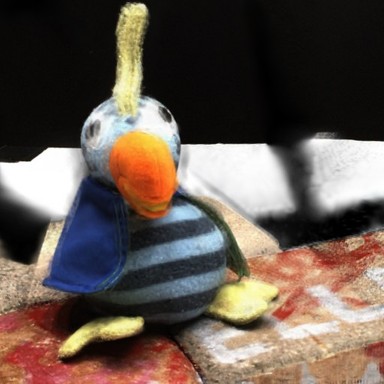}{.389}{.100} &
\result{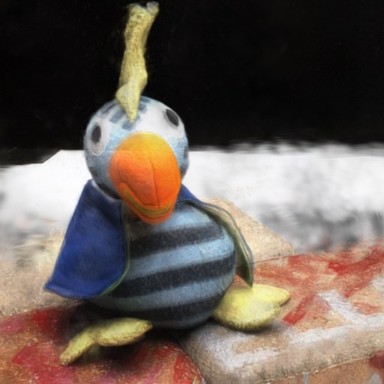}{.507}{.120} &
\result{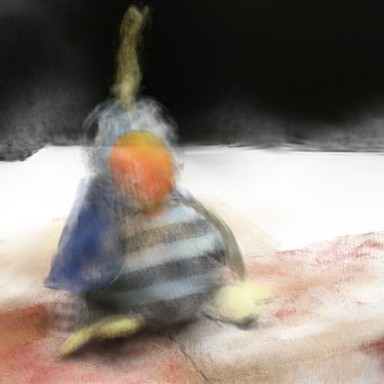}{.511}{.223} \\[1pt]
\end{tabular}
\caption{\textbf{3D Gaussians from posed images.} Every method predicts 3D Gaussians from the same four input views and renders one held-out view, one row per dataset.
The baselines warp or double details, leave holes, or blur, whereas \method-3D stays sharp and complete.
Insets give LPIPS/DISTS of each render, best in bold.}
\label{zqrdt}
\end{figure*}

\begin{figure*}[t]
\centering
\input{t034.tex}
\newlength{\zqbs}\setlength{\zqbs}{\dimexpr(\linewidth-17.5pt)*1000/8000\relax}
\newcommand{\labelfont}{\fontsize{6}{7}\selectfont}
\newcommand{\zqbv}{\fontsize{5.5}{6}\selectfont}
\newcommand{\photo}[2][\zqbs]{\includegraphics[width=#1]{#2}}
\newcommand{\zqch}[1]{\tikz[baseline=(l.center)]\node[rotate=90, inner sep=0pt, text height=4.5pt, text depth=1.5pt, font=\labelfont] (l) {#1};}
\newcommand{\inputs}[1]{\tikz[baseline=(current bounding box.center)]{
  \foreach \name [count=\i from 0] in {#1} {
    \pgfmathtruncatemacro{\col}{mod(\i, 3)}\pgfmathtruncatemacro{\row}{div(\i, 3)}
    \pgfmathsetmacro{\x}{\col + (\row == 2 ? 0.5 : 0)}
    \node[inner sep=0pt, draw=cin, line width=0.4pt, anchor=north west]
      at (\x * 0.343\zqbs, -\row * 0.343\zqbs) {\photo[0.3133\zqbs]{\name}};}}}
\newcommand{\zqbr}[1]{\tikz[baseline=(p.center)]\node[inner sep=0pt] (p) {\photo{#1}};}
\newcommand{\result}[3]{\tikz[baseline=(p.center)]{
  \node[inner sep=0pt] (p) {\photo{#1}};
  \node[anchor=south east, inner sep=0.7pt, fill=white, fill opacity=0.8, text opacity=1, font=\zqbv] at (p.south east) {#2/#3};}}
\newcommand{\zqcb}[3]{\tikz[baseline=(p.center)]{
  \node[inner sep=0pt] (p) {\photo{#1}};
  \draw[zqcz, line width=0.7pt] ([shift={(0.35pt,0.35pt)}]p.south west) rectangle ([shift={(-0.35pt,-0.35pt)}]p.north east);
  \node[anchor=south east, inner sep=0.7pt, fill=white, fill opacity=0.8, text opacity=1, font=\zqbv] at ([shift={(-0.7pt,0.7pt)}]p.south east) {#2/#3};}}
\setlength{\tabcolsep}{0.5pt}
\begin{tabular}{c cc@{\hspace{3pt}}cccccc}
 & {\labelfont Inputs (8 frames)} & {\labelfont Ground truth} & {\labelfont \textcolor{zqcz}{\textbf{\method-3D}}} & {\labelfont InfiniSplat v2} & {\labelfont SplatAnything} & {\labelfont WorldMirror 2.0} & {\labelfont DA3-GS} & {\labelfont tttLRM} \\[1pt]
\zqch{Scene 1} &
\inputs{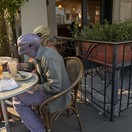,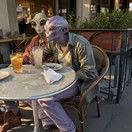,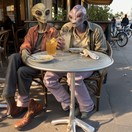,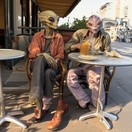,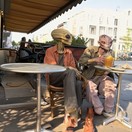,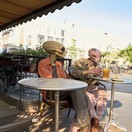,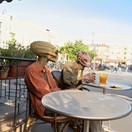,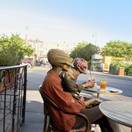} &
\zqbr{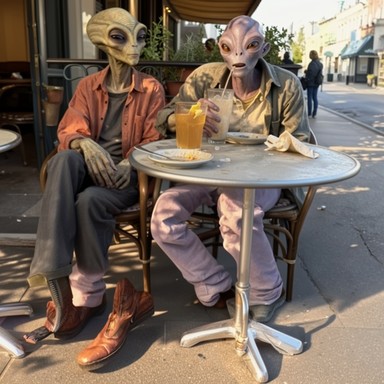} &
\zqcb{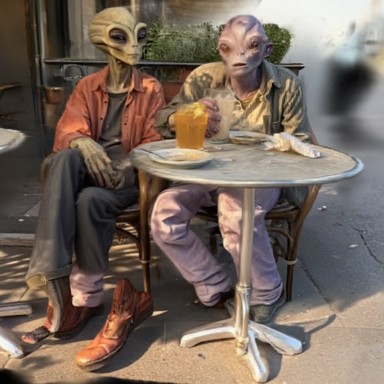}{\textbf{.280}}{\textbf{.095}} &
\result{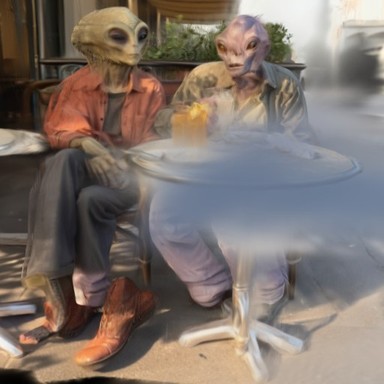}{.470}{.209} &
\result{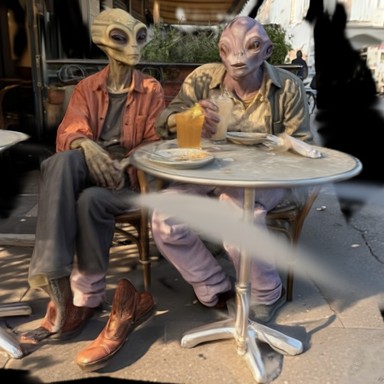}{.347}{.143} &
\result{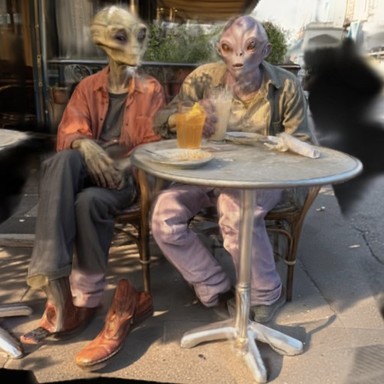}{.328}{.127} &
\result{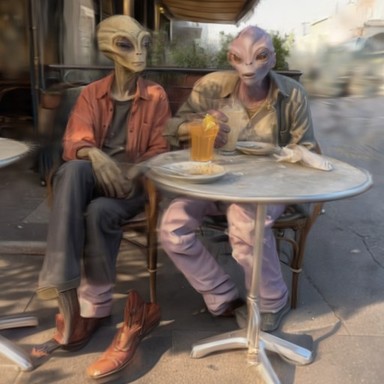}{.528}{.163} &
\result{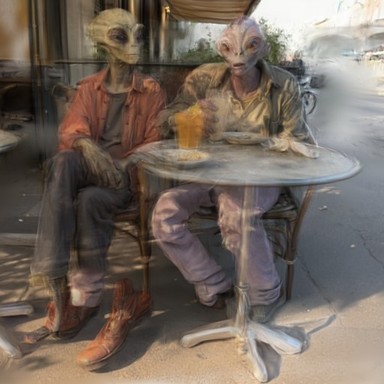}{.350}{.195} \\[1pt]
\zqch{Scene 2} &
\inputs{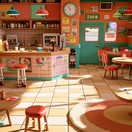,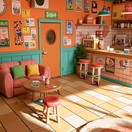,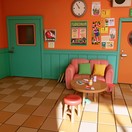,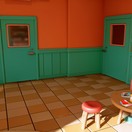,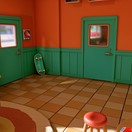,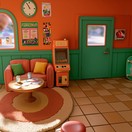,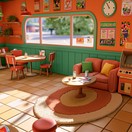,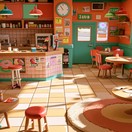} &
\zqbr{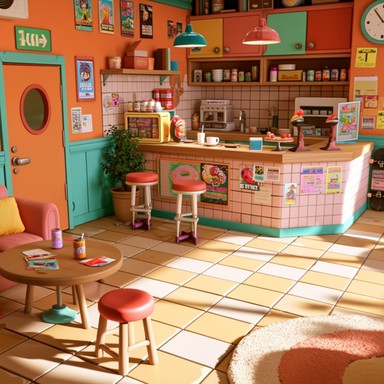} &
\zqcb{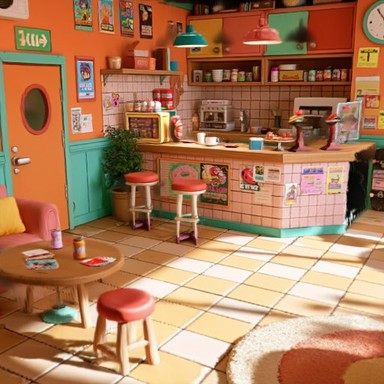}{\textbf{.141}}{\textbf{.072}} &
\result{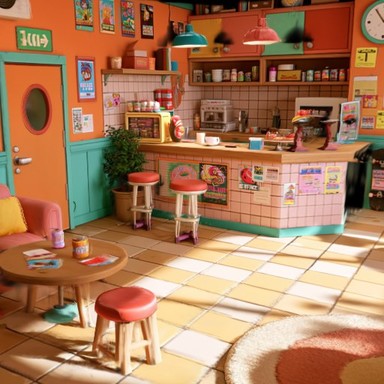}{.183}{.093} &
\result{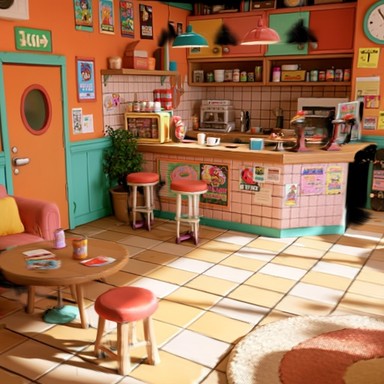}{.184}{.084} &
\result{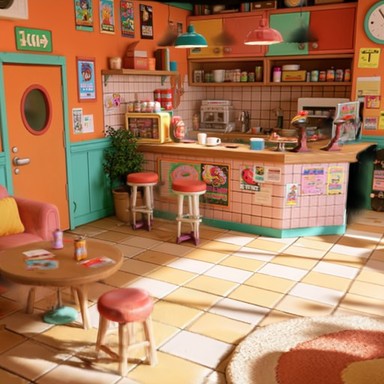}{.190}{.081} &
\result{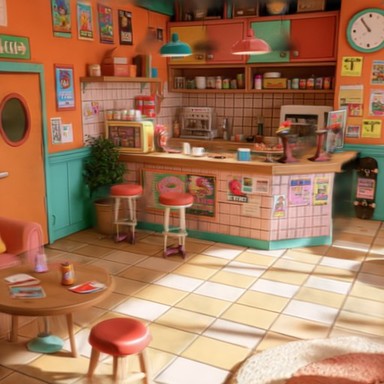}{.654}{.174} &
\result{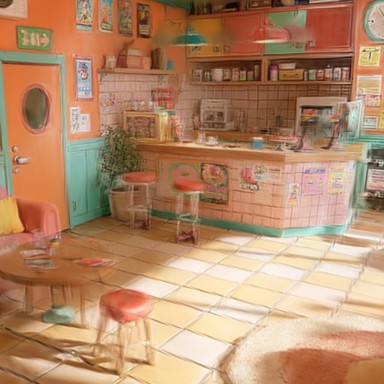}{.314}{.182} \\[1pt]
\zqch{Scene 3} &
\inputs{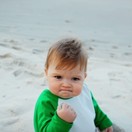,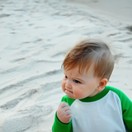,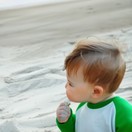,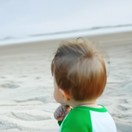,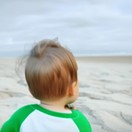,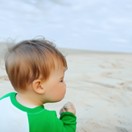,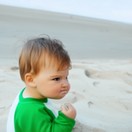,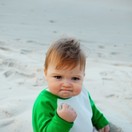} &
\zqbr{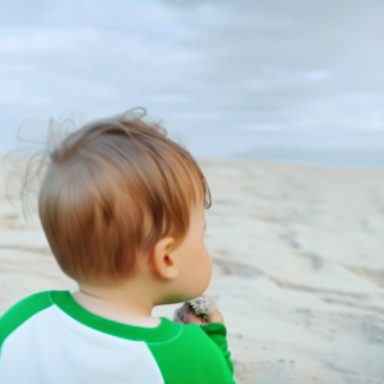} &
\zqcb{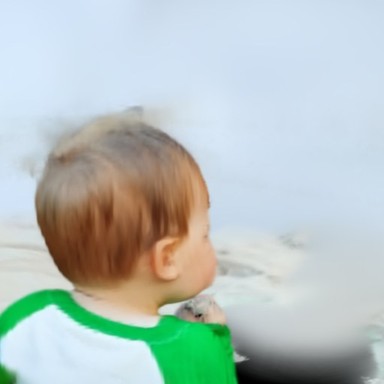}{\textbf{.375}}{\textbf{.136}} &
\result{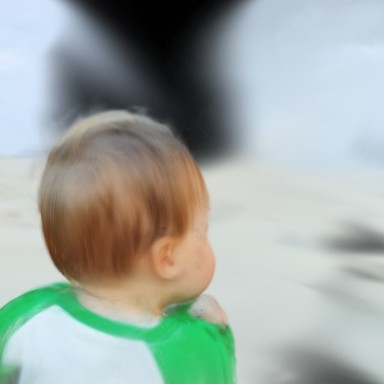}{.408}{.163} &
\result{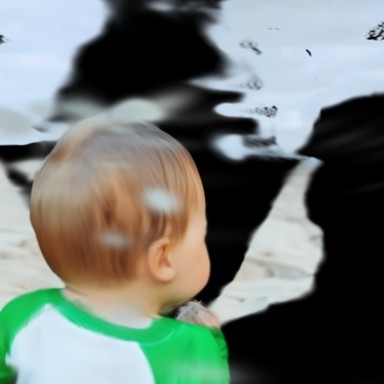}{.513}{.207} &
\result{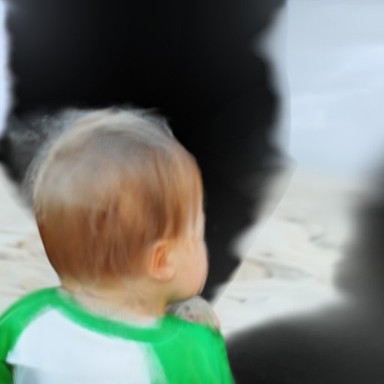}{.487}{.195} &
\result{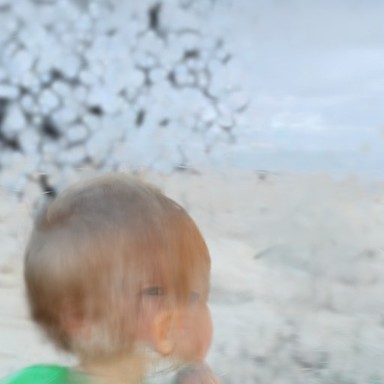}{.656}{.239} &
\result{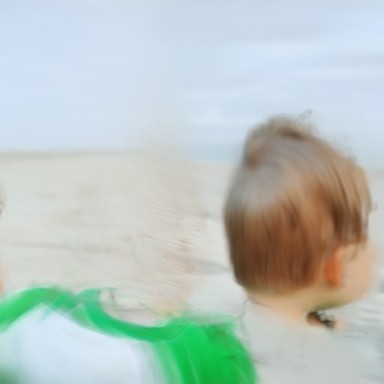}{.664}{.210} \\[1pt]
\zqch{Scene 4} &
\inputs{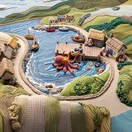,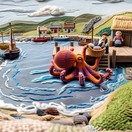,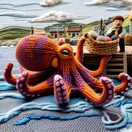,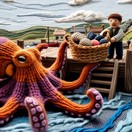,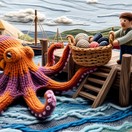,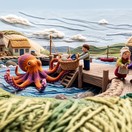,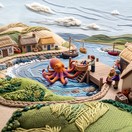,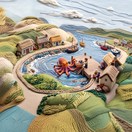} &
\zqbr{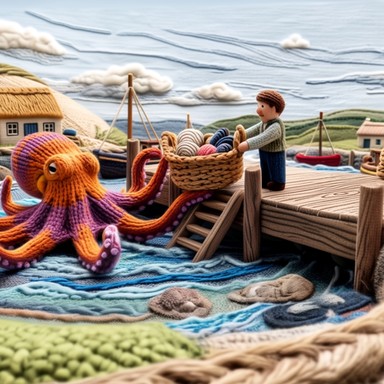} &
\zqcb{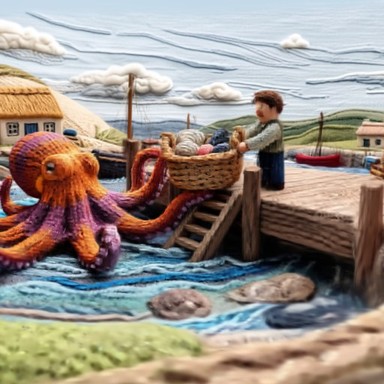}{\textbf{.294}}{\textbf{.092}} &
\result{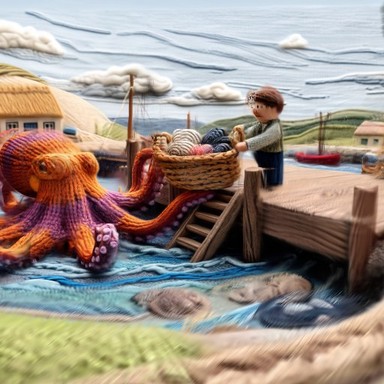}{.361}{.104} &
\result{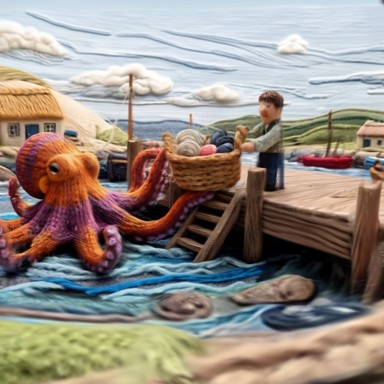}{.366}{.108} &
\result{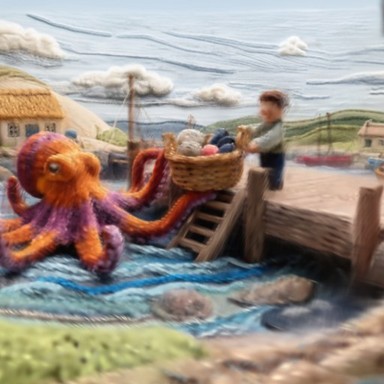}{.449}{.173} &
\result{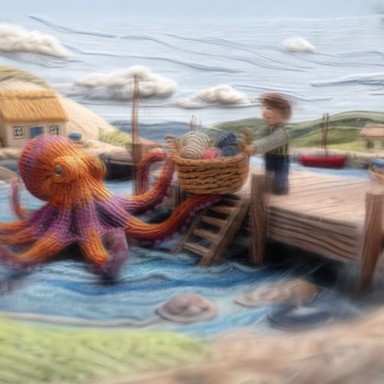}{.505}{.176} &
\result{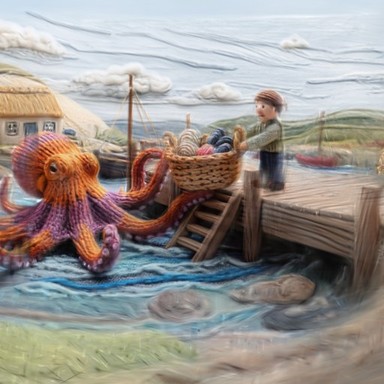}{.362}{.151} \\[1pt]
\end{tabular}
\caption{\textbf{3D Gaussians from generated videos.} Every method predicts 3D Gaussians from the same eight frames of a generated video with known cameras and renders a held-out frame.
The baselines blur or leave holes, haze, or floaters, whereas \method-3D stays sharp and complete.
Insets give LPIPS/DISTS on the full image, best in bold.}
\label{zqrdu}
\end{figure*}

\begin{figure*}[t]
\centering
\input{t034.tex}
\begin{prebuilt}{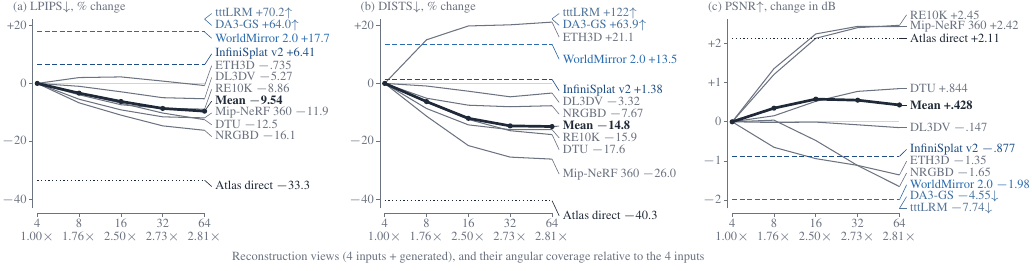}\end{prebuilt}
\caption{\textbf{More generated views for Gaussian reconstruction.}
We reconstruct Gaussians from four input views plus generated views on the 264 four-view examples (\cref{zqrle}) and plot each held-out metric as its change from the four inputs alone: (a, b) LPIPS and DISTS in percent, on one scale, and (c) PSNR in dB.
Gray lines are the six datasets, and the ink line is the change of their equal-weight mean; each name gives the change at 64 views.
On average LPIPS and DISTS fall with diminishing returns, but DISTS rises on ETH3D. PSNR rises on Mip-NeRF 360, RE10K and DTU and falls on DL3DV, ETH3D and NRGBD, so their mean peaks at 16 views.
Dashed lines are baselines from the four inputs alone and the dotted line is \method{} generating the held-out views directly, with their poses known, each at its difference from our four-input mean; arrows mark the ones beyond the axis.
Under each view count is the angular coverage of the cameras relative to the four inputs, averaged over datasets.
}
\label{zqrds}
\end{figure*}

\zqbx{Benchmark.}
We evaluate on six datasets: DL3DV~\cite{zqrhg}, ETH3D~\cite{zqrjl}, NRGBD~\cite{zqrk}, Mip-NeRF 360~\cite{zqro}, RealEstate10K (RE10K)~\cite{zqrrs}, and DTU~\cite{zqrfq}.
Each of the 744 examples has 4, 8, or 16 input views with ground-truth poses and intrinsics (264, 264, and 216 examples), the same for every method, and four held-out views, 2,976 in total.
DTU has no 16-view split, so the 16-view average covers the other five datasets.

\zqbx{Metrics.}
\Cref{zqrmv} reports LPIPS and DISTS, and \cref{zqrnq} adds PSNR and SSIM per dataset.

\zqbx{Baselines.}
We compare with five feedforward models that predict 3D Gaussians from posed images: tttLRM~\cite{zqrpw}, DA3-GS~\cite{zqrhd}, WorldMirror~2.0~\cite{zqrfm}, SplatAnything~\cite{zqrrf}, and InfiniSplat~v2~\cite{zqrfh}.
SplatAnything runs its released checkpoint at its 504-pixel input resolution and is rasterized with the 2D dilation of InfiniSplat~v2 ($\epsilon_\text{2D}=0.01$).
\method-3D reconstructs from the input images and cameras alone, without per-scene optimization or generated views.

\zqbx{\method-3D reconstructs the best Gaussians.}
Averaged over the six datasets, \method-3D is best on all four metrics at every input-view count (\cref{zqrmv,zqrnq}).
Over the 17 combinations of dataset and input-view count, it has the lowest LPIPS and the highest SSIM in all 17, the lowest DISTS in 14, and the highest PSNR in 13.
Generating the held-out views directly with \method, which requires their cameras, gives lower LPIPS and DISTS than every Gaussian reconstruction (gray row of \cref{zqrmv}).
\Cref{zqrdt} shows held-out renders behind \cref{zqrmv}, one per dataset.
\Cref{zqrdu} runs the same methods on eight posed frames of generated videos.

\zqbx{Generated views improve Gaussian reconstruction, with diminishing returns.}
View densification (\cref{zqrmv}) generates $N$ views for $N$ input views and reconstructs Gaussians from all $2N$ with the same checkpoint.
We select the cameras of the generated views greedily from candidates built from the input cameras, by angular coverage and the diversity of viewing directions over points unprojected from the inputs' predicted depth, subject to a covisibility constraint.
We use no held-out camera or image.
View densification lowers the average LPIPS by 2.9\% and DISTS by 5.8\%.
On the 264 four-view examples with up to 60 generated views (\cref{zqrds}), LPIPS falls by 9.5\% and DISTS by 14.8\% from 4 to 64 views.
The last doubling, from 32 to 64 views, adds only 1.0\% and .3\%. On ETH3D DISTS rises, and PSNR falls on DL3DV, ETH3D, and NRGBD, so the mean PSNR peaks at 16 views.

\subsubsection{Depth to views}
\label{zqrkz}
\begin{table}[t]
\caption{\textbf{Depth to views.}
\method-3D follows the depth most closely and generates the most consistent views (\cref{zqrkz}).
Reproj.\ is reprojection PSNR (dB), SigLIP is prompt alignment, and Q-SiT is image quality; the gray row scores the source videos.
}
\label{zqrnu}
\centering
\footnotesize
\adjustbox{max width=\linewidth}{
\setlength{\tabcolsep}{4pt}
\begin{tabular}{@{}l||cc|c|c|c@{}}
\toprule
Method & AbsRel$\downarrow$ & $\delta_1\uparrow$ & Reproj.$\uparrow$ & SigLIP$\uparrow$ & Q-SiT$\uparrow$ \\ \hline
UGG~\cite{zqrgd} & .265 & .608 & 20.4 & 15.2 & .265 \\
Wan2.2-VACE-Fun~\cite{zqrpj,zqrfr} & .197 & .712 & \zqco21.5 & 21.4 & .737 \\
Cosmos3-Nano~\cite{zqrig} & \zqcn.153 & \zqcn.774 & \zqcn22.7 & \zqcn22.5 & \zqco.819 \\
Cosmos3-Super~\cite{zqrig} & \zqco.158 & \zqco.771 & \zqco21.5 & \zqcm22.6 & \zqcm.857 \\
\hline
\method-3D & \zqcm.128 & \zqcm.849 & \zqcm26.6 & \zqco22.4 & \zqcn.851 \\
\hline
\textcolor{gray}{\textit{Source videos}} & \textcolor{gray}{--} & \textcolor{gray}{--} & \textcolor{gray}{25.8} & \textcolor{gray}{21.0} & \textcolor{gray}{.984} \\
\bottomrule
\end{tabular}
}
\end{table}

{\setkeys{Gin}{width=.86\linewidth}\begin{figure*}[tp]
\centering
\input{t034.tex}
\begin{prebuilt}{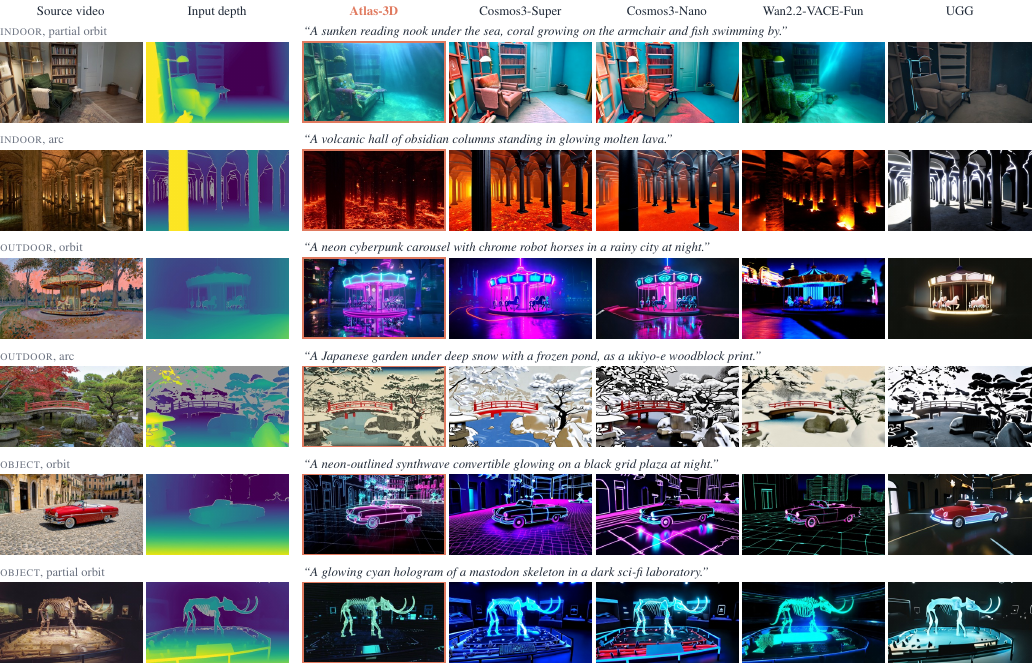}\end{prebuilt}
\caption{\textbf{Depth to views with new prompts.}
Every method restyles six benchmark scenes (\cref{zqrkz}) from the same depth maps and prompt, and only \method-3D receives the cameras.
The source video is shown for reference.
}
\label{zqrdn}
\end{figure*}
\begin{figure*}[tp]
\centering
\input{t034.tex}
\begin{prebuilt}{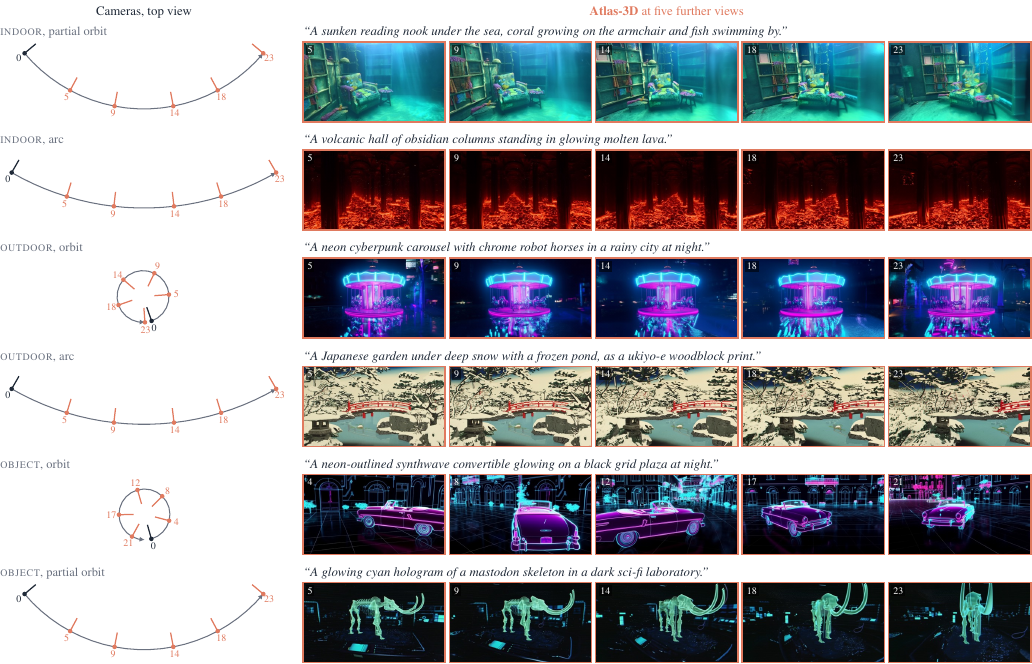}\end{prebuilt}
\caption{\textbf{\method-3D along the camera path.}
\method-3D generates the scenes and prompts of \cref{zqrdn} at five further views of the 24.
Numbers match the top view of the cameras (left), and view 0, in black, is the view compared in \cref{zqrdn}.
The views show one restyled scene along the whole path, such as the car from the side, the back, and the front.
}
\label{zqrdo}
\end{figure*}
}
\zqbx{Benchmark.}
The benchmark has 50 static scenes, each with 24 posed views at $432\times768$, their depth maps, and a text prompt.
Each scene is a video that \method generated with that prompt along a known camera path, from an image in 37 scenes, from text alone in 12, and from three views in one.
The scenes, indoor and outdoor, include photographs, paintings, prints, and stylized animation.
The camera makes a full orbit in 20 scenes, a partial orbit in 4, an arc in 7, and a push-in in 19. Neighboring views of a full orbit are 15$^\circ$ apart.
An earlier \method-3D checkpoint predicts the depth maps from the 24 frames and their cameras and marks low-confidence pixels (14\%) as invalid.
Every method receives the same depth maps and prompt but no frame of the source video, and generates the 24 views once with a fixed seed.

\zqbx{Metrics.}
For depth adherence, we estimate depth with MoGe-2~\cite{zqrps} from each generated image and from the source frame of its depth map, align the two with a per-image median scale, and report AbsRel and $\delta_1$ over the valid pixels of the input depth map.
A pixel where the generated image has no estimated depth, such as sky in place of a wall, counts against $\delta_1$.
Both depths come from the same estimator, so reproducing errors of the input depth is not rewarded.
For view consistency, we warp each view onto the previous one with the input depth and cameras and report the PSNR over the pixels visible in both (reprojection PSNR).
Blurry or dark images also raise it, so we read it with image quality.
For prompt alignment, we report the cosine similarity, scaled by 100, between the SigLIP~2~\cite{zqrpc} embeddings of each generated image and of the scene description in its prompt, and for image quality, Q-SiT~\cite{zqrrk}.
We compute all metrics at $432\times768$ and average over views, then scenes.
We call a difference significant when the mean of the 50 paired per-scene differences exceeds two standard errors.

\zqbx{Baselines.}
We compare with four models that generate video from depth and text: UGG~\cite{zqrgd}, Wan2.2-VACE-Fun~\cite{zqrpj,zqrfr}, and Cosmos3-Nano and Cosmos3-Super~\cite{zqrig} with depth control.
Wan and Cosmos~3 take a control video rather than posed depth maps, so we render the 24 depth maps as a disparity video, normalized per scene, with invalid pixels black. UGG takes the depth maps through its official depth input, with invalid pixels set to zero, which it treats as infinitely far.
The baselines run without cameras, and their prompts gain a sentence that names the camera motion.
Each baseline runs its released checkpoint with its published settings for depth control at its own resolution ($288\times512$ for UGG, $480\times848$ for Wan, and $720\times1280$ for Cosmos~3), and we resize its frames to $432\times768$.
\method-3D takes the depth maps with their validity masks, the cameras, and the prompt, and samples each view at $432\times768$ with 50 Euler steps and classifier-free guidance of 2.5.
We tuned no setting of \method-3D or the baselines on this benchmark.

\zqbx{\method-3D follows the depth most closely and generates the most consistent views.}
Its AbsRel, $\delta_1$, and reprojection PSNR are .128, .849, and 26.6\,dB, against .153, .774, and 22.7\,dB for the best baseline, Cosmos3-Nano (\cref{zqrnu}).
All three differences are significant against every baseline.
On the 20 full orbits, its reprojection PSNR is 20.7\,dB, against at most 17.1\,dB.
Its prompt alignment and image quality are within two standard errors of the Cosmos~3 models, and Wan2.2-VACE-Fun and UGG are significantly worse on all five metrics.
Given also the first source frame, which no other method receives, UGG raises its Q-SiT from .265 to .738. Given the cameras, it does not improve.
\method generated the benchmark's scenes and \method-3D predicted their depth, which may favor it.
\Cref{zqrdn,zqrdo} show qualitative results.

\subsubsection{View synthesis}
\label{zqrkj}
\begin{table}[t]
\caption{\textbf{Post-training preserves view synthesis.}
We report Orbia overall scores (\cref{zqrkj}). Start, the checkpoint post-training starts from, precedes the final \method checkpoint of \cref{zqrnl}.
$\Delta$ is the mean per-case difference $\pm$ one standard error.}
\label{zqrnr}
\centering
\footnotesize
\begin{tabular}{@{}l||cc|c@{}}
\toprule
 & Start & \method-3D & $\Delta$ \\ \hline
Orbia overall$\uparrow$ & 84.1 & 84.5 & $+.30 \pm .08$ \\
\bottomrule
\end{tabular}
\end{table}

\zqbx{Post-training preserves view synthesis.}
On Orbia (\cref{zqrkb,zqrll}), we compare a third-stage \method-3D checkpoint with its starting checkpoint under identical inputs, inference settings, and evaluator (\cref{zqrnr}).
\method-3D is slightly but significantly better ($.30 \pm .08$ per case), so training mostly on depth and Gaussians preserves view synthesis.
Extra view-synthesis updates may explain part of the gain.

\clearpage
    \section{Ablations}
\label{zqrkk}
\subsection{Camera conditioning}
\label{zqrkv}
\zqbx{Image quality and pose adherence.}
\begin{table*}[t]
\caption{\textbf{Camera conditioning, per dataset.}
We train 5B variants of \method with different camera conditioning and matched FLOPs, and evaluate view synthesis with 4 input and 28 output views on RealEstate10K (RE10K), DL3DV, Mip-NeRF 360, and CO3D.
We report LPIPS and pose error (rotation in degrees and scale-aligned normalized translation error) against VGGT-$\Omega$ pose estimates.
FA4 marks whether an encoding runs efficiently with black-box attention kernels.}
\label{zqrmz}
\centering
\footnotesize
\adjustbox{max width=\textwidth}{
\setlength{\tabcolsep}{2pt}
\begin{tabular}{lc||ccc|ccc|ccc|ccc}
\toprule
 & & \multicolumn{3}{c|}{RE10K} & \multicolumn{3}{c|}{DL3DV} & \multicolumn{3}{c|}{Mip-NeRF 360} & \multicolumn{3}{c}{CO3D} \\
Encoding & FA4 & {\scriptsize Rot.$\downarrow$} & {\scriptsize Trans.$\downarrow$} & {\scriptsize LPIPS$\downarrow$} & {\scriptsize Rot.$\downarrow$} & {\scriptsize Trans.$\downarrow$} & {\scriptsize LPIPS$\downarrow$} & {\scriptsize Rot.$\downarrow$} & {\scriptsize Trans.$\downarrow$} & {\scriptsize LPIPS$\downarrow$} & {\scriptsize Rot.$\downarrow$} & {\scriptsize Trans.$\downarrow$} & {\scriptsize LPIPS$\downarrow$} \\ \hline
CamRay~\cite{zqrgv} & $\checkmark$ & 11.8 & .367 & .520 & 71.0 & .0602 & .761 & 93.1 & .0608 & .766 & 86.8 & .182 & .632 \\
Raymap~\cite{zqrep} & $\checkmark$ & .954 & .0430 & .186 & 12.1 & .0196 & .589 & 15.5 & .0152 & .636 & 8.48 & .0299 & .402 \\
Pl\"ucker raymap~\cite{zqrml} & $\checkmark$ & 1.57 & .0434 & .180 & 11.9 & .0203 & .585 & 21.3 & .0185 & .623 & 10.4 & .0339 & .388 \\
\hline
CaPE~\cite{zqrgg} & $\checkmark$ & 7.79 & .113 & .469 & 38.5 & .0489 & .757 & 30.3 & .0301 & .720 & 11.4 & .0394 & .543 \\
GTA~\cite{zqrib} & $\checkmark$ & 10.6 & .122 & .491 & 13.2 & .0247 & .717 & 22.7 & .0201 & .704 & 8.85 & .0322 & .534 \\
ViewRoPE~\cite{zqrqj} & $\checkmark$ & .466 & .184 & .329 & 11.6 & .0427 & .687 & 17.0 & .0249 & .704 & 7.60 & .0402 & .500 \\
PRoPE~\cite{zqrgv} & $\checkmark$ & 1.42 & .0365 & .161 & 11.2 & \zqco.0173 & \zqco.520 & \zqco14.7 & \zqco.0119 & .566 & 4.03 & .0169 & .327 \\
UCPE~\cite{zqrro} & $\checkmark$ & \zqco.367 & .0279 & .156 & \zqco11.1 & .0180 & .525 & 22.9 & .0203 & .595 & 5.81 & .0217 & .339 \\
URoPE~\cite{zqrqm} & $\times$ & 1.86 & .0270 & .151 & 11.5 & .0188 & .531 & 31.4 & .0258 & .595 & 7.83 & .0274 & .340 \\
RayRoPE~\cite{zqrqi} & $\times$ & .971 & \zqco.0201 & \zqco.145 & 11.2 & .0182 & .540 & 27.6 & .0207 & .572 & 6.53 & .0230 & .324 \\
MeRoPE~\cite{zqrjb} & $\times$ & \zqcm.270 & \zqcn.0153 & \zqcn.144 & \zqcm10.9 & .0175 & \zqcn.515 & 20.6 & .0150 & \zqco.558 & 3.27 & .0157 & \zqco.311 \\
\hline
\zql (ours) & $\checkmark$ & \zqcn.296 & \zqcm.0151 & \zqcm.142 & 11.2 & \zqcm.0161 & \zqcm.496 & \zqcn7.39 & \zqcm.00621 & \zqcm.536 & \zqcm1.79 & \zqcm.00999 & \zqcm.296 \\
\quad No camera CFG & $\checkmark$ & 1.17 & .0218 & .146 & 11.3 & \zqcn.0169 & .524 & 16.6 & .0125 & \zqcn.552 & \zqco2.98 & \zqcn.0133 & \zqcn.311 \\
\quad No v-Transform & $\checkmark$ & 1.32 & .0263 & .161 & \zqcn11.1 & .0173 & .528 & \zqcm6.89 & \zqcn.00717 & .564 & \zqcn2.55 & \zqco.0143 & .327 \\
\quad No camera CFG, No v-Transform & $\checkmark$ & .389 & .0229 & .163 & 11.6 & .0186 & .545 & 19.0 & .0157 & .587 & 4.14 & .0190 & .348 \\
\bottomrule
\end{tabular}
}
\end{table*}

\Cref{zqrmz} gives the camera ablation of \cref{zqrmy} for each of RealEstate10K (RE10K), DL3DV, and Mip-NeRF 360, and adds CO3D.
\zql has the lowest translation error and LPIPS on all four datasets.

\definecolor{zqcw}{HTML}{414854}
\definecolor{zqcx}{HTML}{B7BEC9}

\providecommand{\zqq}{{\setlength{\unitlength}{1pt}\color{zqcx}\begin{picture}(22,22)%
\put(3.000,3.000){\rotatebox[origin=Bl]{90.000}{\rule{16.000pt}{0.480pt}}}%
\put(7.000,3.000){\rotatebox[origin=Bl]{90.000}{\rule{16.000pt}{0.220pt}}}%
\put(11.000,3.000){\rotatebox[origin=Bl]{90.000}{\rule{16.000pt}{0.220pt}}}%
\put(15.000,3.000){\rotatebox[origin=Bl]{90.000}{\rule{16.000pt}{0.220pt}}}%
\put(19.000,3.000){\rotatebox[origin=Bl]{90.000}{\rule{16.000pt}{0.480pt}}}%
\put(3.000,3.000){\rotatebox[origin=Bl]{0.000}{\rule{16.000pt}{0.480pt}}}%
\put(3.000,7.000){\rotatebox[origin=Bl]{0.000}{\rule{16.000pt}{0.220pt}}}%
\put(3.000,11.000){\rotatebox[origin=Bl]{0.000}{\rule{16.000pt}{0.220pt}}}%
\put(3.000,15.000){\rotatebox[origin=Bl]{0.000}{\rule{16.000pt}{0.220pt}}}%
\put(3.000,19.000){\rotatebox[origin=Bl]{0.000}{\rule{16.000pt}{0.480pt}}}%
\end{picture}}}

\providecommand{\zqv}{{\setlength{\unitlength}{1pt}\color{zqcw}\begin{picture}(22,22)%
\put(1.000,5.375){\rotatebox[origin=Bl]{90.000}{\rule{11.250pt}{0.480pt}}}%
\put(6.000,5.375){\rotatebox[origin=Bl]{90.000}{\rule{11.250pt}{0.220pt}}}%
\put(11.000,5.375){\rotatebox[origin=Bl]{90.000}{\rule{11.250pt}{0.220pt}}}%
\put(16.000,5.375){\rotatebox[origin=Bl]{90.000}{\rule{11.250pt}{0.220pt}}}%
\put(21.000,5.375){\rotatebox[origin=Bl]{90.000}{\rule{11.250pt}{0.480pt}}}%
\put(1.000,5.375){\rotatebox[origin=Bl]{0.000}{\rule{20.000pt}{0.480pt}}}%
\put(1.000,8.188){\rotatebox[origin=Bl]{0.000}{\rule{20.000pt}{0.220pt}}}%
\put(1.000,11.000){\rotatebox[origin=Bl]{0.000}{\rule{20.000pt}{0.220pt}}}%
\put(1.000,13.812){\rotatebox[origin=Bl]{0.000}{\rule{20.000pt}{0.220pt}}}%
\put(1.000,16.625){\rotatebox[origin=Bl]{0.000}{\rule{20.000pt}{0.480pt}}}%
\end{picture}}}

\providecommand{\zqt}{{\setlength{\unitlength}{1pt}\color{zqcw}\begin{picture}(22,22)%
\put(5.375,1.000){\rotatebox[origin=Bl]{90.000}{\rule{20.000pt}{0.480pt}}}%
\put(8.188,1.000){\rotatebox[origin=Bl]{90.000}{\rule{20.000pt}{0.220pt}}}%
\put(11.000,1.000){\rotatebox[origin=Bl]{90.000}{\rule{20.000pt}{0.220pt}}}%
\put(13.812,1.000){\rotatebox[origin=Bl]{90.000}{\rule{20.000pt}{0.220pt}}}%
\put(16.625,1.000){\rotatebox[origin=Bl]{90.000}{\rule{20.000pt}{0.480pt}}}%
\put(5.375,1.000){\rotatebox[origin=Bl]{0.000}{\rule{11.250pt}{0.480pt}}}%
\put(5.375,6.000){\rotatebox[origin=Bl]{0.000}{\rule{11.250pt}{0.220pt}}}%
\put(5.375,11.000){\rotatebox[origin=Bl]{0.000}{\rule{11.250pt}{0.220pt}}}%
\put(5.375,16.000){\rotatebox[origin=Bl]{0.000}{\rule{11.250pt}{0.220pt}}}%
\put(5.375,21.000){\rotatebox[origin=Bl]{0.000}{\rule{11.250pt}{0.480pt}}}%
\end{picture}}}

\providecommand{\zqn}{{\setlength{\unitlength}{1pt}\color{zqcw}\begin{picture}(22,22)%
\put(3.000,3.000){\rotatebox[origin=Bl]{90.000}{\rule{16.000pt}{0.480pt}}}%
\put(5.286,3.000){\rotatebox[origin=Bl]{90.000}{\rule{16.000pt}{0.220pt}}}%
\put(7.571,3.000){\rotatebox[origin=Bl]{90.000}{\rule{16.000pt}{0.220pt}}}%
\put(9.857,3.000){\rotatebox[origin=Bl]{90.000}{\rule{16.000pt}{0.220pt}}}%
\put(12.143,3.000){\rotatebox[origin=Bl]{90.000}{\rule{16.000pt}{0.220pt}}}%
\put(14.429,3.000){\rotatebox[origin=Bl]{90.000}{\rule{16.000pt}{0.220pt}}}%
\put(16.714,3.000){\rotatebox[origin=Bl]{90.000}{\rule{16.000pt}{0.220pt}}}%
\put(19.000,3.000){\rotatebox[origin=Bl]{90.000}{\rule{16.000pt}{0.480pt}}}%
\put(3.000,3.000){\rotatebox[origin=Bl]{0.000}{\rule{16.000pt}{0.480pt}}}%
\put(3.000,5.286){\rotatebox[origin=Bl]{0.000}{\rule{16.000pt}{0.220pt}}}%
\put(3.000,7.571){\rotatebox[origin=Bl]{0.000}{\rule{16.000pt}{0.220pt}}}%
\put(3.000,9.857){\rotatebox[origin=Bl]{0.000}{\rule{16.000pt}{0.220pt}}}%
\put(3.000,12.143){\rotatebox[origin=Bl]{0.000}{\rule{16.000pt}{0.220pt}}}%
\put(3.000,14.429){\rotatebox[origin=Bl]{0.000}{\rule{16.000pt}{0.220pt}}}%
\put(3.000,16.714){\rotatebox[origin=Bl]{0.000}{\rule{16.000pt}{0.220pt}}}%
\put(3.000,19.000){\rotatebox[origin=Bl]{0.000}{\rule{16.000pt}{0.480pt}}}%
\end{picture}}}

\providecommand{\zqs}{{\setlength{\unitlength}{1pt}\color{zqcw}\begin{picture}(22,22)%
\put(3.000,3.000){\rotatebox[origin=Bl]{90.000}{\rule{16.000pt}{0.480pt}}}%
\put(8.333,3.000){\rotatebox[origin=Bl]{90.000}{\rule{16.000pt}{0.220pt}}}%
\put(13.667,3.000){\rotatebox[origin=Bl]{90.000}{\rule{16.000pt}{0.220pt}}}%
\put(19.000,3.000){\rotatebox[origin=Bl]{90.000}{\rule{16.000pt}{0.480pt}}}%
\put(3.000,3.000){\rotatebox[origin=Bl]{0.000}{\rule{16.000pt}{0.480pt}}}%
\put(3.000,8.333){\rotatebox[origin=Bl]{0.000}{\rule{16.000pt}{0.220pt}}}%
\put(3.000,13.667){\rotatebox[origin=Bl]{0.000}{\rule{16.000pt}{0.220pt}}}%
\put(3.000,19.000){\rotatebox[origin=Bl]{0.000}{\rule{16.000pt}{0.480pt}}}%
\end{picture}}}

\providecommand{\zqw}{{\setlength{\unitlength}{1pt}\color{zqcw}\begin{picture}(22,22)%
\put(3.000,3.000){\rotatebox[origin=Bl]{90.000}{\rule{16.000pt}{0.480pt}}}%
\put(7.000,3.000){\rotatebox[origin=Bl]{90.000}{\rule{16.000pt}{0.220pt}}}%
\put(11.000,3.000){\rotatebox[origin=Bl]{90.000}{\rule{16.000pt}{0.220pt}}}%
\put(15.000,3.000){\rotatebox[origin=Bl]{90.000}{\rule{16.000pt}{0.220pt}}}%
\put(19.000,3.000){\rotatebox[origin=Bl]{90.000}{\rule{16.000pt}{0.480pt}}}%
\put(3.000,3.000){\rotatebox[origin=Bl]{0.000}{\rule{16.000pt}{0.480pt}}}%
\put(3.000,7.000){\rotatebox[origin=Bl]{0.000}{\rule{16.000pt}{0.220pt}}}%
\put(3.000,11.000){\rotatebox[origin=Bl]{0.000}{\rule{16.000pt}{0.220pt}}}%
\put(3.000,15.000){\rotatebox[origin=Bl]{0.000}{\rule{16.000pt}{0.220pt}}}%
\put(3.000,19.000){\rotatebox[origin=Bl]{0.000}{\rule{16.000pt}{0.480pt}}}%
\put(5.000,5.000){\rotatebox[origin=Bl]{0.000}{\rule{12.000pt}{0.480pt}}}%
\put(17.000,5.000){\rotatebox[origin=Bl]{90.000}{\rule{12.000pt}{0.480pt}}}%
\put(5.000,17.000){\rotatebox[origin=Bl]{0.000}{\rule{12.000pt}{0.480pt}}}%
\put(5.000,5.000){\rotatebox[origin=Bl]{90.000}{\rule{12.000pt}{0.480pt}}}%
\put(7.000,7.000){\rotatebox[origin=Bl]{0.000}{\rule{8.000pt}{0.480pt}}}%
\put(15.000,7.000){\rotatebox[origin=Bl]{90.000}{\rule{8.000pt}{0.480pt}}}%
\put(7.000,15.000){\rotatebox[origin=Bl]{0.000}{\rule{8.000pt}{0.480pt}}}%
\put(7.000,7.000){\rotatebox[origin=Bl]{90.000}{\rule{8.000pt}{0.480pt}}}%
\end{picture}}}

\providecommand{\zqm}{{\setlength{\unitlength}{1pt}\color{zqcw}\begin{picture}(22,22)%
\put(3.000,3.000){\rotatebox[origin=Bl]{72.646}{\rule{1.048pt}{0.480pt}}}%
\put(3.312,4.000){\rotatebox[origin=Bl]{74.846}{\rule{1.036pt}{0.480pt}}}%
\put(3.583,5.000){\rotatebox[origin=Bl]{77.093}{\rule{1.026pt}{0.480pt}}}%
\put(3.812,6.000){\rotatebox[origin=Bl]{79.380}{\rule{1.017pt}{0.480pt}}}%
\put(4.000,7.000){\rotatebox[origin=Bl]{81.703}{\rule{1.011pt}{0.480pt}}}%
\put(4.146,8.000){\rotatebox[origin=Bl]{84.053}{\rule{1.005pt}{0.480pt}}}%
\put(4.250,9.000){\rotatebox[origin=Bl]{86.424}{\rule{1.002pt}{0.480pt}}}%
\put(4.312,10.000){\rotatebox[origin=Bl]{88.807}{\rule{1.000pt}{0.480pt}}}%
\put(4.312,12.000){\rotatebox[origin=Bl]{-88.807}{\rule{1.000pt}{0.480pt}}}%
\put(4.250,13.000){\rotatebox[origin=Bl]{-86.424}{\rule{1.002pt}{0.480pt}}}%
\put(4.146,14.000){\rotatebox[origin=Bl]{-84.053}{\rule{1.005pt}{0.480pt}}}%
\put(4.000,15.000){\rotatebox[origin=Bl]{-81.703}{\rule{1.011pt}{0.480pt}}}%
\put(3.812,16.000){\rotatebox[origin=Bl]{-79.380}{\rule{1.017pt}{0.480pt}}}%
\put(3.583,17.000){\rotatebox[origin=Bl]{-77.093}{\rule{1.026pt}{0.480pt}}}%
\put(3.312,18.000){\rotatebox[origin=Bl]{-74.846}{\rule{1.036pt}{0.480pt}}}%
\put(3.000,19.000){\rotatebox[origin=Bl]{-72.646}{\rule{1.048pt}{0.480pt}}}%
\put(7.000,4.000){\rotatebox[origin=Bl]{79.875}{\rule{0.889pt}{0.220pt}}}%
\put(7.156,4.875){\rotatebox[origin=Bl]{81.203}{\rule{0.885pt}{0.220pt}}}%
\put(7.292,5.750){\rotatebox[origin=Bl]{82.539}{\rule{0.882pt}{0.220pt}}}%
\put(7.406,6.625){\rotatebox[origin=Bl]{83.884}{\rule{0.880pt}{0.220pt}}}%
\put(7.500,7.500){\rotatebox[origin=Bl]{85.236}{\rule{0.878pt}{0.220pt}}}%
\put(7.573,8.375){\rotatebox[origin=Bl]{86.594}{\rule{0.877pt}{0.220pt}}}%
\put(7.625,9.250){\rotatebox[origin=Bl]{87.955}{\rule{0.876pt}{0.220pt}}}%
\put(7.656,10.125){\rotatebox[origin=Bl]{89.318}{\rule{0.875pt}{0.220pt}}}%
\put(7.656,11.875){\rotatebox[origin=Bl]{-89.318}{\rule{0.875pt}{0.220pt}}}%
\put(7.625,12.750){\rotatebox[origin=Bl]{-87.955}{\rule{0.876pt}{0.220pt}}}%
\put(7.573,13.625){\rotatebox[origin=Bl]{-86.594}{\rule{0.877pt}{0.220pt}}}%
\put(7.500,14.500){\rotatebox[origin=Bl]{-85.236}{\rule{0.878pt}{0.220pt}}}%
\put(7.406,15.375){\rotatebox[origin=Bl]{-83.884}{\rule{0.880pt}{0.220pt}}}%
\put(7.292,16.250){\rotatebox[origin=Bl]{-82.539}{\rule{0.882pt}{0.220pt}}}%
\put(7.156,17.125){\rotatebox[origin=Bl]{-81.203}{\rule{0.885pt}{0.220pt}}}%
\put(7.000,18.000){\rotatebox[origin=Bl]{-79.875}{\rule{0.889pt}{0.220pt}}}%
\put(11.000,4.333){\rotatebox[origin=Bl]{90.000}{\rule{0.833pt}{0.220pt}}}%
\put(11.000,5.167){\rotatebox[origin=Bl]{90.000}{\rule{0.833pt}{0.220pt}}}%
\put(11.000,6.000){\rotatebox[origin=Bl]{90.000}{\rule{0.833pt}{0.220pt}}}%
\put(11.000,6.833){\rotatebox[origin=Bl]{90.000}{\rule{0.833pt}{0.220pt}}}%
\put(11.000,7.667){\rotatebox[origin=Bl]{90.000}{\rule{0.833pt}{0.220pt}}}%
\put(11.000,8.500){\rotatebox[origin=Bl]{90.000}{\rule{0.833pt}{0.220pt}}}%
\put(11.000,9.333){\rotatebox[origin=Bl]{90.000}{\rule{0.833pt}{0.220pt}}}%
\put(11.000,10.167){\rotatebox[origin=Bl]{90.000}{\rule{0.833pt}{0.220pt}}}%
\put(11.000,11.000){\rotatebox[origin=Bl]{90.000}{\rule{0.833pt}{0.220pt}}}%
\put(11.000,11.833){\rotatebox[origin=Bl]{90.000}{\rule{0.833pt}{0.220pt}}}%
\put(11.000,12.667){\rotatebox[origin=Bl]{90.000}{\rule{0.833pt}{0.220pt}}}%
\put(11.000,13.500){\rotatebox[origin=Bl]{90.000}{\rule{0.833pt}{0.220pt}}}%
\put(11.000,14.333){\rotatebox[origin=Bl]{90.000}{\rule{0.833pt}{0.220pt}}}%
\put(11.000,15.167){\rotatebox[origin=Bl]{90.000}{\rule{0.833pt}{0.220pt}}}%
\put(11.000,16.000){\rotatebox[origin=Bl]{90.000}{\rule{0.833pt}{0.220pt}}}%
\put(11.000,16.833){\rotatebox[origin=Bl]{90.000}{\rule{0.833pt}{0.220pt}}}%
\put(14.844,4.875){\rotatebox[origin=Bl]{-79.875}{\rule{0.889pt}{0.220pt}}}%
\put(14.708,5.750){\rotatebox[origin=Bl]{-81.203}{\rule{0.885pt}{0.220pt}}}%
\put(14.594,6.625){\rotatebox[origin=Bl]{-82.539}{\rule{0.882pt}{0.220pt}}}%
\put(14.500,7.500){\rotatebox[origin=Bl]{-83.884}{\rule{0.880pt}{0.220pt}}}%
\put(14.427,8.375){\rotatebox[origin=Bl]{-85.236}{\rule{0.878pt}{0.220pt}}}%
\put(14.375,9.250){\rotatebox[origin=Bl]{-86.594}{\rule{0.877pt}{0.220pt}}}%
\put(14.344,10.125){\rotatebox[origin=Bl]{-87.955}{\rule{0.876pt}{0.220pt}}}%
\put(14.333,11.000){\rotatebox[origin=Bl]{-89.318}{\rule{0.875pt}{0.220pt}}}%
\put(14.333,11.000){\rotatebox[origin=Bl]{89.318}{\rule{0.875pt}{0.220pt}}}%
\put(14.344,11.875){\rotatebox[origin=Bl]{87.955}{\rule{0.876pt}{0.220pt}}}%
\put(14.375,12.750){\rotatebox[origin=Bl]{86.594}{\rule{0.877pt}{0.220pt}}}%
\put(14.427,13.625){\rotatebox[origin=Bl]{85.236}{\rule{0.878pt}{0.220pt}}}%
\put(14.500,14.500){\rotatebox[origin=Bl]{83.884}{\rule{0.880pt}{0.220pt}}}%
\put(14.594,15.375){\rotatebox[origin=Bl]{82.539}{\rule{0.882pt}{0.220pt}}}%
\put(14.708,16.250){\rotatebox[origin=Bl]{81.203}{\rule{0.885pt}{0.220pt}}}%
\put(14.844,17.125){\rotatebox[origin=Bl]{79.875}{\rule{0.889pt}{0.220pt}}}%
\put(18.688,4.000){\rotatebox[origin=Bl]{-72.646}{\rule{1.048pt}{0.480pt}}}%
\put(18.417,5.000){\rotatebox[origin=Bl]{-74.846}{\rule{1.036pt}{0.480pt}}}%
\put(18.188,6.000){\rotatebox[origin=Bl]{-77.093}{\rule{1.026pt}{0.480pt}}}%
\put(18.000,7.000){\rotatebox[origin=Bl]{-79.380}{\rule{1.017pt}{0.480pt}}}%
\put(17.854,8.000){\rotatebox[origin=Bl]{-81.703}{\rule{1.011pt}{0.480pt}}}%
\put(17.750,9.000){\rotatebox[origin=Bl]{-84.053}{\rule{1.005pt}{0.480pt}}}%
\put(17.688,10.000){\rotatebox[origin=Bl]{-86.424}{\rule{1.002pt}{0.480pt}}}%
\put(17.667,11.000){\rotatebox[origin=Bl]{-88.807}{\rule{1.000pt}{0.480pt}}}%
\put(17.667,11.000){\rotatebox[origin=Bl]{88.807}{\rule{1.000pt}{0.480pt}}}%
\put(17.688,12.000){\rotatebox[origin=Bl]{86.424}{\rule{1.002pt}{0.480pt}}}%
\put(17.750,13.000){\rotatebox[origin=Bl]{84.053}{\rule{1.005pt}{0.480pt}}}%
\put(17.854,14.000){\rotatebox[origin=Bl]{81.703}{\rule{1.011pt}{0.480pt}}}%
\put(18.000,15.000){\rotatebox[origin=Bl]{79.380}{\rule{1.017pt}{0.480pt}}}%
\put(18.188,16.000){\rotatebox[origin=Bl]{77.093}{\rule{1.026pt}{0.480pt}}}%
\put(18.417,17.000){\rotatebox[origin=Bl]{74.846}{\rule{1.036pt}{0.480pt}}}%
\put(18.688,18.000){\rotatebox[origin=Bl]{72.646}{\rule{1.048pt}{0.480pt}}}%
\put(3.000,3.000){\rotatebox[origin=Bl]{17.354}{\rule{1.048pt}{0.480pt}}}%
\put(4.000,3.312){\rotatebox[origin=Bl]{15.154}{\rule{1.036pt}{0.480pt}}}%
\put(5.000,3.583){\rotatebox[origin=Bl]{12.907}{\rule{1.026pt}{0.480pt}}}%
\put(6.000,3.812){\rotatebox[origin=Bl]{10.620}{\rule{1.017pt}{0.480pt}}}%
\put(7.000,4.000){\rotatebox[origin=Bl]{8.297}{\rule{1.011pt}{0.480pt}}}%
\put(8.000,4.146){\rotatebox[origin=Bl]{5.947}{\rule{1.005pt}{0.480pt}}}%
\put(9.000,4.250){\rotatebox[origin=Bl]{3.576}{\rule{1.002pt}{0.480pt}}}%
\put(10.000,4.312){\rotatebox[origin=Bl]{1.193}{\rule{1.000pt}{0.480pt}}}%
\put(11.000,4.333){\rotatebox[origin=Bl]{-1.193}{\rule{1.000pt}{0.480pt}}}%
\put(12.000,4.312){\rotatebox[origin=Bl]{-3.576}{\rule{1.002pt}{0.480pt}}}%
\put(13.000,4.250){\rotatebox[origin=Bl]{-5.947}{\rule{1.005pt}{0.480pt}}}%
\put(14.000,4.146){\rotatebox[origin=Bl]{-8.297}{\rule{1.011pt}{0.480pt}}}%
\put(15.000,4.000){\rotatebox[origin=Bl]{-10.620}{\rule{1.017pt}{0.480pt}}}%
\put(16.000,3.812){\rotatebox[origin=Bl]{-12.907}{\rule{1.026pt}{0.480pt}}}%
\put(17.000,3.583){\rotatebox[origin=Bl]{-15.154}{\rule{1.036pt}{0.480pt}}}%
\put(18.000,3.312){\rotatebox[origin=Bl]{-17.354}{\rule{1.048pt}{0.480pt}}}%
\put(4.000,7.000){\rotatebox[origin=Bl]{10.125}{\rule{0.889pt}{0.220pt}}}%
\put(4.875,7.156){\rotatebox[origin=Bl]{8.797}{\rule{0.885pt}{0.220pt}}}%
\put(5.750,7.292){\rotatebox[origin=Bl]{7.461}{\rule{0.882pt}{0.220pt}}}%
\put(6.625,7.406){\rotatebox[origin=Bl]{6.116}{\rule{0.880pt}{0.220pt}}}%
\put(7.500,7.500){\rotatebox[origin=Bl]{4.764}{\rule{0.878pt}{0.220pt}}}%
\put(8.375,7.573){\rotatebox[origin=Bl]{3.406}{\rule{0.877pt}{0.220pt}}}%
\put(9.250,7.625){\rotatebox[origin=Bl]{2.045}{\rule{0.876pt}{0.220pt}}}%
\put(10.125,7.656){\rotatebox[origin=Bl]{0.682}{\rule{0.875pt}{0.220pt}}}%
\put(11.000,7.667){\rotatebox[origin=Bl]{-0.682}{\rule{0.875pt}{0.220pt}}}%
\put(11.875,7.656){\rotatebox[origin=Bl]{-2.045}{\rule{0.876pt}{0.220pt}}}%
\put(12.750,7.625){\rotatebox[origin=Bl]{-3.406}{\rule{0.877pt}{0.220pt}}}%
\put(13.625,7.573){\rotatebox[origin=Bl]{-4.764}{\rule{0.878pt}{0.220pt}}}%
\put(14.500,7.500){\rotatebox[origin=Bl]{-6.116}{\rule{0.880pt}{0.220pt}}}%
\put(15.375,7.406){\rotatebox[origin=Bl]{-7.461}{\rule{0.882pt}{0.220pt}}}%
\put(16.250,7.292){\rotatebox[origin=Bl]{-8.797}{\rule{0.885pt}{0.220pt}}}%
\put(17.125,7.156){\rotatebox[origin=Bl]{-10.125}{\rule{0.889pt}{0.220pt}}}%
\put(4.333,11.000){\rotatebox[origin=Bl]{0.000}{\rule{0.833pt}{0.220pt}}}%
\put(5.167,11.000){\rotatebox[origin=Bl]{0.000}{\rule{0.833pt}{0.220pt}}}%
\put(6.000,11.000){\rotatebox[origin=Bl]{0.000}{\rule{0.833pt}{0.220pt}}}%
\put(6.833,11.000){\rotatebox[origin=Bl]{0.000}{\rule{0.833pt}{0.220pt}}}%
\put(7.667,11.000){\rotatebox[origin=Bl]{0.000}{\rule{0.833pt}{0.220pt}}}%
\put(8.500,11.000){\rotatebox[origin=Bl]{0.000}{\rule{0.833pt}{0.220pt}}}%
\put(9.333,11.000){\rotatebox[origin=Bl]{0.000}{\rule{0.833pt}{0.220pt}}}%
\put(10.167,11.000){\rotatebox[origin=Bl]{0.000}{\rule{0.833pt}{0.220pt}}}%
\put(11.000,11.000){\rotatebox[origin=Bl]{0.000}{\rule{0.833pt}{0.220pt}}}%
\put(11.833,11.000){\rotatebox[origin=Bl]{0.000}{\rule{0.833pt}{0.220pt}}}%
\put(12.667,11.000){\rotatebox[origin=Bl]{0.000}{\rule{0.833pt}{0.220pt}}}%
\put(13.500,11.000){\rotatebox[origin=Bl]{0.000}{\rule{0.833pt}{0.220pt}}}%
\put(14.333,11.000){\rotatebox[origin=Bl]{0.000}{\rule{0.833pt}{0.220pt}}}%
\put(15.167,11.000){\rotatebox[origin=Bl]{0.000}{\rule{0.833pt}{0.220pt}}}%
\put(16.000,11.000){\rotatebox[origin=Bl]{0.000}{\rule{0.833pt}{0.220pt}}}%
\put(16.833,11.000){\rotatebox[origin=Bl]{0.000}{\rule{0.833pt}{0.220pt}}}%
\put(4.000,15.000){\rotatebox[origin=Bl]{-10.125}{\rule{0.889pt}{0.220pt}}}%
\put(4.875,14.844){\rotatebox[origin=Bl]{-8.797}{\rule{0.885pt}{0.220pt}}}%
\put(5.750,14.708){\rotatebox[origin=Bl]{-7.461}{\rule{0.882pt}{0.220pt}}}%
\put(6.625,14.594){\rotatebox[origin=Bl]{-6.116}{\rule{0.880pt}{0.220pt}}}%
\put(7.500,14.500){\rotatebox[origin=Bl]{-4.764}{\rule{0.878pt}{0.220pt}}}%
\put(8.375,14.427){\rotatebox[origin=Bl]{-3.406}{\rule{0.877pt}{0.220pt}}}%
\put(9.250,14.375){\rotatebox[origin=Bl]{-2.045}{\rule{0.876pt}{0.220pt}}}%
\put(10.125,14.344){\rotatebox[origin=Bl]{-0.682}{\rule{0.875pt}{0.220pt}}}%
\put(11.000,14.333){\rotatebox[origin=Bl]{0.682}{\rule{0.875pt}{0.220pt}}}%
\put(11.875,14.344){\rotatebox[origin=Bl]{2.045}{\rule{0.876pt}{0.220pt}}}%
\put(12.750,14.375){\rotatebox[origin=Bl]{3.406}{\rule{0.877pt}{0.220pt}}}%
\put(13.625,14.427){\rotatebox[origin=Bl]{4.764}{\rule{0.878pt}{0.220pt}}}%
\put(14.500,14.500){\rotatebox[origin=Bl]{6.116}{\rule{0.880pt}{0.220pt}}}%
\put(15.375,14.594){\rotatebox[origin=Bl]{7.461}{\rule{0.882pt}{0.220pt}}}%
\put(16.250,14.708){\rotatebox[origin=Bl]{8.797}{\rule{0.885pt}{0.220pt}}}%
\put(17.125,14.844){\rotatebox[origin=Bl]{10.125}{\rule{0.889pt}{0.220pt}}}%
\put(3.000,19.000){\rotatebox[origin=Bl]{-17.354}{\rule{1.048pt}{0.480pt}}}%
\put(4.000,18.688){\rotatebox[origin=Bl]{-15.154}{\rule{1.036pt}{0.480pt}}}%
\put(5.000,18.417){\rotatebox[origin=Bl]{-12.907}{\rule{1.026pt}{0.480pt}}}%
\put(6.000,18.188){\rotatebox[origin=Bl]{-10.620}{\rule{1.017pt}{0.480pt}}}%
\put(7.000,18.000){\rotatebox[origin=Bl]{-8.297}{\rule{1.011pt}{0.480pt}}}%
\put(8.000,17.854){\rotatebox[origin=Bl]{-5.947}{\rule{1.005pt}{0.480pt}}}%
\put(9.000,17.750){\rotatebox[origin=Bl]{-3.576}{\rule{1.002pt}{0.480pt}}}%
\put(10.000,17.688){\rotatebox[origin=Bl]{-1.193}{\rule{1.000pt}{0.480pt}}}%
\put(11.000,17.667){\rotatebox[origin=Bl]{1.193}{\rule{1.000pt}{0.480pt}}}%
\put(12.000,17.688){\rotatebox[origin=Bl]{3.576}{\rule{1.002pt}{0.480pt}}}%
\put(13.000,17.750){\rotatebox[origin=Bl]{5.947}{\rule{1.005pt}{0.480pt}}}%
\put(14.000,17.854){\rotatebox[origin=Bl]{8.297}{\rule{1.011pt}{0.480pt}}}%
\put(15.000,18.000){\rotatebox[origin=Bl]{10.620}{\rule{1.017pt}{0.480pt}}}%
\put(16.000,18.188){\rotatebox[origin=Bl]{12.907}{\rule{1.026pt}{0.480pt}}}%
\put(17.000,18.417){\rotatebox[origin=Bl]{15.154}{\rule{1.036pt}{0.480pt}}}%
\put(18.000,18.688){\rotatebox[origin=Bl]{17.354}{\rule{1.048pt}{0.480pt}}}%
\end{picture}}}

\providecommand{\zqo}{{\setlength{\unitlength}{1pt}\color{zqcw}\begin{picture}(22,22)%
\put(3.929,5.432){\rotatebox[origin=Bl]{-48.389}{\rule{1.064pt}{0.480pt}}}%
\put(3.370,6.227){\rotatebox[origin=Bl]{-54.875}{\rule{0.973pt}{0.480pt}}}%
\put(2.927,7.023){\rotatebox[origin=Bl]{-60.872}{\rule{0.911pt}{0.480pt}}}%
\put(2.581,7.818){\rotatebox[origin=Bl]{-66.534}{\rule{0.867pt}{0.480pt}}}%
\put(2.322,8.614){\rotatebox[origin=Bl]{-71.959}{\rule{0.837pt}{0.480pt}}}%
\put(2.142,9.409){\rotatebox[origin=Bl]{-77.221}{\rule{0.816pt}{0.480pt}}}%
\put(2.035,10.205){\rotatebox[origin=Bl]{-82.374}{\rule{0.803pt}{0.480pt}}}%
\put(2.000,11.000){\rotatebox[origin=Bl]{-87.465}{\rule{0.796pt}{0.480pt}}}%
\put(2.000,11.000){\rotatebox[origin=Bl]{87.465}{\rule{0.796pt}{0.480pt}}}%
\put(2.035,11.795){\rotatebox[origin=Bl]{82.374}{\rule{0.803pt}{0.480pt}}}%
\put(2.142,12.591){\rotatebox[origin=Bl]{77.221}{\rule{0.816pt}{0.480pt}}}%
\put(2.322,13.386){\rotatebox[origin=Bl]{71.959}{\rule{0.837pt}{0.480pt}}}%
\put(2.581,14.182){\rotatebox[origin=Bl]{66.534}{\rule{0.867pt}{0.480pt}}}%
\put(2.927,14.977){\rotatebox[origin=Bl]{60.872}{\rule{0.911pt}{0.480pt}}}%
\put(3.370,15.773){\rotatebox[origin=Bl]{54.875}{\rule{0.973pt}{0.480pt}}}%
\put(3.929,16.568){\rotatebox[origin=Bl]{48.389}{\rule{1.064pt}{0.480pt}}}%
\put(7.465,3.634){\rotatebox[origin=Bl]{-71.443}{\rule{1.110pt}{0.220pt}}}%
\put(7.185,4.686){\rotatebox[origin=Bl]{-75.110}{\rule{1.089pt}{0.220pt}}}%
\put(6.963,5.738){\rotatebox[origin=Bl]{-78.107}{\rule{1.075pt}{0.220pt}}}%
\put(6.791,6.791){\rotatebox[origin=Bl]{-80.682}{\rule{1.066pt}{0.220pt}}}%
\put(6.661,7.843){\rotatebox[origin=Bl]{-82.982}{\rule{1.060pt}{0.220pt}}}%
\put(6.571,8.895){\rotatebox[origin=Bl]{-85.100}{\rule{1.056pt}{0.220pt}}}%
\put(6.518,9.948){\rotatebox[origin=Bl]{-87.103}{\rule{1.054pt}{0.220pt}}}%
\put(6.500,11.000){\rotatebox[origin=Bl]{-89.041}{\rule{1.052pt}{0.220pt}}}%
\put(6.500,11.000){\rotatebox[origin=Bl]{89.041}{\rule{1.052pt}{0.220pt}}}%
\put(6.518,12.052){\rotatebox[origin=Bl]{87.103}{\rule{1.054pt}{0.220pt}}}%
\put(6.571,13.105){\rotatebox[origin=Bl]{85.100}{\rule{1.056pt}{0.220pt}}}%
\put(6.661,14.157){\rotatebox[origin=Bl]{82.982}{\rule{1.060pt}{0.220pt}}}%
\put(6.791,15.209){\rotatebox[origin=Bl]{80.682}{\rule{1.066pt}{0.220pt}}}%
\put(6.963,16.262){\rotatebox[origin=Bl]{78.107}{\rule{1.075pt}{0.220pt}}}%
\put(7.185,17.314){\rotatebox[origin=Bl]{75.110}{\rule{1.089pt}{0.220pt}}}%
\put(7.465,18.366){\rotatebox[origin=Bl]{71.443}{\rule{1.110pt}{0.220pt}}}%
\put(11.000,2.000){\rotatebox[origin=Bl]{90.000}{\rule{1.125pt}{0.220pt}}}%
\put(11.000,3.125){\rotatebox[origin=Bl]{90.000}{\rule{1.125pt}{0.220pt}}}%
\put(11.000,4.250){\rotatebox[origin=Bl]{90.000}{\rule{1.125pt}{0.220pt}}}%
\put(11.000,5.375){\rotatebox[origin=Bl]{90.000}{\rule{1.125pt}{0.220pt}}}%
\put(11.000,6.500){\rotatebox[origin=Bl]{90.000}{\rule{1.125pt}{0.220pt}}}%
\put(11.000,7.625){\rotatebox[origin=Bl]{90.000}{\rule{1.125pt}{0.220pt}}}%
\put(11.000,8.750){\rotatebox[origin=Bl]{90.000}{\rule{1.125pt}{0.220pt}}}%
\put(11.000,9.875){\rotatebox[origin=Bl]{90.000}{\rule{1.125pt}{0.220pt}}}%
\put(11.000,11.000){\rotatebox[origin=Bl]{90.000}{\rule{1.125pt}{0.220pt}}}%
\put(11.000,12.125){\rotatebox[origin=Bl]{90.000}{\rule{1.125pt}{0.220pt}}}%
\put(11.000,13.250){\rotatebox[origin=Bl]{90.000}{\rule{1.125pt}{0.220pt}}}%
\put(11.000,14.375){\rotatebox[origin=Bl]{90.000}{\rule{1.125pt}{0.220pt}}}%
\put(11.000,15.500){\rotatebox[origin=Bl]{90.000}{\rule{1.125pt}{0.220pt}}}%
\put(11.000,16.625){\rotatebox[origin=Bl]{90.000}{\rule{1.125pt}{0.220pt}}}%
\put(11.000,17.750){\rotatebox[origin=Bl]{90.000}{\rule{1.125pt}{0.220pt}}}%
\put(11.000,18.875){\rotatebox[origin=Bl]{90.000}{\rule{1.125pt}{0.220pt}}}%
\put(14.182,2.581){\rotatebox[origin=Bl]{71.443}{\rule{1.110pt}{0.220pt}}}%
\put(14.535,3.634){\rotatebox[origin=Bl]{75.110}{\rule{1.089pt}{0.220pt}}}%
\put(14.815,4.686){\rotatebox[origin=Bl]{78.107}{\rule{1.075pt}{0.220pt}}}%
\put(15.037,5.738){\rotatebox[origin=Bl]{80.682}{\rule{1.066pt}{0.220pt}}}%
\put(15.209,6.791){\rotatebox[origin=Bl]{82.982}{\rule{1.060pt}{0.220pt}}}%
\put(15.339,7.843){\rotatebox[origin=Bl]{85.100}{\rule{1.056pt}{0.220pt}}}%
\put(15.429,8.895){\rotatebox[origin=Bl]{87.103}{\rule{1.054pt}{0.220pt}}}%
\put(15.482,9.948){\rotatebox[origin=Bl]{89.041}{\rule{1.052pt}{0.220pt}}}%
\put(15.482,12.052){\rotatebox[origin=Bl]{-89.041}{\rule{1.052pt}{0.220pt}}}%
\put(15.429,13.105){\rotatebox[origin=Bl]{-87.103}{\rule{1.054pt}{0.220pt}}}%
\put(15.339,14.157){\rotatebox[origin=Bl]{-85.100}{\rule{1.056pt}{0.220pt}}}%
\put(15.209,15.209){\rotatebox[origin=Bl]{-82.982}{\rule{1.060pt}{0.220pt}}}%
\put(15.037,16.262){\rotatebox[origin=Bl]{-80.682}{\rule{1.066pt}{0.220pt}}}%
\put(14.815,17.314){\rotatebox[origin=Bl]{-78.107}{\rule{1.075pt}{0.220pt}}}%
\put(14.535,18.366){\rotatebox[origin=Bl]{-75.110}{\rule{1.089pt}{0.220pt}}}%
\put(14.182,19.419){\rotatebox[origin=Bl]{-71.443}{\rule{1.110pt}{0.220pt}}}%
\put(17.364,4.636){\rotatebox[origin=Bl]{48.389}{\rule{1.064pt}{0.480pt}}}%
\put(18.071,5.432){\rotatebox[origin=Bl]{54.875}{\rule{0.973pt}{0.480pt}}}%
\put(18.630,6.227){\rotatebox[origin=Bl]{60.872}{\rule{0.911pt}{0.480pt}}}%
\put(19.073,7.023){\rotatebox[origin=Bl]{66.534}{\rule{0.867pt}{0.480pt}}}%
\put(19.419,7.818){\rotatebox[origin=Bl]{71.959}{\rule{0.837pt}{0.480pt}}}%
\put(19.678,8.614){\rotatebox[origin=Bl]{77.221}{\rule{0.816pt}{0.480pt}}}%
\put(19.858,9.409){\rotatebox[origin=Bl]{82.374}{\rule{0.803pt}{0.480pt}}}%
\put(19.965,10.205){\rotatebox[origin=Bl]{87.465}{\rule{0.796pt}{0.480pt}}}%
\put(19.965,11.795){\rotatebox[origin=Bl]{-87.465}{\rule{0.796pt}{0.480pt}}}%
\put(19.858,12.591){\rotatebox[origin=Bl]{-82.374}{\rule{0.803pt}{0.480pt}}}%
\put(19.678,13.386){\rotatebox[origin=Bl]{-77.221}{\rule{0.816pt}{0.480pt}}}%
\put(19.419,14.182){\rotatebox[origin=Bl]{-71.959}{\rule{0.837pt}{0.480pt}}}%
\put(19.073,14.977){\rotatebox[origin=Bl]{-66.534}{\rule{0.867pt}{0.480pt}}}%
\put(18.630,15.773){\rotatebox[origin=Bl]{-60.872}{\rule{0.911pt}{0.480pt}}}%
\put(18.071,16.568){\rotatebox[origin=Bl]{-54.875}{\rule{0.973pt}{0.480pt}}}%
\put(17.364,17.364){\rotatebox[origin=Bl]{-48.389}{\rule{1.064pt}{0.480pt}}}%
\put(4.636,4.636){\rotatebox[origin=Bl]{-41.611}{\rule{1.064pt}{0.480pt}}}%
\put(5.432,3.929){\rotatebox[origin=Bl]{-35.125}{\rule{0.973pt}{0.480pt}}}%
\put(6.227,3.370){\rotatebox[origin=Bl]{-29.128}{\rule{0.911pt}{0.480pt}}}%
\put(7.023,2.927){\rotatebox[origin=Bl]{-23.466}{\rule{0.867pt}{0.480pt}}}%
\put(7.818,2.581){\rotatebox[origin=Bl]{-18.041}{\rule{0.837pt}{0.480pt}}}%
\put(8.614,2.322){\rotatebox[origin=Bl]{-12.779}{\rule{0.816pt}{0.480pt}}}%
\put(9.409,2.142){\rotatebox[origin=Bl]{-7.626}{\rule{0.803pt}{0.480pt}}}%
\put(10.205,2.035){\rotatebox[origin=Bl]{-2.535}{\rule{0.796pt}{0.480pt}}}%
\put(11.000,2.000){\rotatebox[origin=Bl]{2.535}{\rule{0.796pt}{0.480pt}}}%
\put(11.795,2.035){\rotatebox[origin=Bl]{7.626}{\rule{0.803pt}{0.480pt}}}%
\put(12.591,2.142){\rotatebox[origin=Bl]{12.779}{\rule{0.816pt}{0.480pt}}}%
\put(13.386,2.322){\rotatebox[origin=Bl]{18.041}{\rule{0.837pt}{0.480pt}}}%
\put(14.182,2.581){\rotatebox[origin=Bl]{23.466}{\rule{0.867pt}{0.480pt}}}%
\put(14.977,2.927){\rotatebox[origin=Bl]{29.128}{\rule{0.911pt}{0.480pt}}}%
\put(15.773,3.370){\rotatebox[origin=Bl]{35.125}{\rule{0.973pt}{0.480pt}}}%
\put(16.568,3.929){\rotatebox[origin=Bl]{41.611}{\rule{1.064pt}{0.480pt}}}%
\put(2.581,7.818){\rotatebox[origin=Bl]{-18.557}{\rule{1.110pt}{0.220pt}}}%
\put(3.634,7.465){\rotatebox[origin=Bl]{-14.890}{\rule{1.089pt}{0.220pt}}}%
\put(4.686,7.185){\rotatebox[origin=Bl]{-11.893}{\rule{1.075pt}{0.220pt}}}%
\put(5.738,6.963){\rotatebox[origin=Bl]{-9.318}{\rule{1.066pt}{0.220pt}}}%
\put(6.791,6.791){\rotatebox[origin=Bl]{-7.018}{\rule{1.060pt}{0.220pt}}}%
\put(7.843,6.661){\rotatebox[origin=Bl]{-4.900}{\rule{1.056pt}{0.220pt}}}%
\put(8.895,6.571){\rotatebox[origin=Bl]{-2.897}{\rule{1.054pt}{0.220pt}}}%
\put(9.948,6.518){\rotatebox[origin=Bl]{-0.959}{\rule{1.052pt}{0.220pt}}}%
\put(11.000,6.500){\rotatebox[origin=Bl]{0.959}{\rule{1.052pt}{0.220pt}}}%
\put(12.052,6.518){\rotatebox[origin=Bl]{2.897}{\rule{1.054pt}{0.220pt}}}%
\put(13.105,6.571){\rotatebox[origin=Bl]{4.900}{\rule{1.056pt}{0.220pt}}}%
\put(14.157,6.661){\rotatebox[origin=Bl]{7.018}{\rule{1.060pt}{0.220pt}}}%
\put(15.209,6.791){\rotatebox[origin=Bl]{9.318}{\rule{1.066pt}{0.220pt}}}%
\put(16.262,6.963){\rotatebox[origin=Bl]{11.893}{\rule{1.075pt}{0.220pt}}}%
\put(17.314,7.185){\rotatebox[origin=Bl]{14.890}{\rule{1.089pt}{0.220pt}}}%
\put(18.366,7.465){\rotatebox[origin=Bl]{18.557}{\rule{1.110pt}{0.220pt}}}%
\put(2.000,11.000){\rotatebox[origin=Bl]{0.000}{\rule{1.125pt}{0.220pt}}}%
\put(3.125,11.000){\rotatebox[origin=Bl]{0.000}{\rule{1.125pt}{0.220pt}}}%
\put(4.250,11.000){\rotatebox[origin=Bl]{0.000}{\rule{1.125pt}{0.220pt}}}%
\put(5.375,11.000){\rotatebox[origin=Bl]{0.000}{\rule{1.125pt}{0.220pt}}}%
\put(6.500,11.000){\rotatebox[origin=Bl]{0.000}{\rule{1.125pt}{0.220pt}}}%
\put(7.625,11.000){\rotatebox[origin=Bl]{0.000}{\rule{1.125pt}{0.220pt}}}%
\put(8.750,11.000){\rotatebox[origin=Bl]{0.000}{\rule{1.125pt}{0.220pt}}}%
\put(9.875,11.000){\rotatebox[origin=Bl]{0.000}{\rule{1.125pt}{0.220pt}}}%
\put(11.000,11.000){\rotatebox[origin=Bl]{0.000}{\rule{1.125pt}{0.220pt}}}%
\put(12.125,11.000){\rotatebox[origin=Bl]{0.000}{\rule{1.125pt}{0.220pt}}}%
\put(13.250,11.000){\rotatebox[origin=Bl]{0.000}{\rule{1.125pt}{0.220pt}}}%
\put(14.375,11.000){\rotatebox[origin=Bl]{0.000}{\rule{1.125pt}{0.220pt}}}%
\put(15.500,11.000){\rotatebox[origin=Bl]{0.000}{\rule{1.125pt}{0.220pt}}}%
\put(16.625,11.000){\rotatebox[origin=Bl]{0.000}{\rule{1.125pt}{0.220pt}}}%
\put(17.750,11.000){\rotatebox[origin=Bl]{0.000}{\rule{1.125pt}{0.220pt}}}%
\put(18.875,11.000){\rotatebox[origin=Bl]{0.000}{\rule{1.125pt}{0.220pt}}}%
\put(2.581,14.182){\rotatebox[origin=Bl]{18.557}{\rule{1.110pt}{0.220pt}}}%
\put(3.634,14.535){\rotatebox[origin=Bl]{14.890}{\rule{1.089pt}{0.220pt}}}%
\put(4.686,14.815){\rotatebox[origin=Bl]{11.893}{\rule{1.075pt}{0.220pt}}}%
\put(5.738,15.037){\rotatebox[origin=Bl]{9.318}{\rule{1.066pt}{0.220pt}}}%
\put(6.791,15.209){\rotatebox[origin=Bl]{7.018}{\rule{1.060pt}{0.220pt}}}%
\put(7.843,15.339){\rotatebox[origin=Bl]{4.900}{\rule{1.056pt}{0.220pt}}}%
\put(8.895,15.429){\rotatebox[origin=Bl]{2.897}{\rule{1.054pt}{0.220pt}}}%
\put(9.948,15.482){\rotatebox[origin=Bl]{0.959}{\rule{1.052pt}{0.220pt}}}%
\put(11.000,15.500){\rotatebox[origin=Bl]{-0.959}{\rule{1.052pt}{0.220pt}}}%
\put(12.052,15.482){\rotatebox[origin=Bl]{-2.897}{\rule{1.054pt}{0.220pt}}}%
\put(13.105,15.429){\rotatebox[origin=Bl]{-4.900}{\rule{1.056pt}{0.220pt}}}%
\put(14.157,15.339){\rotatebox[origin=Bl]{-7.018}{\rule{1.060pt}{0.220pt}}}%
\put(15.209,15.209){\rotatebox[origin=Bl]{-9.318}{\rule{1.066pt}{0.220pt}}}%
\put(16.262,15.037){\rotatebox[origin=Bl]{-11.893}{\rule{1.075pt}{0.220pt}}}%
\put(17.314,14.815){\rotatebox[origin=Bl]{-14.890}{\rule{1.089pt}{0.220pt}}}%
\put(18.366,14.535){\rotatebox[origin=Bl]{-18.557}{\rule{1.110pt}{0.220pt}}}%
\put(4.636,17.364){\rotatebox[origin=Bl]{41.611}{\rule{1.064pt}{0.480pt}}}%
\put(5.432,18.071){\rotatebox[origin=Bl]{35.125}{\rule{0.973pt}{0.480pt}}}%
\put(6.227,18.630){\rotatebox[origin=Bl]{29.128}{\rule{0.911pt}{0.480pt}}}%
\put(7.023,19.073){\rotatebox[origin=Bl]{23.466}{\rule{0.867pt}{0.480pt}}}%
\put(7.818,19.419){\rotatebox[origin=Bl]{18.041}{\rule{0.837pt}{0.480pt}}}%
\put(8.614,19.678){\rotatebox[origin=Bl]{12.779}{\rule{0.816pt}{0.480pt}}}%
\put(9.409,19.858){\rotatebox[origin=Bl]{7.626}{\rule{0.803pt}{0.480pt}}}%
\put(10.205,19.965){\rotatebox[origin=Bl]{2.535}{\rule{0.796pt}{0.480pt}}}%
\put(11.000,20.000){\rotatebox[origin=Bl]{-2.535}{\rule{0.796pt}{0.480pt}}}%
\put(11.795,19.965){\rotatebox[origin=Bl]{-7.626}{\rule{0.803pt}{0.480pt}}}%
\put(12.591,19.858){\rotatebox[origin=Bl]{-12.779}{\rule{0.816pt}{0.480pt}}}%
\put(13.386,19.678){\rotatebox[origin=Bl]{-18.041}{\rule{0.837pt}{0.480pt}}}%
\put(14.182,19.419){\rotatebox[origin=Bl]{-23.466}{\rule{0.867pt}{0.480pt}}}%
\put(14.977,19.073){\rotatebox[origin=Bl]{-29.128}{\rule{0.911pt}{0.480pt}}}%
\put(15.773,18.630){\rotatebox[origin=Bl]{-35.125}{\rule{0.973pt}{0.480pt}}}%
\put(16.568,18.071){\rotatebox[origin=Bl]{-41.611}{\rule{1.064pt}{0.480pt}}}%
\end{picture}}}

\providecommand{\zqx}[1]{\makebox[36pt][c]{\scriptsize #1}}
\providecommand{\zqr}[1]{\makebox[44pt][c]{#1}}
\providecommand{\zqu}[3]{\zqr{#1}\zqr{#2}\zqr{#3}}
\providecommand{\zqp}[1]{\zqr{\shortstack[c]{#1}}}

\begin{table*}[t]
\caption{\textbf{Camera conditioning across intrinsics complexity.}
We evaluate the camera encodings zero-shot on cameras of increasing intrinsics complexity, training every model with the same FLOPs and data.
\textbf{Easy (L0--L1):} pinhole inputs at
256$\times$256, 448$\times$256, or 256$\times$448 (width$\times$height).
\textbf{Medium (L2--L3):} inputs at 384$\times$384 or
192$\times$192 with fixed field of view, or 256$\times$256
with per-view focal multipliers in [1.5, 2.1].
\textbf{Hard (L4--L5):} barrel-distorted inputs at
256$\times$256 ($k_1=-.25$), or fisheye inputs with pinhole
outputs (L5-in) or fisheye outputs (L5-inout).
All outputs are 256$\times$256 pinhole square crops except in
L5-inout, which uses 256$\times$256 fisheye outputs.   We report LPIPS and pose error (rotation degree and rel. translation error) against oracle poses from VGGT-$\Omega$. Each group averages its three settings equally; Hard pose errors
exclude the all-fisheye setting, which has no pose measurements.
}
\label{zqrnt}
\centering
\footnotesize
\adjustbox{max width=\linewidth}{
\setlength{\tabcolsep}{4pt}
\begin{tabular}{l||ccc|ccc|ccc}
\toprule

\multicolumn{1}{r||}{}
 & \multicolumn{3}{c|}{Easy (L0--L1)}
 & \multicolumn{3}{c|}{Medium (L2--L3)}
 & \multicolumn{3}{c}{Hard (L4--L5)} \\[3pt]

\multicolumn{1}{r||}{\scriptsize\textcolor{zqcw}{input setting}}
 & \multicolumn{3}{@{}c@{}|}{%
   \zqp{training\\camera\\256$\times$256}%
   \zqp{wider\\$\approx$16:9\\448$\times$256}%
   \zqp{taller\\$\approx$9:16\\256$\times$448}}
 & \multicolumn{3}{@{}c@{}|}{%
   \zqp{more\\pixels\\384$\times$384}%
   \zqp{fewer\\pixels\\192$\times$192}%
   \zqp{zoom\\per view\\256$\times$256}}
 & \multicolumn{3}{@{}c@{}}{%
   \zqp{barrel\\lens\\256$\times$256}%
   \zqp{fisheye\\inputs\\L5-in}%
   \zqp{fisheye\\in/out\\L5-inout}} \\[3pt]

\multicolumn{1}{r||}{\scriptsize\textcolor{zqcw}{inputs}}
 & \multicolumn{3}{@{}c@{}|}{%
   \zqu
     {\raisebox{-8pt}{\zqq}}
     {\raisebox{-8pt}{\zqv}}
     {\raisebox{-8pt}{\zqt}}}
 & \multicolumn{3}{@{}c@{}|}{%
   \zqu
     {\raisebox{-8pt}{\zqn}}
     {\raisebox{-8pt}{\zqs}}
     {\raisebox{-8pt}{\zqw}}}
 & \multicolumn{3}{@{}c@{}}{%
   \zqu
     {\raisebox{-8pt}{\zqm}}
     {\raisebox{-8pt}{\zqo}}
     {\raisebox{-8pt}{\zqo}}} \\[3pt]

\multicolumn{1}{r||}{\scriptsize\textcolor{zqcw}{outputs (256$\times$256)}}
 & \multicolumn{3}{@{}c@{}|}{%
   \zqu
     {\raisebox{-8pt}{\zqq}}
     {\raisebox{-8pt}{\zqq}}
     {\raisebox{-8pt}{\zqq}}}
 & \multicolumn{3}{@{}c@{}|}{%
   \zqu
     {\raisebox{-8pt}{\zqq}}
     {\raisebox{-8pt}{\zqq}}
     {\raisebox{-8pt}{\zqq}}}
 & \multicolumn{3}{@{}c@{}}{%
   \zqu
     {\raisebox{-8pt}{\zqq}}
     {\raisebox{-8pt}{\zqq}}
     {\raisebox{-8pt}{\zqo}}} \\[3pt]

Encoding
 & \zqx{Rot.$\downarrow$}
 & \zqx{Trans.$\downarrow$}
 & \zqx{LPIPS$\downarrow$}
 & \zqx{Rot.$\downarrow$}
 & \zqx{Trans.$\downarrow$}
 & \zqx{LPIPS$\downarrow$}
 & \zqx{Rot.$\downarrow$}
 & \zqx{Trans.$\downarrow$}
 & \zqx{LPIPS$\downarrow$} \\
\hline

CamRay~\cite{zqrgv}
 & 64.0 & .0574 & .655
 & 67.3 & .0574 & .652
 & 71.5 & .0574 & .642 \\

Raymap~\cite{zqrep}
 & 16.3 & .0243 & .498
 & 15.3 & .0229 & .476
 & 8.25 & .0149 & .435 \\

Pl\"ucker raymap~\cite{zqrml}
 & 16.5 & .0280 & .505
 & 17.3 & .0261 & .486
 & 7.15 & .0170 & .433 \\
\hline

CaPE~\cite{zqrgg}
 & 48.9 & .0533 & .661
 & 49.7 & .0533 & .658
 & 42.7 & .0500 & .631 \\

GTA~\cite{zqrib}
 & 19.5 & .0301 & .589
 & 19.2 & .0315 & .581
 & 16.0 & .0271 & .559 \\

ViewRoPE~\cite{zqrqj}
 & 16.2 & .0490 & .597
 & 15.5 & .0501 & .583
 & 7.75 & .0459 & .569 \\

PRoPE~\cite{zqrgv}
 & 21.4 & .0291 & .494
 & 18.3 & .0263 & .472
 & \zqco3.58 & .00811 & .370 \\

UCPE~\cite{zqrro}
 & 7.21 & \zqco.0107 & \zqcn.401
 & \zqco4.91 & \zqcn.00939 & \zqcn.373
 & 3.85 & .00712 & \zqcn.341 \\

URoPE~\cite{zqrqm}
 & 26.3 & .0332 & .532
 & 27.3 & .0330 & .504
 & 5.85 & .0104 & .390 \\

RayRoPE~\cite{zqrqi}
 & 13.5 & .0197 & .477
 & 10.8 & .0171 & .440
 & 7.64 & .0142 & .442 \\

MeRoPE~\cite{zqrjb}
 & \zqco6.15 & \zqcn.0105 & \zqco.412
 & 5.71 & .00995 & \zqco.387
 & 4.15 & .00846 & \zqco.353 \\
\hline

\zql (ours)
 & \zqcm2.18 & \zqcm.00469 & \zqcm.399
 & \zqcm2.12 & \zqcm.00333 & \zqcm.370
 & \zqcn2.78 & \zqcm.00350 & \zqcm.336 \\

\quad No camera guidance
 & 8.98 & .0142 & .429
 & 11.1 & .0164 & .419
 & 3.76 & \zqco.00620 & .355 \\

\quad No v-transform
 & \zqcn4.81 & .0107 & .455
 & \zqcn4.88 & \zqco.00964 & .428
 & \zqcm2.22 & \zqcn.00428 & .374 \\

\quad Neither
 & 11.5 & .0184 & .471
 & 11.1 & .0181 & .452
 & 3.79 & .00674 & .384 \\

\bottomrule
\end{tabular}
}
\end{table*}
\zqbx{Intrinsics complexity.}
Outputs in \cref{zqrnt} are pinhole views except in L5-inout; VGGT-$\Omega$ fails to pose its fisheye outputs, so that setting has no pose errors.
\zql outperforms the other camera encodings in every group (Easy, Medium, Hard).

\subsection{Training recipe}
\label{zqrmd}
\begin{table*}[t]
  \caption{\textbf{FLOPs of the pretraining methods.}
  (a) Forward cost of one layer; teacher forcing (TF) is the
  double-sequence variant.
  (b) Panel (a) evaluated for our model with
  \cref{eq:flops-sample}, in TFLOPs ($10^{12}$ FLOPs).
  The 33--36 and 65--68 columns average over the 1--4 anchor copies.
  ``TF / method'' is the ratio of mix means, and ``Compute vs.\ TF''
  is the run's estimated total compute relative to TF.}
  \label{zqrnk}
  \centering
  \small
  \renewcommand{\arraystretch}{1.25}
  \setlength{\tabcolsep}{3pt}

  \textbf{(a)} Forward FLOPs per layer and sample\\[2pt]
  \adjustbox{max width=\linewidth}{
  \begin{tabular}{@{}lllll@{}}
    \toprule
    & \multicolumn{2}{c}{Attention core, $4dA$}
    & Projections & SwiGLU \\
    \cmidrule(lr){2-3}
    & Global layer & Local layer & & \\
    \midrule
    General
    & $4d\,A_g$
    & $4d\,A_l$
    & $4(1+1/g)\,d^2S$
    & $6\,d\,d_{\mathrm{ff}}\,S$ \\
    Bidirectional
    & $4d\,(KB+T)^2$
    & $4d\,(KB^2+T^2)$
    & $4(1+1/g)\,d^2(KB+T)$
    & $6\,d\,d_{\mathrm{ff}}\,(KB+T)$ \\
    Diffusion forcing
    & $4d\left(\frac{K(K+1)}{2}B^2+KBT+T^2\right)$
    & $4d\,(KB^2+T^2)$
    & $4(1+1/g)\,d^2(KB+T)$
    & $6\,d\,d_{\mathrm{ff}}\,(KB+T)$ \\
    Teacher forcing
    & $4d\left(K^2B^2+(2K-1)BT+T^2\right)$
    & $4d\left((2K-1)B^2+T^2\right)$
    & $4(1+1/g)\,d^2\left((2K-1)B+T\right)$
    & $6\,d\,d_{\mathrm{ff}}\left((2K-1)B+T\right)$ \\
    \bottomrule
  \end{tabular}
  }

  \vspace{8pt}
  \textbf{(b)} Estimated training cost per sample and per run\\[2pt]
  \setlength{\tabcolsep}{4pt}
  \adjustbox{max width=\linewidth}{
  \begin{tabular}{@{}lrrrrrrrrrrrr@{}}
    \toprule
    & \multicolumn{9}{c}{}
    & \multicolumn{3}{c}{130{,}000-step run} \\
    \cmidrule(l){11-13}
    Images per sample $K$
    & 1 & 8 & 16 & 32 & 33--36 & 64 & 65--68
    & \shortstack[r]{Mix\\mean}
    & \shortstack[r]{TF /\\method}
    & \shortstack[r]{Tokens\\per GPU}
    & \shortstack[r]{Samples\\per step}
    & \shortstack[r]{Compute\\vs.\ TF} \\
    Share of samples
    & 5.62\% & 41.20\% & 16.16\% & 16.16\%
    & 2.35\% & 16.16\% & 2.35\%
    & 100\% & & & & \\
    \midrule
    & \multicolumn{8}{c}{
      \textit{Training TFLOPs for one sample with $K$ images}
    } & & & & \\
    \cmidrule(lr){2-9}
    Bidirectional
    & 25.5 & 88.0 & 165 & 336 & 365 & 747 & 783
    & 266 & 1.71 & 35{,}424 & 171 & 100\% \\
    Diffusion forcing
    & 25.4 & 86.0 & 158 & 311 & 336 & 650 & 679
    & 242 & 1.89 & 38{,}912 & 188 & 99.6\% \\
    Teacher forcing
    & 25.4 & 146 & 290 & 594 & 644 & 1{,}270 & 1{,}330
    & 457 & 1.00 & 38{,}912 & 100 & 100\% \\
    \bottomrule
  \end{tabular}
  }

\end{table*}

\begin{table}
\caption{\textbf{Sparse view synthesis by dataset and input-view count.}
We report results on nine Mip-NeRF 360 and 140 DL3DV scenes at seed 0, with input and ground-truth images center-cropped to square.
Bidir.\ $\to$ TF pretrains bidirectionally for 100k steps, then trains with teacher forcing for 30k.
LPIPS uses VGG with inputs normalized to $[-1,1]$, and means use unrounded scores.
Teacher forcing outperforms diffusion forcing on every mean.}
\label{zqrmw}
\centering
\footnotesize
\setlength{\tabcolsep}{4pt}
\begin{tabular}{@{}c@{\hspace{2pt}}c@{\hspace{3pt}}l||rrrr|r}
\toprule
& & & \multicolumn{4}{c|}{Number of input views} & \\
& & Method & 2 & 4 & 8 & 16 & Mean \\
\hline
\multirow{8}{*}{\rotatebox[origin=c]{90}{\scriptsize\textit{Mip-NeRF 360}}}
& \multirow{4}{*}{\rotatebox[origin=c]{90}{\scriptsize\textit{LPIPS$\downarrow$}}}
& Bidirectional
& \zqcm.423 & \zqcm.336 & \zqcm.275 & \zqcm.226 & \zqcm.315 \\
\cline{3-8}
& & Diffusion forcing~\cite{zqrbj}
& .468 & \zqco.375 & .312 & .262 & .354 \\
& & Bidir.\ $\to$ TF
& \zqcn.462 & \zqcn.363 & \zqcn.289 & \zqcn.234 & \zqcn.337 \\
& & Double-seq.\ teacher forcing
& \zqco.466 & .379 & \zqco.303 & \zqco.246 & \zqco.348 \\
\cline{2-8}
& \multirow{4}{*}{\rotatebox[origin=c]{90}{\scriptsize\textit{MIND$\downarrow$}}}
& Bidirectional
& \zqcm 13.7 & \zqcm 9.66 & \zqcn 8.17 & \zqcn 6.78 & \zqcm 9.57 \\
\cline{3-8}
& & Diffusion forcing~\cite{zqrbj}
& 16.9 & 12.5 & 9.73 & 7.66 & 11.7 \\
& & Bidir.\ $\to$ TF
& \zqcn 14.6 & \zqcn 10.2 & \zqcm 7.99 & \zqcm 6.53 & \zqcn 9.82 \\
& & Double-seq.\ teacher forcing
& \zqco 15.6 & \zqco 10.5 & \zqco 8.78 & \zqco 6.95 & \zqco 10.5 \\
\hline
\multirow{8}{*}{\rotatebox[origin=c]{90}{\scriptsize\textit{DL3DV}}}
& \multirow{4}{*}{\rotatebox[origin=c]{90}{\scriptsize\textit{LPIPS$\downarrow$}}}
& Bidirectional
& \zqcm.364 & \zqcm.262 & \zqcm.201 & \zqcm.156 & \zqcm.246 \\
\cline{3-8}
& & Diffusion forcing~\cite{zqrbj}
& \zqco.396 & .303 & .240 & .197 & .284 \\
& & Bidir.\ $\to$ TF
& \zqcn.380 & \zqcn.282 & \zqcn.214 & \zqcn.162 & \zqcn.259 \\
& & Double-seq.\ teacher forcing
& .399 & \zqco.297 & \zqco.225 & \zqco.170 & \zqco.273 \\
\cline{2-8}
& \multirow{4}{*}{\rotatebox[origin=c]{90}{\scriptsize\textit{MIND$\downarrow$}}}
& Bidirectional
& \zqcn 1.57 & \zqco 1.39 & \zqcn 1.45 & \zqco 1.43 & \zqco 1.46 \\
\cline{3-8}
& & Diffusion forcing~\cite{zqrbj}
& 2.55 & 2.07 & \zqco 1.76 & 1.55 & 1.98 \\
& & Bidir.\ $\to$ TF
& \zqcm 1.56 & \zqcm 1.17 & \zqcm.982 & \zqcm.823 & \zqcm 1.13 \\
& & Double-seq.\ teacher forcing
& \zqco 1.76 & \zqcn 1.19 & \zqcm.982 & \zqcn.850 & \zqcn 1.19 \\
\bottomrule
\end{tabular}
\end{table}

We compare three training recipes: double-sequence teacher forcing,
diffusion forcing, and a two-stage approach that combines bidirectional
pretraining with teacher-forcing post-training.
\Cref{zqrcs} illustrates their attention patterns.
All three recipes produce frame-autoregressive models with the same
architecture and inference cost.%

Apart from the effective batch sizes (\cref{zqri}), we share training settings and sweep learning-rate multipliers of $1$, $\sqrt{2}$, and $2$; the reported variants use $\sqrt{2}$.

We evaluate sparse view synthesis on Mip-NeRF 360 and DL3DV: given 2, 4, 8, or 16 posed input views and a scene description, each model generates images at held-out target poses.
All methods condition on RGB only and use $256\times256$ inputs, generated targets, and ground truth.
Autoregressive models generate targets in bit-reversal order, conditioning on the inputs and earlier targets; the bidirectional reference jointly denoises all targets.

We report VGG LPIPS between each generated image and its ground-truth target, and MIND, a projected Monge distance between the Inception-feature distributions of generated and ground-truth images, computed separately for each dataset and input-view budget; lower is better for both.
\Cref{zqrmw} gives the full results.
Teacher forcing outperforms diffusion forcing on all four means; the two-stage recipe is slightly better but adds a training stage.

\subsubsection{Training FLOPs matching}\label{zqri}

All three recipes share the same inference cost, so we match their training costs to compare them fairly.

\zqbx{Counting FLOPs.}
We estimate training compute from the matrix multiplications (matmuls)
in the attention and feedforward layers.
Multiplying an $n\times m$ matrix $X$ by an $m\times k$ matrix $W$
takes $nmk$ multiply-adds.
We count each as two operations and write $C$ for a cost in FLOPs:
\begin{equation}
  C(XW)=2nmk .
\end{equation}
We omit normalization, activations, softmax, RoPE, adaLN modulation,
the input and output projections, the VAE, and the text encoder,
so the totals estimate the dominant matmul cost.
For a matmul $Y=XW$, the backward pass computes
$dX=dY\,W^\top$ and $dW=X^\top dY$, two more matmuls of the
forward's size.
We therefore approximate the training cost as
$C_{\mathrm{train}}\approx 3C_{\mathrm{fwd}}$,
which excludes recomputation.

\zqbx{Grouped-query attention.}
A layer processes $S$ tokens of width $d$ with $H_q$ query heads of
width $d_h=d/H_q$.
Grouped-query attention (GQA) shares each key-value head among $g$
query heads, so it has $H_{kv}=H_q/g$ key-value heads.
The query and output projections
$W_Q,W_O\in\mathbb{R}^{d\times d}$ keep the full width, and the key
and value projections $W_K,W_V\in\mathbb{R}^{d\times d/g}$ are $g$
times narrower.
Applied to $S$ tokens, the four projections cost
\begin{equation}
  \begin{aligned}
    C_{\mathrm{proj}}
      &=\underbrace{2Sd^2}_{W_Q}
       +\underbrace{4Sd\,(d/g)}_{W_K,\,W_V}
       +\underbrace{2Sd^2}_{W_O} \\
      &=4(1+1/g)\,d^2S .
  \end{aligned}
\end{equation}
The attention itself scales with pairs instead of tokens.
Let $A$ count the query-key pairs that the attention mask permits.
For every such pair, each of the $H_q$ heads computes a score, which
is a dot product of length $d_h$, and adds a weighted value of the
same length:
\begin{equation}
  C_{\mathrm{core}}
    =\underbrace{2Ad_hH_q}_{\text{scores}}
    +\underbrace{2Ad_hH_q}_{\text{values}}
    =4dA .
\end{equation}
This attention core does not depend on $g$: every query head still
attends over all of its permitted keys.

\zqbx{SwiGLU.}
The feedforward layer is a SwiGLU with hidden width $d_{\mathrm{ff}}$:
\begin{equation}
  \begin{aligned}
    U &= XW_{\mathrm{up}}, \\
    G &= \operatorname{SiLU}(XW_{\mathrm{gate}}), \\
    \operatorname{SwiGLU}(X) &= (G\odot U)\,W_{\mathrm{down}},
  \end{aligned}
\end{equation}
with $W_{\mathrm{up}},W_{\mathrm{gate}}\in
\mathbb{R}^{d\times d_{\mathrm{ff}}}$ and
$W_{\mathrm{down}}\in\mathbb{R}^{d_{\mathrm{ff}}\times d}$.
Its three matmuls scale with the tokens alone:
\begin{equation}
  C_{\mathrm{ffn}}=6\,d\,d_{\mathrm{ff}}\,S .
\end{equation}

\zqbx{Pretraining methods.}
A layer costs $C_{\mathrm{core}}+C_{\mathrm{proj}}+C_{\mathrm{ffn}}$,
so the methods differ in cost only through their tokens $S$ and
permitted pairs $A$.
Each sample holds one text block of $T$ tokens and $K$ images of $B$
tokens each; $K$ counts every image the data pipeline emits, including
the anchor copies described below.
Global and local layers alternate.
Local layers are block-diagonal: each image and the text attend only
within themselves.
In global layers, images attend to the text, and the text attends to
the images only under bidirectional training.
\begin{itemize}
  \item \textbf{Bidirectional:}
    every image attends to all images.
  \item \textbf{Diffusion forcing:}
    image $i$ attends to images $1$ through $i$.
  \item \textbf{Double-sequence teacher forcing:}
    the sequence holds $K-1$ clean copies in addition to the $K$ noisy
    targets.
    Clean copies attend block-causally among themselves, and noisy
    target $i$ attends to clean copies $1$ through $i-1$ and to itself.
\end{itemize}
\Cref{zqrnk}a gives the resulting cost per layer.
In global layers, teacher forcing has as many image-to-image pairs as
bidirectional training, $K^2B^2$, but it runs almost twice as many
image tokens through the projections and SwiGLU.
With $L_g$ global and $L_l$ local layers, $L=L_g+L_l$, the estimated
training cost of a sample is
\begin{equation}
  \begin{aligned}
    C_{\mathrm{sample}}
      &=3\left[
        L\kappa d^2S
        +4d\,(L_gA_g+L_lA_l)
      \right], \\
    \kappa
      &=4(1+1/g)+6\,d_{\mathrm{ff}}/d ,
  \end{aligned}
  \label{eq:flops-sample}
\end{equation}
where $\kappa d^2$ is the cost per token and layer of the projections
and SwiGLU, and $A_g$ and $A_l$ are the permitted pairs in a global
and a local layer.

\zqbx{Model and data mix.}
Our model has $d=4096$, $g=4$, $d_{\mathrm{ff}}=3d$, and 14 global
plus 14 local layers, which gives $\kappa=23$.
The projections and SwiGLU then cost $3L\kappa d^2=32.4$\,GFLOPs per
token in training.
Every image has $B=256$ tokens, and we assume a prompt of
$T=512$ tokens.

For example, a 64-image sample under diffusion forcing has
$S=16{,}896$ tokens, $A_g\approx 1.45\times10^8$ pairs per global
layer, and $A_l\approx 4.46\times10^6$ pairs per local layer.
It costs an estimated 547.7\,TFLOPs in the projections and SwiGLU and
102.8 in the attention core, 650.5\,TFLOPs in total.

Samples in our data mix have 1, 8, 16, 32, or 64 images.
The dense interpolation lanes prepend 1--4 independently augmented
copies of trajectory frames as anchors, which gives 33--36 or 65--68
images.
These copies add compute but no new source frames, since the original
trajectory stays complete.
The ordinary keyframe and interpolation lanes only reorder existing
frames and keep their image count.

\zqbx{Matching training compute.}
Under this model, a teacher-forcing sample costs about $1.89\times$ a
diffusion-forcing sample and $1.71\times$ a bidirectional sample
(\cref{zqrnk}b).
Training packs samples up to a token budget per GPU, so a method with
cheaper samples fits more of them into each step, and we match compute
through this budget.
We train each method for 130{,}000 steps on 32 GPUs.
Teacher forcing and diffusion forcing use 38{,}912 tokens per GPU;
bidirectional training uses 35{,}424 to offset its higher attention
cost.
Assuming a fixed 512-token prompt and fully filled packs, the
estimated total compute of each run is within .4\% of teacher
forcing's.
We therefore call the comparison approximately compute-matched.
The percentages are analytical estimates, not measurements of
executed FLOPs.

\begin{table}[t]
\caption{\textbf{Pure-noise training.} Pure-noise training sets the timestep of each view to $t = 1$ with probability .1. We train two \zqbz{} models for 50k steps on 32 H100 GPUs with identical data and report the validation loss at $t = 1$ and autoregressive generation quality on DL3DV. Pure-noise training lowers the validation loss at $t = 1$ by 13.6\% and improves LPIPS and PSNR.}
\label{zqrna}
\centering
\footnotesize
\adjustbox{max width=\linewidth}{
\setlength{\tabcolsep}{2pt}
\begin{tabular}{l||ccc}
\toprule
Training & Val.\ loss$\downarrow$ & LPIPS$\downarrow$ & PSNR$\uparrow$ \\ \hline
Without & \zqcn.637 & \zqcn.530 & \zqcn 12.2 \\
With    & \zqcm.551 & \zqcm.506 & \zqcm 12.4 \\
\bottomrule
\end{tabular}
}
\end{table}

\subsection{Scale anchors}
\label{zqrlu}
Scale anchors help most with one input view, which leaves the scale undetermined.
\begin{table}[t]
\caption{\textbf{Scale anchors reduce scale failures in single-view generation.}
We report DL3DV results averaged over scene scales from $.25\times$ to $4\times$, without ($\times$) and with ($\checkmark$) scale anchors.
Anchors cut the single-view scale failure rate from $50\%$ to $2\%$ and, with one to four input views, lower both scale error and LPIPS.}
\vspace{-2mm}
\label{zqrod}
\centering
\footnotesize
\setlength{\tabcolsep}{3pt}%
\begin{tabularx}{\linewidth}{lc||*{5}{>{\centering\arraybackslash}X}}
\toprule
 & & \multicolumn{5}{c}{Input views} \\
Metric$\downarrow$ & Anchors & 1 & 2 & 4 & 8 & 16 \\
\hline
\multirow{2}{*}{\shortstack[l]{Scale failure\\rate}}
 & $\times$ & 50\% & 1\% & 1\% & 1\% & 1\% \\
 & $\checkmark$ & 2\% & 1\% & 1\% & 1\% & 0\% \\
\hline
\multirow{2}{*}{Scale error}
 & $\times$ & .788 & .0408 & .0221 & .0200 & .0119 \\
 & $\checkmark$ & .0682 & .0340 & .0195 & .0200 & .0112 \\
\hline
\multirow{2}{*}{LPIPS}
 & $\times$ & .472 & .241 & .147 & .101 & .0790 \\
 & $\checkmark$ & .339 & .233 & .146 & .101 & .0790 \\
\bottomrule
\end{tabularx}%
\end{table}

\Cref{zqrod} breaks down the DL3DV results of \cref{zqrnb} by input-view count.
A generation counts as a scale failure when $\hat{s}$ (\cref{zqrjo}) falls outside $[1/1.5,\,1.5]$, that is, when the scene comes out more than $1.5\times$ too large or too small.
With one input view, $50\%$ of generations without anchors fail, against $2\%$ with anchors.
From two views on, the posed inputs already fix the scale, and both models fail in about $1\%$ of generations.

\clearpage
\section{Reconstruction-Generation Spectrum}
\label{zqrmb}
\suppressfloats[t]
\begin{figure}[t]
\centering
\input{t034.tex}%
\begin{prebuilt}{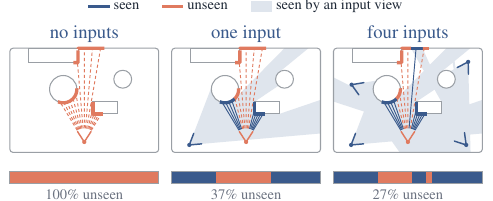}\end{prebuilt}
\caption{\textbf{Input covisibility.}
We show a room from above with the target camera (coral) and the input cameras (indigo).
Thick strokes mark the surfaces the target sees, and the strip under each room is the target view.
A pixel is seen when an input camera sees the surface point it shows.
More inputs leave less of the target unseen, but surfaces that no input sees, such as part of the armchair, must still be generated.}
\label{zqrdm}
\end{figure}

\begin{figure*}[t]
\centering
\input{t034.tex}
\begin{prebuilt}{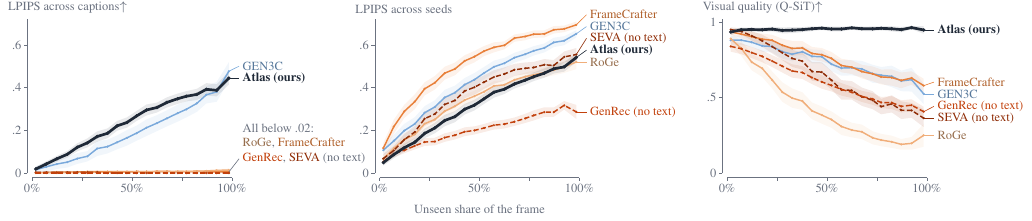}\end{prebuilt}
\caption{
\textbf{Impact of input covisibility on visual diversity and quality.}
We report caption diversity (left), seed diversity (middle), and Q-SiT (right) against the unseen share, each as the mean over scenes in 5\% bins with its 95\% confidence interval shaded.
Only \method (ours) and GEN3C change their output with the caption, and only \method keeps its quality as the unseen share grows.
}
\label{zqreg}
\end{figure*}

\newlength{\zqcj}
\definecolor{zqds}{gray}{0.9}
\begin{figure*}[tp]
\centering
\setlength{\zqcj}{0.235\linewidth}
\setlength{\tabcolsep}{0.5pt}
\renewcommand{\arraystretch}{0}
\colorbox{zqds}{\begin{tabular}{@{}c@{\hspace{1pt}}c@{\hspace{1pt}}c@{\hspace{1pt}}c@{}}
\multicolumn{4}{c}{\scriptsize\strut Input views} \\[2pt]
\includegraphics[width=0.2\linewidth]{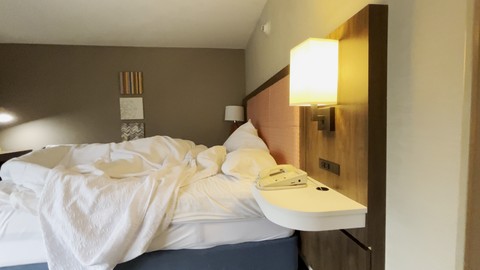} & \includegraphics[width=0.2\linewidth]{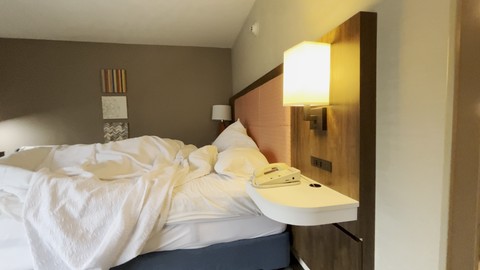} & \includegraphics[width=0.2\linewidth]{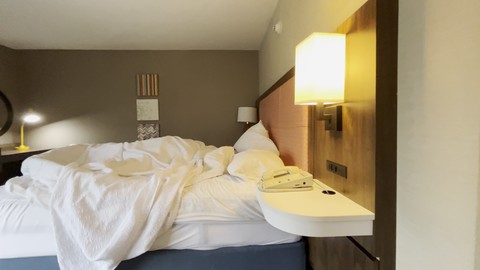} & \includegraphics[width=0.2\linewidth]{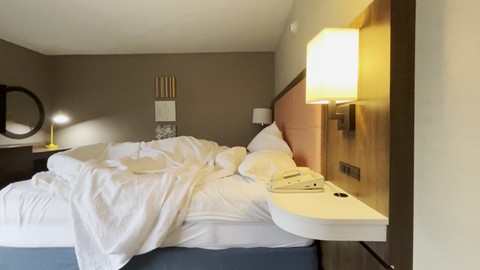} \\
\end{tabular}}\par\vspace{4pt}
\parbox{0.95\linewidth}{\small\strut``\emph{A hotel bedroom features an unmade bed with messy white sheets and pillows. A wooden headboard panel is mounted on the wall with a built-in floating nightstand and a glowing lamp. Opposite the bed stands a gray tufted sofa.}''\strut}\par\vspace{6pt}
\begin{tabular}{c cccc}
 & {\scriptsize\strut 25\% unseen} & {\scriptsize\strut 51\% unseen} & {\scriptsize\strut 74\% unseen} & {\scriptsize\strut 100\% unseen} \\[2pt]
\rotatebox{90}{\makebox[0.5625\zqcj][c]{\scriptsize \method (ours)}} & \includegraphics[width=\zqcj]{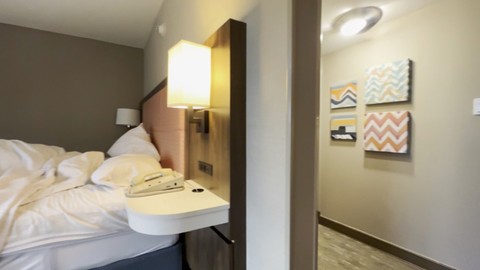} & \includegraphics[width=\zqcj]{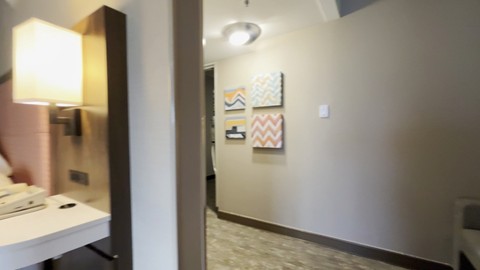} & \includegraphics[width=\zqcj]{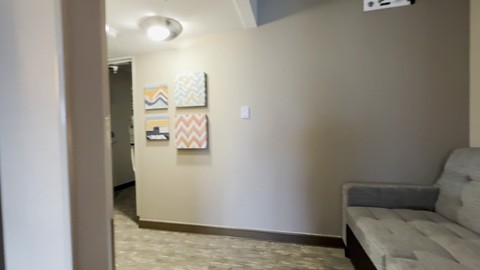} & \includegraphics[width=\zqcj]{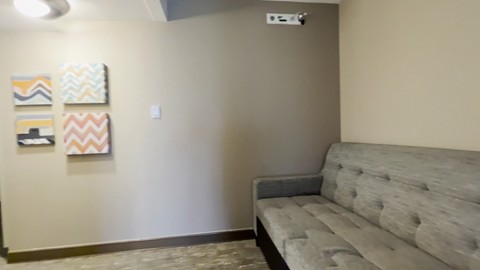} \\[1pt]
\rotatebox{90}{\makebox[0.5625\zqcj][c]{\scriptsize GEN3C}} & \includegraphics[width=\zqcj]{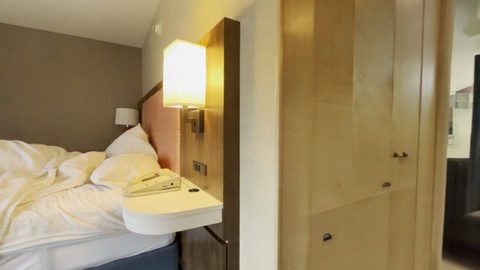} & \includegraphics[width=\zqcj]{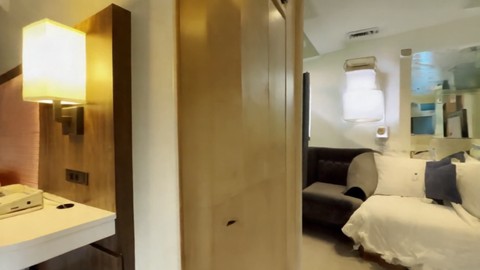} & \includegraphics[width=\zqcj]{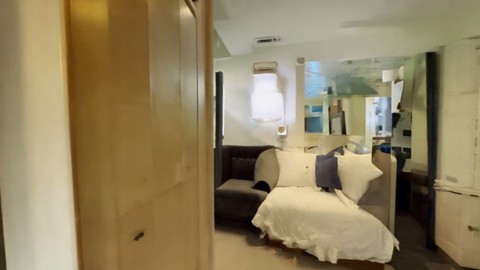} & \includegraphics[width=\zqcj]{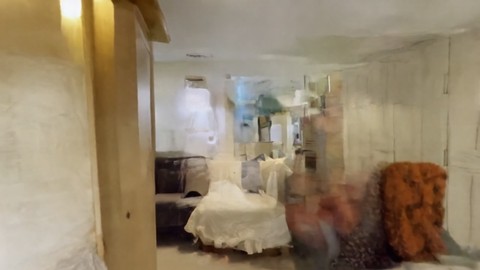} \\[1pt]
\rotatebox{90}{\makebox[0.5625\zqcj][c]{\scriptsize FrameCrafter}} & \includegraphics[width=\zqcj]{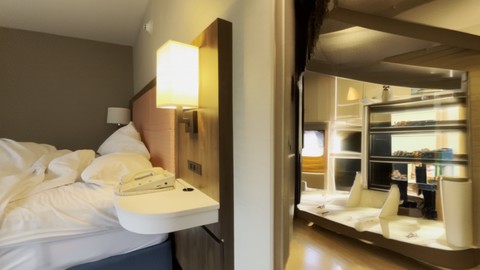} & \includegraphics[width=\zqcj]{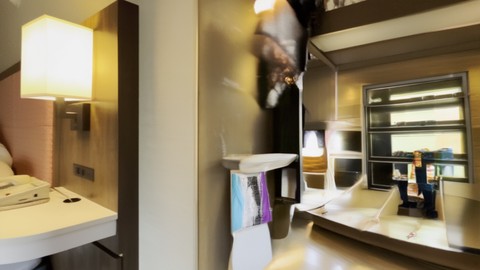} & \includegraphics[width=\zqcj]{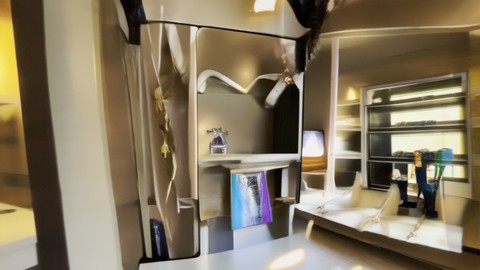} & \includegraphics[width=\zqcj]{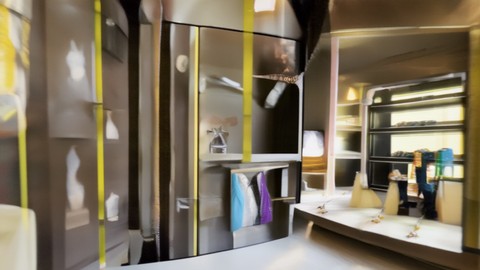} \\[1pt]
\rotatebox{90}{\makebox[0.5625\zqcj][c]{\scriptsize RoGe}} & \includegraphics[width=\zqcj]{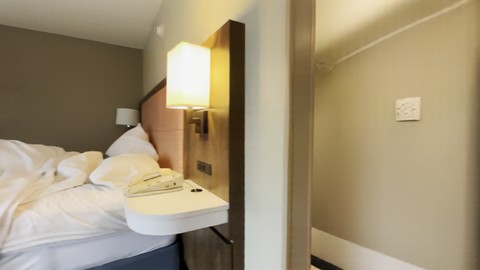} & \includegraphics[width=\zqcj]{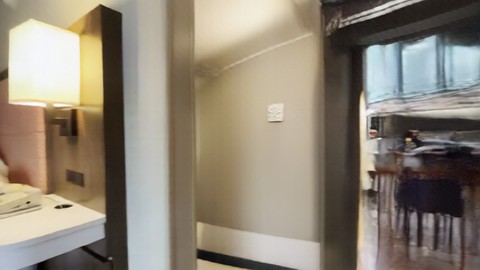} & \includegraphics[width=\zqcj]{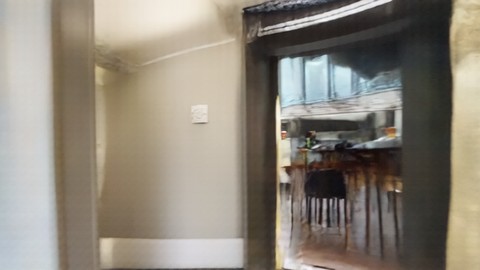} & \includegraphics[width=\zqcj]{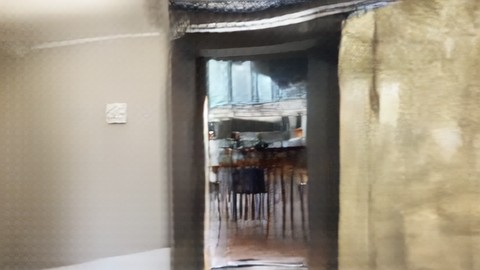} \\[1pt]
\rotatebox{90}{\makebox[0.5625\zqcj][c]{\scriptsize SEVA}} & \includegraphics[width=\zqcj]{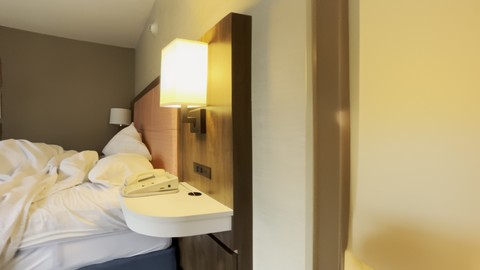} & \includegraphics[width=\zqcj]{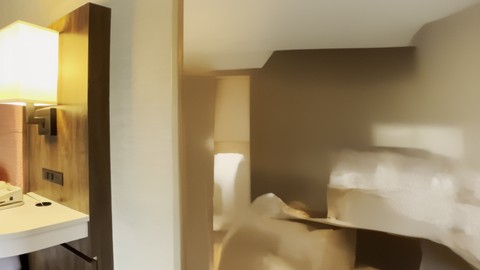} & \includegraphics[width=\zqcj]{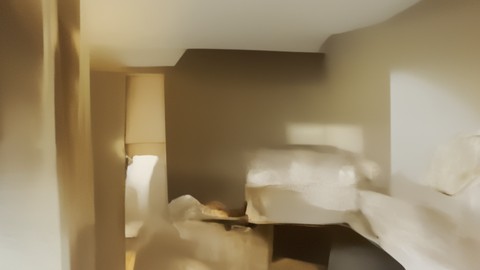} & \includegraphics[width=\zqcj]{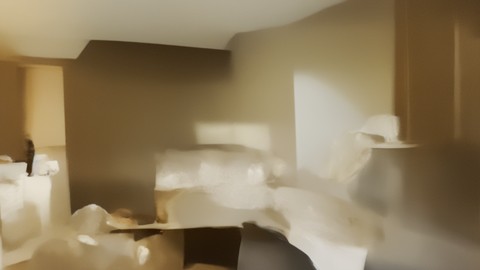} \\[1pt]
\rotatebox{90}{\makebox[0.5625\zqcj][c]{\scriptsize GenRec}} & \includegraphics[width=\zqcj]{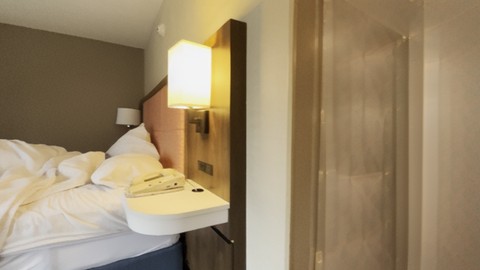} & \includegraphics[width=\zqcj]{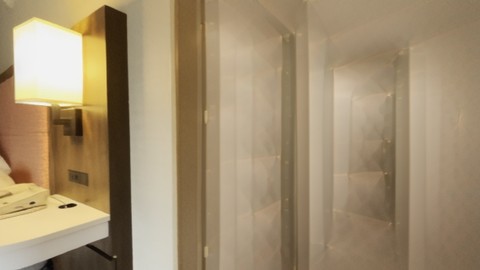} & \includegraphics[width=\zqcj]{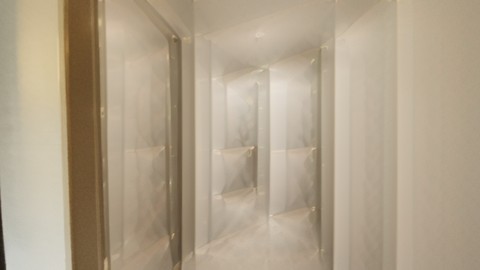} & \includegraphics[width=\zqcj]{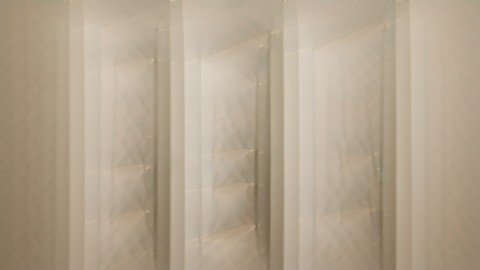} \\[1pt]
\end{tabular}
\caption{\textbf{Generation beyond the input views (bedroom).} We show frames at increasing unseen shares (columns) from the input views and the real caption (seed 0). \method keeps the room consistent and adds the sofa named in the caption. GEN3C drifts into a different bedroom, FrameCrafter and RoGe into unrelated interiors, and SEVA and GenRec blur or repeat panels.}
\label{zqrdq}
\end{figure*}
\begin{figure*}[tp]
\centering
\setlength{\zqcj}{0.235\linewidth}
\setlength{\tabcolsep}{0.5pt}
\renewcommand{\arraystretch}{0}
\colorbox{zqds}{\begin{tabular}{@{}c@{\hspace{1pt}}c@{\hspace{1pt}}c@{\hspace{1pt}}c@{}}
\multicolumn{4}{c}{\scriptsize\strut Input views} \\[2pt]
\includegraphics[width=0.2\linewidth]{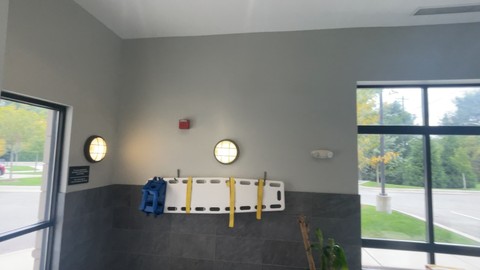} & \includegraphics[width=0.2\linewidth]{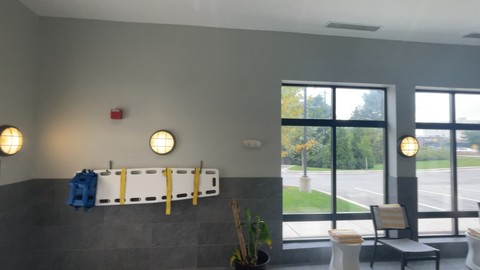} & \includegraphics[width=0.2\linewidth]{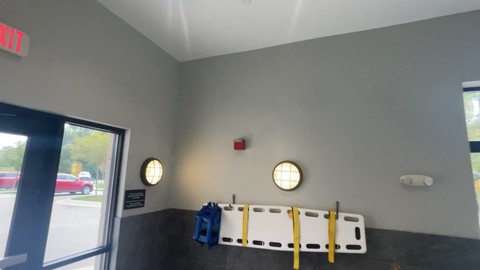} & \includegraphics[width=0.2\linewidth]{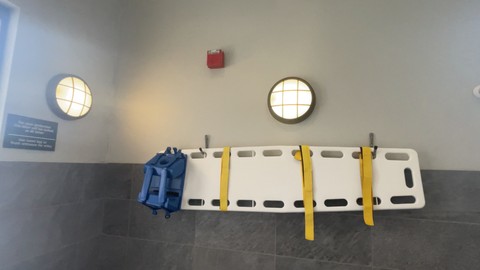} \\
\end{tabular}}\par\vspace{4pt}
\parbox{0.95\linewidth}{\small\strut``\emph{A white rescue spineboard with yellow straps hangs on a tiled wall. This wall belongs to an indoor facility with large windows. Beside the wall with the spineboard lies a large rectangular swimming pool.}''\strut}\par\vspace{6pt}
\begin{tabular}{c cccc}
 & {\scriptsize\strut 23\% unseen} & {\scriptsize\strut 50\% unseen} & {\scriptsize\strut 73\% unseen} & {\scriptsize\strut 97\% unseen} \\[2pt]
\rotatebox{90}{\makebox[0.5625\zqcj][c]{\scriptsize \method (ours)}} & \includegraphics[width=\zqcj]{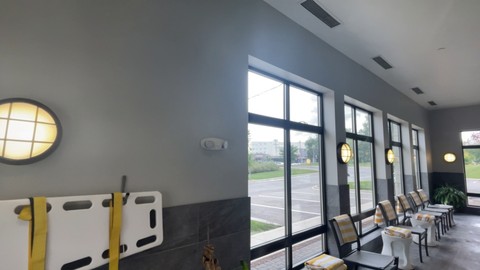} & \includegraphics[width=\zqcj]{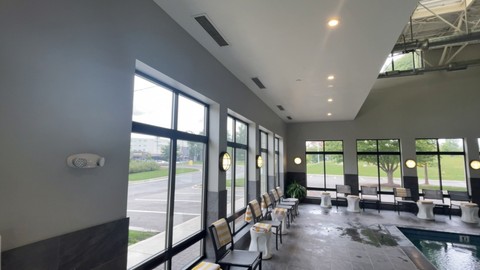} & \includegraphics[width=\zqcj]{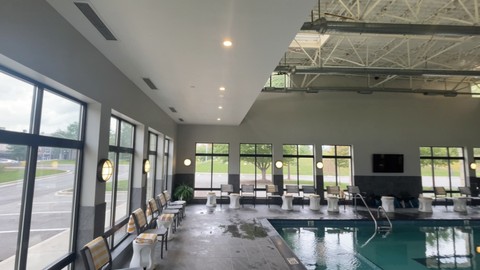} & \includegraphics[width=\zqcj]{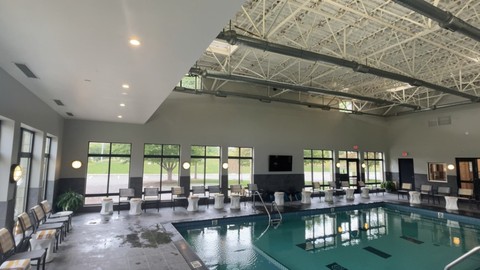} \\[1pt]
\rotatebox{90}{\makebox[0.5625\zqcj][c]{\scriptsize GEN3C}} & \includegraphics[width=\zqcj]{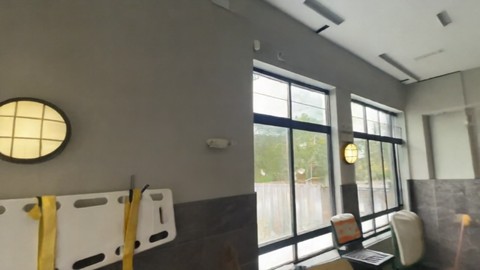} & \includegraphics[width=\zqcj]{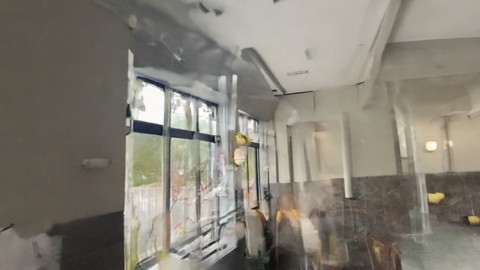} & \includegraphics[width=\zqcj]{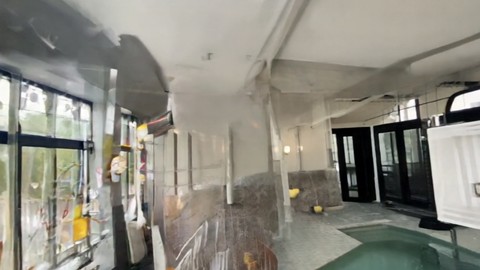} & \includegraphics[width=\zqcj]{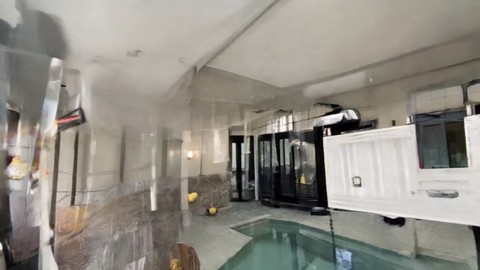} \\[1pt]
\rotatebox{90}{\makebox[0.5625\zqcj][c]{\scriptsize FrameCrafter}} & \includegraphics[width=\zqcj]{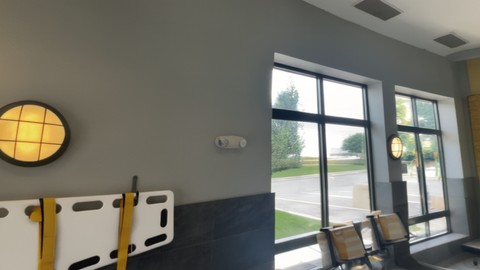} & \includegraphics[width=\zqcj]{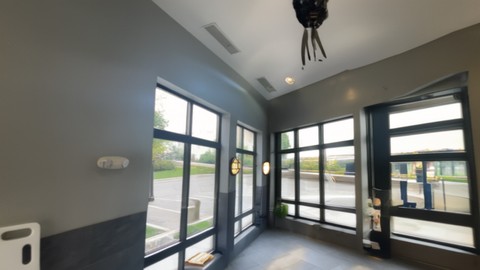} & \includegraphics[width=\zqcj]{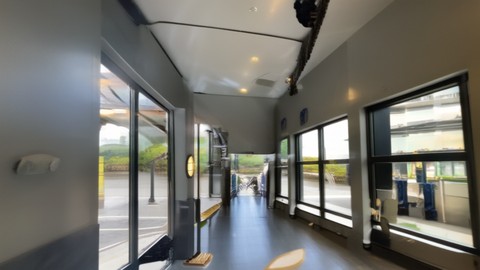} & \includegraphics[width=\zqcj]{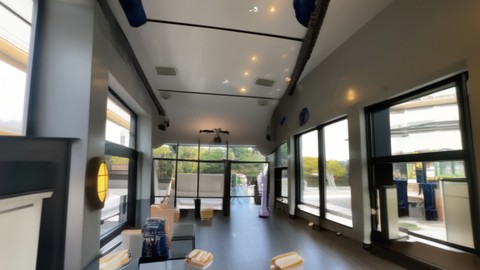} \\[1pt]
\rotatebox{90}{\makebox[0.5625\zqcj][c]{\scriptsize RoGe}} & \includegraphics[width=\zqcj]{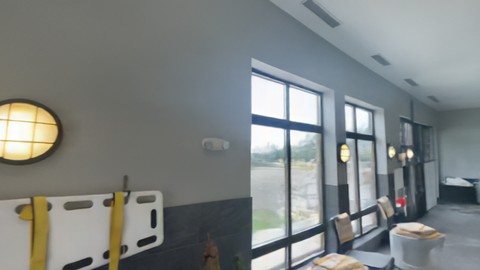} & \includegraphics[width=\zqcj]{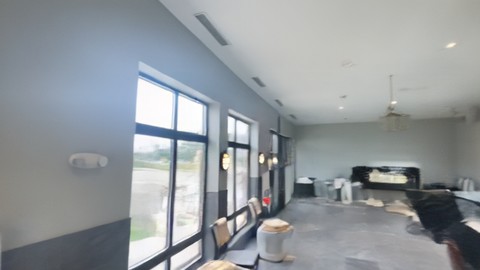} & \includegraphics[width=\zqcj]{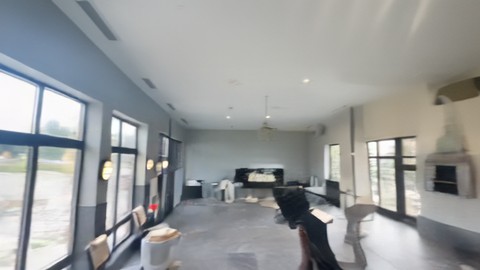} & \includegraphics[width=\zqcj]{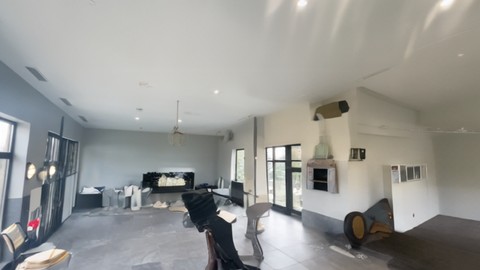} \\[1pt]
\rotatebox{90}{\makebox[0.5625\zqcj][c]{\scriptsize SEVA}} & \includegraphics[width=\zqcj]{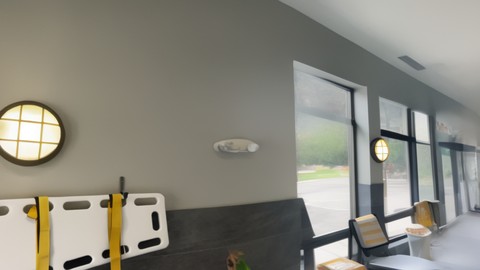} & \includegraphics[width=\zqcj]{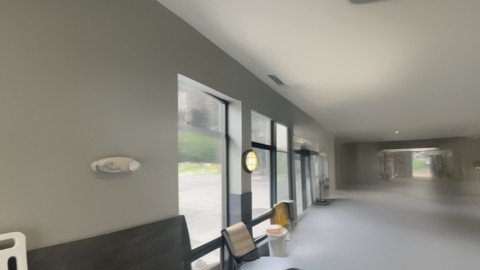} & \includegraphics[width=\zqcj]{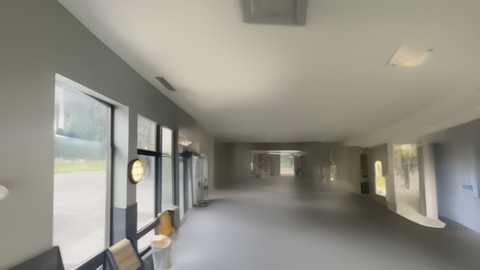} & \includegraphics[width=\zqcj]{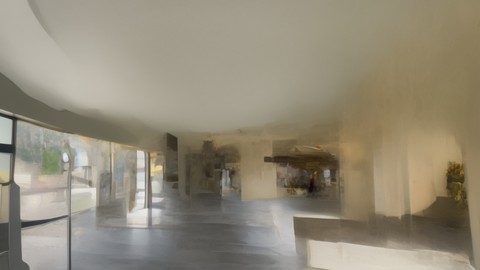} \\[1pt]
\rotatebox{90}{\makebox[0.5625\zqcj][c]{\scriptsize GenRec}} & \includegraphics[width=\zqcj]{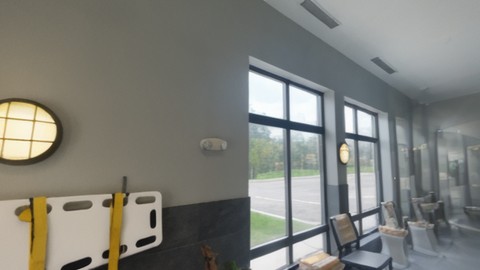} & \includegraphics[width=\zqcj]{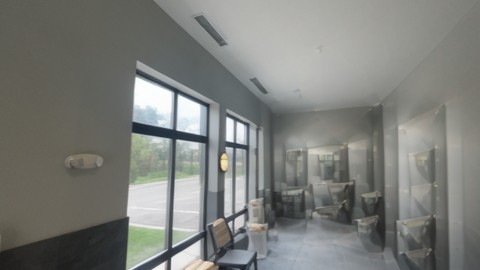} & \includegraphics[width=\zqcj]{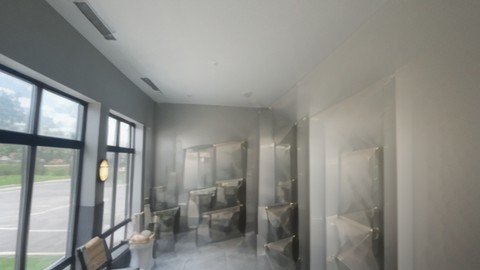} & \includegraphics[width=\zqcj]{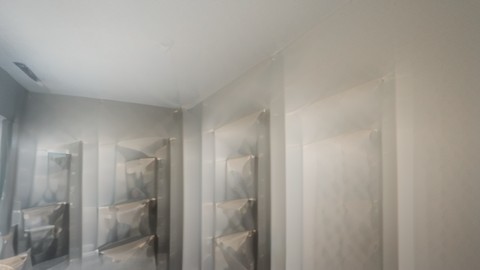} \\[1pt]
\end{tabular}
\caption{\textbf{Generation beyond the input views (pool hall).} Layout as in \cref{zqrdq}. \method continues the hall and reveals the pool named in the caption; GEN3C reaches a pool but warps the room. FrameCrafter and RoGe show no pool, SEVA blurs, and GenRec repeats panels.}
\label{zqrdr}
\end{figure*}

\newlength{\zqbo}
\definecolor{zqdh}{gray}{0.9}
\begin{figure*}[tp]
\centering
\setlength{\zqbo}{0.125\linewidth}
\setlength{\tabcolsep}{0.5pt}
\renewcommand{\arraystretch}{0}
\colorbox{zqdh}{\begin{tabular}{@{}c@{\hspace{1pt}}c@{\hspace{1pt}}c@{\hspace{1pt}}c@{}}
\multicolumn{4}{c}{\scriptsize\strut Input views} \\[2pt]
\includegraphics[width=0.12\linewidth]{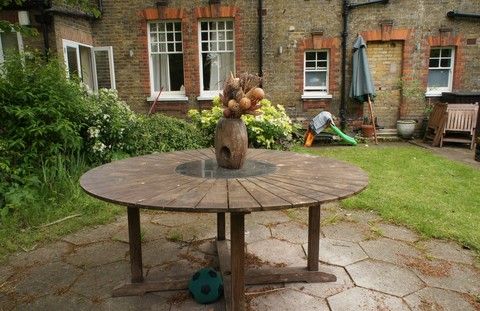} & \includegraphics[width=0.12\linewidth]{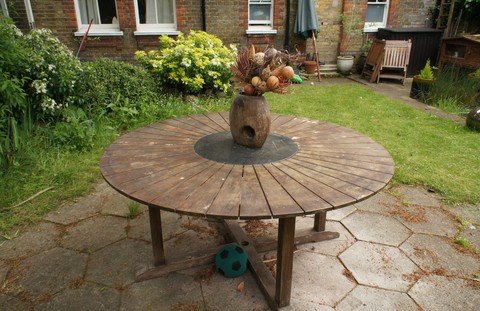} & \includegraphics[width=0.12\linewidth]{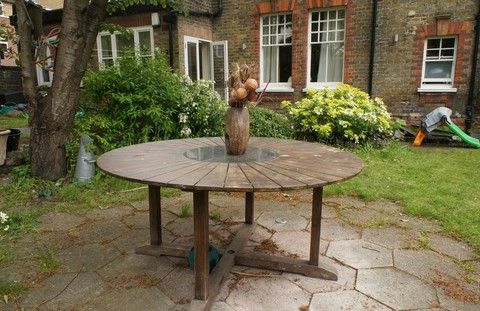} & \includegraphics[width=0.12\linewidth]{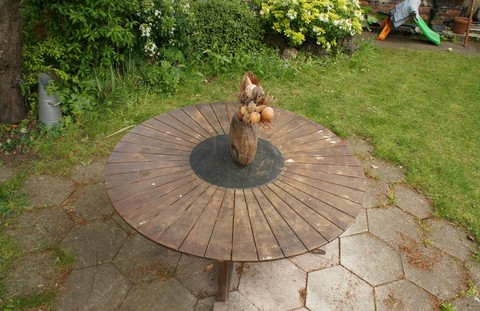} \\
\end{tabular}}\par\vspace{4pt}
\parbox{0.95\linewidth}{\small\strut``\emph{A backyard patio features a round wooden table set on stone paving. A green lawn and brick house facade lie in the background. Across the lawn from the table is a black wooden gate set in a brick wall.}''\strut}\par\vspace{6pt}
\begin{tabular}{cc}
 & \begin{tabular}{@{}ccccccc@{}}\makebox[\zqbo]{\scriptsize\strut 36\% unseen} & \makebox[\zqbo]{\scriptsize\strut 63\% unseen} & \makebox[\zqbo]{\scriptsize\strut 78\% unseen} & \makebox[\zqbo]{\scriptsize\strut 81\% unseen} & \makebox[\zqbo]{\scriptsize\strut 50\% unseen} & \makebox[\zqbo]{\scriptsize\strut 24\% unseen} & \makebox[\zqbo]{\scriptsize\strut 24\% unseen}\end{tabular} \\[2pt]
\rotatebox{90}{\makebox[1.125\zqbo][c]{\scriptsize \method (ours)}} & \begin{tabular}[b]{@{}ccccccc@{}}\includegraphics[width=\zqbo]{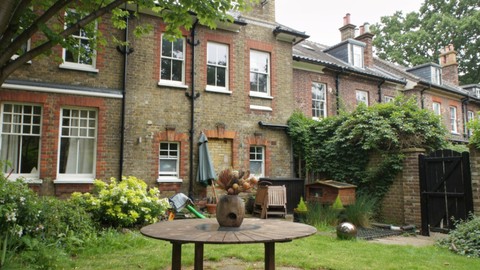} & \includegraphics[width=\zqbo]{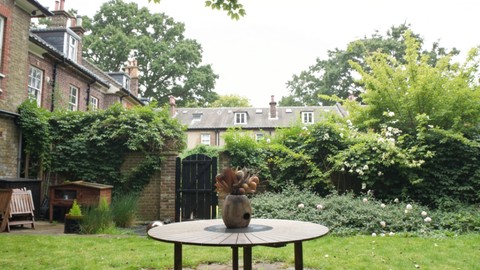} & \includegraphics[width=\zqbo]{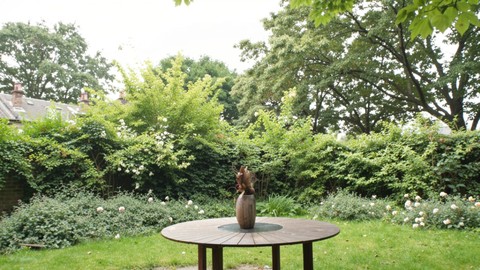} & \includegraphics[width=\zqbo]{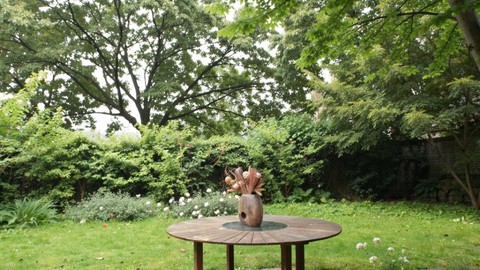} & \includegraphics[width=\zqbo]{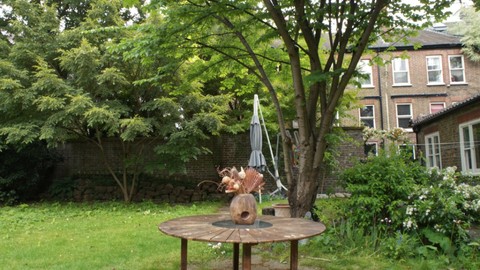} & \includegraphics[width=\zqbo]{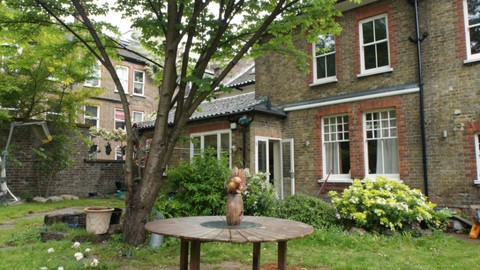} & \includegraphics[width=\zqbo]{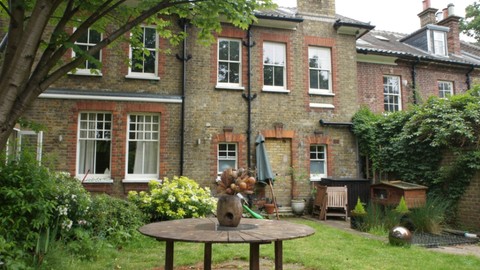} \\[0.5pt] \includegraphics[width=\zqbo]{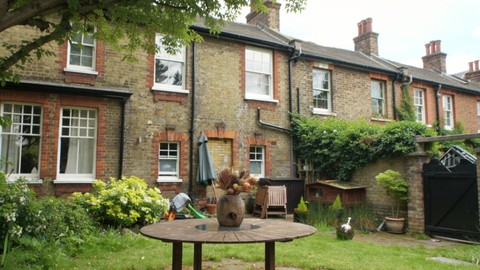} & \includegraphics[width=\zqbo]{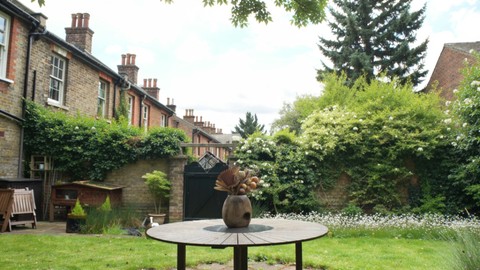} & \includegraphics[width=\zqbo]{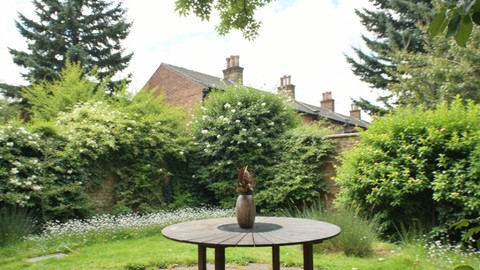} & \includegraphics[width=\zqbo]{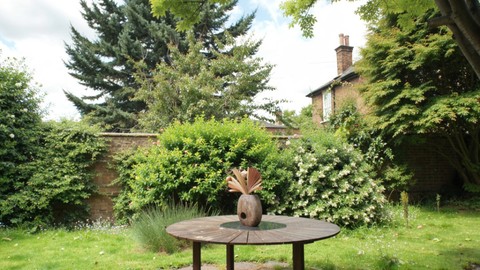} & \includegraphics[width=\zqbo]{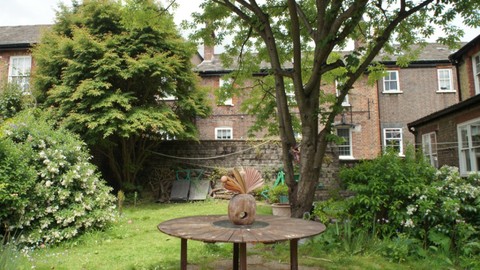} & \includegraphics[width=\zqbo]{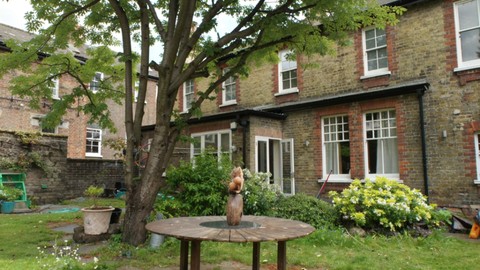} & \includegraphics[width=\zqbo]{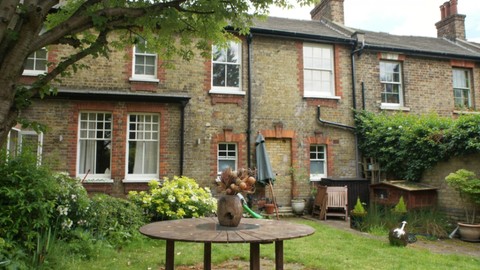}\end{tabular} \\[7pt]
\rotatebox{90}{\makebox[1.125\zqbo][c]{\scriptsize GEN3C}} & \begin{tabular}[b]{@{}ccccccc@{}}\includegraphics[width=\zqbo]{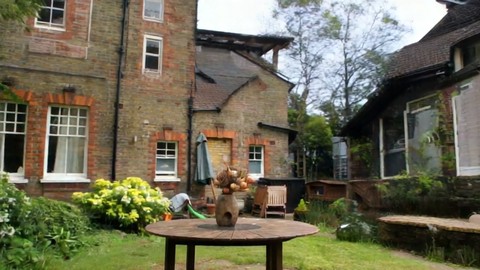} & \includegraphics[width=\zqbo]{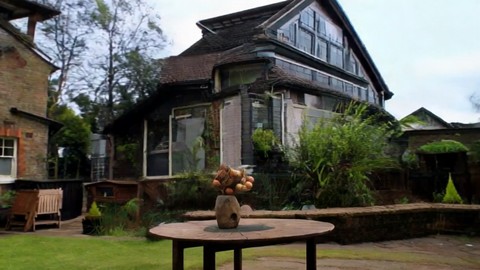} & \includegraphics[width=\zqbo]{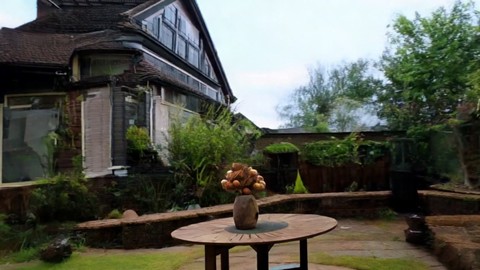} & \includegraphics[width=\zqbo]{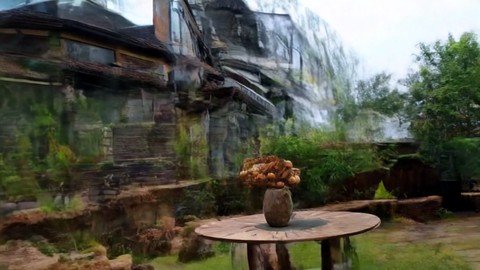} & \includegraphics[width=\zqbo]{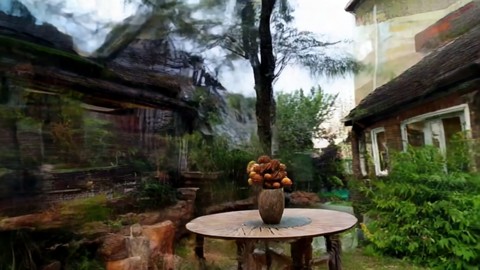} & \includegraphics[width=\zqbo]{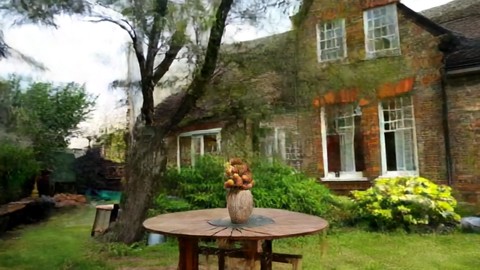} & \includegraphics[width=\zqbo]{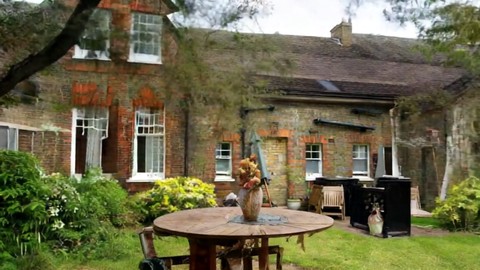} \\[0.5pt] \includegraphics[width=\zqbo]{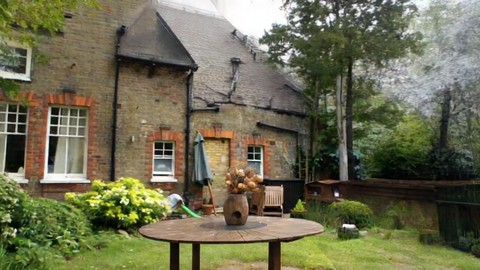} & \includegraphics[width=\zqbo]{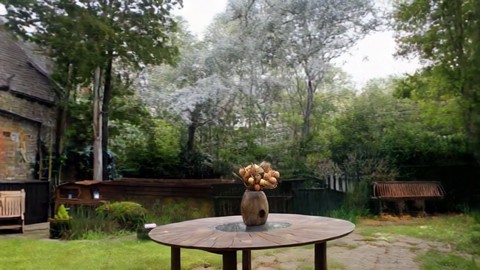} & \includegraphics[width=\zqbo]{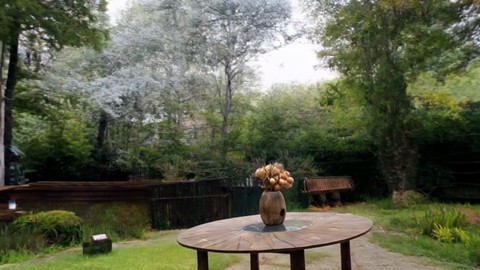} & \includegraphics[width=\zqbo]{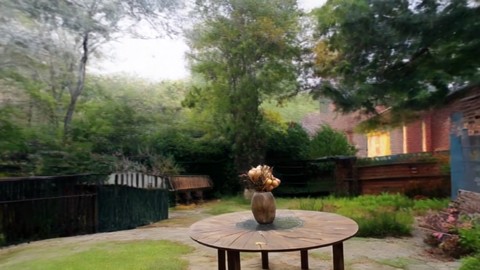} & \includegraphics[width=\zqbo]{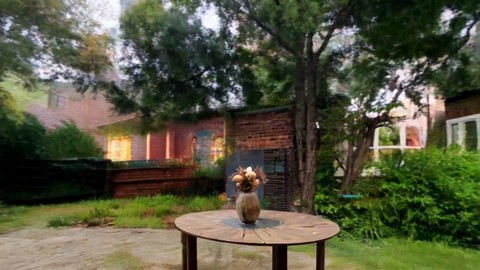} & \includegraphics[width=\zqbo]{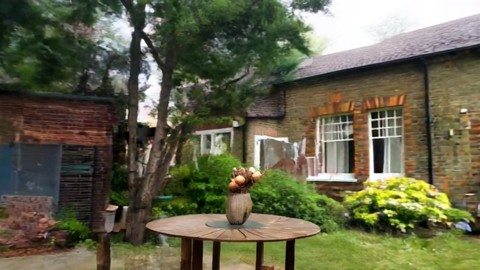} & \includegraphics[width=\zqbo]{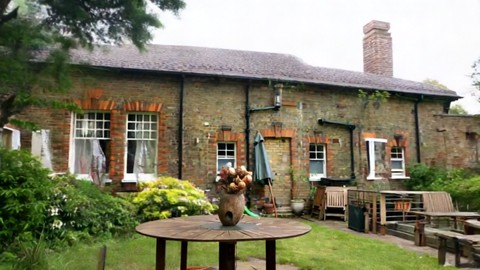}\end{tabular} \\[7pt]
\rotatebox{90}{\makebox[1.125\zqbo][c]{\scriptsize FrameCrafter}} & \begin{tabular}[b]{@{}ccccccc@{}}\includegraphics[width=\zqbo]{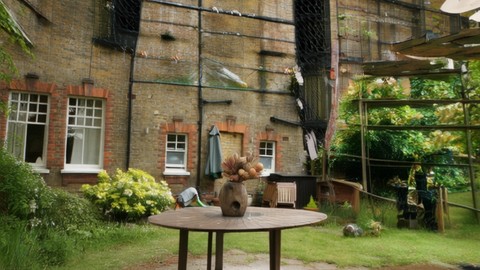} & \includegraphics[width=\zqbo]{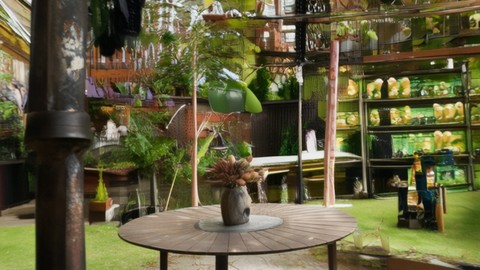} & \includegraphics[width=\zqbo]{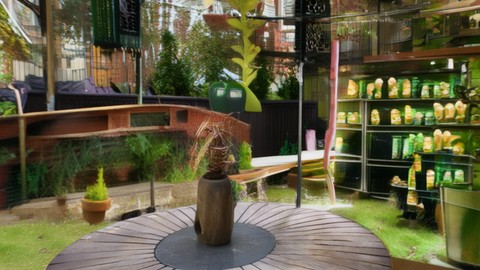} & \includegraphics[width=\zqbo]{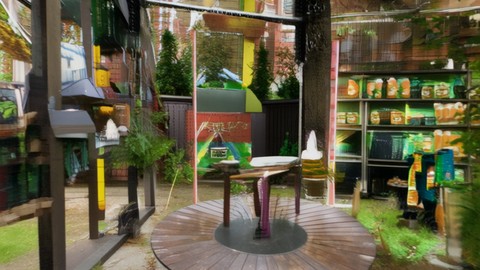} & \includegraphics[width=\zqbo]{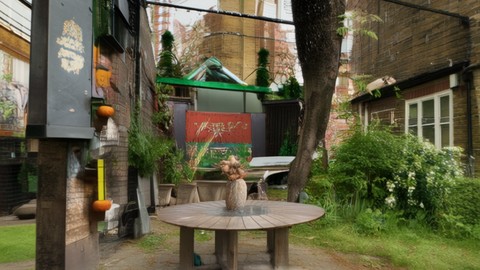} & \includegraphics[width=\zqbo]{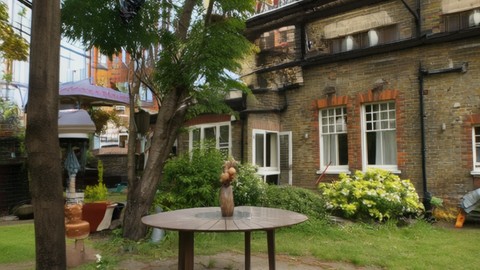} & \includegraphics[width=\zqbo]{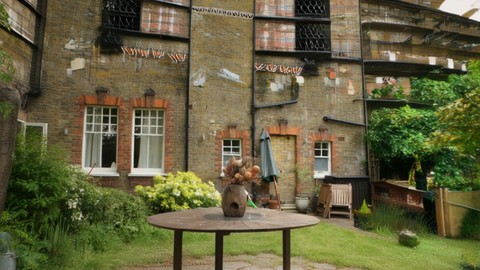} \\[0.5pt] \includegraphics[width=\zqbo]{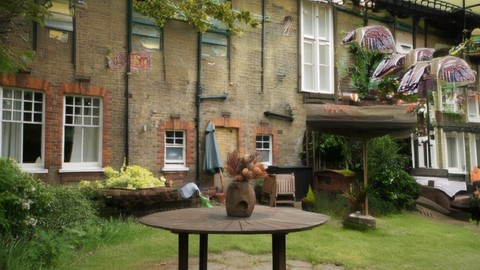} & \includegraphics[width=\zqbo]{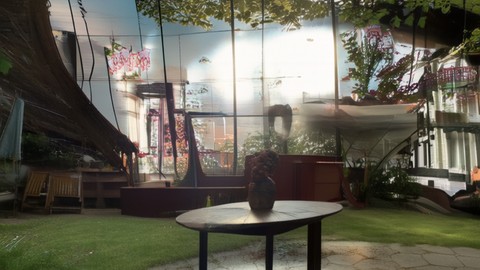} & \includegraphics[width=\zqbo]{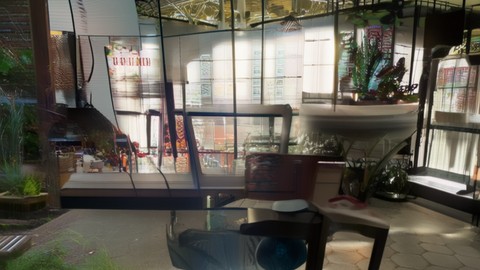} & \includegraphics[width=\zqbo]{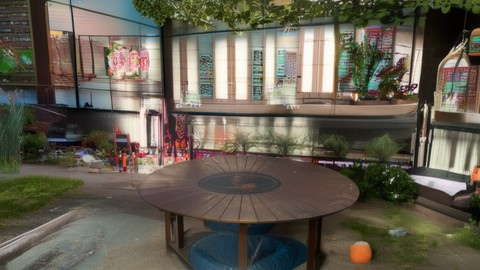} & \includegraphics[width=\zqbo]{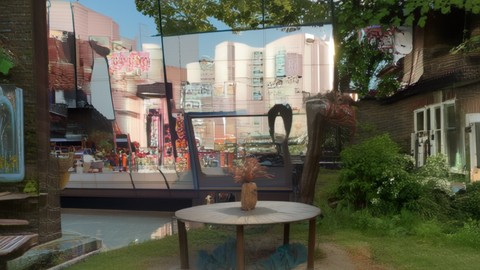} & \includegraphics[width=\zqbo]{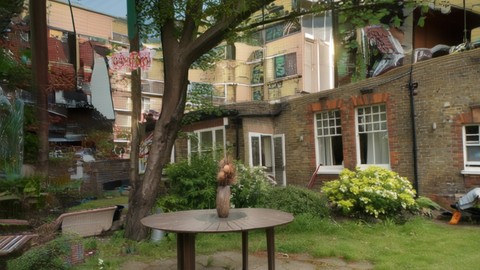} & \includegraphics[width=\zqbo]{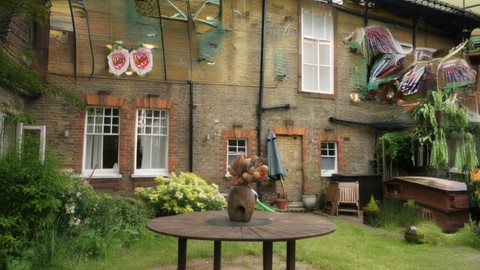}\end{tabular} \\[7pt]
\rotatebox{90}{\makebox[1.125\zqbo][c]{\scriptsize RoGe}} & \begin{tabular}[b]{@{}ccccccc@{}}\includegraphics[width=\zqbo]{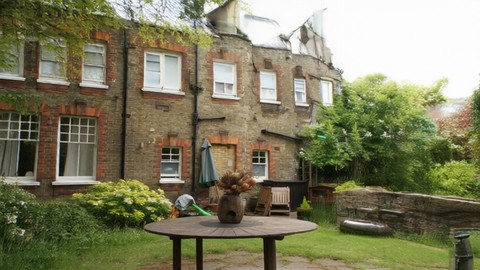} & \includegraphics[width=\zqbo]{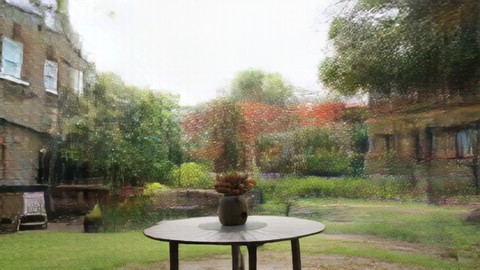} & \includegraphics[width=\zqbo]{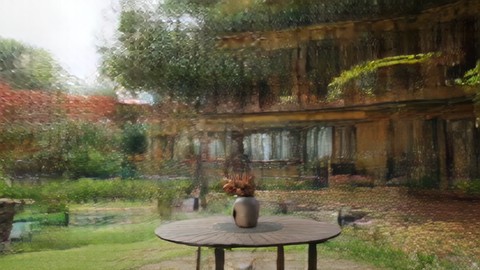} & \includegraphics[width=\zqbo]{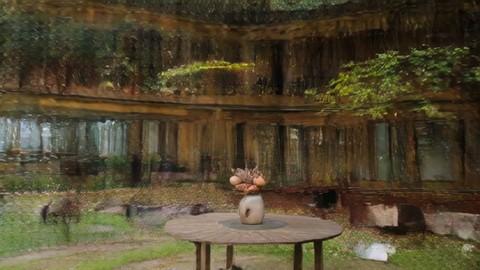} & \includegraphics[width=\zqbo]{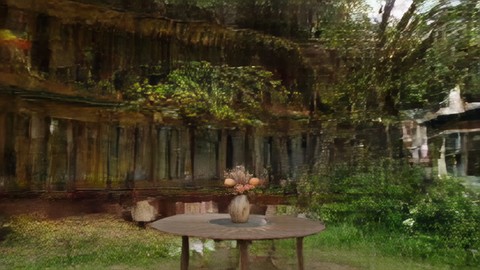} & \includegraphics[width=\zqbo]{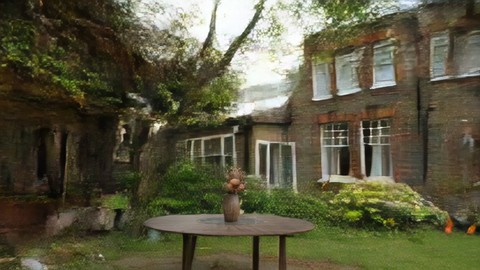} & \includegraphics[width=\zqbo]{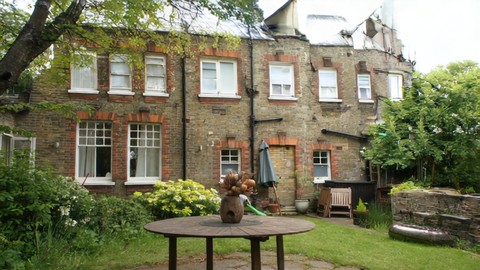} \\[0.5pt] \includegraphics[width=\zqbo]{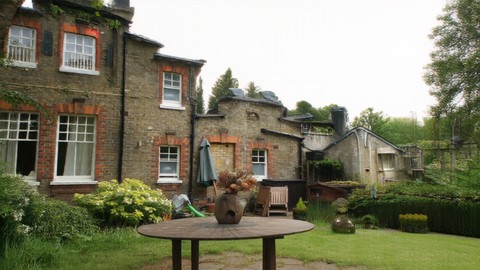} & \includegraphics[width=\zqbo]{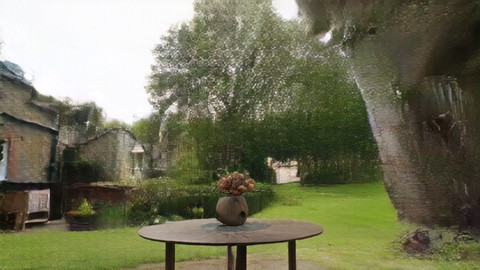} & \includegraphics[width=\zqbo]{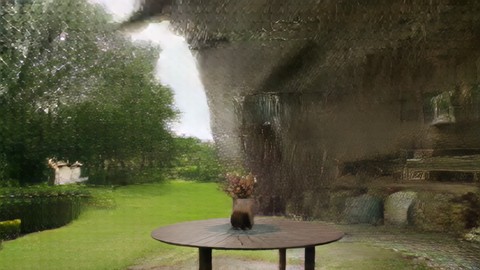} & \includegraphics[width=\zqbo]{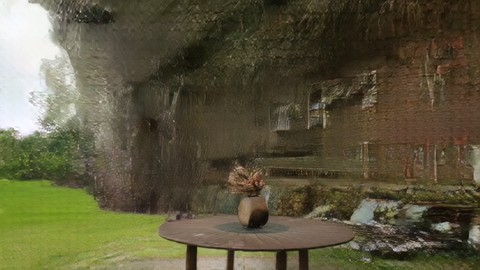} & \includegraphics[width=\zqbo]{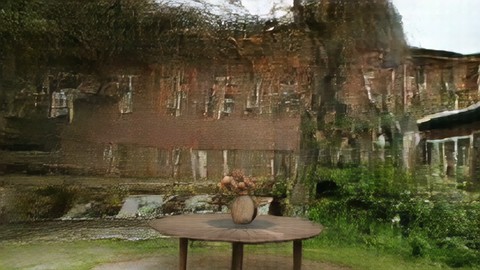} & \includegraphics[width=\zqbo]{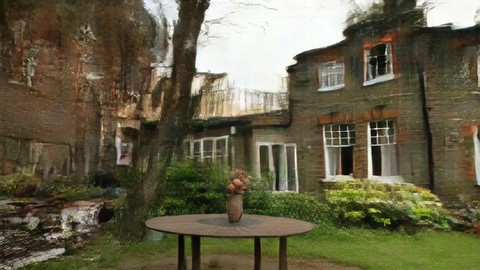} & \includegraphics[width=\zqbo]{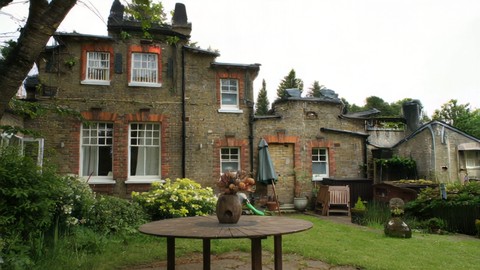}\end{tabular} \\[7pt]
\rotatebox{90}{\makebox[1.125\zqbo][c]{\scriptsize SEVA}} & \begin{tabular}[b]{@{}ccccccc@{}}\includegraphics[width=\zqbo]{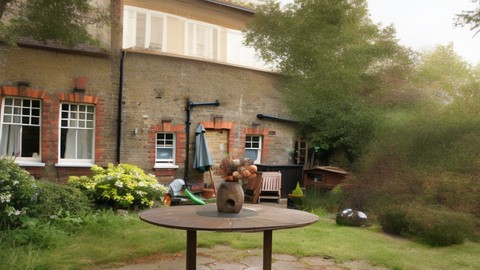} & \includegraphics[width=\zqbo]{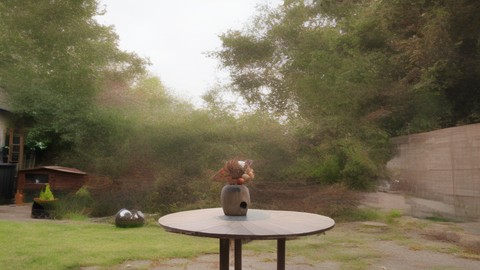} & \includegraphics[width=\zqbo]{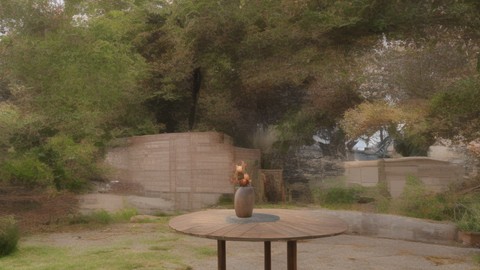} & \includegraphics[width=\zqbo]{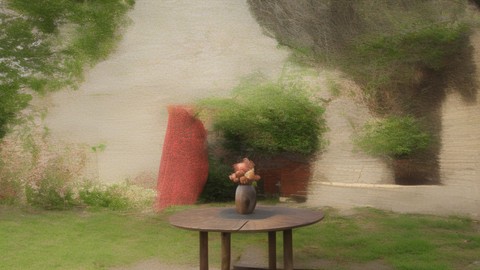} & \includegraphics[width=\zqbo]{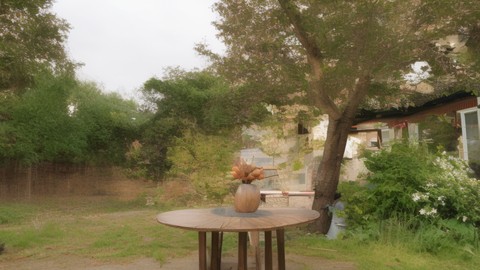} & \includegraphics[width=\zqbo]{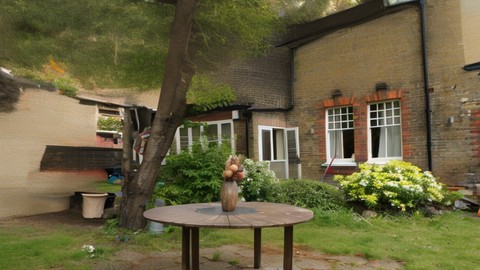} & \includegraphics[width=\zqbo]{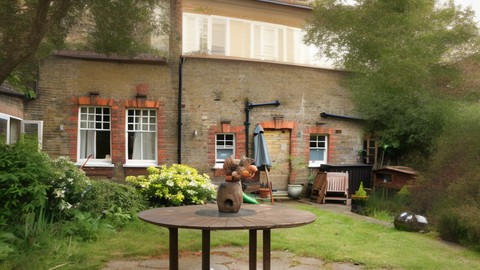} \\[0.5pt] \includegraphics[width=\zqbo]{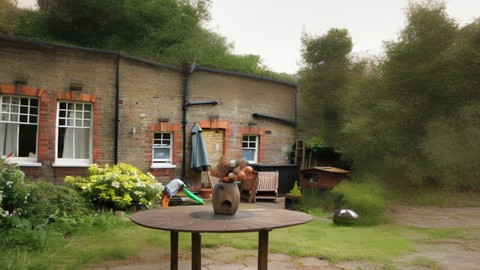} & \includegraphics[width=\zqbo]{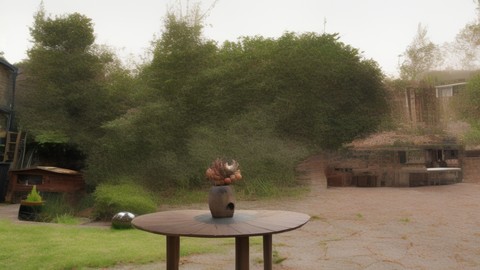} & \includegraphics[width=\zqbo]{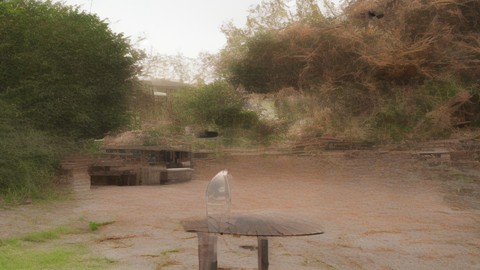} & \includegraphics[width=\zqbo]{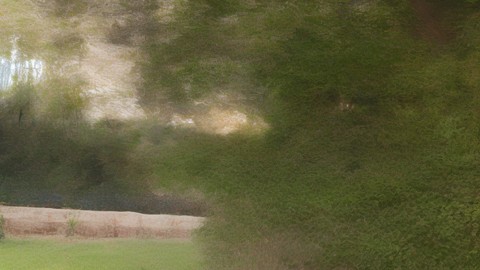} & \includegraphics[width=\zqbo]{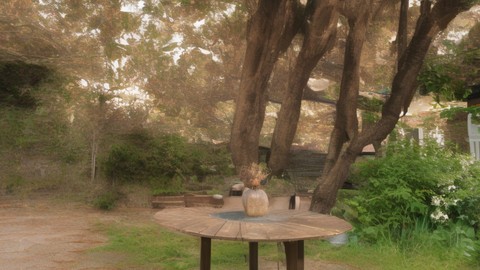} & \includegraphics[width=\zqbo]{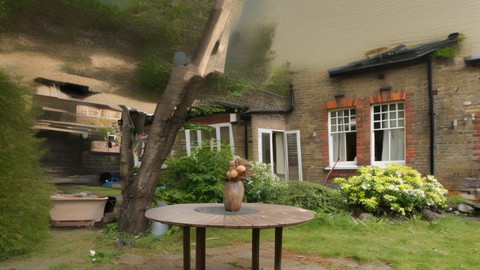} & \includegraphics[width=\zqbo]{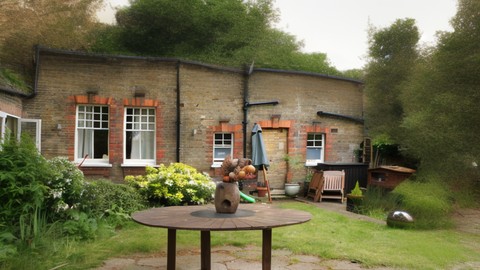}\end{tabular} \\[7pt]
\rotatebox{90}{\makebox[1.125\zqbo][c]{\scriptsize GenRec}} & \begin{tabular}[b]{@{}ccccccc@{}}\includegraphics[width=\zqbo]{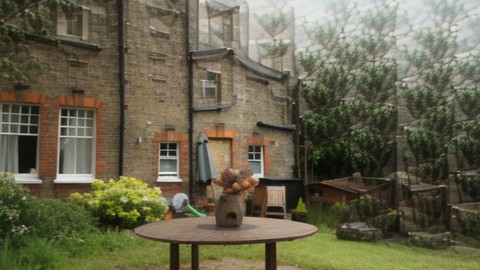} & \includegraphics[width=\zqbo]{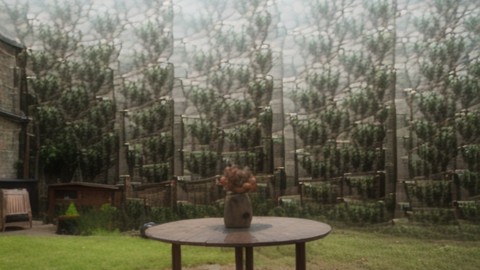} & \includegraphics[width=\zqbo]{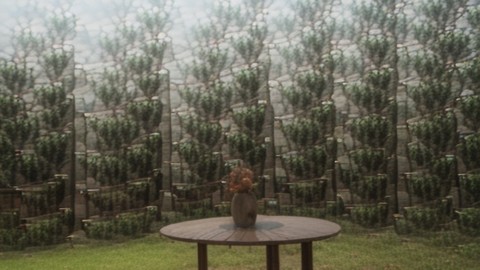} & \includegraphics[width=\zqbo]{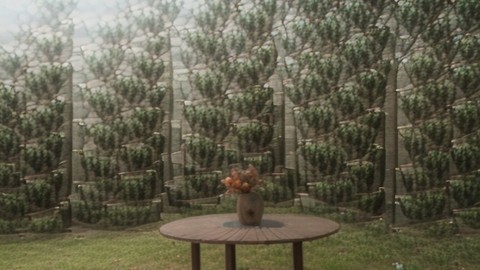} & \includegraphics[width=\zqbo]{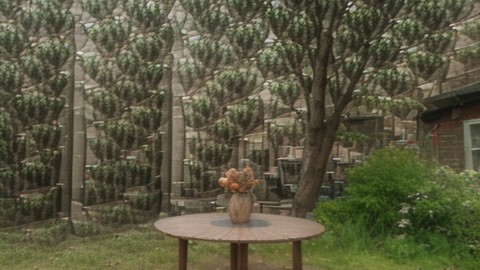} & \includegraphics[width=\zqbo]{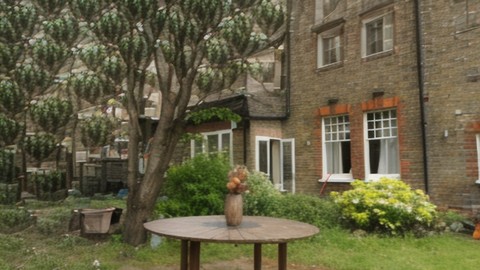} & \includegraphics[width=\zqbo]{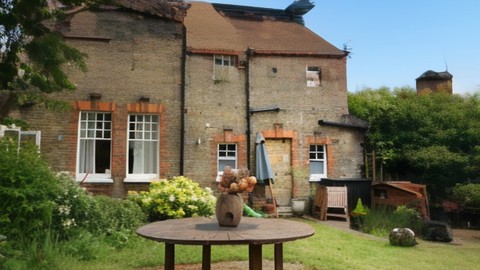} \\[0.5pt] \includegraphics[width=\zqbo]{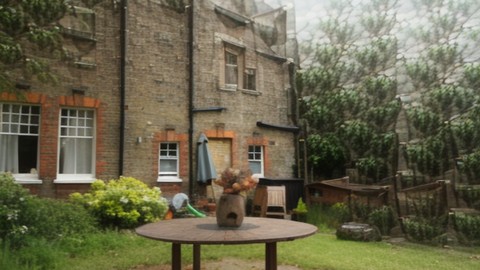} & \includegraphics[width=\zqbo]{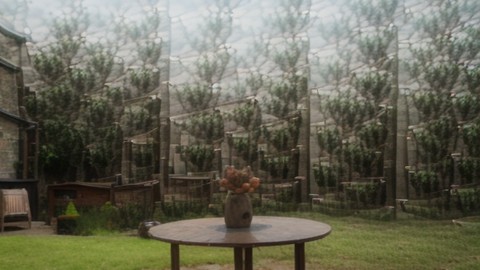} & \includegraphics[width=\zqbo]{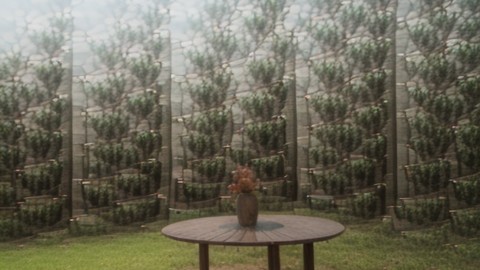} & \includegraphics[width=\zqbo]{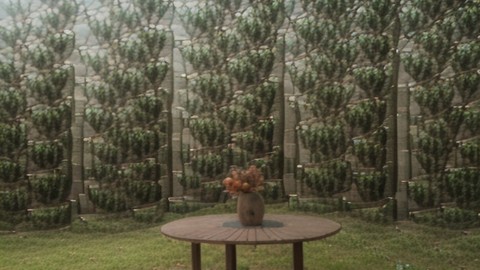} & \includegraphics[width=\zqbo]{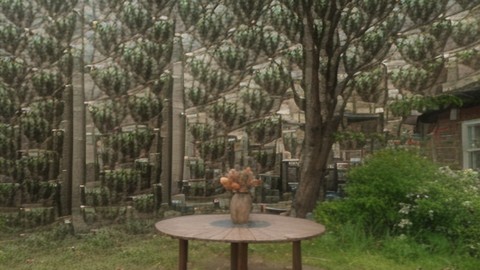} & \includegraphics[width=\zqbo]{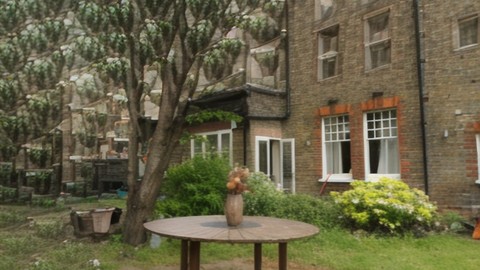} & \includegraphics[width=\zqbo]{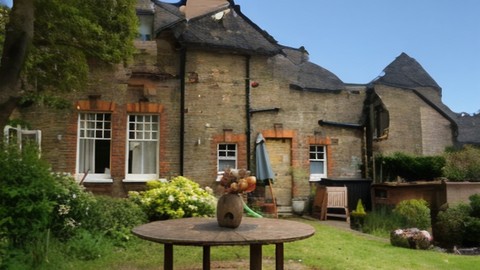}\end{tabular} \\[7pt]
\end{tabular}
\caption{\textbf{Diversity across seeds (garden).} We show two seeds (rows) per model with the real caption, along a trajectory that leaves the inputs and returns (columns). \method varies the garden's unseen part, keeps the house and table, and returns to the same house. GEN3C smears the most unseen frames, FrameCrafter drifts to unrelated scenes, RoGe warps, SEVA blurs, and GenRec repeats a texture.}
\label{zqrea}
\end{figure*}

\newlength{\zqe}
\definecolor{zqcu}{gray}{0.9}
\definecolor{zqcv}{HTML}{0072B2}
\definecolor{zqcr}{HTML}{D55E00}
\definecolor{zqcs}{HTML}{009E73}
\definecolor{zqct}{HTML}{882255}
\begin{figure*}[tp]
\centering
\setlength{\zqe}{0.235\linewidth}
\setlength{\tabcolsep}{0.5pt}
\renewcommand{\arraystretch}{0}
\colorbox{zqcu}{\begin{tabular}{@{}c@{\hspace{1pt}}c@{\hspace{1pt}}c@{\hspace{1pt}}c@{}}
\multicolumn{4}{c}{\scriptsize\strut Input views} \\[2pt]
\includegraphics[width=0.2\linewidth]{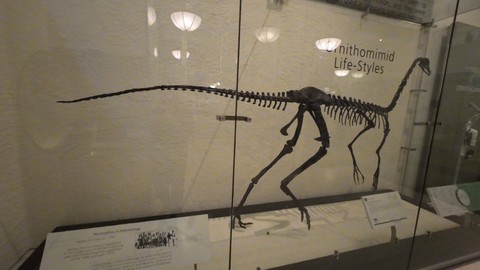} & \includegraphics[width=0.2\linewidth]{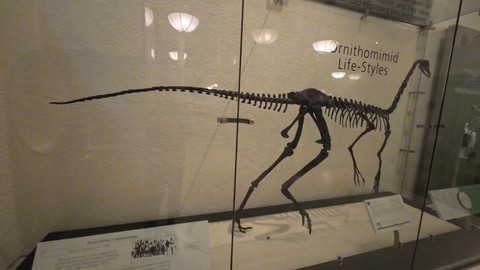} & \includegraphics[width=0.2\linewidth]{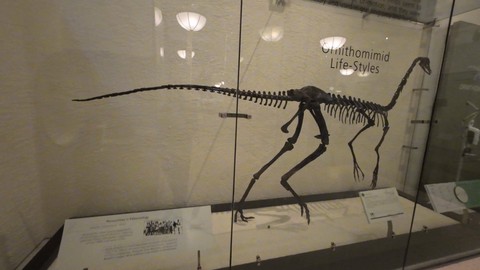} & \includegraphics[width=0.2\linewidth]{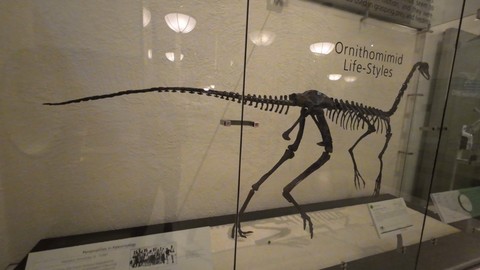} \\
\end{tabular}}\par\vspace{4pt}
\parbox{0.95\linewidth}{\small\strut``\emph{A museum gallery displays a full dinosaur skeleton inside a large glass cabinet. The skeleton is mounted on two legs with a long neck and tail. To the right of the glass cabinet stands a} \textcolor{gray}{\ldots}''\strut}\par\vspace{6pt}
\begin{tabular}{c cccc}
 & \parbox[t]{\zqe}{\centering\scriptsize \textcolor{zqcv}{green display kiosk with a circular glass window}\strut} & \parbox[t]{\zqe}{\centering\scriptsize \textcolor{zqcr}{bright yellow vintage sports car}\strut} & \parbox[t]{\zqe}{\centering\scriptsize \textcolor{zqcs}{giant glossy pink flamingo statue}\strut} & \parbox[t]{\zqe}{\centering\scriptsize \textcolor{zqct}{massive polished gold sarcophagus}\strut} \\[1pt]
 & \textcolor{zqcv}{\rule{\zqe}{1.5pt}} & \textcolor{zqcr}{\rule{\zqe}{1.5pt}} & \textcolor{zqcs}{\rule{\zqe}{1.5pt}} & \textcolor{zqct}{\rule{\zqe}{1.5pt}} \\[2pt]
\rotatebox{90}{\makebox[0.5625\zqe][c]{\scriptsize \method (ours)}} & \includegraphics[width=\zqe]{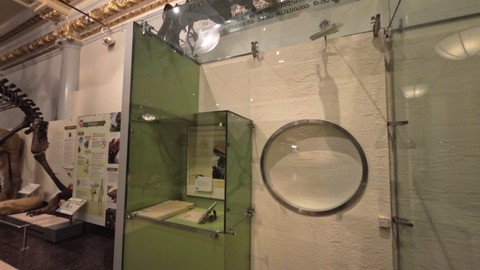} & \includegraphics[width=\zqe]{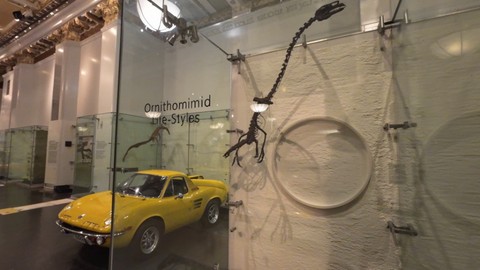} & \includegraphics[width=\zqe]{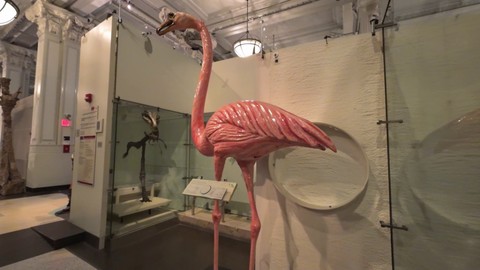} & \includegraphics[width=\zqe]{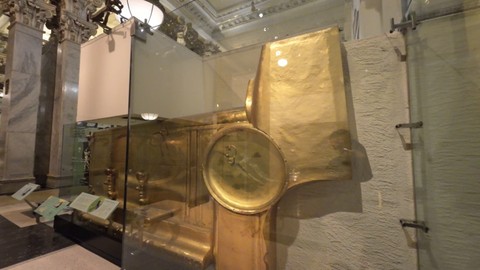} \\[1pt]
\rotatebox{90}{\makebox[0.5625\zqe][c]{\scriptsize GEN3C}} & \includegraphics[width=\zqe]{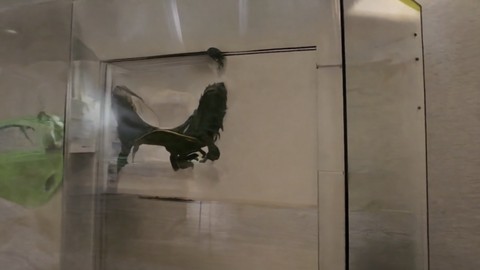} & \includegraphics[width=\zqe]{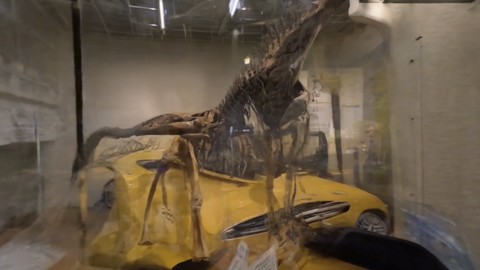} & \includegraphics[width=\zqe]{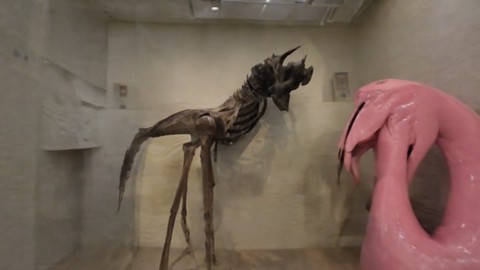} & \includegraphics[width=\zqe]{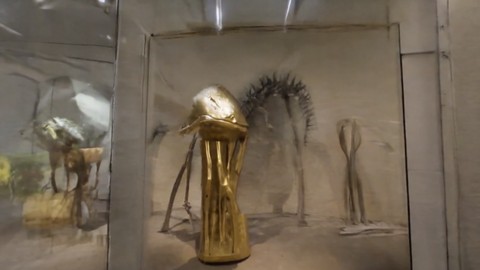} \\[1pt]
\rotatebox{90}{\makebox[0.5625\zqe][c]{\scriptsize FrameCrafter}} & \includegraphics[width=\zqe]{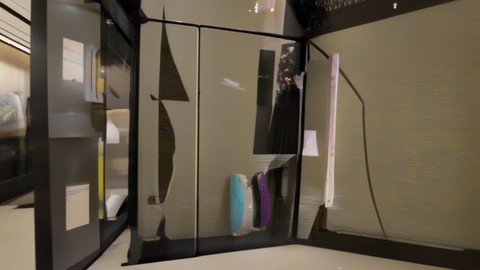} & \includegraphics[width=\zqe]{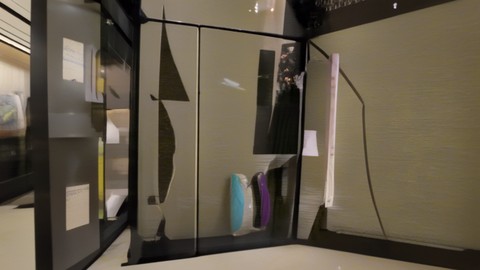} & \includegraphics[width=\zqe]{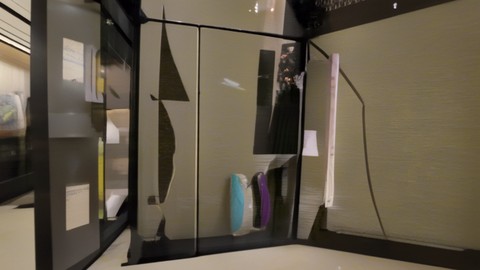} & \includegraphics[width=\zqe]{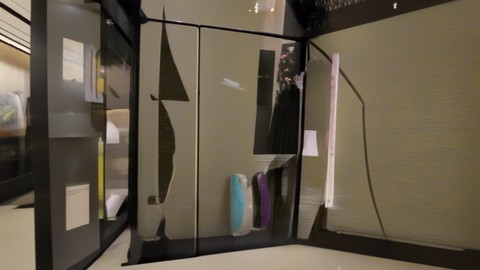} \\[1pt]
\rotatebox{90}{\makebox[0.5625\zqe][c]{\scriptsize RoGe}} & \includegraphics[width=\zqe]{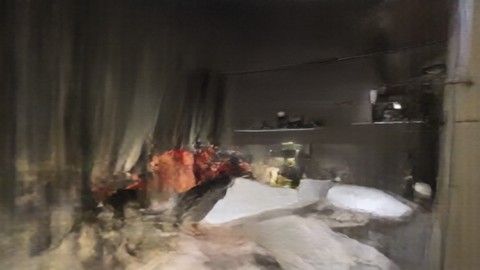} & \includegraphics[width=\zqe]{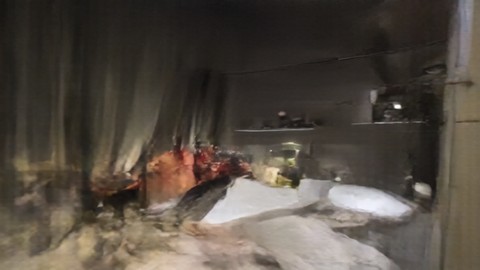} & \includegraphics[width=\zqe]{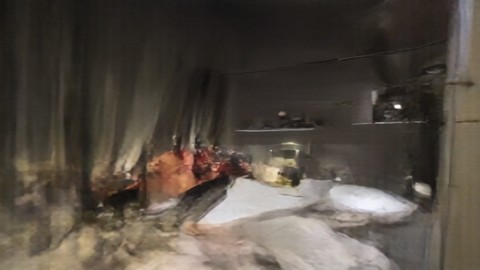} & \includegraphics[width=\zqe]{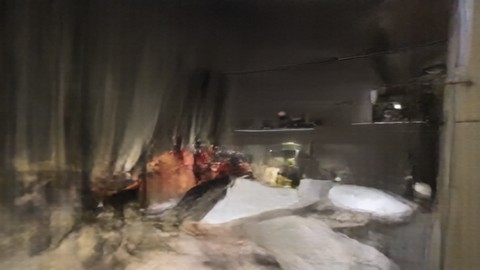} \\[1pt]
\end{tabular}
\caption{\textbf{Prompt adherence in unseen regions (museum).} We show the least-seen frame of the trajectory (100\% unseen, seed 0) under each of the scene's four captions (columns), which differ only in the colored ending; the first is the real caption. \method places each object and keeps the gallery; GEN3C adds them but distorts the room, and FrameCrafter and RoGe ignore the caption.}
\label{zqrdg}
\end{figure*}
\begin{figure*}[tp]
\centering
\setlength{\zqe}{0.235\linewidth}
\setlength{\tabcolsep}{0.5pt}
\renewcommand{\arraystretch}{0}
\colorbox{zqcu}{\begin{tabular}{@{}c@{\hspace{1pt}}c@{\hspace{1pt}}c@{\hspace{1pt}}c@{}}
\multicolumn{4}{c}{\scriptsize\strut Input views} \\[2pt]
\includegraphics[width=0.2\linewidth]{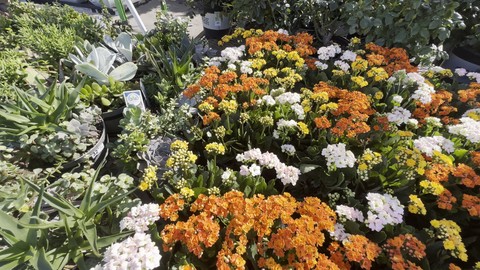} & \includegraphics[width=0.2\linewidth]{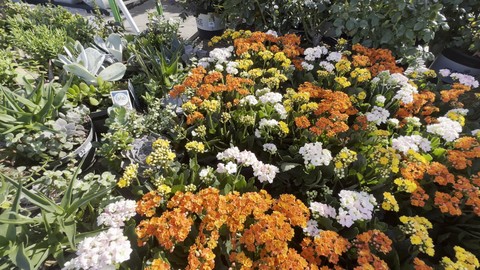} & \includegraphics[width=0.2\linewidth]{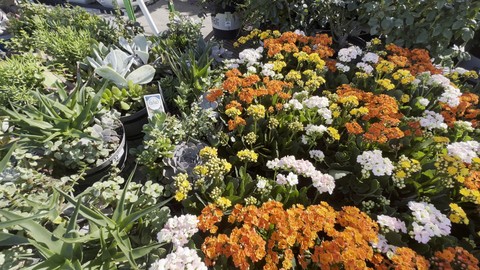} & \includegraphics[width=0.2\linewidth]{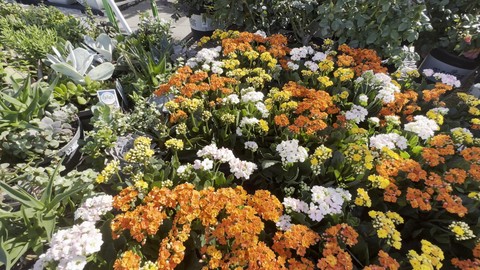} \\
\end{tabular}}\par\vspace{4pt}
\parbox{0.95\linewidth}{\small\strut``\emph{A nursery display table is packed with vibrant potted plants. Bright orange, yellow, and white flowers bloom next to lush green succulents. Across the concrete walkway from the display table} \textcolor{gray}{\ldots}''\strut}\par\vspace{6pt}
\begin{tabular}{c cccc}
 & \parbox[t]{\zqe}{\centering\scriptsize \textcolor{zqcv}{stand tall metal storage racks}\strut} & \parbox[t]{\zqe}{\centering\scriptsize \textcolor{zqcr}{stands a giant bright yellow rubber duck}\strut} & \parbox[t]{\zqe}{\centering\scriptsize \textcolor{zqcs}{stands a classic red telephone booth}\strut} & \parbox[t]{\zqe}{\centering\scriptsize \textcolor{zqct}{stands a large pink flamingo statue}\strut} \\[1pt]
 & \textcolor{zqcv}{\rule{\zqe}{1.5pt}} & \textcolor{zqcr}{\rule{\zqe}{1.5pt}} & \textcolor{zqcs}{\rule{\zqe}{1.5pt}} & \textcolor{zqct}{\rule{\zqe}{1.5pt}} \\[2pt]
\rotatebox{90}{\makebox[0.5625\zqe][c]{\scriptsize \method (ours)}} & \includegraphics[width=\zqe]{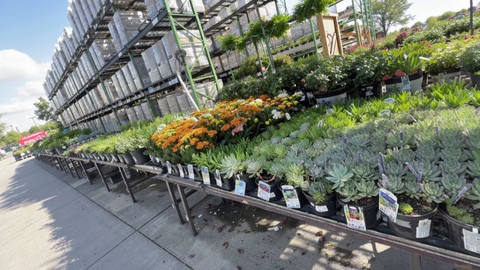} & \includegraphics[width=\zqe]{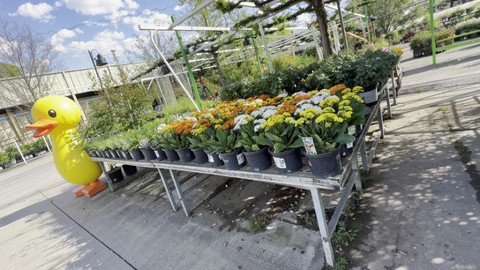} & \includegraphics[width=\zqe]{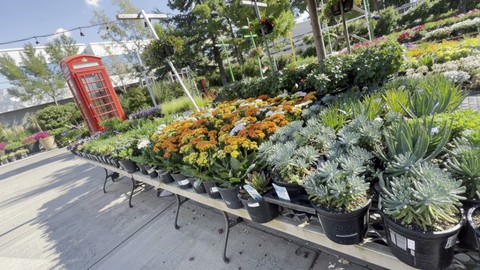} & \includegraphics[width=\zqe]{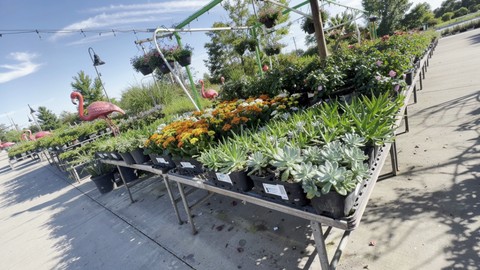} \\[1pt]
\rotatebox{90}{\makebox[0.5625\zqe][c]{\scriptsize GEN3C}} & \includegraphics[width=\zqe]{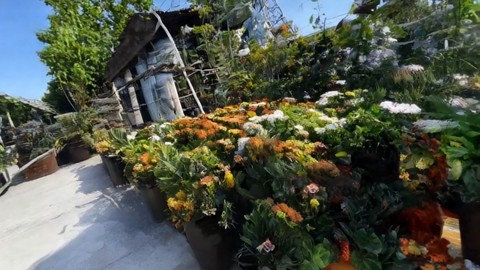} & \includegraphics[width=\zqe]{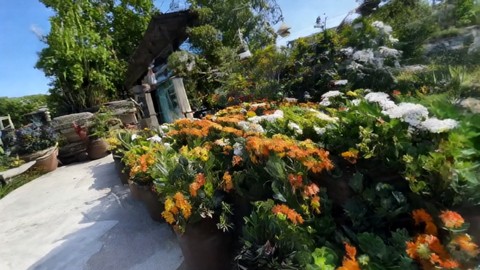} & \includegraphics[width=\zqe]{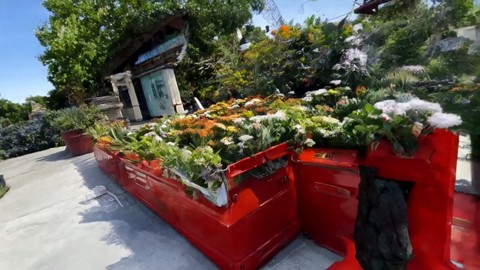} & \includegraphics[width=\zqe]{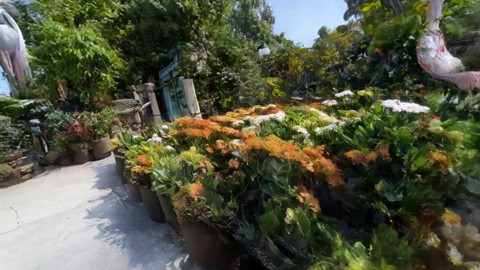} \\[1pt]
\rotatebox{90}{\makebox[0.5625\zqe][c]{\scriptsize FrameCrafter}} & \includegraphics[width=\zqe]{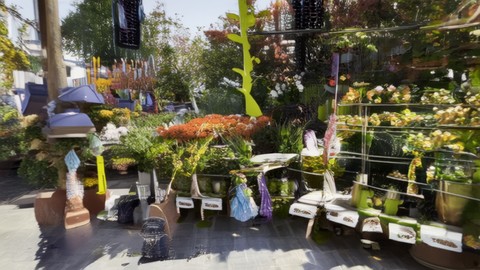} & \includegraphics[width=\zqe]{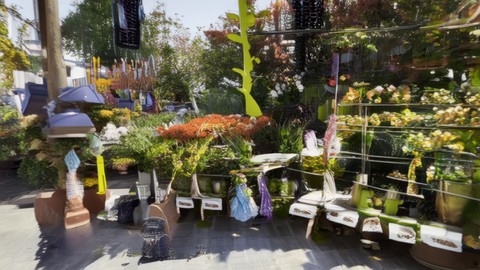} & \includegraphics[width=\zqe]{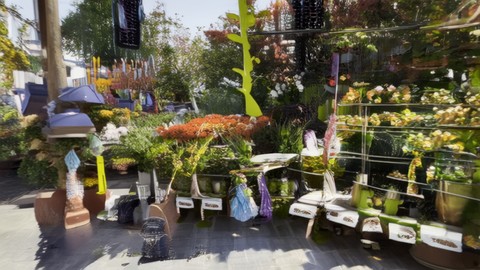} & \includegraphics[width=\zqe]{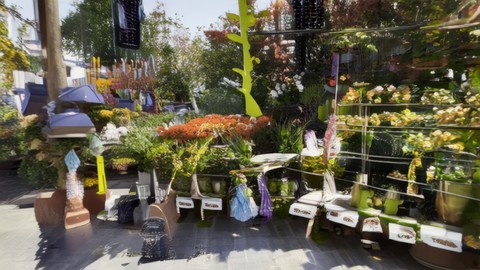} \\[1pt]
\rotatebox{90}{\makebox[0.5625\zqe][c]{\scriptsize RoGe}} & \includegraphics[width=\zqe]{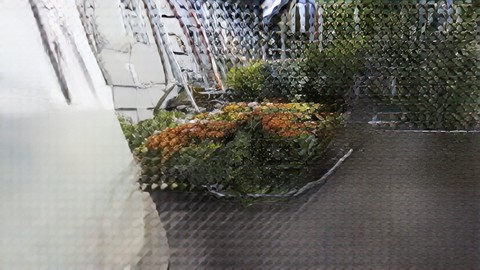} & \includegraphics[width=\zqe]{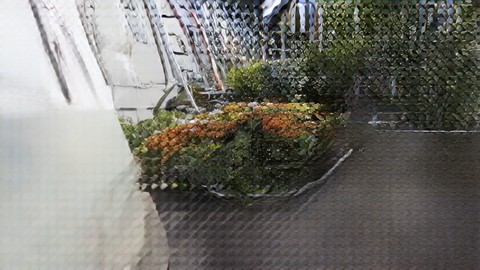} & \includegraphics[width=\zqe]{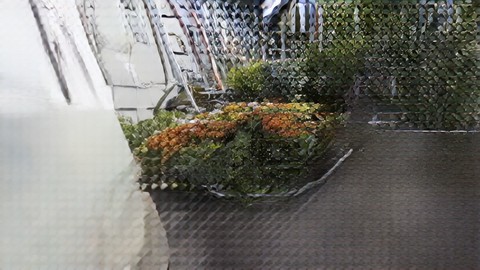} & \includegraphics[width=\zqe]{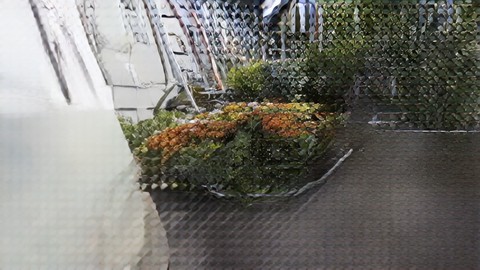} \\[1pt]
\end{tabular}
\caption{\textbf{Prompt adherence in unseen regions (garden market).} Layout as in \cref{zqrdg}; frames are 97\% unseen. \method places each object along the walkway, GEN3C repaints the table instead (red for the telephone booth), and FrameCrafter and RoGe ignore the caption.}
\label{zqrdf}
\end{figure*}

We view reconstruction and generation as the two ends of one spectrum, with reconstruction as grounded generation.
Whether a target view reconstructs the scene or generates novel content depends on how much of it the input views observe, which we measure as its covisibility with the inputs (\cref{zqrdm}).
Pixels that the inputs observe are constrained by their geometry and appearance, and pixels that no input observes must be generated.
A target view is a reconstruction when the inputs see all of its pixels and a generation when they see none; most targets fall between.

We evaluate how \method traverses this spectrum within a single generation, on trajectories whose target views have variable input covisibility.
We measure how covisibility affects generation quality and, since the inputs do not constrain the unseen content, how much the outputs vary and how well text prompts steer them.

\zqbx{Evaluation set.}
We curate 50 scenes from DL3DV-140~\cite{zqrhg}, Mip-NeRF~360~\cite{zqro}, and Tanks and Temples~\cite{zqrgf}.
Each scene has four input views and a 36-frame camera trajectory that starts in a highly covisible part of the scene and moves to a part with zero covisibility.
We compute the covisibility of every frame with the inputs on a point cloud from the VGGT-$\Omega$~\cite{zqrpx} depth of the captured frames.
We report results against the unseen share of the frame, $1 - $ covisibility, where 0 means completely seen by the inputs and 1 means completely unseen.
Each scene has four captions that share a first part, which describes what the input views show, and differ in a second part, which describes the unseen region.
One variant describes the real scene, and the other three name a counterfactual object that is large, vividly colored, and standing on the ground, so that its presence is easy to judge (for example, a purple bounce house beside a swimming pool).
Gemini~3.5 Flash writes all four from the input views and the captured frames.
Every model and seed receives the same captions, without prompt enhancement.

\zqbx{Baselines.} 
We compare \method with models that take several posed input views, a camera trajectory, and a text prompt: GEN3C~\cite{zqrjc}, FrameCrafter~\cite{zqrqh}, and RoGe~\cite{zqrgl}.
We also run SEVA~\cite{zqrrv} and GenRec~\cite{zqrba}, which take several views but no text, as references for how much a model varies without text control.
Every model generates all 200 scene-caption pairs with four seeds.

\zqbx{Metrics.}
We evaluate visual diversity, visual quality, and prompt adherence.
We measure diversity as the mean pairwise LPIPS~\cite{zqrri} distance between frames generated for the same target camera: \emph{caption diversity} compares the four captions of a scene at a fixed seed, and \emph{seed diversity} compares the four seeds at a fixed caption.
A model that ignores the prompt has no caption diversity, however much its samples vary with the seed.
We measure \emph{visual quality} with Q-SiT~\cite{zqrrk}, a no-reference image quality score from 0 to 1, and report diversity and quality per frame, in 5\% bins of the unseen share, as the mean and 95\% confidence interval over scenes.
We measure \emph{prompt adherence} by treating the 36 frames as one clip and scoring it against each of the four captions of its scene with two judges.
Gemini~3.6 Flash answers whether the clip shows the caption (yes or no), and VQAScore~\cite{zqrhb} with Qwen2.5-VL-7B~\cite{zqrm} gives the probability of the answer ``Yes'' to the same question.
For VQAScore, we count how often the clip's own caption scores highest among the three counterfactual captions and among all four.
Counterfactual captions are the stronger test, since a model can show the real scene without reading the caption.

\zqbx{Visual quality.}
\method keeps a Q-SiT score of about .95 at every unseen share, but the quality of every baseline falls as the target leaves the inputs (\cref{zqreg}, right).
GEN3C, the one baseline that follows the caption, drops to about half the quality of \method in fully unseen frames.
\Cref{zqrdq,zqrdr} show this: \method keeps each scene's seen part and continues it plausibly; the baselines blur the unseen region, repeat structure, or replace it with an unrelated scene.

\zqbx{Seed diversity.}
Seed diversity grows with the unseen share for every model (\cref{zqreg}, middle), as expected where the inputs do not constrain the content.
The models differ less in how much their samples vary than in what they vary into (\cref{zqrea}).
\method produces different but plausible completions of the unseen part and agrees with the inputs where the trajectory returns to them.
FrameCrafter has the highest seed diversity, but its samples turn into scenes that are inconsistent with the inputs, and the variation of SEVA and GenRec is mostly blur and repeated texture.

\zqbx{Prompt adherence.}
Only \method and GEN3C follow the caption (\cref{zqreg}, left; \cref{zqroe}; \cref{zqrdg,zqrdf}).
Their caption diversity is close to zero where the target is seen and grows with the unseen share, so the caption changes what the inputs do not constrain and leaves what they do.
FrameCrafter and RoGe do not respond to the caption, even though both receive it: at a fixed seed their frames are nearly identical for all four captions, their caption diversity matches that of SEVA and GenRec, and both judges score them at chance.
Gemini finds the real content in about half of their clips but the counterfactual object in about 5\% or fewer, which suggests that they continue the scene from the inputs and the video prior alone.
One explanation is that fine-tuning a video backbone for view synthesis with fixed or empty prompts leaves the text pathway with little effect on the output; RoGe's released configuration, for instance, samples with an empty prompt and no text guidance.
GEN3C follows counterfactual captions less often than real ones (\cref{zqroe}), but \method follows both equally often.

\begin{table}[t]
\caption{\textbf{Prompt adherence.}
We report the share of clips that Gemini judges to show their own caption, for counterfactual (Alt.) and real captions, and the share whose own caption has the top VQAScore among the three counterfactual captions (Alt.) or all four (All).
Only \method and GEN3C follow the caption.}
\label{zqroe}
\centering
\footnotesize
\setlength{\tabcolsep}{5pt}
\begin{tabular}{l||cc|cc}
\toprule
 & \multicolumn{2}{c|}{Gemini yes $\uparrow$} & \multicolumn{2}{c}{VQAScore top-1 $\uparrow$} \\
Method & Alt. & Real & Alt. & All \\ \hline
GEN3C~\cite{zqrjc} & \zqcn.595 & \zqcn.680 & \zqcn.812 & \zqcn.660 \\
FrameCrafter~\cite{zqrqh} & \zqco.0533 & .465 & \zqco.337 & \zqco.253 \\
RoGe~\cite{zqrgl} & .0333 & \zqco.515 & .330 & .250 \\
Chance & -- & -- & .333 & .250 \\
\hline
\method (ours) & \zqcm.777 & \zqcm.770 & \zqcm.902 & \zqcm.754 \\
\bottomrule
\end{tabular}
\end{table}

\clearpage
\clearpage

\section{Space-time control}
\label{zqrlv}

We evaluate \method's space-time control (\cref{zqrnp}) in three settings across four dynamic-scene benchmarks (\cref{zqroo}).
Cam$\times$Time tests \textbf{time control} by retiming a video along its original camera path.
AnyViewBench and NVDynScene's \emph{Fixed time} subset test \textbf{camera control} by changing the viewpoint while keeping the target instant.
DyCheck and NVDynScene's \emph{Both vary} subset test \textbf{joint camera and time control}.

\subsection{Benchmark}
\begin{table*}[!b]
\caption{\textbf{Dynamic-scene benchmarks.} Covisibility: the fraction of a target frame's pixels with confident depth that at least one input frame sees, averaged over target frames. The AnyViewBench row uses its zero-shot split. Image sizes are height by width.}
\label{zqroo}
\centering\small
\begin{tabular*}{\linewidth}{@{\extracolsep{\fill}}lllrll@{}}
\toprule
Benchmark & Target control & Source views & Samples & Covisibility & Scoring size \\
\midrule
Cam$\times$Time & Time & Moving camera, half frame rate & 128 & 92.8\% & $480\times832$ \\
NVDynScene & Camera or joint & Three posed images & 128 & 90.7\% & $720\times1280$ \\
DyCheck & Joint & Handheld camera, half frame rate & 82 & 69.9\% & $480\times360$ \\
AnyViewBench & Camera & Synchronized source video & 256 & 28.2\% & 576 px long side \\
\bottomrule
\end{tabular*}
\end{table*}

\begin{figure}[t]
\centering
\input{t034.tex}%
\begin{prebuilt}{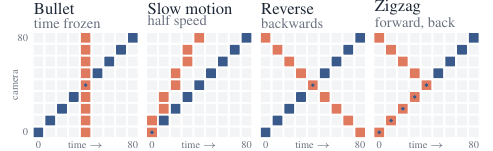}\end{prebuilt}
\caption{
\textbf{Cam$\times$Time setup.} Inputs: indigo; targets: coral. Scene time is frozen (Bullet), played at half speed (Slow motion), reversed (Reverse), or played forward then backward (Zigzag).
}
\label{zqrec}
\end{figure}

\zqbx{Cam$\times$Time.}\phantomsection\label{zqrlx}
Cam$\times$Time comes from SpaceTimePilot~\cite{zqrfj}: its released evaluation set has 32 synthetic scenes of animated human characters, each filmed along one moving-camera path of 81 frames.
Each target follows the input camera path with the frames retimed in one of four modes (\cref{zqrec}): Bullet freezes time at the middle frame, Slow motion plays the first half at half speed, Reverse plays the video backwards, and Zigzag plays to the middle frame and back to the start.
We omit SpaceTimePilot's forward mode, whose target is the input video itself.
We sample every second frame of the 81-frame video (41 frames, or 40 on five scenes) and give each frame its camera and time at 30 frames per second.
As in SpaceTimePilot's preprocessing, we scale the 1080$\times$1080 input and target renders to cover 480$\times$832 and center-crop them, and we score outputs at that size following SpaceTimePilot's evaluation script.

\begin{figure}[t]
\centering
\input{t034.tex}%
\begin{prebuilt}{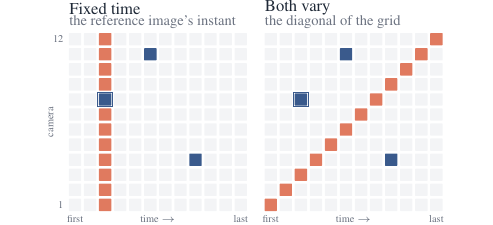}\end{prebuilt}
\caption{
\textbf{NVDynScene setup.} Inputs: indigo; targets: coral. Three posed inputs span distinct cameras and times, with the reference outlined. Fixed time scores the other 11 cameras at the reference instant; Both vary scores the grid diagonal.
}
\label{zqree}
\end{figure}

\zqbx{NVDynScene.}\phantomsection\label{zqrlz}
NVDynScene is the NVIDIA Dynamic Scene dataset~\cite{zqrqy}: eight scenes filmed by 12 synchronized cameras at 12 instants.
Following CAT4D~\cite{zqrqf}, each sample takes three cells of the camera-by-instant grid as input, with distinct cameras and distinct instants, and one input is the reference (\cref{zqree}).
Fixed time scores the other 11 cameras at the reference instant; Both vary scores the diagonal, where camera and time change together, excluding the inputs on it.
Eight scenes, eight random input sets, and two target sets give 128 samples.
The release states no frame rate, so we place the 12 instants 0.1\,s apart and pass the three images as a short video with their instants' times.
We resize the 540$\times$960 input and target frames to 720$\times$1280 and score outputs at that size; scoring at the native 540$\times$960 instead costs every method 0.1 to 0.5\,dB and leaves the first eight ranks unchanged.
We give GCD, ReCamMaster, InfCam, CameraAnything, and ReDirector the nearest input image for each target.
In a check on six samples, giving these methods all three images as one video lowers PSNR by 0.16 to 1.13\,dB.
Vista4D selects the nearest source instant per target; AnyView and Holo4D retime the source and repeat the reference image for Fixed time.
CAT4D does not state its resolution, crop, or LPIPS network and does not release its input sets, so its numbers are not directly comparable to ours.

\begin{figure}[t]
\centering
\input{t034.tex}%
\begin{prebuilt}{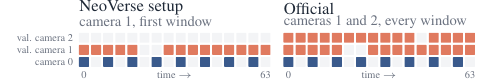}\end{prebuilt}
\caption{
\textbf{DyCheck setup.} Inputs: indigo; targets: coral. Inputs sample every second frame of a 64-frame window from handheld camera 0. Targets span the same window across static validation cameras, including intermediate times. Gaps denote frames excluded by DyCheck.
}
\label{zqred}
\end{figure}

\zqbx{DyCheck.}\phantomsection\label{zqrly}
DyCheck~\cite{zqreo} records seven scenes with a handheld camera~0 and two synchronized static validation cameras (1 and 2); \emph{wheel} has only camera~1.
We cut the handheld video into 64-frame windows and input camera 0 at every second frame (\cref{zqred}). 
The targets are the frames of a validation camera in the window, including the instants between inputs.
The NeoVerse setup~\cite{zqrqt} scores camera 1 in the first window of five scenes (64 frames each, 22 for \emph{apple}).
NeoVerse does not state whether it masks, so we report results scored on both the full frame and the covisible pixels.
The official setup scores DyCheck's whole test set, 3,928 frames in 82 samples of one window and one validation camera.
Copying the nearest input scores 10.5\,dB inside the official masks.
Shape of Motion excludes \emph{space-out} and \emph{wheel} because of camera and LiDAR errors, and we also report the average over its remaining five scenes.
Inputs and targets are 480$\times$360 (height$\times$width) frames.
We score outputs at that size with DyCheck's masked metrics as Shape of Motion implements them (unmasked for the full-frame columns) and average the frames of each scene, then the scenes.

\begin{figure}[t]
\centering
\input{t034.tex}%
\begin{prebuilt}{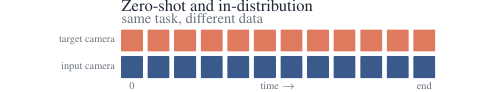}\end{prebuilt}
\caption{
\textbf{AnyViewBench setup.} Inputs: indigo; targets: coral. Inputs span all frames of one camera, and targets are synchronized frames from a second camera.
}
\label{zqreb}
\end{figure}

\zqbx{AnyViewBench.}\phantomsection\label{zqrlw}
AnyViewBench~\cite{zqrpg} pairs two synchronized cameras: the input is every frame of one, and the targets are the other's frames at the same instants (\cref{zqreb}).
We use the episodes whose frames are released.
The zero-shot split, whose datasets AnyView does not train on, gives 256 of its 320 episodes: 64 each from Argoverse, AssemblyHands, DDAD, and two held-out DROID labs combined.
The in-distribution split gives 316 of its 444 test episodes, from DROID, Kubric-4D, Kubric-5D, LBM, Lyft, and ParallelDomain-4D, all in AnyView's training mixture.
GCD also trains on Kubric-4D and ParallelDomain-4D, and GEN3C on Kubric-4D.
We rank methods on the zero-shot split and use the in-distribution split as a check against AnyView's paper.
We resize frames once from their native size to AnyView's grid, 576 pixels on the long side, and score outputs there against ground truth resized the same way, as AnyView's released evaluation does.
On one in-distribution episode, TrajectoryCrafter's depth estimate cannot be aligned to the shared depth, so TrajectoryCrafter warps with the shared depth instead.

\subsection{Protocol}
\label{zqrma}
\zqbx{Inputs.}
When the source camera moves, we register depth from $\pi^3$X~\cite{zqrpt} to the cameras; otherwise we use depth from MoGe-2~\cite{zqrps}.
\method samples scale anchors from this shared depth (\cref{zqrkm}).
A shared caption describes up to four evenly spaced source frames. TrajectoryCrafter uses a short caption with its prompt suffix, and EX-4D its fixed prompt.

\zqbx{Scoring.}
We report PSNR, SSIM, LPIPS (VGG and AlexNet), DreamSim~\cite{zqrem}, and MIND against the target images.
DreamSim is a perceptual distance tuned to human similarity judgments.
In the result tables, we order rows within each baseline family by the main comparison metric, with the best method last: LPIPS (VGG) for Cam$\times$Time and NVDynScene, and MIND for DyCheck and zero-shot AnyViewBench.
The gray row scores a copy of the nearest input in time (nearest in camera, then time, on NVDynScene).
A $^\dagger$ marks published values excluded from the ranking.

\subsection{Baselines}
We group released methods by how they produce target pixels (\cref{zqrnp}).
\emph{4D recon.} methods render the targets from a 4D scene that they predict (MoVieS~\cite{zqrhe}, 4DGT~\cite{zqrqo}) or fit to each input video (MoSca~\cite{zqrgo}, Shape of Motion~\cite{zqrpp}, World from Motion~\cite{zqrsb}).
\emph{Warp} methods guide video generation with target-view renderings or projected tracks (NeoVerse~\cite{zqrqt}, TrajAttn~\cite{zqrqk}, GEN3C~\cite{zqrjc}, TrajectoryCrafter~\cite{zqrrd}, EX-4D~\cite{zqrfg}, SierpinskiCam~\cite{zqrqc}, Vista4D~\cite{zqrhf}, Holo4D~\cite{zqrgk}, CogNVS~\cite{zqrbo}).
\emph{Direct} methods generate the targets from the inputs and their cameras without reconstructing scene geometry (SpaceTimePilot~\cite{zqrfj}, BulletTime~\cite{zqrpq}, AnyView~\cite{zqrpg}, GCD~\cite{zqrpf}, ReCamMaster~\cite{zqrn}, InfCam~\cite{zqrgc}, CameraAnything~\cite{zqrgx}, ReDirector~\cite{zqrip}).
We retain released sampling settings and adapt source lengths and windows to each model.
MoVieS uses up to 13 evenly spaced inputs, and 4DGT trims or repeats frames to its supported lengths.
SpaceTimePilot, BulletTime, NeoVerse, MoVieS, and 4DGT accept target times, which MoVieS and 4DGT clamp to the inputs' time span; on AnyViewBench, inputs and targets are already synchronized.
In the result tables (\cref{zqrop,zqrou,zqrot,zqron}), an asterisk marks methods that fit or fine-tune on each input video: CogNVS fine-tunes its inpainter, Shape of Motion fits for at least 5,000 steps, and MoSca and World from Motion refine the supplied source poses during scene fitting.
We omit MoSca's separate test-camera optimization and report World from Motion only on DyCheck, where it refines the fit using generated views.

\zqbx{Geometry and image size.}
We pass the shared depth directly to Vista4D, SierpinskiCam, GEN3C, CogNVS, and the per-scene reconstructors.
TrajAttn, TrajectoryCrafter, and EX-4D use the shared depth directly on NVDynScene and elsewhere align their own depth to it, as Holo4D does throughout.
MoVieS and NeoVerse use the shared depth for scale, as does 4DGT on DyCheck, and NeoVerse also registers its predicted poses to the supplied cameras.
GCD uses depth to set its three-degree-of-freedom orbit radius, clipped on AnyViewBench, and runs in 14-frame windows on the video benchmarks.
InfCam estimates its focal length with UniDepth~\cite{zqris}, and SpaceTimePilot and ReCamMaster take no intrinsics.
AnyView uses its released per-dataset translation scales.
BulletTime maps time to $[0,80/30]$ seconds and scales the camera rig to at most five units.
We resize frames to each model's inference grid and return predictions to the scoring grid.
AnyView and MoVieS preserve aspect ratio at 576 and 518 pixels on the long side, and per-scene Gaussian methods render at input size.
TrajectoryCrafter pads and crops, except on portrait DyCheck frames, which it resizes.

\zqbx{Camera paths and fitting.}
For methods that require the generated camera path to start at the input view, we add a lead-in: we hold the source instant fixed while interpolating camera position and rotation to the first target, then discard the lead-in frames.
TrajAttn, GEN3C, and SierpinskiCam use this lead-in throughout, ReCamMaster and CameraAnything everywhere except Cam$\times$Time, and ReDirector on Cam$\times$Time and NVDynScene.
For fitting, MoSca and World from Motion use every fourth frame as a keyframe and reduce the stride on short clips to retain nine keyframes when possible.
MoSca uses its short-sequence profile on NVDynScene and relaxes track filters when a fit finds no dynamic tracks elsewhere.
On AnyViewBench, to fit in GPU memory, we disable MoSca's node densification on 45 episodes (44 in-distribution, 1 zero-shot) and cap Shape of Motion at 3M Gaussians on 27 episodes (25 in-distribution, 2 zero-shot).

\subsection{Checking the baselines}

\begin{table}[!t]
\caption{\textbf{Cam$\times$Time: checks and variants.} Bullet and Slow motion are the two modes that SpaceTimePilot's paper reports in its Table 2. We leave out that table's average, which covers all five modes, including the forward playback we omit. $^\dagger$ denotes the run reported in \cref{zqrop}.}
\label{zqror}
\centering
\scriptsize
\setlength{\tabcolsep}{3pt}
\adjustbox{max width=\linewidth}{
\begin{tabular}{@{}llcccc@{}}
\toprule
 & Run & \shortstack{Bullet\\PSNR$\uparrow$} & \shortstack{Slow\\PSNR$\uparrow$} & \shortstack{Avg.\\PSNR$\uparrow$} & \shortstack{Avg.\\LPIPS$\downarrow$} \\
\midrule
\multirow{2}{*}{SpaceTimePilot} & ours$^\dagger$ & 23.5 & 20.9 & 22.3 & .272 \\
 & paper & 22.0 & 20.5 & -- & -- \\
\midrule
\multirow{3}{*}{TrajectoryCrafter} & padded into its grid$^\dagger$ & 21.0 & 21.0 & 21.4 & .334 \\
 & resized to its grid & 21.0 & 21.1 & 21.4 & .333 \\
 & paper (SpaceTimePilot) & 14.9 & 14.1 & -- & -- \\
\midrule
\multirow{2}{*}{ReCamMaster} & ours$^\dagger$ & 15.4 & 18.0 & 16.4 & .475 \\
 & paper (SpaceTimePilot) & 14.6 & 14.5 & -- & -- \\
\midrule
\multirow{2}{*}{AnyView} & input retimed to the targets$^\dagger$ & 13.6 & 15.9 & 15.4 & .544 \\
 & one generation per target & 12.0 & 14.5 & 13.6 & .606 \\
\midrule
\multirow{2}{*}{BulletTime} & times mapped to its training range$^\dagger$ & 18.0 & 19.8 & 19.1 & .383 \\
 & times as given & 15.6 & 16.0 & 15.9 & .415 \\
\bottomrule
\end{tabular}
}
\end{table}
\zqbx{Cam$\times$Time.}
Only SpaceTimePilot's paper reports numbers on this benchmark, for SpaceTimePilot, TrajectoryCrafter, and ReCamMaster on Bullet and Slow motion (\cref{zqror}).
All three of our runs score above that paper's numbers, TrajectoryCrafter and ReCamMaster by 0.8 to 6.9\,dB.
Like ours, that paper's runs of these two reorder the input frames to the target times, but it does not state their depth or cameras.

\zqbx{NVDynScene.}
No released method reports numbers on this protocol.
CAT4D reports numbers for itself and for 4DiM~\cite{zqrpz}, neither of which is released.

\begin{table}[!tbp]
\caption{\textbf{DyCheck: checks and variants.}
N: NeoVerse's setup (camera 1, full frame);
O7: the official seven scenes and S5: Shape of Motion's five scenes, both on covisible pixels;
S5$'$: S5 at 960$\times$720 inside Shape of Motion's masks;
F5: S5 on the full frame;
H: Vista4D's 49-frame, 288$\times$512 split as released by Holo4D (full frame);
M: MoVieS's 13-frame clips and 518-pixel crops.
Paper: reported in the original or cited paper.
\emph{Its protocol}: all training frames with the method's own cameras and depth and, for MoSca, its test-camera optimization.
$^\dagger$ denotes the run in \cref{zqrot} that uses 32 input frames at the released cameras.}
\label{zqros}
\centering
\scriptsize
\setlength{\tabcolsep}{3pt}
\adjustbox{max width=\linewidth}{
\begin{tabular}{@{}llcc@{}}
\toprule
 & Run & Set & PSNR$\uparrow$ \\
\midrule
\multirow{2}{*}{NeoVerse} & ours$^\dagger$ & N & 13.8 \\
 & paper & N & 14.6 \\
\midrule
\multirow{4}{*}{World from Motion} & ours$^\dagger$ & N & 11.1 \\
 & + test-camera alignment & N & 12.6 \\
 & whole video + alignment & N & 18.1 \\
 & paper & N & 18.1 \\
\midrule
\multirow{4}{*}{Vista4D} & ours$^\dagger$ & N & 12.6 \\
 & Shape of Motion's cameras, depth & N & 13.6 \\
 & ours & H & 13.7 \\
 & paper & H & 14.1 \\
\midrule
\multirow{5}{*}{TrajectoryCrafter} & ours$^\dagger$ & N & 12.3 \\
 & Shape of Motion's cameras, depth & N & 13.0 \\
 & paper & N & 14.2 \\
 & ours & H & 13.3 \\
 & paper (Vista4D) & H & 13.1 \\
\midrule
\multirow{2}{*}{Holo4D} & ours & H & 13.8 \\
 & paper & H & 13.2 \\
\midrule
\multirow{5}{*}{GEN3C} & ours$^\dagger$ & F5 & 14.4 \\
 & paper (AnyView, 288$\times$384) & F5 & 10.1 \\
 & ours & H & 15.0 \\
 & paper (Vista4D) & H & 12.1 \\
 & paper (Holo4D) & H & 12.2 \\
\midrule
\multirow{3}{*}{EX-4D} & ours & H & 14.6 \\
 & paper (Vista4D) & H & 12.6 \\
 & paper (Holo4D) & H & 12.9 \\
\midrule
\multirow{4}{*}{MoSca} & ours$^\dagger$ & O7 & 13.7 \\
 & whole video & O7 & 16.2 \\
 & its protocol & O7 & 18.5 \\
 & paper & O7 & 19.3 \\
\midrule
\multirow{7}{*}{Shape of Motion} & ours$^\dagger$ & S5 & 13.7 \\
 & whole video & S5 & 16.2 \\
 & its protocol & S5 & 17.4 \\
 & its protocol and scorer & S5$'$ & 16.7 \\
 & paper & S5$'$ & 16.7 \\
 & ours$^\dagger$ & O7 & 13.8 \\
 & paper (MoSca) & O7 & 17.3 \\
\midrule
\multirow{2}{*}{CogNVS} & ours$^\dagger$ & S5 & 15.2 \\
 & paper, MegaSAM recon. & S5$'$ & 15.3 \\
\midrule
\multirow{2}{*}{AnyView} & ours$^\dagger$ & F5 & 13.6 \\
 & paper (AnyView, 288$\times$384) & F5 & 13.5 \\
\midrule
\multirow{2}{*}{GCD} & ours$^\dagger$ & F5 & 11.6 \\
 & paper (AnyView, 288$\times$384) & F5 & 11.4 \\
\midrule
\multirow{2}{*}{TrajAttn} & ours$^\dagger$ & F5 & 12.9 \\
 & paper (AnyView, 288$\times$384) & F5 & 10.3 \\
\midrule
\multirow{2}{*}{MoVieS} & ours$^\dagger$ & O7 & 12.3 \\
 & paper & M & 18.5 \\
\bottomrule
\end{tabular}
}
\end{table}

\zqbx{DyCheck.}
\Cref{zqros} compares each rerun with the numbers in other papers.
Run under the setup of each paper we compare with, World from Motion, Shape of Motion, CogNVS, AnyView, GCD, Vista4D, and TrajectoryCrafter come within 0.5\,dB of a PSNR value reported on the same scenes, and MoSca, NeoVerse, and Holo4D within 1\,dB.
The larger gaps between our main runs ($^\dagger$) and the papers come from inputs or scoring.
In their papers, World from Motion, Shape of Motion, and MoSca fit the whole training video rather than 32 frames, Shape of Motion also scores at another resolution inside its own masks, and MoVieS scores on its own clips.
TrajectoryCrafter's paper also uses Shape of Motion's refined cameras and depth.
CogNVS's paper scores at another resolution inside its own masks as well, yet stays within 0.5\,dB of our run.
Conversely, for GEN3C, EX-4D, and TrajAttn, other papers report lower PSNR than we obtain.
BTimer~\cite{zqrgy} renders each target instant from 12 context frames sampled uniformly across the full video (its Table~1(a)), while we use 32 input frames from a single 64-frame window.
CAT4D~\cite{zqrqf} optimizes on each scene's whole video at test time and does not state the source of its poses.
We report its half-resolution Table~4 numbers, which match our 480$\times$360 scoring size.

\begin{table}[!tbp]
\caption{\textbf{AnyViewBench: checks and variants.}
Paper rows average AnyView's published per-group scores (arXiv v2, Table 3; ReCamMaster: Table 8, zero-shot only) over the groups with released frames.
LPIPS uses VGG features.
ZS: zero-shot; ID: in-distribution.
$^\dagger$ denotes the run in \cref{zqron}.}
\label{zqroq}
\centering
\scriptsize
\setlength{\tabcolsep}{3pt}
\adjustbox{max width=\linewidth}{
\begin{tabular}{@{}llcccc@{}}
\toprule
 & Run & \shortstack{ZS\\PSNR}$\uparrow$ & \shortstack{ZS\\LPIPS}$\downarrow$ & \shortstack{ID\\PSNR}$\uparrow$ & \shortstack{ID\\LPIPS}$\downarrow$ \\
\midrule
\multirow{2}{*}{AnyView} & ours$^\dagger$ & 11.2 & .642 & 17.8 & .443 \\
 & paper (AnyView) & 11.2 & .632 & 17.9 & .439 \\
\midrule
\multirow{2}{*}{GCD} & ours$^\dagger$ & 10.4 & .701 & 14.1 & .618 \\
 & paper (AnyView) & 10.7 & .698 & 14.3 & .615 \\
\midrule
\multirow{2}{*}{TrajAttn} & ours$^\dagger$ & 10.2 & .656 & 12.9 & .602 \\
 & paper (AnyView) & 10.1 & .675 & 12.6 & .625 \\
\midrule
\multirow{2}{*}{GEN3C} & ours$^\dagger$ & 10.7 & .635 & 13.0 & .596 \\
 & paper (AnyView) & 10.1 & .671 & 12.5 & .616 \\
\midrule
\multirow{3}{*}{TrajectoryCrafter} & ours$^\dagger$ & 10.5 & .647 & 11.8 & .632 \\
 & stretched into its grid & 10.4 & .653 & 11.8 & .634 \\
 & paper (AnyView) & 11.1 & .624 & 13.1 & .597 \\
\midrule
\multirow{2}{*}{CogNVS} & ours$^\dagger$ & 11.3 & .629 & 13.5 & .594 \\
 & paper (AnyView) & 10.5 & .629 & 12.4 & .603 \\
\midrule
\multirow{3}{*}{ReCamMaster} & start-aligned path$^\dagger$ & 10.2 & .706 & 12.6 & .674 \\
 & target path only & 8.66 & .722 & 10.4 & .689 \\
 & paper (AnyView) & 10.6 & .719 & -- & -- \\
\midrule
\multirow{2}{*}{BulletTime} & times mapped to its training range$^\dagger$ & 10.3 & .688 & 12.7 & .645 \\
 & times as given & 9.30 & .700 & 11.1 & .666 \\
\bottomrule
\end{tabular}
}
\end{table}

\zqbx{AnyViewBench.}
Our runs of AnyView, TrajAttn, GCD, and ReCamMaster come within 0.4\,dB of the numbers AnyView's paper reports, and GEN3C within 0.7\,dB (\cref{zqroq}).
The two larger gaps match differences in how that paper ran the methods: it replaces TrajectoryCrafter's DepthCrafter warping with reprojections from metric DepthAnythingV2 depth, and it runs CogNVS without its test-time fine-tuning, which our run includes.

\makeatletter
\newskip\zqci
\zqci=\@dblfpsep
\@dblfpsep=10pt plus 1pt minus 2pt
\makeatother
\subsection{Results}

\begin{table*}[!tbp]
\caption{\textbf{Results on Cam$\times$Time.} Each target of Cam$\times$Time~\cite{zqrfj} (32 scenes, 128 samples) follows the input camera path with its frames retimed in one of four modes. Average is the mean over the four modes.}
\label{zqrop}
\centering
\scriptsize
\adjustbox{max width=\linewidth}{
\setlength{\tabcolsep}{2.5pt}
\begin{tabular}{@{}cl||cccc|cccc|cccc|cccc|cccc|cc}
\toprule
 & & \multicolumn{4}{c|}{Bullet} & \multicolumn{4}{c|}{Reverse} & \multicolumn{4}{c|}{Slow motion} & \multicolumn{4}{c|}{Zigzag} & \multicolumn{4}{c|}{Average} & \multicolumn{2}{c}{Distribution} \\
& Method & PSNR$\uparrow$ & SSIM$\uparrow$ & \shortstack{LPIPS\\VGG$\downarrow$} & \shortstack{LPIPS\\Alex$\downarrow$} & PSNR$\uparrow$ & SSIM$\uparrow$ & \shortstack{LPIPS\\VGG$\downarrow$} & \shortstack{LPIPS\\Alex$\downarrow$} & PSNR$\uparrow$ & SSIM$\uparrow$ & \shortstack{LPIPS\\VGG$\downarrow$} & \shortstack{LPIPS\\Alex$\downarrow$} & PSNR$\uparrow$ & SSIM$\uparrow$ & \shortstack{LPIPS\\VGG$\downarrow$} & \shortstack{LPIPS\\Alex$\downarrow$} & PSNR$\uparrow$ & SSIM$\uparrow$ & \shortstack{LPIPS\\VGG$\downarrow$} & \shortstack{LPIPS\\Alex$\downarrow$} & DreamSim$\downarrow$ & MIND$\downarrow$ \\
\hline
& \textcolor{gray}{Copy nearest input} & \textcolor{gray}{17.8} & \textcolor{gray}{.629} & \textcolor{gray}{.412} & \textcolor{gray}{.332} & \textcolor{gray}{16.0} & \textcolor{gray}{.591} & \textcolor{gray}{.482} & \textcolor{gray}{.430} & \textcolor{gray}{18.0} & \textcolor{gray}{.634} & \textcolor{gray}{.408} & \textcolor{gray}{.328} & \textcolor{gray}{25.1} & \textcolor{gray}{.746} & \textcolor{gray}{.300} & \textcolor{gray}{.229} & \textcolor{gray}{19.2} & \textcolor{gray}{.650} & \textcolor{gray}{.400} & \textcolor{gray}{.330} & \textcolor{gray}{.0945} & \textcolor{gray}{12.6} \\
\hline
\multirow{4}{*}{\rotatebox[origin=c]{90}{\shortstack{\textit{4D}\\\textit{recon.}}}} & 4DGT~\cite{zqrqo} & 17.2 & .662 & .535 & .535 & 16.3 & .650 & .554 & .561 & 17.3 & .666 & .533 & .531 & 17.5 & .670 & .529 & .528 & 17.1 & .662 & .538 & .539 & .426 & 145 \\
 & MoSca~\cite{zqrgo}$^{\ast}$ & 23.1 & .772 & .300 & .197 & 22.0 & .760 & .317 & .216 & 22.3 & .764 & .309 & .207 & 22.8 & .767 & .305 & .204 & 22.5 & .766 & .308 & .206 & .125 & 34.4 \\
 & Shape of Motion~\cite{zqrpp}$^{\ast}$ & \zqcn25.6 & \zqcn.864 & .263 & .171 & \zqcn23.5 & \zqcn.831 & .295 & .217 & \zqcn25.1 & \zqcn.861 & \zqco.264 & .174 & \zqcn26.8 & \zqcn.875 & .253 & .163 & \zqcn25.3 & \zqcn.858 & \zqco.269 & .181 & .120 & 41.2 \\
 & MoVieS~\cite{zqrhe} & \zqco23.7 & \zqco.824 & \zqco.255 & \zqco.169 & \zqco22.9 & \zqco.815 & \zqcn.267 & \zqco.182 & \zqco23.7 & \zqco.824 & \zqcn.253 & \zqcn.165 & 24.1 & .829 & .249 & .162 & \zqco23.6 & \zqco.823 & \zqcn.256 & \zqcn.170 & .0831 & 21.2 \\
\hline
\multirow{9}{*}{\rotatebox[origin=c]{90}{\shortstack{\textit{Warp}}}} & NeoVerse~\cite{zqrqt} & 19.0 & .616 & .453 & .393 & 18.6 & .666 & .389 & .289 & 19.7 & .679 & .347 & .234 & 20.8 & .698 & .334 & .223 & 19.5 & .665 & .381 & .285 & .0977 & 22.5 \\
 & TrajAttn~\cite{zqrqk} & 20.7 & .729 & .334 & .239 & 18.1 & .675 & .408 & .331 & 20.6 & .733 & .332 & .241 & 23.6 & .787 & .288 & .202 & 20.7 & .731 & .341 & .253 & .109 & 11.7 \\
 & EX-4D~\cite{zqrfg} & 21.0 & .740 & .326 & .229 & 18.7 & .697 & .382 & .297 & 20.5 & .734 & .333 & .239 & 22.2 & .782 & .295 & .210 & 20.6 & .738 & .334 & .244 & .102 & 13.1 \\
 & TrajectoryCrafter~\cite{zqrrd} & 21.0 & .729 & .335 & .230 & 19.1 & .688 & .383 & .294 & 21.0 & .731 & .332 & .228 & 24.3 & .796 & .285 & .185 & 21.4 & .736 & .334 & .234 & .100 & 13.4 \\
 & SierpinskiCam~\cite{zqrqc} & 22.0 & .752 & .286 & .178 & 20.0 & .706 & .350 & .246 & 21.9 & .748 & .294 & .184 & 23.7 & .781 & .263 & .153 & 21.9 & .747 & .298 & .190 & .0833 & 12.5 \\
 & Holo4D~\cite{zqrgk} & 21.1 & .726 & .310 & .199 & 20.3 & .711 & .330 & .226 & 22.2 & .745 & .288 & .178 & 25.3 & .805 & \zqco.240 & \zqcn.133 & 22.2 & .747 & .292 & .184 & \zqcn.0662 & 8.75 \\
 & GEN3C~\cite{zqrjc} & 22.2 & .775 & .285 & .186 & 20.6 & .743 & .327 & .229 & 22.3 & .776 & .290 & .192 & 24.0 & .808 & .266 & .170 & 22.3 & .775 & .292 & .194 & .0750 & 10.4 \\
 & Vista4D~\cite{zqrhf} & 20.6 & .709 & .323 & .207 & 21.0 & .716 & .305 & .192 & 22.1 & .734 & .284 & \zqco.172 & 24.5 & .772 & .250 & \zqco.140 & 22.1 & .733 & .290 & .178 & \zqco.0667 & \zqco8.35 \\
 & CogNVS~\cite{zqrbo}$^{\ast}$ & 22.5 & .784 & .287 & .195 & 21.1 & .752 & .322 & .239 & 23.1 & .791 & .271 & .179 & \zqco25.9 & \zqco.835 & \zqcn.235 & .150 & 23.1 & .790 & .279 & .191 & .0765 & 12.7 \\
\hline
\multirow{8}{*}{\rotatebox[origin=c]{90}{\shortstack{\textit{Direct}}}} & AnyView~\cite{zqrpg} & 13.6 & .519 & .598 & .605 & 13.4 & .508 & .594 & .596 & 15.9 & .571 & .513 & .472 & 18.5 & .614 & .470 & .436 & 15.4 & .553 & .544 & .527 & .387 & 89.5 \\
 & GCD~\cite{zqrpf} & 17.3 & .637 & .491 & .428 & 15.8 & .625 & .552 & .524 & 17.5 & .651 & .496 & .440 & 19.2 & .676 & .476 & .409 & 17.4 & .647 & .504 & .450 & .190 & 49.9 \\
 & ReCamMaster~\cite{zqrn} & 15.4 & .581 & .503 & .442 & 13.9 & .546 & .561 & .530 & 18.0 & .631 & .422 & .334 & 18.3 & .639 & .413 & .320 & 16.4 & .599 & .475 & .407 & .124 & 13.6 \\
 & CameraAnything~\cite{zqrgx} & 13.9 & .546 & .524 & .468 & 16.3 & .592 & .435 & .337 & 15.7 & .576 & .452 & .361 & 18.1 & .642 & .374 & .266 & 16.0 & .589 & .446 & .358 & .134 & 16.5 \\
 & InfCam~\cite{zqrgc} & 17.6 & .637 & .403 & .306 & 17.2 & .625 & .430 & .340 & 18.3 & .647 & .391 & .297 & 20.9 & .706 & .324 & .220 & 18.5 & .654 & .387 & .291 & .0877 & 11.8 \\
 & BulletTime~\cite{zqrpq} & 18.0 & .659 & .418 & .330 & 18.4 & .666 & .389 & .300 & 19.8 & .685 & .365 & .271 & 20.2 & .692 & .360 & .265 & 19.1 & .676 & .383 & .292 & .101 & 13.4 \\
 & ReDirector~\cite{zqrip} & 19.2 & .650 & .376 & .265 & 18.2 & .635 & .397 & .291 & 19.7 & .662 & .355 & .242 & 24.2 & .751 & .277 & .175 & 20.3 & .675 & .351 & .243 & .0718 & \zqcn8.02 \\
 & SpaceTimePilot~\cite{zqrfj} & 23.5 & .787 & \zqcn.241 & \zqcn.142 & 21.4 & .753 & \zqco.277 & \zqcn.177 & 20.9 & .737 & .296 & .206 & 23.3 & .762 & .272 & .179 & 22.3 & .760 & .272 & \zqco.176 & .0710 & 8.43 \\
 & \method (ours) & \zqcm26.0 & \zqcm.875 & \zqcm.195 & \zqcm.104 & \zqcm25.4 & \zqcm.869 & \zqcm.203 & \zqcm.112 & \zqcm26.6 & \zqcm.884 & \zqcm.186 & \zqcm.0954 & \zqcm28.2 & \zqcm.899 & \zqcm.174 & \zqcm.0862 & \zqcm26.5 & \zqcm.881 & \zqcm.189 & \zqcm.0993 & \zqcm.0399 & \zqcm6.58 \\
\bottomrule
\end{tabular}
}
\end{table*}

\begin{figure*}[p]
\centering
\zqcd{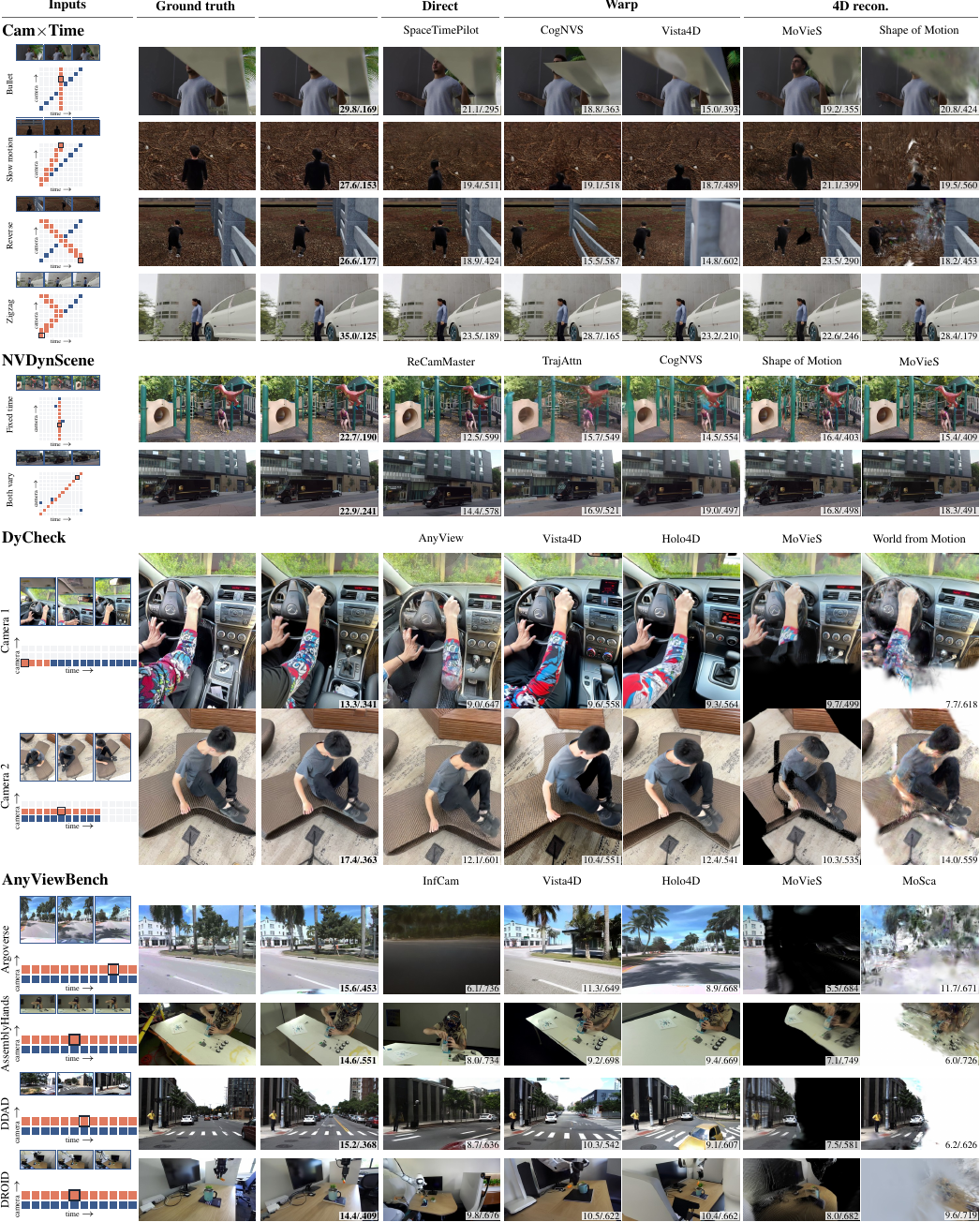}%
\adjustbox{width=\linewidth,height=.941\textheight,keepaspectratio}{\begin{tikzpicture}[x=1bp,y=1bp]
  \node[inner sep=0pt, anchor=south west] at (0,0) {\includegraphics{f179.pdf}};
  \node[inner sep=0pt, anchor=base, font=\fontsize{6.97bp}{8bp}\selectfont\bfseries] at (162.85,620.61) {\method~(ours)};
\end{tikzpicture}}
\caption{\textbf{Space-time control across four benchmarks.} Each row shows one outlined target. Indigo and coral mark inputs and targets in the camera--time grid. Insets give frame PSNR and LPIPS (VGG).}
\label{zqref}
\end{figure*}

\zqbx{Cam$\times$Time.}
\method has the lowest Average LPIPS (VGG), .189, against .256 for MoVieS and .269 for Shape of Motion, the two closest baselines (\cref{zqrop}).
On PSNR these two baselines swap places: \method reaches 26.5\,dB, compared with 25.3\,dB for Shape of Motion, 23.6\,dB for MoVieS, and 22.3\,dB for SpaceTimePilot, which introduced the benchmark.
\Cref{zqref} shows all four retiming modes.

\begin{table*}[!tbp]
\caption{\textbf{Results on NVDynScene.} We evaluate on NVDynScene~\cite{zqrqy} in our re-implementation of the protocol of CAT4D~\cite{zqrqf}, with three posed input images per sample. $^\dagger$Numbers reported by CAT4D~\cite{zqrqf}; not ranked.}
\label{zqrou}
\centering
\scriptsize
\adjustbox{max width=\linewidth}{
\setlength{\tabcolsep}{2.5pt}
\begin{tabular}{@{}cl||cccc|cccc|cc}
\toprule
 & & \multicolumn{4}{c|}{Fixed time} & \multicolumn{4}{c|}{Both vary} & \multicolumn{2}{c}{Distribution} \\
& Method & PSNR$\uparrow$ & SSIM$\uparrow$ & \shortstack{LPIPS\\VGG$\downarrow$} & \shortstack{LPIPS\\Alex$\downarrow$} & PSNR$\uparrow$ & SSIM$\uparrow$ & \shortstack{LPIPS\\VGG$\downarrow$} & \shortstack{LPIPS\\Alex$\downarrow$} & DreamSim$\downarrow$ & MIND$\downarrow$ \\
\hline
& \textcolor{gray}{Copy nearest input} & \textcolor{gray}{15.6} & \textcolor{gray}{.420} & \textcolor{gray}{.506} & \textcolor{gray}{.456} & \textcolor{gray}{16.0} & \textcolor{gray}{.441} & \textcolor{gray}{.489} & \textcolor{gray}{.440} & \textcolor{gray}{.0873} & \textcolor{gray}{14.0} \\
\hline
 & CAT4D$^{\dagger}$~\cite{zqrqf} & 21.7 & .588 & -- & -- & 19.7 & .533 & -- & -- & -- & -- \\
 & 4DiM$^{\dagger}$~\cite{zqrpz} & 18.8 & .428 & -- & -- & 17.3 & .378 & -- & -- & -- & -- \\
\hline
\multirow{4}{*}{\rotatebox[origin=c]{90}{\shortstack{\textit{4D}\\\textit{recon.}}}} & 4DGT~\cite{zqrqo} & 11.5 & .302 & .659 & .697 & 11.6 & .308 & .653 & .687 & .500 & 335 \\
 & MoSca~\cite{zqrgo}$^{\ast}$ & 16.1 & .409 & .453 & \zqco.343 & 15.9 & .406 & .456 & \zqco.348 & .203 & 80.1 \\
 & MoVieS~\cite{zqrhe} & 17.7 & \zqco.512 & \zqco.411 & .367 & 17.5 & \zqco.513 & \zqco.419 & .379 & .119 & 29.8 \\
 & Shape of Motion~\cite{zqrpp}$^{\ast}$ & 17.1 & \zqcn.531 & \zqcn.405 & \zqcn.310 & 16.9 & \zqcn.536 & \zqcn.408 & \zqcn.318 & .143 & 54.4 \\
\hline
\multirow{9}{*}{\rotatebox[origin=c]{90}{\shortstack{\textit{Warp}}}} & GEN3C~\cite{zqrjc} & 15.4 & .437 & .579 & .580 & 15.4 & .425 & .580 & .579 & .278 & 97.7 \\
 & SierpinskiCam~\cite{zqrqc} & 15.7 & .390 & .554 & .501 & 15.7 & .394 & .549 & .490 & .175 & 41.8 \\
 & Vista4D~\cite{zqrhf} & 15.3 & .370 & .548 & .487 & 15.1 & .367 & .553 & .491 & .123 & 25.7 \\
 & NeoVerse~\cite{zqrqt} & 15.4 & .373 & .552 & .492 & 15.5 & .385 & .542 & .478 & \zqcn.0957 & 27.4 \\
 & TrajectoryCrafter~\cite{zqrrd} & 17.7 & .487 & .531 & .527 & 17.5 & .486 & .536 & .534 & .207 & 81.7 \\
 & EX-4D~\cite{zqrfg} & 17.3 & .466 & .508 & .454 & 17.0 & .464 & .512 & .462 & .172 & 61.5 \\
 & Holo4D~\cite{zqrgk} & 16.8 & .423 & .512 & .437 & 16.9 & .432 & .503 & .425 & \zqco.103 & 29.7 \\
 & CogNVS~\cite{zqrbo}$^{\ast}$ & \zqco17.8 & .473 & .496 & .448 & \zqcn17.6 & .475 & .499 & .454 & .123 & 41.0 \\
 & TrajAttn~\cite{zqrqk} & \zqcn17.9 & .468 & .474 & .397 & \zqco17.5 & .473 & .480 & .411 & .147 & 30.6 \\
\hline
\multirow{8}{*}{\rotatebox[origin=c]{90}{\shortstack{\textit{Direct}}}} & AnyView~\cite{zqrpg} & 12.7 & .321 & .652 & .672 & 12.9 & .325 & .646 & .672 & .381 & 110 \\
 & BulletTime~\cite{zqrpq} & 13.6 & .359 & .666 & .675 & 14.3 & .371 & .611 & .598 & .297 & 75.8 \\
 & SpaceTimePilot~\cite{zqrfj} & 13.9 & .351 & .620 & .596 & 13.8 & .349 & .624 & .600 & .220 & 43.3 \\
 & GCD~\cite{zqrpf} & 15.4 & .417 & .617 & .663 & 15.4 & .418 & .614 & .659 & .180 & 67.0 \\
 & CameraAnything~\cite{zqrgx} & 13.4 & .347 & .616 & .578 & 13.5 & .348 & .613 & .576 & .229 & 37.6 \\
 & InfCam~\cite{zqrgc} & 14.9 & .375 & .557 & .498 & 15.0 & .380 & .550 & .489 & .128 & 18.8 \\
 & ReDirector~\cite{zqrip} & 15.3 & .394 & .544 & .487 & 15.4 & .399 & .538 & .481 & .129 & \zqco15.6 \\
 & ReCamMaster~\cite{zqrn} & 15.1 & .397 & .542 & .490 & 15.3 & .406 & .533 & .481 & .122 & \zqcn14.6 \\
 & \method (ours) & \zqcm22.4 & \zqcm.717 & \zqcm.230 & \zqcm.137 & \zqcm21.6 & \zqcm.709 & \zqcm.242 & \zqcm.153 & \zqcm.0487 & \zqcm9.06 \\
\bottomrule
\end{tabular}
}
\end{table*}

\zqbx{NVDynScene.}
Averaged over the two target sets, \method has an LPIPS (VGG) of .236, against .406 for Shape of Motion, the closest baseline on that metric (\cref{zqrou}).
\Cref{zqref} shows a fixed-time target and one where camera and time vary together.

\begin{table*}[!tbp]
\caption{\textbf{Results on DyCheck.} NeoVerse setup: camera 1 in the first window of five scenes; Official: every window and validation camera of the seven scenes; 5 scenes: the official set limited to Shape of Motion's five~\cite{zqrpp} scenes. Masked scores cover covisible pixels. $^\dagger$Published scores of methods without released code, not ranked: BTimer~\cite{zqrgy} conditions on 12 frames spread over the whole video and CAT4D~\cite{zqrqf} optimizes on all frames, while every ranked method sees one 64-frame window.}
\label{zqrot}
\centering
\scriptsize
\adjustbox{max width=\linewidth}{
\setlength{\tabcolsep}{2.5pt}
\begin{tabular}{@{}cl||cccc|cccc|cccc|cccc|cc}
\toprule
 & & \multicolumn{4}{c|}{NeoVerse setup} & \multicolumn{4}{c|}{NeoVerse setup, masked} & \multicolumn{4}{c|}{Official, masked} & \multicolumn{4}{c|}{5 scenes, masked} & \multicolumn{2}{c}{Distribution (official split)} \\
& Method & PSNR$\uparrow$ & SSIM$\uparrow$ & \shortstack{LPIPS\\VGG$\downarrow$} & \shortstack{LPIPS\\Alex$\downarrow$} & PSNR$\uparrow$ & SSIM$\uparrow$ & \shortstack{LPIPS\\VGG$\downarrow$} & \shortstack{LPIPS\\Alex$\downarrow$} & PSNR$\uparrow$ & SSIM$\uparrow$ & \shortstack{LPIPS\\VGG$\downarrow$} & \shortstack{LPIPS\\Alex$\downarrow$} & PSNR$\uparrow$ & SSIM$\uparrow$ & \shortstack{LPIPS\\VGG$\downarrow$} & \shortstack{LPIPS\\Alex$\downarrow$} & DreamSim$\downarrow$ & MIND$\downarrow$ \\
\hline
& \textcolor{gray}{Copy nearest input} & \textcolor{gray}{10.6} & \textcolor{gray}{.182} & \textcolor{gray}{.673} & \textcolor{gray}{.716} & \textcolor{gray}{10.3} & \textcolor{gray}{.379} & \textcolor{gray}{.637} & \textcolor{gray}{.643} & \textcolor{gray}{10.5} & \textcolor{gray}{.392} & \textcolor{gray}{.629} & \textcolor{gray}{.622} & \textcolor{gray}{10.5} & \textcolor{gray}{.406} & \textcolor{gray}{.631} & \textcolor{gray}{.630} & \textcolor{gray}{.182} & \textcolor{gray}{36.0} \\
\hline
 & BTimer$^{\dagger}$~\cite{zqrgy} & -- & -- & -- & -- & -- & -- & -- & -- & 16.5 & .570 & -- & -- & -- & -- & -- & -- & -- & -- \\
 & CAT4D (half-res)$^{\dagger}$~\cite{zqrqf} & -- & -- & -- & -- & -- & -- & -- & -- & -- & -- & -- & -- & 18.2 & .666 & -- & -- & -- & -- \\
\hline
\multirow{5}{*}{\rotatebox[origin=c]{90}{\shortstack{\textit{4D}\\\textit{recon.}}}} & Shape of Motion~\cite{zqrpp}$^{\ast}$ & 10.8 & .269 & .624 & .632 & 11.3 & .440 & .566 & .519 & 13.8 & .486 & .491 & .413 & 13.7 & .492 & .508 & .442 & .293 & 149 \\
 & 4DGT~\cite{zqrqo} & 10.8 & .231 & .676 & .697 & 11.5 & .419 & .634 & .612 & 11.4 & .430 & .593 & .553 & 11.3 & .440 & .610 & .578 & .294 & 137 \\
 & MoSca~\cite{zqrgo}$^{\ast}$ & 10.9 & .267 & .628 & .632 & 11.3 & .441 & .571 & .516 & 13.7 & .491 & .485 & .398 & 13.5 & .497 & .495 & .420 & .278 & 135 \\
 & World from Motion~\cite{zqrsb}$^{\ast}$ & 11.1 & .294 & .626 & .622 & 11.6 & .463 & .570 & .516 & 14.3 & .508 & .470 & .378 & 14.1 & .516 & .486 & .405 & .234 & 92.6 \\
 & MoVieS~\cite{zqrhe} & 9.08 & .215 & .595 & .612 & 10.6 & .403 & .547 & .522 & 12.3 & .474 & .471 & .421 & 12.3 & .479 & .483 & .434 & .246 & 92.5 \\
\hline
\multirow{9}{*}{\rotatebox[origin=c]{90}{\shortstack{\textit{Warp}}}} & TrajAttn~\cite{zqrqk} & 13.2 & .301 & .611 & .606 & 13.4 & .471 & .563 & .524 & 13.6 & .490 & .521 & .469 & 13.5 & .499 & .543 & .498 & .232 & 60.3 \\
 & TrajectoryCrafter~\cite{zqrrd} & 12.3 & .265 & .598 & .594 & 12.5 & .445 & .551 & .514 & 13.4 & .476 & .504 & .450 & 13.1 & .479 & .523 & .477 & .189 & 53.0 \\
 & CogNVS~\cite{zqrbo}$^{\ast}$ & 13.7 & \zqcn.313 & .545 & \zqco.509 & 14.1 & \zqco.480 & \zqco.493 & \zqcn.417 & \zqcn15.2 & \zqcn.516 & \zqcn.422 & \zqcn.338 & \zqcn15.2 & \zqcn.523 & \zqcn.441 & \zqcn.360 & .157 & 50.6 \\
 & SierpinskiCam~\cite{zqrqc} & 14.0 & .291 & .548 & .523 & 14.1 & .464 & .504 & .439 & 14.2 & .480 & .466 & .385 & 13.9 & .486 & .489 & .418 & .160 & 41.0 \\
 & EX-4D~\cite{zqrfg} & \zqcn14.3 & \zqco.311 & .548 & .533 & \zqcn14.4 & \zqcn.481 & .512 & .468 & 14.6 & .507 & .465 & .407 & 14.3 & .512 & .487 & .434 & .148 & 40.3 \\
 & NeoVerse~\cite{zqrqt} & 13.8 & .283 & \zqcn.531 & \zqcn.500 & 13.8 & .460 & \zqcn.490 & \zqco.423 & 13.9 & .477 & .453 & .374 & 13.9 & .490 & .465 & .391 & .138 & 36.4 \\
 & GEN3C~\cite{zqrjc} & \zqco14.1 & .295 & .538 & .510 & \zqco14.2 & .473 & .496 & .437 & \zqco15.1 & \zqco.513 & .429 & .356 & \zqco15.1 & \zqco.520 & \zqco.446 & .378 & .130 & 34.7 \\
 & Holo4D~\cite{zqrgk} & 13.6 & .279 & \zqco.537 & .514 & 13.5 & .458 & .496 & .440 & 14.3 & .489 & .431 & .351 & 14.1 & .495 & .455 & .382 & .118 & \zqco26.3 \\
 & Vista4D~\cite{zqrhf} & 12.6 & .270 & .545 & .513 & 12.8 & .448 & .502 & .441 & 14.0 & .484 & \zqco.426 & \zqco.344 & 13.8 & .491 & .449 & \zqco.375 & \zqco.117 & \zqcn25.4 \\
\hline
\multirow{8}{*}{\rotatebox[origin=c]{90}{\shortstack{\textit{Direct}}}} & GCD~\cite{zqrpf} & 11.8 & .280 & .729 & .774 & 11.6 & .450 & .682 & .686 & 11.5 & .457 & .678 & .670 & 11.4 & .470 & .680 & .677 & .430 & 230 \\
 & ReCamMaster~\cite{zqrn} & 10.3 & .202 & .696 & .743 & 9.97 & .389 & .666 & .675 & 10.7 & .407 & .634 & .623 & 10.5 & .421 & .646 & .643 & .259 & 56.2 \\
 & BulletTime~\cite{zqrpq} & 11.0 & .216 & .694 & .735 & 10.9 & .402 & .658 & .660 & 11.0 & .415 & .633 & .622 & 10.9 & .430 & .646 & .643 & .210 & 53.1 \\
 & SpaceTimePilot~\cite{zqrfj} & 11.0 & .196 & .670 & .724 & 10.7 & .388 & .643 & .646 & 10.9 & .412 & .609 & .588 & 10.9 & .428 & .617 & .601 & .214 & 47.0 \\
 & ReDirector~\cite{zqrip} & 11.6 & .206 & .648 & .673 & 11.4 & .396 & .610 & .598 & 11.2 & .407 & .606 & .583 & 11.1 & .423 & .624 & .605 & .237 & 42.0 \\
 & InfCam~\cite{zqrgc} & 10.7 & .194 & .663 & .703 & 10.5 & .385 & .631 & .634 & 10.6 & .398 & .624 & .613 & 10.5 & .411 & .631 & .625 & .184 & 37.5 \\
 & CameraAnything~\cite{zqrgx} & 11.1 & .219 & .655 & .676 & 10.9 & .401 & .624 & .616 & 11.1 & .411 & .594 & .565 & 11.2 & .431 & .604 & .580 & .159 & 33.6 \\
 & AnyView~\cite{zqrpg} & 13.5 & .265 & .567 & .537 & 13.2 & .439 & .547 & .496 & 13.4 & .446 & .511 & .436 & 13.6 & .466 & .510 & .434 & \zqcn.111 & 30.5 \\
 & \method (ours) & \zqcm15.8 & \zqcm.370 & \zqcm.422 & \zqcm.349 & \zqcm16.0 & \zqcm.536 & \zqcm.378 & \zqcm.281 & \zqcm16.1 & \zqcm.548 & \zqcm.353 & \zqcm.262 & \zqcm16.2 & \zqcm.548 & \zqcm.370 & \zqcm.276 & \zqcm.0892 & \zqcm16.2 \\
\bottomrule
\end{tabular}
}
\end{table*}

\zqbx{DyCheck.}
On MIND, \method scores 16.2, against 25.4 for Vista4D, the closest baseline (\cref{zqrot}).
On PSNR, \method leads the strongest rerun by 1.5\,dB in the NeoVerse setup (EX-4D, 15.8 against 14.3\,dB) and by 0.9\,dB on the official set (CogNVS, 16.1 against 15.2\,dB).
\Cref{zqref} shows predictions from both validation cameras.

\begin{table*}[!tbp]
\caption{\textbf{Results on AnyViewBench.} We rank methods on the 256 zero-shot episodes. The in-distribution columns score 316 test episodes from datasets in AnyView's training mixture~\cite{zqrpg}.}
\label{zqron}
\centering
\scriptsize\renewcommand{\arraystretch}{.92}
\adjustbox{max width=\linewidth}{
\setlength{\tabcolsep}{2.5pt}
\begin{tabular}{@{}cl||cccc|cc|cccc|cc}
\toprule
 & & \multicolumn{6}{c|}{Zero-shot} & \multicolumn{6}{c}{In-distribution} \\
& Method & PSNR$\uparrow$ & SSIM$\uparrow$ & \shortstack{LPIPS\\VGG$\downarrow$} & \shortstack{LPIPS\\Alex$\downarrow$} & DreamSim$\downarrow$ & MIND$\downarrow$ & PSNR$\uparrow$ & SSIM$\uparrow$ & \shortstack{LPIPS\\VGG$\downarrow$} & \shortstack{LPIPS\\Alex$\downarrow$} & DreamSim$\downarrow$ & MIND$\downarrow$ \\
\hline
& \textcolor{gray}{Copy nearest input} & \textcolor{gray}{9.77} & \textcolor{gray}{.307} & \textcolor{gray}{.684} & \textcolor{gray}{.686} & \textcolor{gray}{.361} & \textcolor{gray}{22.7} & \textcolor{gray}{11.7} & \textcolor{gray}{.383} & \textcolor{gray}{.633} & \textcolor{gray}{.640} & \textcolor{gray}{.320} & \textcolor{gray}{83.7} \\
\hline
\multirow{4}{*}{\rotatebox[origin=c]{90}{\shortstack{\textit{4D}\\\textit{recon.}}}} & 4DGT~\cite{zqrqo} & 8.43 & .219 & .680 & .802 & .572 & 364 & 9.40 & .208 & .678 & .815 & .646 & 684 \\
 & Shape of Motion~\cite{zqrpp}$^{\ast}$ & 7.79 & .359 & .711 & .776 & .624 & 359 & 8.89 & .378 & .676 & .719 & .571 & 400 \\
 & MoSca~\cite{zqrgo}$^{\ast}$ & 7.04 & .352 & .695 & .743 & .591 & 354 & 8.47 & .377 & .661 & .698 & .573 & 401 \\
 & MoVieS~\cite{zqrhe} & 8.53 & .187 & .667 & .748 & .515 & 295 & 10.0 & .228 & .646 & .724 & .483 & 279 \\
\hline
\multirow{9}{*}{\rotatebox[origin=c]{90}{\shortstack{\textit{Warp}}}} & CogNVS~\cite{zqrbo}$^{\ast}$ & 11.3 & \zqcm.442 & \zqco.629 & .632 & .406 & 104 & 13.5 & .494 & .594 & .595 & .368 & 113 \\
 & SierpinskiCam~\cite{zqrqc} & \zqcn11.5 & .385 & .659 & .656 & .450 & 98.5 & 13.8 & .455 & .606 & .600 & .372 & 102 \\
 & NeoVerse~\cite{zqrqt} & 10.5 & .330 & .672 & .650 & .404 & 79.3 & 12.7 & .384 & .639 & .643 & .372 & 106 \\
 & TrajectoryCrafter~\cite{zqrrd} & 10.5 & .350 & .647 & .629 & .406 & 77.2 & 11.8 & .377 & .632 & .638 & .383 & 91.6 \\
 & EX-4D~\cite{zqrfg} & \zqco11.3 & \zqco.407 & .642 & .632 & .399 & 75.3 & 13.6 & .462 & .606 & .601 & .351 & 90.2 \\
 & TrajAttn~\cite{zqrqk} & 10.2 & .367 & .656 & .643 & .398 & 65.0 & 12.9 & .450 & .602 & .589 & .358 & 83.7 \\
 & GEN3C~\cite{zqrjc} & 10.7 & .356 & .635 & \zqco.617 & .342 & 60.5 & 13.0 & .400 & .596 & .580 & .302 & 77.6 \\
 & Holo4D~\cite{zqrgk} & 10.5 & .361 & .638 & .619 & .350 & \zqco45.1 & 13.0 & .418 & .595 & .582 & .283 & 51.0 \\
 & Vista4D~\cite{zqrhf} & 11.1 & .364 & \zqcn.616 & \zqcn.585 & \zqcn.311 & \zqcn36.8 & 13.1 & .421 & .589 & .569 & .270 & 52.9 \\
\hline
\multirow{8}{*}{\rotatebox[origin=c]{90}{\shortstack{\textit{Direct}}}} & GCD~\cite{zqrpf} & 10.4 & .370 & .701 & .723 & .559 & 265 & 14.1 & .484 & .618 & .615 & .401 & 182 \\
 & CameraAnything~\cite{zqrgx} & 9.17 & .279 & .729 & .740 & .546 & 176 & 10.5 & .279 & .709 & .727 & .527 & 280 \\
 & ReCamMaster~\cite{zqrn} & 10.2 & .358 & .706 & .726 & .498 & 140 & 12.6 & .445 & .674 & .717 & .511 & 253 \\
 & BulletTime~\cite{zqrpq} & 10.3 & .321 & .688 & .686 & .494 & 137 & 12.7 & .400 & .645 & .644 & .438 & 162 \\
 & ReDirector~\cite{zqrip} & 10.0 & .280 & .707 & .708 & .509 & 125 & 11.1 & .293 & .702 & .720 & .563 & 296 \\
 & SpaceTimePilot~\cite{zqrfj} & 10.2 & .342 & .697 & .714 & .481 & 123 & 12.7 & .435 & .680 & .745 & .536 & 280 \\
 & AnyView~\cite{zqrpg} & 11.2 & .343 & .642 & .627 & \zqco.336 & 81.5 & 17.8 & .545 & .443 & .345 & .136 & 38.8 \\
 & InfCam~\cite{zqrgc} & 9.93 & .317 & .704 & .712 & .414 & 59.6 & 12.0 & .405 & .666 & .698 & .415 & 156 \\
 & \method (ours) & \zqcm12.6 & \zqcn.437 & \zqcm.563 & \zqcm.515 & \zqcm.223 & \zqcm36.4 & 14.3 & .460 & .529 & .490 & .192 & 38.7 \\
\bottomrule
\end{tabular}
}
\end{table*}

\zqbx{AnyViewBench.}
On the zero-shot split, \method reaches a MIND of 36.4, against 36.8 for Vista4D, the closest baseline (\cref{zqron}).
It also has the lowest LPIPS (.563 against .616 for Vista4D) and the highest PSNR, 1.1\,dB above the next-best baseline, SierpinskiCam.
CogNVS has a slightly higher SSIM (.442 against .437).
On the in-distribution split, drawn from datasets in AnyView's training mixture, AnyView leads on PSNR (17.8 against 14.3\,dB), SSIM, LPIPS, and DreamSim.
\method is second on PSNR, LPIPS, and DreamSim, and matches AnyView on MIND (38.7 against 38.8).
On both splits, all four 4D reconstruction baselines score worse than copying the nearest input on PSNR, LPIPS (AlexNet), DreamSim, and MIND.
Examples from all four zero-shot groups in \cref{zqref} show how hard it is to reconstruct regions unseen in the inputs.

\clearpage
\makeatletter
\@dblfpsep=\zqci
\makeatother

\clearpage

\clearpage
\section{Scaling with pretraining}
\label{zqrlo}

\begin{figure*}[b]
\centering
\input{t034.tex}
\begin{prebuilt}{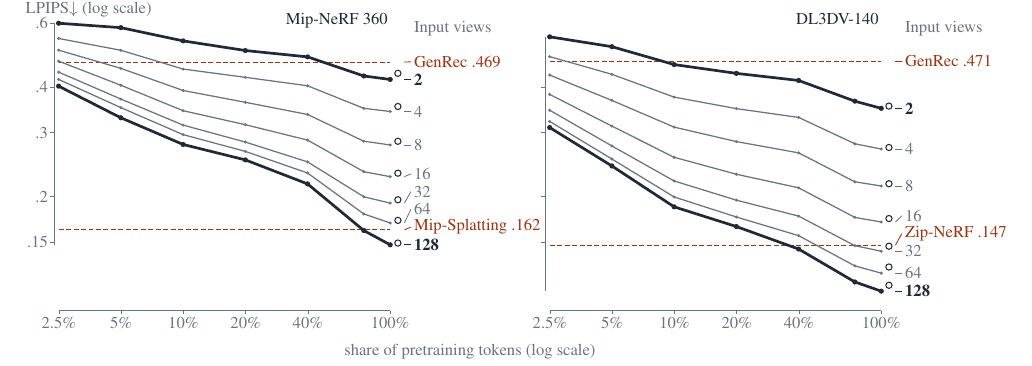}\end{prebuilt}
\caption{\textbf{Reconstruction at pretraining checkpoints.} We report LPIPS, on a log scale, at the checkpoints of \cref{zqrda}, one line per number of input views. The gain from more pretraining grows with the number of input views. Open circles are our final, post-trained model, and dashed lines are the strongest baseline in \cref{zqrom} with 2 and with 128 views.}
\label{zqrdb}
\end{figure*}

To measure how performance scales with pretraining, we evaluate intermediate checkpoints of our 14B run on the reconstruction and generation benchmarks of \cref{zqrlf,zqrlr}; the checkpoints roughly double in tokens.

\zqbx{Finetuning recipe.}
Early checkpoints were trained on square views at $256{\times}256$ or $512{\times}512$, without the centered rotary coordinates and lens models of phase~\zqd{} (\cref{zqrju}), so they cannot be evaluated at the benchmark resolution as they are.
We therefore finetune each for 2{,}000 steps of 921{,}600 tokens with the recipe of phase~\zqd{}: its data mixture of view-generation lanes, views of up to $720{\times}1280$, sequences of up to 128 views, and teacher forcing.

\zqbx{Optimization.}
The finetunes use the optimizer settings of \cref{zqrnh}: AdamW with $(\beta_1, \beta_2) = (.9, .95)$, weight decay .01, and gradient clipping at a global norm of 1.
Each initializes its raw and EMA weights from the checkpoint and starts with a new optimizer state.
The learning rate warms up linearly from zero over 400 steps to $3.67{\times}10^{-6}$ and then stays constant.
We evaluate the raw weights of each finetune, since we find that its EMA weights perform poorly after so short a run; we evaluate the final checkpoint as it is, with its EMA weights and no finetune.
For reconstruction, every checkpoint samples with 50 steps and classifier-free guidance at 2.5; for Orbia, with 20 steps.

\begin{table}[t]
\caption{\textbf{Reconstruction over pretraining.} We report LPIPS$\downarrow$ by number of input views at the checkpoints of \cref{zqrda}, which plots the mean; we first finetune every checkpoint but the final one for 2{,}000 steps. Post-trained is our final model, distilled to 8 steps (\cref{zqrom}). The numbers are comparable to those in \cref{zqrei}.}
\label{zqrno}
\centering
\footnotesize
\adjustbox{max width=\linewidth}{
\setlength{\tabcolsep}{2.5pt}
\begin{tabular}{@{}cr||ccccccc|c@{}}
\toprule
 & & \multicolumn{7}{c|}{Input views} & \\
 & Tokens (\%) & 2 & 4 & 8 & 16 & 32 & 64 & 128 & Mean \\ \hline
\multirow{8}{*}{\rotatebox[origin=c]{90}{\scriptsize\textit{Mip-NeRF 360}}} & 2.49 & .600 & .545 & .506 & .472 & .440 & .420 & .403 & .484 \\
 & 4.98 & .584 & .506 & .451 & .405 & .371 & .351 & .330 & .428 \\
 & 9.96 & .537 & .449 & .392 & .345 & .315 & .296 & .278 & .373 \\
 & 19.9 & .505 & .426 & .364 & .316 & .283 & .266 & .252 & .344 \\
 & 39.8 & .485 & .404 & .337 & .286 & .249 & .232 & .217 & .316 \\
 & 74.5 & .430 & .350 & .284 & .234 & .200 & .179 & .161 & .263 \\
 & 100 & .420 & .343 & .278 & .227 & .192 & .169 & .147 & .254 \\
\cline{2-10}
 & Post-trained & .437 & .354 & .284 & .232 & .196 & .172 & .149 & .261 \\
\hline
\multirow{8}{*}{\rotatebox[origin=c]{90}{\scriptsize\textit{DL3DV-140}}} & 2.49 & .551 & .486 & .432 & .382 & .346 & .322 & .310 & .404 \\
 & 4.98 & .517 & .434 & .368 & .313 & .276 & .254 & .243 & .344 \\
 & 9.96 & .462 & .376 & .311 & .257 & .221 & .200 & .187 & .288 \\
 & 19.9 & .437 & .349 & .283 & .230 & .196 & .176 & .165 & .262 \\
 & 39.8 & .418 & .330 & .264 & .211 & .177 & .156 & .143 & .243 \\
 & 74.5 & .366 & .280 & .220 & .175 & .146 & .129 & .116 & .205 \\
 & 100 & .350 & .270 & .214 & .170 & .141 & .123 & .110 & .197 \\
\cline{2-10}
 & Post-trained & .355 & .273 & .217 & .174 & .146 & .128 & .114 & .201 \\
\bottomrule
\end{tabular}
}
\end{table}

\zqbx{Reconstruction quality improves with more pretraining.}
On DL3DV and Mip-NeRF 360, LPIPS falls from each checkpoint to the next at every number of input views (\cref{zqrno,zqrdb}).
The gain grows with the number of views: from the first checkpoint to the final checkpoint, LPIPS on Mip-NeRF 360 falls by 30\% with 2 views (.600 to .420) and by 64\% with 128 views (.403 to .147).
On Mip-NeRF 360, the strongest baseline at each end of the range is ahead of the first five checkpoints and behind the last two: GenRec with 2 views (.469) and Mip-Splatting with 128 views (.162).

\newpage
\begin{figure}[t]
\centering
\input{t034.tex}
\begin{prebuilt}{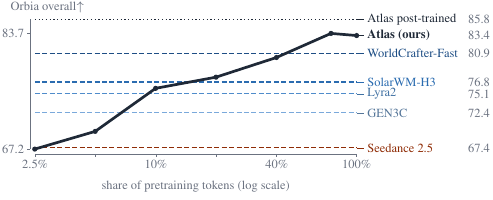}\end{prebuilt}
\caption{\textbf{Generation improves with more pretraining.}
We report the Orbia overall score of the checkpoints of \cref{zqrda}, each sampled with 20 steps. Dashed lines are four baseline world models (blue) and the strongest TI2V model (red); the dotted line is our final, post-trained model.}
\label{zqrcz}
\end{figure}

\begin{table}[t]
\caption{\textbf{Generation over pretraining.} We report Orbia~\cite{zqrhr} scores on all 720 cases at the checkpoints of \cref{zqrda}, each sampled with 20 steps, with Orbia's updated evaluator (\cref{zqrll}). Post-trained is our final model, distilled to 8 steps. Camera control gains the most and visual quality the least.}
\label{zqrnn}
\centering
\footnotesize
\adjustbox{max width=\linewidth}{
\setlength{\tabcolsep}{3pt}
\begin{tabular}{@{}r||cccccc|c@{}}
\toprule
Tokens (\%) & \makecell{Cam\\Ctrl.$\uparrow$} & \makecell{Vis.\\Qual.$\uparrow$} & \makecell{Input\\Pres.$\uparrow$} & \makecell{Content\\Pers.$\uparrow$} & \makecell{3D\\Cons.$\uparrow$} & \makecell{Temp.\\Stab.$\uparrow$} & Overall$\uparrow$ \\ \hline
2.49 & 59.5 & 65.8 & 65.4 & 73.7 & 61.0 & 79.6 & 67.2 \\
4.98 & 64.6 & 67.6 & 66.3 & 75.6 & 62.6 & 81.4 & 69.8 \\
9.96 & 74.1 & 70.6 & 74.2 & 84.9 & 69.6 & 84.3 & 75.9 \\
19.9 & 80.7 & 69.9 & 73.9 & 85.1 & 69.1 & 85.1 & 77.5 \\
39.8 & 88.4 & 70.2 & 77.4 & 86.3 & 69.6 & 86.5 & 80.3 \\
74.5 & 90.0 & 74.2 & 82.2 & 90.9 & 75.7 & 89.0 & 83.7 \\
100 & 90.0 & 74.0 & 82.0 & 90.4 & 74.9 & 88.6 & 83.4 \\
\hline
Post-trained & 93.3 & 77.0 & 83.6 & 90.9 & 75.3 & 91.1 & 85.8 \\
\bottomrule
\end{tabular}
}
\end{table}
\zqbx{Later checkpoints also generate better.}
\Cref{zqrcz} scores the same checkpoints on the 720 cases of Orbia: the overall score rises from 67.2 at 2.5\% of the tokens to 83.7 at 75\%, and the final checkpoint, at 83.4, is 2.4 below our post-trained model.
By tier (\cref{zqrnn}), control gains the most, from 59.5 to 90.0, and quality the least, from 65.8 to 74.0.

\FloatBarrier

\end{document}